\documentclass[10pt,twocolumn,letterpaper]{article}

\usepackage[pagenumbers]{cvpr}

\usepackage{cuted}

\usepackage{currfile}

\usepackage{caption}

\usepackage{tikz}
\usetikzlibrary{arrows.meta,calc,fit,backgrounds}
\newcommand{\wavedivider}[1]{\begin{tikzpicture}[baseline=0pt]%
  \pgfmathsetmacro\wvH{(#1)/28.45274}%
  \draw[black!40, line width=0.45pt, domain=0:1, samples=400, variable=\t]
    plot ({0.03*sin(\t*\wvH/0.24*360)}, {\t*\wvH});%
  \end{tikzpicture}}
\newsavebox{\wsL}\newsavebox{\wsR}\newlength{\wsH}
\NewDocumentCommand{\wavesplit}{O{0pt}O{0pt}mm}{\sbox{\wsL}{#3}\sbox{\wsR}{#4}%
  \setlength{\wsH}{\ht\wsL}\ifdim\ht\wsR>\wsH\setlength{\wsH}{\ht\wsR}\fi
  \usebox{\wsL}\hfill\hspace*{#1}\wavedivider{\wsH-#2}\hspace*{-#1}\hfill\usebox{\wsR}}
\DeclareRobustCommand{\camicon}{\raisebox{-0.2ex}{\tikz{\fill[black!55, rounded corners=1pt] (0,0) rectangle (0.28,0.22); \fill[white, rounded corners=0.4pt] (0.04,0.035) rectangle (0.24,0.17); \fill[white] (0.1,0.17) rectangle (0.18,0.2); \fill[black!55] (0.14,0.1) circle (0.035);}}}

\usepackage{paperstyle}
\newcommand{\abselect}{0}
\ExplSyntaxOn
\int_new:N \l__ab_idx_int
\NewDocumentCommand{\ab}{}{ \int_zero:N \l__ab_idx_int \__ab_next: }
\cs_new_protected:Npn \__ab_next: { \peek_meaning:NTF [ { \__ab_opt:w } { } }
\cs_new_protected:Npn \__ab_opt:w [#1]
  {
    \int_incr:N \l__ab_idx_int
    \int_compare:nNnTF { \abselect } = { 0 }
      {
        \int_compare:nNnT { \l__ab_idx_int } > { 1 } { \textcolor{gray}{\,|\,} }
        \exp_args:Ne \textcolor
          { abcolor \int_eval:n { \int_mod:nn { \l__ab_idx_int - 1 } { 6 } + 1 } }
          {#1}
      }
      { \int_compare:nNnT { \l__ab_idx_int } = { \abselect } {#1} }
    \__ab_next:
  }
\ExplSyntaxOff

\usepackage[subtle]{savetrees}

\newif\ifsepappendix
\sepappendixfalse
\DeclareRobustCommand{\appendixref}[2]{\ifsepappendix#1\else#2\fi}
\newif\ifsuppappended
\suppappendedtrue
\DeclareRobustCommand{\suppref}[2]{\ifsuppappended#2\else#1\fi}

\makeatletter
\renewcommand\paragraph{\@startsection{paragraph}{4}{\z@}%
  {3pt \@plus 1pt \@minus 1pt}{-1em}{\normalfont\normalsize\bfseries}}
\g@addto@macro\normalsize{%
  \setlength\abovedisplayskip{4pt \@plus 2pt \@minus 3pt}%
  \setlength\belowdisplayskip{4pt \@plus 2pt \@minus 3pt}%
  \setlength\abovedisplayshortskip{0pt \@plus 2pt}%
  \setlength\belowdisplayshortskip{3pt \@plus 2pt \@minus 1pt}}
\makeatother

\usepackage{xspace}
\NewDocumentCommand{\ours}{o}{\textsc{Crumble}\IfValueT{#1}{\,{\footnotesize(#1)}}\xspace}
\NewDocumentCommand{\ourslogo}{o}{\crumbleiconimg\;\textcolor{crumble}{\textsc{Crumble}}\IfValueT{#1}{\,{\footnotesize(#1)}}\xspace}
\newcommand{\shadestrut}{\rule{0pt}{\dimexpr\ht\strutbox+0.18em\relax}}
\NewDocumentCommand{\ourstable}{o}{\shadestrut\crumbleiconimg[0.7em]\;\textcolor{crumble}{\textsc{Crumble}}\IfValueT{#1}{\,{\footnotesize(#1)}}\xspace}

\usepackage{xsavebox}
\input{fig/crumble_icon}
\newcommand{\oursdata}{HOIGen1M-3D\xspace}

\usepackage{colortbl}
\usepackage{pifont}
\usepackage{dsfont}
\newcommand{\cmark}{\ding{51}}
\newcommand{\xmark}{\ding{55}}
\newcommand{\g}{\color{basegray}}
\newcommand{\tablegroup}[2]{\multicolumn{#1}{l}{\footnotesize\color{grouplabel}\textit{#2}}}
\newcommand{\thinrule}{\arrayrulecolor{lightgray}%
    \specialrule{0.05em}{\dimexpr\aboverulesep*5/8\relax}{\dimexpr\belowrulesep+\aboverulesep*3/8\relax}%
    \arrayrulecolor{black}}
\newcommand{\halfthinrule}{\arrayrulecolor{lightgray}%
    \specialrule{0.05em}{0pt}{\dimexpr(\aboverulesep+\belowrulesep)/2-0.025em\relax}%
    \arrayrulecolor{black}}

\newsavebox{\sbsBoxA}\newsavebox{\sbsBoxB}
\newlength{\sbsAvail}\newlength{\sbsSum}\newlength{\sbsWA}\newlength{\sbsWB}
\newcommand{\sidebysidetables}[4]{%
    \sbox{\sbsBoxA}{#1}\sbox{\sbsBoxB}{#3}%
    \setlength{\sbsAvail}{\dimexpr\textwidth-2em\relax}%
    \setlength{\sbsSum}{\dimexpr\wd\sbsBoxA+\wd\sbsBoxB\relax}%
    \ifdim\sbsSum>\sbsAvail
        \setlength{\sbsWA}{\numexpr\wd\sbsBoxA*\sbsAvail/\sbsSum\relax sp}%
        \setlength{\sbsWB}{\numexpr\wd\sbsBoxB*\sbsAvail/\sbsSum\relax sp}%
    \else
        \setlength{\sbsWA}{\wd\sbsBoxA}\setlength{\sbsWB}{\wd\sbsBoxB}%
    \fi
    \begin{minipage}[t]{\sbsWA}\vspace{0pt}\centering\resizebox{\sbsWA}{!}{\usebox{\sbsBoxA}}#2\end{minipage}\hfill
    \begin{minipage}[t]{\sbsWB}\vspace{0pt}\centering\resizebox{\sbsWB}{!}{\usebox{\sbsBoxB}}#4\end{minipage}%
}

\newsavebox{\fitBox}
\newcommand{\fitlinewidth}[1]{%
    \sbox{\fitBox}{#1}%
    \ifdim\wd\fitBox>\linewidth\resizebox{\linewidth}{!}{\usebox{\fitBox}}\else\usebox{\fitBox}\fi
}

\usepackage{circledsteps}
\usepackage{comment}

\definecolor{cvprblue}{rgb}{0.21,0.49,0.74}
\usepackage[pagebackref,breaklinks,colorlinks,allcolors=cvprblue]{hyperref}

\def\confName{CVPR}
\def\confYear{2027}

\title{
\ourslogo: Large-Scale Pretraining for\\
Human-Object Interaction Reconstruction
}

\author{
    {
        Alexandros Benetatos\textsuperscript{1}\quad\quad
        Ilya A. Petrov\textsuperscript{2,3}\quad\quad
        Gerard Pons-Moll\textsuperscript{2,3,4}\quad\quad
        Gül Varol\textsuperscript{1}
    }\\[0.2em]
    {
        \small\textsuperscript{1} LIGM, École des Ponts, IP Paris, Univ Gustave Eiffel, CNRS\quad
        \small\textsuperscript{2} University of Tübingen, Germany
    }\\
    {
        \small\textsuperscript{3} Tübingen AI Center, Germany\quad
        \small\textsuperscript{4} Max Planck Institute for Informatics, Saarland Informatics Campus, Germany
    }\\[0.2em]
    {\tt\normalsize \href{https://crumble.abenetatos.com}{crumble.abenetatos.com}}
}

\begin{document}
\maketitle
\setlength{\stripsep}{8pt plus 2pt minus 2pt}
\begin{strip}
\centering
\resizebox{0.95\linewidth}{!}{\input{fig/teaser_tikz_v3}}
\captionsetup{hypcap=false}
\captionof{figure}{\textbf{Large-scale pseudo-labels allow feedforward human-object interaction reconstruction in the wild:} We automatically annotate images from the interaction dataset HOIGen-1M~\cite{hoigen1m} with 3D humans and objects to collect \oursdata (left). Trained on this, we obtain \ours, a feedforward model which outperforms state-of-the-art reconstruction methods (right). Each human-object pair is identified via an external model \cite{sam3,gemini38flash}, and individually input to our model to output a single HOI along with a human-to-object distance field, shown with the color coding.
}
\captionsetup{hypcap=true}
\label{fig:\currfilebase}%
\end{strip}

\begin{abstract}
Images of people interacting with objects are abundant, yet their 3D annotations are scarce and mostly limited to lab captures.
Existing approaches to 3D human-object interaction reconstruction either train on these constrained datasets and fail to generalize, or rely on foundation models for initialization followed by typically costly per-image optimization.
Our key idea is to trade clean labels and test-time optimization for large-scale noisy supervision.
We automatically annotate 1.45M diverse in-the-wild interactions with off-the-shelf foundation models that reconstruct humans and objects independently, and align them through monocular depth estimates.
Individually, these labels can be noisy; at scale, they enable training our
model \ours,
which jointly predicts
whole-body human and object poses, along with an interaction distance field, from a single image.
On the challenging Open3DHOI in-the-wild benchmark, it outperforms all optimization-based and initialization-free learning-based
methods without any initialization or test-time optimization.
We also show successful transfer results on the standard in-lab BEHAVE benchmark.
Beyond reconstruction, probing \ours's frozen features sets a new state of the art for dense 3D human contact estimation on the DAMON and 3DIR benchmarks, surpassing all specialized methods.
Our data, code, and models will be publicly released.
\end{abstract}

\section{Introduction}
\label{sec:intro}

Object interaction is an integral part of daily life, spanning activities
from grasping and manipulating tools to sitting on furniture or carrying personal belongings.
Recovering these diverse interactions in 3D from images is therefore an important step towards understanding the physical world.
While the field has made progress in independently estimating the human \cite{prompthmr,camerahmr,hmrKanazawa17,goel2023humans4d,yang2026sam3dbody} or
the object geometry \cite{sam3dobj,yang2024hunyuan3d,xiang2024trellis},
reconstructing a coherent 3D human-object \textit{interaction} (HOI) remains challenging, as recovering their relative configuration from 2D observations is non-trivial, especially for \textit{any} object `in the wild'.

Existing approaches to HOI reconstruction broadly follow two directions.
Learning-based feedforward methods~\cite{contho,hoitg,stackflow,hdm,lexisflow} directly predict human-object configurations from images.
However, because they rely on laboratory-captured~\cite{behave} or procedurally synthesized~\cite{hdm} training data, their generalization to diverse in-the-wild interactions is limited.
Optimization-based methods~\cite{phosa,pico,open3dhoi,tehor,chore,wildhoi,interactvlm} therefore remain competitive and prevalent.
They combine human and object reconstruction priors with image evidence and interaction constraints.
However, they require per-image fitting, which makes inference computationally expensive and sensitive to initialization.

A fundamental obstacle is the lack of large-scale 3D training data. Most existing datasets are captured in controlled laboratory environments using calibrated multi-view cameras and a limited set of object instances \cite{behave,intercap,hodome,imhd} (see \cref{tab:hoi_datasets}). In-the-wild datasets rely on human intervention to produce or correct annotations \cite{wildhoi,open3dhoi}.
To the best of our knowledge, Open3DHOI~\cite{open3dhoi} is the only in-the-wild benchmark with diverse objects, but it provides only small-scale evaluation data without a corresponding training set. Consequently, models trained on available 3D annotations have limited exposure to the diversity of real-world interactions, restricting their ability to generalize beyond the few objects and settings these datasets cover.
In contrast, images depicting human-object interactions are abundant on the internet,
but it is not straightforward to leverage them. One needs to identify interacting human-object pairs in images,
and also recover their meshes in a shared 3D coordinate frame.
Manually annotating such interactions at the scale needed to train reconstruction models is impractical.

We address these challenges by introducing a large-scale automatic annotation pipeline that turns readily available interaction images into noisy but diverse 3D supervision.
Starting from HOIGen-1M~\cite{hoigen1m}, a large set of HOI videos originally collected for video generation,
we leverage off-the-shelf foundation models to independently reconstruct humans and objects, and align their predictions in a shared 3D coordinate frame using monocular scene geometry.
A naive reconstruction pipeline results in an extreme level of noise, due to close-ups, tiny humans in the background, large human-object distances and many more reasons. We carefully design a framework to identify relevant interactions via a VLM~\cite{gemini38flash}, and check consistency across expert models such as segmentation \cite{sam3}, depth estimation \cite{moge2}, human pose estimation \cite{khirodkar2026sapiens2,nlf}, hand pose estimation \cite{wilor}, object reconstruction \cite{sam3dobj}, incorporating filtering at several stages of the pipeline.
This yields \oursdata, a dataset of 1.45 million interactions, annotated with SMPL-X~\cite{smplx}
human poses and object meshes (\cref{fig:teaser} left).
Besides 3D annotations, we collect rich metadata such as text descriptions and object categories, which are not used in this work, but will be released for future research.
Although individual 3D pseudo-labels are imperfect, their diversity and scale provide sufficient supervision to learn consistent interaction geometry.
Building on this dataset, we introduce \ours, a feedforward model extending PromptHMR~\cite{prompthmr} by adding an
interaction stream prompted by an object mesh,
to jointly estimate whole-body human pose, including articulated hands, 6DOF object pose and scale,
as well as
dense human-to-object distances (\cref{fig:teaser} right). In particular, the distance representation provides a direct learning signal for interaction geometry, while a consistency objective ties predicted distances to the geometry of the reconstructed human and object, encouraging coherent configurations despite noisy supervision.

Our contributions are the following:~(i)~We introduce \oursdata, a fully automatically annotated dataset comprising 1.45 million 3D \textit{human-object interactions} across 726k diverse \textit{in-the-wild images}, substantially expanding the scale and diversity of available 3D HOI training data.
(ii)~We propose \ours, a feedforward approach for monocular 3D HOI reconstruction that leverages large-scale pseudo-supervision to jointly recover human and object geometry.
(iii)~We demonstrate state-of-the-art performance on the challenging Open3DHOI in-the-wild reconstruction benchmark and show that \ours learns strong interaction-aware features: a simple \textit{probe} on its \textit{frozen representations} achieves state-of-the-art dense human contact estimation on both DAMON and 3DIR benchmarks.

\begin{table}%
    \centering
    \footnotesize
    \setlength{\tabcolsep}{3pt}
    \begin{tabular}{lrrrcl}
        \toprule
        Dataset & \#Obj. & \#Img. & Views & Train & 3D annotation \\
        \midrule
        \tablegroup{6}{Lab} \\
        \enspace BEHAVE~\cite{behave}       & 20    & 61k   & 4  & \cmark & RGB-D fitting \\
        \enspace InterCap~\cite{intercap}   & 10    & 404k  & 6  & \cmark & RGB-D fitting \\
        \enspace HODome~\cite{hodome}       & 23    & 71M   & 76 & \cmark & RGB fit + markers \\
        \enspace CHAIRS~\cite{chairs}       & 81    & 7.4M  & 4  & \cmark & mocap \\
        \enspace IMHD~\cite{imhd}           & 10    & 28.5M & 32 & \cmark & RGB fit + IMU \\
        \thinrule
        \tablegroup{6}{In-the-wild} \\
        \enspace WildHOI~\cite{wildhoi}     & 8     & 477k  & 1  & \cmark & semi-manual \\
        \enspace Open3DHOI~\cite{open3dhoi} & 2.5k  & 2.5k  & 1  & \xmark & manual fixing \\
        \rowcolor{oursrow}
        \enspace  \shadestrut\textcolor{crumble}{\oursdata} & 1.45M & 726k  & 1  & \cmark & fully automatic \\
        \bottomrule
    \end{tabular}
    \caption{\textbf{3D HOI datasets with paired images.}
    \#Obj.: 3D object instances; \#Img.: annotated frames $\times$ views; \textit{Train}: provides a training split.
    \oursdata provides more than a million fully automatic labels for training of feedforward models that generalize in the wild.}
    \label{tab:hoi_datasets}
\end{table}

\section{Related Work}
\label{sec:related_work}
\paragraph{Human-object interaction datasets.}
    Most datasets pairing images with 3D human-object ground truth are captured in the lab: body models and pre-scanned object templates are fitted to multi-view RGB-D~\cite{behave,intercap} or RGB video~\cite{hodome,imhd}, or tracked with motion capture~\cite{chairs,arctic}, with similar setups used for human-scene interaction~\cite{pigraphs,prox,rich}.
    Their labels are accurate, but each dataset covers only a few capture spaces and at most 81 object instances.
    ProciGen~\cite{hdm} increases shape diversity by procedurally transferring the interactions of~\cite{behave,intercap} to 21k object shapes of the same category, but its synthetic renderings inherit the lab-captured interactions
    and lack real appearance and backgrounds.
    Similarly, COSMI~\cite{cosmi} scales lab captures compositionally to multi-object interactions, but produces 3D motions without paired images.
    WildHOI~\cite{wildhoi} and Open3DHOI~\cite{open3dhoi} annotate internet images semi-automatically, but manually correcting off-the-shelf predictions limits them to 8 object categories
    and a 2.5k-image test set, respectively.
    Dense contact annotations~\cite{deco,lemon,pico} are cheaper to collect and can guide optimization-based reconstruction~\cite{pico,interactvlm}, but contacts alone do not fully determine interactions and fail to represent limited-contact cases.
    Meanwhile, 2D HOI and visual relationship datasets~\cite{hico,hico_det,vcoco,pastanet,hake,vrd,visualgenome,openimages,actiongenome,ava,hoigen1m} offer far greater scale and diversity, but lack 3D annotations. We bridge this gap by automatically reconstructing interactions from HOIGen-1M~\cite{hoigen1m}, originally designed for video generation. After filtering unreliable reconstructions, we obtain \oursdata, a fully automatically annotated dataset that brings in-the-wild 3D HOI reconstruction to a scale and diversity difficult to achieve with manual annotation or motion capture (\cref{tab:hoi_datasets}).

\paragraph{3D reconstruction.}
    Human mesh recovery methods estimate a parametric body~\cite{smpl,smplx} from a single image~\cite{hmrKanazawa17,spin,goel2023humans4d,tokenhmr,camerahmr,multihmr,nlf,prompthmr,yang2026sam3dbody}, with dedicated models for hands~\cite{hamer,wilor}.
    Recent advances have enabled reconstructing an object's 3D shape from a single image~\cite{yang2024hunyuan3d,xiang2024trellis}, with SAM~3D~Objects~\cite{sam3dobj} additionally predicting its pose in the scene.
    A mesh can also be retrieved from large 3D collections~\cite{objaverse} with joint image-shape embeddings~\cite{openshape}, as done for HOI reconstruction~\cite{pico,interactvlm}. Pose estimators then recover the 6D pose of a given mesh~\cite{foundpose,foundationpose}.
    However, human and object reconstruction methods operate independently, without reasoning about their interaction. We use them to pseudo-label \oursdata and build on PromptHMR~\cite{prompthmr} to predict both jointly.

\paragraph{Optimization-based HOI reconstruction.}
    Many approaches reconstruct human-object interactions through test-time optimization~\cite{phosa,pico,open3dhoi,tehor,chore,wildhoi,interactvlm,vistracker,intertrack,cari4d}. They typically initialize the human and object with off-the-shelf estimators or 3D shape priors~\cite{pico,interactvlm}, then refine their poses using image evidence and interaction constraints.
    Some rely primarily on hand-designed geometric objectives~\cite{phosa,pico,open3dhoi,tehor}. PHOSA~\cite{phosa} fits object templates to image masks alongside a fixed regressed body, using part contact, scale, depth-ordering, and collision constraints. PICO-fit~\cite{pico} guides joint fitting with contact correspondences retrieved from PICO-db. HOI-Gaussian~\cite{open3dhoi} and TeHOR~\cite{tehor} jointly refine humans and objects represented as 3D Gaussians using rendering and interaction constraints. TeHOR also uses text-guided diffusion priors.
    Others learn the cues that guide the optimization~\cite{chore,wildhoi,interactvlm,vistracker,intertrack,cari4d}. CHORE~\cite{chore} predicts neural distance and correspondence fields, while Huo~\etal~\cite{wildhoi} learn a normalizing-flow prior over 2D human-object keypoint layouts. InteractVLM~\cite{interactvlm} predicts body-object contact correspondences with a fine-tuned vision-language model. Video-based methods~\cite{vistracker,intertrack,cari4d} additionally enforce temporal consistency.
    Even with learned cues, test-time optimization remains computationally costly and sensitive to initialization and noisy predictions.

\paragraph{Learning-based HOI reconstruction.}
    Feedforward methods instead predict 3D human-object interactions from images without requiring external initialization or per-image fitting~\cite{contho,hoitg,stackflow,hdm,lexisflow,scorehoi}.
    CONTHO~\cite{contho} and HOI-TG~\cite{hoitg} first estimate human and object poses within a unified network, then learn to refine their reconstructions guided by predicted contacts or a graph-based encoding of human-object relations, respectively.
    StackFLOW~\cite{stackflow} uses stacked normalizing flows to predict human pose and dense human-object offsets, recovering the object pose through closed-form alignment, with optional post-hoc optimization.
    HDM~\cite{hdm} removes the need for an object template, generating human and object point clouds with a diffusion model trained on procedurally synthesized interactions.
    ScoreHOI~\cite{scorehoi} predicts human and object poses and refines them through iterative score-guided diffusion, using contact and penetration constraints to improve physical plausibility.
    LEXIS-Flow~\cite{lexisflow} extends the pose tokenization of TokenHMR~\cite{tokenhmr} to encode human-object proximity, then uses flow matching over the resulting latent codes and object pose, with decoded proximity fields guiding sampling.
    However, all of these methods learn 3D interactions from lab-captured~\cite{behave,intercap} or synthetic~\cite{hdm} data.
    Even LEXIS-Flow, which targets in-the-wild images, has no 3D interaction supervision from them.
    In contrast, we train on pseudo-labeled in-the-wild images from \oursdata and jointly estimate human body and hand poses, object pose and scale, and per-vertex human-to-object distances.
    The resulting model substantially improves feedforward reconstruction on in-the-wild images (\cref{tab:open3dhoi_comparison}).

\section{Scaling 3D HOI Reconstruction Annotations}
\label{sec:data}

\begin{figure*}
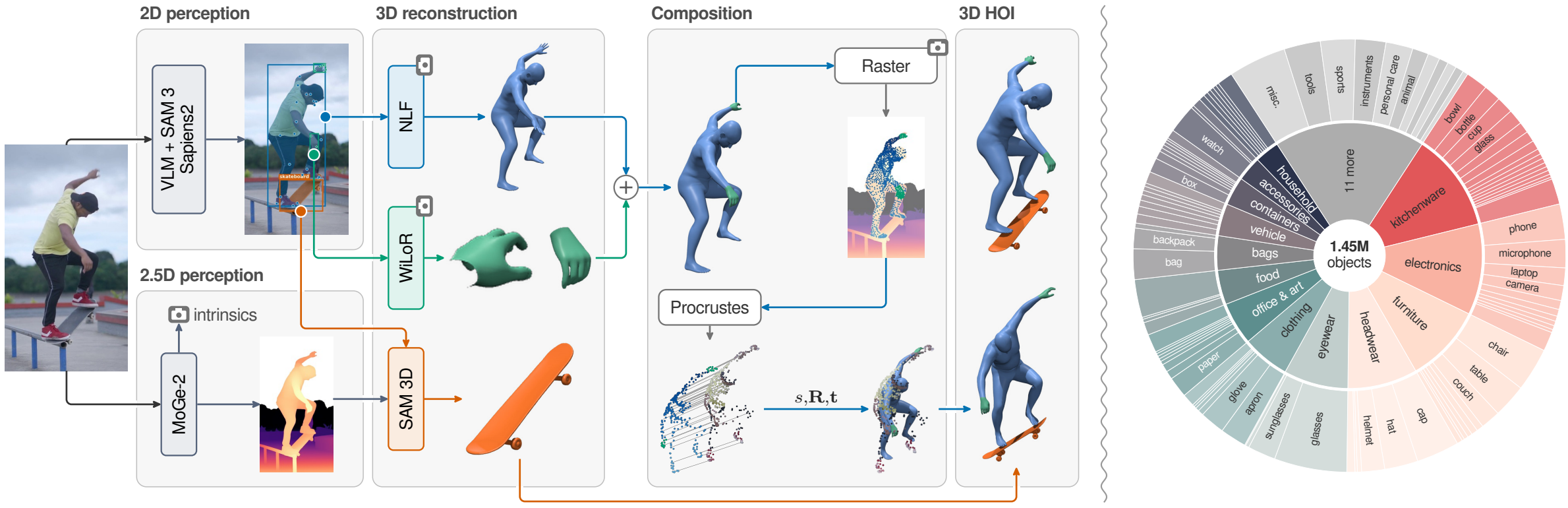
%
    \centering
    \resizebox{0.9\linewidth}{!}{\makebox[\linewidth]{\wavesplit[-0.6mm][1.1mm]{\resizebox{0.69\linewidth}{!}{\input{fig/data_pipeline}}}{\raisebox{9.5pt}{\resizebox{0.28\linewidth}{!}{\input{fig/object_sunburst}}}}}}
    \caption{\textbf{(left) Annotation pipeline overview:} A VLM~\cite{gemini38flash}, SAM~3~\cite{sam3}, and Sapiens2~\cite{khirodkar2026sapiens2} detect the interacting human and object, name and segment them, and localize the hands from 2D keypoints. MoGe-2~\cite{moge2} estimates the metric depth and camera intrinsics. NLF~\cite{nlf}, WiLoR~\cite{wilor}, and SAM~3D~\cite{sam3dobj} then reconstruct the body, hands, and object. The hands are stitched onto the body~\cite{pymafx}. The human mesh is rasterized to find its visible vertices and their 2D location to retrieve corresponding estimated depth values from these pixels; a Procrustes fit~\cite{procrustes} places the human in the point-map frame next to the object. \camicon{}~marks models that use the intrinsics.
    \textbf{(right) Object categories} of the 1.45M object instances that pass all filtering stages in \oursdata: categories (inner ring) and object classes (outer ring), sized by instance count.
    }
    \label{fig:data_pipeline}
\end{figure*}

Our automatic annotation pipeline is illustrated in \cref{fig:data_pipeline} (left). We first identify interacting human-object pairs with 2D foundation models (\cref{ssec:data_label_2d}). We then reconstruct the human and the object independently (\cref{ssec:data_3d}) and place both in a shared 3D frame defined by monocular geometry (\cref{ssec:data_3d_align}).
At each stage, we perform filtering to remove unreliable annotations (\cref{ssec:data_filtering}).

Applied to one million frames sampled from in-the-wild videos, the pipeline yields \oursdata, a dataset of \textbf{1.45M} \textit{human-object interactions} across \textbf{726k} \textit{images} (\cref{tab:hoi_datasets}).
While the labels can be noisy, we accept this trade-off in exchange for scale, as is common in large-scale vision datasets~\cite{radford21clip,miech19howto100m,interpose,align,jft300m,instagram,cc3m,cc12m,sa1b,depthanything}.

\subsection{Data sourcing and 2D annotations}
\label{ssec:data_label_2d}

We source our data from HOIGen-1M~\cite{hoigen1m}, a large-scale dataset of one million video clips depicting human-object interactions. We extract the middle frame of each clip, yielding one million in-the-wild images for our pipeline.

For each image, we first use a vision-language model (VLM)~\cite{gemini38flash} to identify interacting human-object pairs and extract their bounding boxes $\mathbf{B}_\mathrm{H}$ and $\mathbf{B}_\mathrm{O}$, along with textual descriptions of the objects, interactions, and overall scene. We then use SAM 3~\cite{sam3} to segment all human and object instances, using language prompts derived from the VLM-generated object descriptions. To associate these masks with the detected interactions, we select the segmentation instances $\mathbf{S}_\mathrm{H}$ and $\mathbf{S}_\mathrm{O}$ with the highest intersection-over-union (IoU) with the corresponding VLM-predicted bounding boxes. Additionally, we estimate 2D human keypoints using Sapiens2~\cite{khirodkar2026sapiens2}, which we use for accurate hand localization and subsequent quality filtering.

\subsection{Whole-body human and object reconstruction}
\label{ssec:data_3d}
    We obtain whole-body (excluding facial expressions) human reconstructions by combining NLF~\cite{nlf} body estimates with WiLoR~\cite{wilor} hand estimates, while SAM~3D~\cite{sam3dobj} handles the reconstruction and 3D placement of the interacting objects.

    Given the input image $\mathbf{I}$, a human bounding box $\mathbf{B}_\mathrm{H}$, and camera intrinsics $\mathbf{K}$, we use NLF to recover an initial posed SMPL-X~\cite{smplx} mesh $\mathcal{M}_\mathrm{H}^0$ parameterized as $\mathcal{H}^0 = (\boldsymbol{\theta}_\mathrm{H}, \boldsymbol{\beta}_\mathrm{H}, \mathbf{t}_\mathrm{H})$, denoting the body pose, shape, and global translation, respectively.

    To capture fine hand articulation, we use WiLoR to estimate MANO~\cite{mano} finger poses $\boldsymbol{\theta}_\mathrm{M}^h$ and global hand orientations $\mathbf{R}_\mathrm{M}^h$ for each hand $h \in \{\mathrm{L},\mathrm{R}\}$, given the image $\mathbf{I}$, hand bounding boxes $\mathbf{B}_\mathrm{M}^h$ derived from the 2D keypoints, and camera intrinsics $\mathbf{K}$. Following PyMAF-X~\cite{pymafx}, we integrate the hand predictions into SMPL-X by transferring the finger poses and recovering the local wrist rotations as:
    \begin{equation}
        \mathbf{R}_{\mathrm{wrist}}^h = (\mathbf{R}_{\mathrm{arm}}^{0,h})^{-1}\mathbf{R}_\mathrm{M}^h,
        \label{eq:hand_stitch}
    \end{equation}
    where $\mathbf{R}_{\mathrm{arm}}^{0,h}$ denotes the original global rotation of the wrist's parent joint. We also apply elbow-twist compensation~\cite{pymafx} to correct unnatural wrist rotations, yielding a unified SMPL-X mesh $\mathcal{M}_\mathrm{H}$ with refined hand articulation.

    For the object, given the input image $\mathbf{I}$, scene point map $\mathbf{P}$, and segmentation mask $\mathbf{S}_\mathrm{O}$, we use SAM~3D to reconstruct its mesh $\mathcal{M}_\mathrm{O}$, along with its 6DOF pose ($\mathbf{R}_\mathrm{O}$,$\mathbf{t}_\mathrm{O}$) and scale $s_\mathrm{O}$.

\subsection{Depth alignment}
\label{ssec:data_3d_align}

    To bridge 2D annotation and 3D reconstruction, we use MoGe-2~\cite{moge2} to estimate the scene geometry, obtaining a dense metric depth map $\mathbf{D}$, camera intrinsics $\mathbf{K}$, and the corresponding 3D point map $\mathbf{P}$.

    Since the human and object meshes are reconstructed independently, their scale and depth are not consistent with each other. Following prior work~\cite{sam3dobj,open3dhoi,lexisflow,cari4d,tehor}, we use the point map $\mathbf{P}$ as a shared 3D reference frame. However, rather than relying on heuristics to match meshes to this frame through depth or size ratios or ICP-based registration, we exploit complementary properties of the two reconstruction models.

    The object mesh $\mathcal{M}_\mathrm{O}$ is reconstructed conditioned on $\mathbf{P}$ and already lies in its frame. To align the human mesh $\mathcal{M}_\mathrm{H}$ to the same frame, we exploit its strong image-space alignment, encouraged by 2D reprojection losses during training. While its absolute depth may be inaccurate, the projected mesh closely follows the human silhouette. The depth at the projection of each visible vertex therefore gives its target 3D position in the scene frame. Specifically, we rasterize the human mesh using camera intrinsics $\mathbf{K}$ to identify its visible vertices $\mathbf{V}_\mathrm{vis} = \{\mathbf{v}_i,\, i=1\dots N\}$ and their projected image coordinates $(u_i,v_i)$. We retain only vertices within the human segmentation mask $\mathbf{S}_\mathrm{H}$ and sample their corresponding depths $d_i$ from $\mathbf{D}$ using mask-aware bilinear interpolation. Backprojecting these pixels with $\mathbf{K}$ yields the target 3D points $\mathbf{p}_i = d_i\mathbf{K}^{-1}[u_i,v_i,1]^\top$, so that each vertex $\mathbf{v}_i$ is paired with a scene point $\mathbf{p}_i$.

    Given these correspondences, we solve for the optimal similarity transform through Procrustes alignment~\cite{procrustes}:
    \begin{equation}
        (s^*,\mathbf{R}^*,\mathbf{t}^*) =
        \arg\min_{s,\mathbf{R},\mathbf{t}}
        \sum_{i=1}^{N}
        \left\|s\mathbf{R}\mathbf{v}_i+\mathbf{t}-\mathbf{p}_i\right\|_2^2,
        \label{eq:procrustes}
    \end{equation}
    where $s$, $\mathbf{R}$, and $\mathbf{t}$ denote the global scale, rotation, and translation. Applying this transform to the human mesh brings both reconstructions into a shared 3D reference frame.

\subsection{Dataset filtering and statistics}
\label{ssec:data_filtering}
    To improve annotation quality and computational efficiency, we progressively filter unreliable human-object pairs between pipeline stages, so that each step only processes promising candidates.
    Details about filtering decisions are outlined in \suppref{Sec.~A.5 of the sup.\ mat.}{\cref{ssec:supp_filtering}}; here we provide an overview.
    First, we discard VLM detections based on their object categories, \eg, if they concern a body-part or person-person interaction. Additionally, we discard detections of children and tiny bounding boxes. After segmentation and depth estimation, we remove pairs with too small or poorly covering masks, invalid depth, or a large depth gap between the human and the object regions. We also require enough confident body keypoints outside the hands, which removes close-up crops. Following human reconstruction, we reject meshes that poorly overlap the human mask or have implausible shape parameters. Finally, after object reconstruction and alignment, we discard pairs whose object mesh does not match its mask, whose meshes have excessive 3D separation, or whose aligned human has an implausible height. We then run WiLoR only on the retained human detections to refine their hand articulation.

    This process discards 30\% of candidate interactions. We group the reconstructed objects into 24 high-level categories,
    illustrated in \cref{fig:data_pipeline} (right).
    The distribution is naturally long-tailed (as opposed to laboratory datasets) while capturing a diverse set of objects. Similarly, 22 of the 1.9k interaction verbs cover approximately 90\% of the pairs. Such long-tailed distributions are characteristic of visual relationships~\cite{vrd,visualgenome}. Further analysis of \oursdata is provided in \suppref{Sec.~A.8 of the sup.\ mat.}{\cref{ssec:supp_stats}}.

\section{Method}
\label{sec:method}
\begin{figure}
        \centering
        \resizebox{0.85\linewidth}{!}{\input{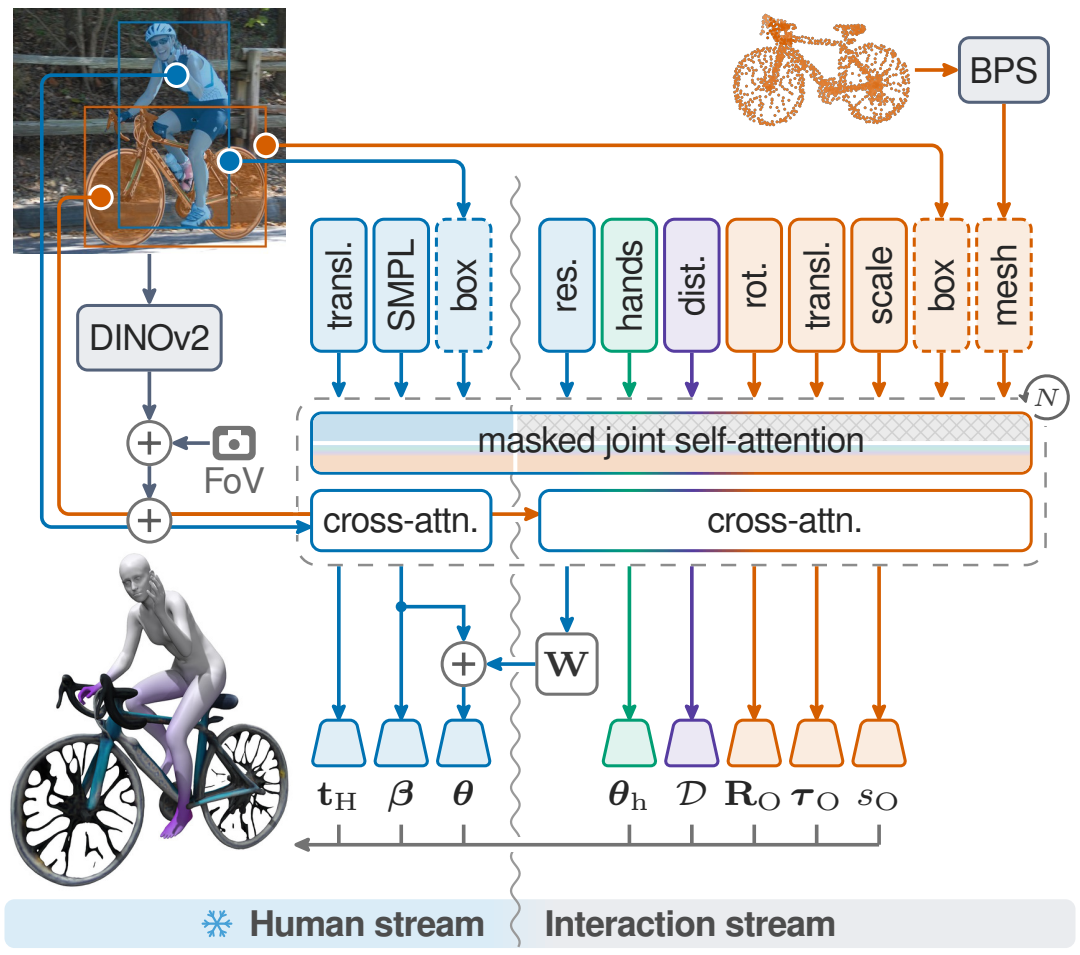}}
        \definecolor{capice}{RGB}{70,160,215}\definecolor{capscene}{RGB}{84,98,122}%
        \caption{\textbf{Method overview:} We use a mixture-of-transformers~\cite{mot,bagel} to leverage the human priors of PromptHMR~\cite{prompthmr}. We freeze its weights (\textit{human stream}), and learn a parallel transformer to predict \textcolor{abcolor2}{object pose}, an interaction \textcolor{abcolor5}{distance field}, human \textcolor{abcolor1}{pose residuals} and \textcolor{abcolor3}{hand poses} (\textit{interaction stream}). The masked joint self-attention prevents PromptHMR tokens from attending to \textit{interaction stream} tokens.}
        \label{fig:method}
    \end{figure}

Given an image $\mathbf{I}$ and visual prompts $\mathbf{B}_\mathrm{H}, \mathbf{S}_\mathrm{H}, \mathbf{B}_\mathrm{O}, \mathbf{S}_\mathrm{O}$ for an interacting human and object (\cref{ssec:data_label_2d}), together with the object mesh $\bar{\mathcal{M}}_\mathrm{O}$ in a canonical, normalized frame, \ours predicts the whole-body human $\hat{\mathcal{H}}$, the object pose and scale $\hat{\mathcal{O}}$, and a human-to-object distance field $\hat{\mathcal{D}}$ in a single forward pass:
\begin{equation}
    f\big(\mathbf{I}, \mathbf{B}_\mathrm{H}, \mathbf{S}_\mathrm{H}, \mathbf{B}_\mathrm{O}, \mathbf{S}_\mathrm{O}, \bar{\mathcal{M}}_\mathrm{O}\big) = \big(\hat{\mathcal{H}}, \hat{\mathcal{O}}, \hat{\mathcal{D}}\big),
    \label{eq:model}
\end{equation}
where $\mathcal{H} = (\boldsymbol\theta, \boldsymbol\beta, \mathbf{t}_\mathrm{H})$ are SMPL-X~\cite{smplx} parameters, $\mathcal{O} = (\mathbf{R}_\mathrm{O}, \mathbf{t}_\mathrm{O}, s_\mathrm{O})$ places the object mesh as $\mathcal{M}_\mathrm{O} = s_\mathrm{O}\mathbf{R}_\mathrm{O}\bar{\mathcal{M}}_\mathrm{O} + \mathbf{t}_\mathrm{O}$, and the distance field $\mathcal{D}$ describes how far each body vertex is from the object (\cref{ssec:method_distance}). In practice, similar to prior works on template-based HOI reconstruction~\cite{lexisflow,open3dhoi,tehor}, $\bar{\mathcal{M}}_\mathrm{O}$ is reconstructed by an off-the-shelf model~\cite{sam3dobj}. We denote our model's predictions with a hat and pseudo-labels from \oursdata without one.
We build on PromptHMR~\cite{prompthmr}, extending it to comprehensively model human-object interactions (\cref{ssec:method_arch}). Beyond refining its body pose, we predict the hand poses, the object pose and scale, and a probabilistic distance field that ties the human and the object together (\cref{ssec:method_distance}). This field also guides the predicted geometry during training (\cref{ssec:method_losses}). The architecture is illustrated in \cref{fig:method}.

\subsection{\texorpdfstring{\ours}{Crumble} architecture}
\label{ssec:method_arch}

    \paragraph{PromptHMR.}
        PromptHMR~\cite{prompthmr} is a promptable human mesh reconstruction model that encodes the image $\mathbf{I}$ with a tuned DINOv2~\cite{dinov2} vision encoder and the human prompts $\mathbf{B}_\mathrm{H}, \mathbf{S}_\mathrm{H}$ with box and mask encoders. Then a transformer decoder predicts SMPL-X parameters from learned query tokens conditioned on the image and prompts. We call this frozen decoder branch the \emph{human stream}. Trained on large and diverse human data, it provides a strong prior over human pose and shape that is aligned with the image.

    \paragraph{Interaction stream.}
        To extend PromptHMR to human-object interactions, we add a parallel \emph{interaction stream} conditioned on the canonical object mesh $\bar{\mathcal{M}}_\mathrm{O}$ and object prompts $\mathbf{B}_\mathrm{O}, \mathbf{S}_\mathrm{O}$. Its learnable query tokens $\mathcal{Q}_\mathrm{I}$ predict the object pose and scale $\hat{\mathcal{O}}$, the human-object distance field $\hat{\mathcal{D}}$, human pose residuals $\hat{\mathcal{H}}_\mathrm{res}$, and hand poses $\hat{\mathcal{H}}_\mathrm{hand}$. Following a mixture-of-transformers design~\cite{mot,bagel}, the \textit{interaction stream} uses separate decoder weights and attends to the frozen human-stream tokens through joint self-attention over $[\mathcal{Q}_\mathrm{H};\mathcal{Q}_\mathrm{I}]$.
        Inspired by SAM~3D~\cite{sam3dobj}, an asymmetric mask lets $\mathcal{Q}_\mathrm{I}$ attend to all tokens while restricting $\mathcal{Q}_\mathrm{H}$ to itself. As such, information flows from the \textit{human} to the \textit{interaction stream}, using human pose as a cue for object placement~\cite{objectpopup}, while preserving the PromptHMR outputs.

        We encode the canonical object mesh with a basis point set (bps)~\cite{bps}. For $K$ fixed basis points $\{\mathbf{q}_k\}_{k=1}^{K}$, sampled once uniformly inside the unit ball that contains the normalized mesh, we take the offsets $\mathbf{x}_k = \mathbf{p}_k - \mathbf{q}_k$, where $\mathbf{p}_k$ is the point of $\bar{\mathcal{M}}_\mathrm{O}$ nearest to $\mathbf{q}_k$. A linear layer projects the stacked offsets $\mathbf{x}_\mathrm{O} \in \mathbb{R}^{3K}$ to a geometry token $\mathbf{z}_\mathrm{O} \in \mathbb{R}^{1024}$. The object prompts $\mathbf{B}_\mathrm{O}, \mathbf{S}_\mathrm{O}$ are encoded with the box and mask encoders of PromptHMR.

        Three \emph{object tokens} predict a 6D camera-frame rotation~\cite{zhou2019rot6d}, mapped to $\hat{\mathbf{R}}_\mathrm{O}\in SO(3)$ by Gram-Schmidt orthogonalization, a torso-relative translation $\hat{\boldsymbol\tau}_\mathrm{O}$, and the log-scale $\log\hat{s}_\mathrm{O}$. The torso frame is centered at the pelvis $\mathbf{j}_0$ and oriented by $\mathbf{R}_\mathrm{torso}$, obtained by rigidly aligning the rest-pose torso joints to the posed human, giving $\hat{\mathbf{t}}_\mathrm{O}=\mathbf{R}_\mathrm{torso}\hat{\boldsymbol\tau}_\mathrm{O}+\mathbf{j}_0$. This avoids dependence on the ambiguous human depth, while $\mathbf{R}_\mathrm{torso}$ follows the visible upper body more closely than the SMPL-X global orientation. A \emph{distance token} predicts $\hat{\mathcal{D}}$ (\cref{ssec:method_distance}).

    \paragraph{Whole-body human pose.}
        The interaction stream also refines the human. PromptHMR predicts only the body, so a \emph{hand token} regresses the 6D rotations of hand joints, and a \emph{residual token} corrects the body pose. Let $\mathbf{f}_\theta$ be the PromptHMR feature that its pose head decodes into the global orientation and body pose. We instead feed the head with $\mathbf{f}_\theta + \mathbf{W}\mathbf{h}_\mathrm{res}$, where $\mathbf{h}_\mathrm{res}$ is the output of the residual token and $\mathbf{W}$ is a zero-initialized linear layer, so that training starts from the PromptHMR prediction. We correct only the pose and keep all other PromptHMR outputs. In particular, the human translation needs no correction, since the object translation is predicted relative to the human. Note that while we refer to the combination of body and hands as `whole-body', we are not concerned with facial expressions.

\subsection{Human-to-object distance field}
\label{ssec:method_distance}
    Distances between humans and objects have been modeled for reconstruction~\cite{chore,stackflow,arctic,toch,lexisflow,graspingfield,echo} and synthesis~\cite{manipnet,grasptta,goal,grip,cghoi,graspingfield}. We define them on a fixed set of $N = 4096$ SMPL-X vertices $\{\mathbf{v}_i\}$, obtained by farthest point sampling of the template. The distance of vertex $i$ to the object is $d_i = \min_{\mathbf{p}\in\mathcal{M}_\mathrm{O}} \lVert \mathbf{v}_i - \mathbf{p} \rVert_2$, and its contact label is $c_i = \mathds{1}[d_i \le \delta]$ with $\delta = 5$\,cm. Rather than regressing $d_i$ deterministically, the distance token predicts a Laplace distribution per vertex, with location $\mu_i$ and scale $b_i$, following heteroscedastic regression~\cite{nixweigend,kendall2017uncertainties,ilg2018uncertainty} and per-point uncertainty in human pose estimation~\cite{rle,nlf}. We denote the predicted field by $\hat{\mathcal{D}} = \{(\mu_i, b_i)\}_{i=1}^{N}$. Only distances near the surface matter for contact, so we treat distances beyond $d_\mathrm{max} = 15$\,cm as right-censored~\cite{tobin1958}. Such vertices contribute only the likelihood of exceeding $d_\mathrm{max}$, and the loss is the negative log-likelihood:
    \begin{equation}
        \mathcal{L}_\mathrm{dist} = \frac{1}{N}\sum_{i=1}^{N}
        \begin{cases}
            \dfrac{\lvert d_i - \mu_i\rvert}{b_i} + \log 2b_i, & d_i < d_\mathrm{max},\\[6pt]
            -\log P\big(d \ge d_\mathrm{max} \mid \mu_i, b_i\big), & d_i \ge d_\mathrm{max}.
        \end{cases}
        \label{eq:dist}
    \end{equation}
    The scale $b_i$ down-weights vertices whose distance the image does not determine. The predicted distribution gives the contact probability $P(d \le \delta \mid \mu_i, b_i)$ through the Laplace CDF. The features of the distance token also transfer well to dense human contact estimation (\cref{ssec:exp_contact}).

\subsection{Training objective}
\label{ssec:method_losses}
We train only the interaction stream, while the image and prompt encoders and the human stream remain frozen.

    \paragraph{Reconstruction losses.}
        Following standard practice in human mesh recovery~\cite{hmrKanazawa17,spin,goel2023humans4d,hand4whole,multihmr,camerahmr}, we supervise both the predicted parameters and the resulting geometry. The human and object parameters are supervised with L1 losses, as in~\cite{hand4whole,multihmr}. The geometry terms cover the posed 3D body and hand keypoints and the posed human and object vertices.
        We formalize these terms in \suppref{Sec.~B.3 of the sup.\ mat.}{\cref{ssec:supp_losses}}.

    \paragraph{Geometric contact loss.}
        We compute contacts directly on the predicted posed meshes. Let $\tilde d_i$ be the distance from the predicted vertex $\hat{\mathbf{v}}_i$ to the predicted object $\hat{\mathcal{M}}_\mathrm{O}$, and $\tilde p_i = \sigma\big((\delta - \tilde d_i)/T\big)$ the resulting soft contact, with temperature $T = 1$\,cm. Since only a few vertices are typically in contact, we supervise $\tilde p_i$ with a class-balanced binary cross-entropy against the labels $c_i$,
        \begin{equation}
            \mathcal{L}_\mathrm{contact} = -\frac{1}{2\lvert\mathcal{C}^{+}\rvert}\sum_{i\in\mathcal{C}^{+}} \log \tilde p_i \;-\; \frac{1}{2\lvert\mathcal{C}^{-}\rvert}\sum_{i\in\mathcal{C}^{-}} \log\big(1 - \tilde p_i\big),
            \label{eq:contact}
        \end{equation}
        where $\mathcal{C}^{+} = \{i : c_i = 1\}$ and $\mathcal{C}^{-} = \{i : c_i = 0\}$ are the contact and non-contact vertices. Like the attraction term of~\cite{obman}, this loss pulls contact vertices to within $\delta$ of the object. It additionally pushes the remaining ones beyond it. Prior methods rely on a fixed set of contact regions~\cite{obman,prox,phosa} or on contacts predicted from the image~\cite{deco,contho,interactvlm}. Our labels are instead dense, specific to each sample, and computed from the 3D pseudo-labels.

    \paragraph{Distance consistency.}
        Methods that predict interaction fields or contacts typically enforce them on the geometry only at inference, through test-time optimization~\cite{grasptta,contactopt,chore} or guided sampling~\cite{tridi,cghoi,hoidiff,scorehoi,lexisflow}. We instead move this signal into training. The predicted geometry is pulled toward the network's own distance field, weighted by its confidence,
        \begin{equation}
            \mathcal{L}_\mathrm{cons} = \frac{1}{N}\sum_{i=1}^{N} \frac{1}{\mathrm{sg}(b_i)}
            \left\{\begin{array}{@{}l@{\enspace}l@{}}
                \lvert \tilde d_i - \mathrm{sg}(\mu_i) \rvert,\quad \mathrm{sg}(\mu_i) < d_\mathrm{max},\\
                \max(0,\,d_\mathrm{max} - \tilde d_i),\enspace \text{otherwise},
            \end{array}\right.
            \label{eq:cons}
        \end{equation}
        where $\mathrm{sg}(\cdot)$ denotes the stop-gradient operator. The stop-gradient keeps the distance token tied to the pseudo-labels. Without it, the token could reduce the term by drifting towards the errors of the geometry or by inflating its scale $b_i$. Related consistency objectives have been used for grasp synthesis~\cite{grasptta,contact2grasp}.

    \paragraph{Penetration loss.}
        Following~\cite{multiperson,obman,prox,phosa,pico}, we penalize object points inside the human body. We query the signed distance $\phi_\mathrm{H}$ of the predicted body from VolumetricSMPL~\cite{volumetricsmpl} at two point sets of the predicted object, $\mathcal{P}_\mathrm{s}$ on its surface and $\mathcal{P}_\mathrm{v}$ inside its volume. The volume points capture body parts sunk into an object, which surface points alone may miss. As in VolumetricSMPL, each point is penalized by its penetration depth beyond a small tolerance $\epsilon = 5$\,mm, $e(\mathbf{p}) = \max\big(0, -\phi_\mathrm{H}(\mathbf{p}) - \epsilon\big)$. A mean over all points would dilute the few penetrating ones, so we instead average the $k = 512$ largest values of each set,
        \begin{equation}
            \mathcal{L}_\mathrm{pen} = \frac{\alpha}{k}\sum_{\mathbf{p}\in\mathrm{top}_k(\mathcal{P}_\mathrm{s})} e(\mathbf{p}) + \frac{1-\alpha}{k}\sum_{\mathbf{p}\in\mathrm{top}_k(\mathcal{P}_\mathrm{v})} e(\mathbf{p}),
            \label{eq:pen}
        \end{equation}
        where $\mathrm{top}_k(\mathcal{P})$ denotes the $k$ points of $\mathcal{P}$ with the largest $e(\mathbf{p})$ and $\alpha = 0.2$. The sampling of $\mathcal{P}_\mathrm{v}$ is described in \suppref{Sec.~B.4 of the sup.\ mat.}{\cref{ssec:supp_volume}}.

    \paragraph{Overall objective.}
        We group losses into a human $\mathcal{L}_\mathrm{H}$ and an object term $\mathcal{L}_\mathrm{O}$, the latter including $\mathcal{L}_\mathrm{contact}$, $\mathcal{L}_\mathrm{dist}$, and $\mathcal{L}_\mathrm{cons}$, and balance them with learned homoscedastic uncertainties~\cite{kendall2018uncertainty}:
        \begin{equation}
            \mathcal{L} = \sum_{g\in\{\mathrm{H},\mathrm{O}\}} \big(e^{-\eta_g}\mathcal{L}_g + \eta_g\big) + \lambda_\mathrm{pen}\mathcal{L}_\mathrm{pen},
            \label{eq:total}
        \end{equation}
        where $\eta_g$ is the learned log-variance of group $g$. We keep $\mathcal{L}_\mathrm{pen}$ at a fixed weight $\lambda_\mathrm{pen}$. As a hinge with a margin, it vanishes whenever no point penetrates beyond $\epsilon$. The optimal uncertainty weight is inversely proportional to the loss, so it would grow without bound as penetrations become rare.
        Loss weights and further training details are in \suppref{Secs.~B.3 and B.5 of the sup.\ mat.}{\cref{ssec:supp_losses,ssec:supp_training}}.

\section{Experiments}
\label{sec:experiments}

Here, we describe the experimental setup (\cref{ssec:exp_setup}),
compare \ours with prior work on 3D HOI reconstruction (\cref{ssec:exp_results}), probe its features for dense binary human contact estimation (\cref{ssec:exp_contact}), and finally
provide ablations (\cref{ssec:exp_ablations}).

\subsection{Setup}
\label{ssec:exp_setup}
    \paragraph{Datasets.}
        \ours is trained on \oursdata,
        and evaluated on two benchmarks; in-the-wild using Open3DHOI~\cite{open3dhoi} and in-lab using BEHAVE~\cite{behave}. We draw our conclusions from the results on Open3DHOI and also report on BEHAVE for completeness. As existing methods evaluated on BEHAVE are also trained on it, we fine-tune \ours using the official train-test split. For the Open3DHOI evaluation, we infer the object mesh using SAM~3D~\cite{sam3dobj} for all baselines, while the BEHAVE evaluation uses original object templates.

    \paragraph{Metrics.}
        Following prior work~\cite{lexisflow}, we calculate the similarity transform that aligns the predicted human body mesh to the ground truth~\cite{procrustes} and apply it to the HOI reconstruction in order to remove any depth-scale ambiguity from the evaluation. For BEHAVE, we follow the standard evaluation \cite{chore,contho,hoitg,lexisflow}, which instead calculates the similarity transform over the joint human and object vertices. Then the metrics are computed on 10k randomly sampled surface points from each mesh. We report the Chamfer distance error for the human CD$_h$ and the object CD$_o$ (cm, lower is better), body contact F1@5cm (\%, higher is better), where a human point is in contact if within 5\,cm of the object, and collision (\%, lower is better), for the percentage of human points inside the object.

\subsection{Comparison to the state of the art}
\label{ssec:exp_results}

\begin{table}
    \centering
    \setlength{\tabcolsep}{4pt}
    \fitlinewidth{%
    \begin{tabular}{lccccc}
        \toprule
        & & \multicolumn{2}{c}{Geometry} & \multicolumn{2}{c}{Interaction} \\
        \cmidrule(lr){3-4} \cmidrule(lr){5-6}
        Method & Optim. & CD$_h$$\downarrow$ & CD$_o$$\downarrow$ & F1$\uparrow$ & Col.$\downarrow$ \\
        \midrule
        \tablegroup{6}{Requires initialization} \\
        \g \enspace InteractVLM~\cite{interactvlm} & \g \cmark & \g \phantom{0}7.20 & \g 38.20 & \g 37.2 & \g 5.4 \\
        \g \enspace HOI-Gaussian~\cite{open3dhoi} & \g \cmark & \g \phantom{0}7.28 & \g 32.02 & \g 15.1 & \g 6.1 \\
        \g \enspace InteractVLM++~\cite{interactvlm,lexisflow} & \g \cmark & \g \phantom{0}7.20 & \g 30.11 & \g 39.4 & \g 4.7 \\
        \g \enspace LEXIS-Flow$^*$~\cite{lexisflow} & \g \xmark & \g \phantom{0}\underline{7.05} & \g \textbf{22.96} & \g \underline{45.1} & \g \underline{4.1} \\
        \thinrule
        \tablegroup{6}{Without initialization} \\
        \enspace HDM~\cite{hdm} & \xmark & 13.50 & 49.38 & 14.1 & 8.9 \\
        \enspace CameraHMR~\cite{camerahmr} + SAM~3D~\cite{sam3dobj} & \xmark & \phantom{0}7.20 & 37.30 & 18.2 & 5.1 \\
        \enspace LEXIS-Flow~\cite{lexisflow} & \xmark & \phantom{0}8.85 & 35.01 & 21.1 & 6.0 \\
        \rowcolor{oursrow}
        \enspace \ourstable & \xmark & \phantom{0}\textbf{6.53} & \underline{26.97} & \textbf{47.4} & \textbf{1.9} \\
        \bottomrule
    \end{tabular}}
    \caption{\textbf{3D HOI reconstruction on Open3DHOI~\cite{open3dhoi}.}
    \textit{Optim.}: per-image test-time optimization.
    {\color{basegray}Grayed-out methods} require initialization and refine estimates from ``CameraHMR\,+\,SAM~3D", except InteractVLM, which uses an ICP-based object pose instead of the SAM~3D pose. LEXIS-Flow$^*$ refines the estimates via SDEdit~\cite{sdedit}.
    Baselines from LEXIS~\cite{lexisflow}. Best in \textbf{bold}, second best \underline{underlined}.}
    \label{tab:open3dhoi_comparison}
\end{table}

    \paragraph{In-the-wild reconstruction on Open3DHOI~\cite{open3dhoi}.}

        \cref{tab:open3dhoi_comparison} compares \ours with methods that \textit{require initialization} from an external HOI reconstruction (top) and methods that run \textit{without initialization} (bottom).
        Despite no clean 3D HOI training data,
        \ours outperforms all initialization-free methods on every metric, more than doubling the contact F1@5cm of the previous best, LEXIS-Flow~\cite{lexisflow} (21.1 vs.\ 47.4 F1). Among all methods, \ours achieves the best human reconstruction, contact, and collision scores; only LEXIS-Flow$^*$ obtains a lower object reconstruction error, by 4.0\,cm, using external human and object pose initialization followed by guided SDEdit~\cite{sdedit} sampling.
        Note that the LEXIS-Flow~\cite{lexisflow} code is not available. We therefore copy its results from the paper, without access to its evaluation code, and cannot include it in the qualitative comparison.

        As a baseline,
        \cite{lexisflow} reports the performance of their initialization (``CameraHMR~\cite{camerahmr}\,+\,SAM~3D'' row), which
        independently reconstructs the human and object, and aligns them through depth and size-ratio matching using MoGe-estimated metric depth~\cite{moge}.
        This baseline initializes all methods in the top block (LEXIS-Flow$^*$~\cite{lexisflow}, InteractVLM++~\cite{interactvlm,lexisflow}, HOI-Gaussian~\cite{open3dhoi}) except InteractVLM~\cite{interactvlm}, which keeps its original object pose initialization.
        InteractVLM++ is reported by \cite{lexisflow} for a fair comparison with the same initialization, and is the most competitive open-source baseline (that we also use for qualitative comparisons).
        \ours improves over these baselines significantly (InteractVLM++ 39.4 vs.\ ours 47.4 F1).

\begin{figure*}
        \centering
        \input{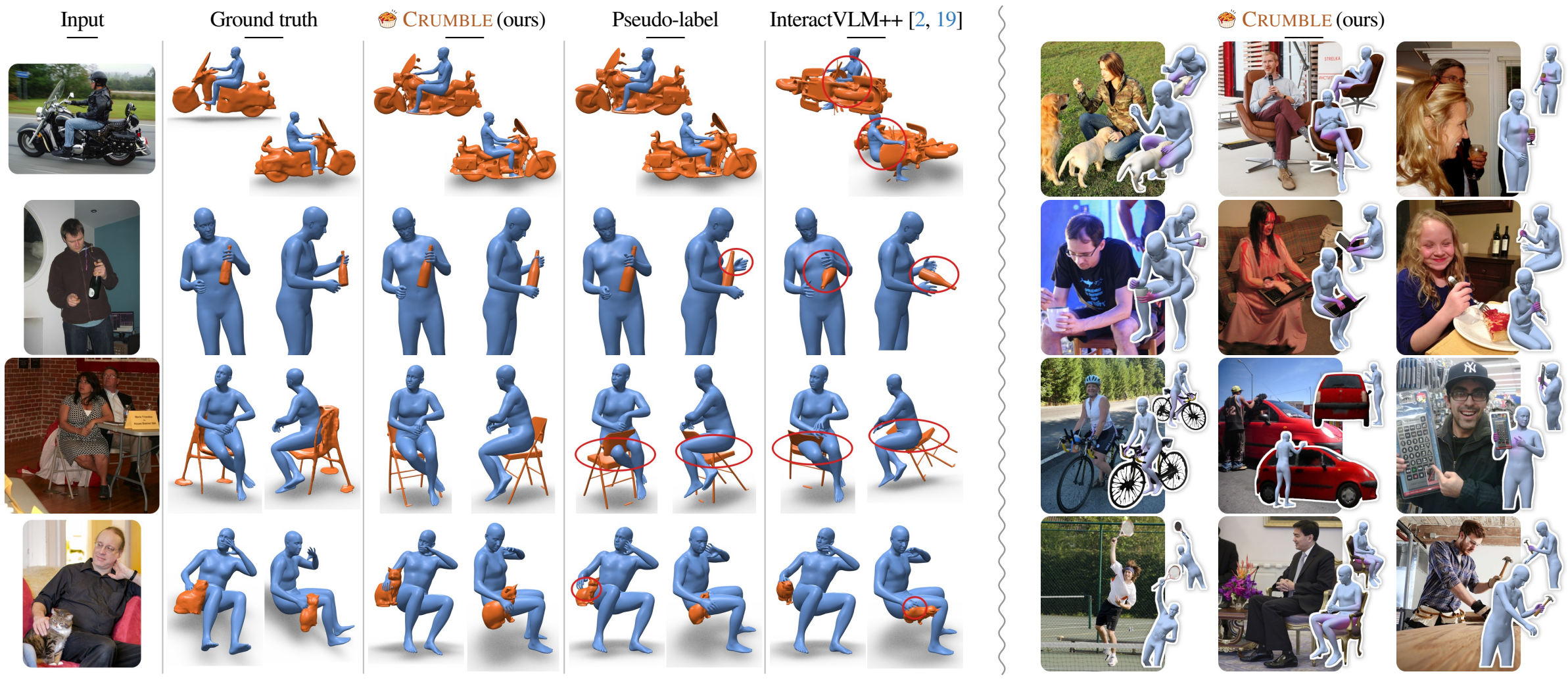}
        \begin{minipage}{0.9\linewidth}%
        \wavesplit{\begin{minipage}[b]{\qualLw}
            \qualheader
            \qualrow{motorcycle__HICO_train2015_00012899}
            \qualrow{bottle__HICO_train2015_00002270}
            \qualrow{chair__cf363cb5502545b7}
            \qualrow{cat__HICO_train2015_00012766}
        \end{minipage}}{\begin{minipage}[b]{\qualRw}
            \qualcardheader
            \qualcardrow{dog__9263808e2cd4aa49}{chair__a414311505a2d8b9}{wine_glass__c8dfcf28c09243f7}
            \qualcardrow{cup__71df4569781588a7}{laptop__COCO_train2014_000000250249}{fork__COCO_train2014_000000497915}
            \qualcardrow{bicycle__HICO_train2015_00013282}{car__HICO_train2015_00011553}{remote__HICO_train2015_00003051}
            \qualcardrow{tennis_racket__COCO_val2014_000000502776}{chair__e51577377ed7d62e}{hammer__hammer}
        \end{minipage}}
        \end{minipage}
        \vspace{-.1cm}
        \caption{\textbf{Qualitative results on Open3DHOI:} \textbf{(left)}~We compare predictions from our model \ours against the ground truth and InteractVLM++. We observe better interactions with \ours, particularly thanks to hand predictions, but some penetrations remain. \textbf{(right)}~We provide more results from our method and additionally show the predicted distance field.
        }
        \vspace{-.3cm}
        \label{fig:qualitative}
    \end{figure*}

        We also conduct a perceptual study to evaluate our model. Trials compare \ours with InteractVLM++ or with the ground truth on 510 samples. Each trial is rated by three participants, and we report the majority vote. Across 64 participants and 3.4k valid votes, \ours is preferred over InteractVLM++ in 75\% of the cases and is rated better than or indistinguishable from the ground truth in 56\%. Details of this study can be seen in \suppref{Sec.~C.6 of the sup.\ mat.}{\cref{ssec:supp_perceptual}}, and qualitative comparisons in \cref{fig:qualitative}.

\begin{table}
    \centering
    \setlength{\tabcolsep}{4pt}
    \fitlinewidth{%
    \begin{tabular}{lccccc}
        \toprule
        & & \multicolumn{2}{c}{Training data} & \multicolumn{2}{c}{Geometry} \\
        \cmidrule(lr){3-4} \cmidrule(lr){5-6}
        Method & Optim. & BEHAVE & \oursdata & CD$_h$$\downarrow$ & CD$_o$$\downarrow$ \\
        \midrule
        PHOSA~\cite{phosa} & \cmark & \xmark & \xmark & 12.17 & 26.62 \\
        \halfthinrule
        HDM~\cite{hdm} & \xmark & \cmark & \xmark & 11.61 & 11.35 \\
        Huo~\etal~\cite{wildhoi} & \cmark & \cmark & \xmark & \phantom{0}4.55 & 11.32 \\
        CHORE~\cite{chore} & \cmark & \cmark & \xmark & \phantom{0}5.55 & 10.02 \\
        StackFLOW~\cite{stackflow} & \cmark & \cmark & \xmark & \phantom{0}4.33 & \phantom{0}8.87 \\
        CONTHO~\cite{contho} & \xmark & \cmark & \xmark & \phantom{0}4.99 & \phantom{0}8.42 \\
        HOI-TG~\cite{hoitg} & \xmark & \cmark & \xmark & \phantom{0}4.59 & \phantom{0}8.00 \\
        ScoreHOI~\cite{scorehoi} & \cmark & \cmark & \xmark & \phantom{0}4.85 & \phantom{0}7.86 \\
        LEXIS-Flow~\cite{lexisflow} & \xmark & \cmark & \xmark & \phantom{0}3.90 & \phantom{0}7.60 \\
        \halfthinrule
        \ourstable[zero-shot] & \xmark & \xmark & \cmark & \phantom{0}5.10 & 15.22 \\
        \ourstable[scratch] & \xmark & \cmark & \xmark & \phantom{0}3.94 & \phantom{0}7.75 \\
        \rowcolor{oursrow}
        \ourstable[pretrained] & \xmark & \cmark & \cmark & \phantom{0}\textbf{3.81} & \phantom{0}\textbf{6.97} \\
        \bottomrule
    \end{tabular}}
    \caption{\textbf{3D HOI reconstruction on BEHAVE~\cite{behave}.}
    Baselines from HOI-TG~\cite{hoitg}, Huo~\etal~\cite{wildhoi}, LEXIS~\cite{lexisflow}, StackFLOW~\cite{stackflow}, and ScoreHOI~\cite{scorehoi}; for methods reported in several of them, we use the best reported result.
    \textit{Optim.}: per-image test-time optimization; \textit{BEHAVE}: trained on the BEHAVE training set (Huo~\etal: 2D supervision only); \textit{\oursdata}: pretrained on our pseudo-labeled data.}
    \label{tab:behave_comparison}
\end{table}

    \paragraph{In-lab reconstruction on BEHAVE~\cite{behave}.}
        In \cref{tab:behave_comparison},
        we compare against CHORE~\cite{chore}, HDM~\cite{hdm}, HOI-TG~\cite{hoitg}, Huo \etal~\cite{wildhoi}, LEXIS-Flow~\cite{lexisflow}, PHOSA~\cite{phosa}, and StackFLOW~\cite{stackflow}. All these methods (besides PHOSA) train on BEHAVE, so we report our \ours results in three different ways: \textit{zero-shot} without any BEHAVE-specific training, with training from \textit{scratch} on BEHAVE, and \textit{pretrained} on \oursdata but fine-tuned on BEHAVE.
        \ours trained from \textit{scratch} is on par with the best methods, validating our architecture, and \textit{pretraining} on \oursdata sets the new state of the art, signaling the value of our training data.

\begin{table}
    \centering
    \small
    \setlength{\tabcolsep}{2pt}
    \resizebox{\linewidth}{!}{
    \begin{tabular}{lcccccccc}
        \toprule
        & \multicolumn{4}{c}{DAMON test set} & \multicolumn{4}{c}{3DIR test set} \\
        \cmidrule(lr){2-5} \cmidrule(lr){6-9}
        Method & F1$\uparrow$ & Prec.$\uparrow$ & Rec.$\uparrow$ & Geo.~d.$\downarrow$ & F1$\uparrow$ & Prec.$\uparrow$ & Rec.$\uparrow$ & Geo.~d.$\downarrow$ \\
        \midrule
        POSA$^\text{PIXIE}$~\cite{posa,pixie} & 31.0 & 42.0 & 34.0 & 33.00 & -- & -- & -- & -- \\
        BSTRO~\cite{rich} & 46.0 & 51.0 & 53.0 & 38.06 & 55.0 & 57.0 & 58.0 & 28.58 \\
        DECO~\cite{deco} & 55.0 & 65.0 & 57.0 & 21.32 & 69.0 & 70.0 & 72.0 & 15.25 \\
        LEMON~\cite{lemon}\,{\footnotesize(PointNet++)} & -- & -- & -- & -- & 77.0 & 76.0 & 81.0 & \phantom{0}9.02 \\
        LEMON~\cite{lemon}\,{\footnotesize(DGCNN)} & -- & -- & -- & -- & 78.0 & 78.0 & \underline{82.0} & \phantom{0}7.55 \\
        InteractVLM~\cite{interactvlm,interactvlmfix} & \underline{70.3} & \underline{67.9} & \underline{78.9} & \underline{11.80} & \underline{78.4} & \underline{82.5} & 76.3 & \phantom{0}\underline{6.73} \\
        \thinrule
        PromptHMR~\cite{prompthmr}\,{\footnotesize(probe)} & 63.7 & 63.6 & 73.6 & 21.55 & 69.4 & 64.9 & 80.0 & 23.00 \\
        DINOv2~\cite{dinov2}\,{\footnotesize(probe)} & 68.3 & 67.0 & 76.6 & 15.12 & 78.0 & 77.8 & 81.6 & 11.38 \\
        \rowcolor{oursrow}
        \ourstable[probe] & \textbf{70.8} & \textbf{69.4} & \textbf{79.4} & \textbf{11.03} & \textbf{80.4} & \textbf{82.6} & \textbf{82.1} & \phantom{0}\textbf{3.69} \\
        \bottomrule
    \end{tabular}
    }
    \caption{\textbf{Binary human contact estimation} on the DAMON~\cite{deco} and 3DIR~\cite{lemon} test sets.
    Top: dedicated contact estimators with their reported results (InteractVLM uses its corrected numbers~\cite{interactvlmfix}).
    Bottom: the same 2-layer MLP probe, trained on frozen features of each backbone on the training set of each dataset.
    Contact F1, Precision, and Recall in \%; Geo.~d.: geodesic distance error (cm).}
    \vspace{-.2cm}
    \label{tab:contact_estimation}
\end{table}

\subsection{Feature probing for human contact estimation}
\label{ssec:exp_contact}

To test whether \ours learns transferable representations for human-object interactions, we train simple probes over frozen \textit{human-object distance token} features for dense human contact estimation on DAMON~\cite{deco} and 3DIR~\cite{lemon}.
As a baseline, we train the same probes over frozen DINOv2~\cite{dinov2} and PromptHMR~\cite{prompthmr} features, and compare with state-of-the-art dense human contact estimation models like InteractVLM~\cite{interactvlm} and LEMON~\cite{lemon}.
As shown in \cref{tab:contact_estimation}, the probe on \ours features outperforms all specialized methods on both datasets, and comparisons with the DINOv2 and PromptHMR probes show that the performance gain comes from pretraining on \oursdata{} with our training objective using the \textit{interaction stream}. More details are in \suppref{Sec.~C.5 of the sup.\ mat.}{\cref{ssec:supp_contact_probe}}.

\subsection{Ablations}
\label{ssec:exp_ablations}

    \begin{table}
    \centering
    \small
    \setlength{\tabcolsep}{3.5pt}
    \resizebox{.65\linewidth}{!}{
    \begin{tabular}{lcccc}
        \toprule
        & \multicolumn{2}{c}{Geometry} & \multicolumn{2}{c}{Interaction} \\
        \cmidrule(lr){2-3} \cmidrule(lr){4-5}
        Variant & CD$_h$$\downarrow$ & CD$_o$$\downarrow$ & F1$\uparrow$ & Col.$\downarrow$ \\
        \midrule
        \rowcolor{oursrow}
        \ourstable & \textbf{6.53} & \textbf{26.97} & \textbf{47.4} & \textbf{1.86} \\
        \thinrule
        \quad w/o $\mathcal{L}_\mathrm{pen}$ & \underline{6.55} & \underline{26.98} & \underline{46.9} & \underline{2.09} \\
        \quad\quad w/o $\mathcal{L}_\mathrm{cons}$ & 6.60 & 27.75 & 45.1 & 2.41 \\
        \quad\quad w/o distance head & 6.66 & 27.65 & 45.6 & 2.45 \\
        \bottomrule
    \end{tabular}
    }

    \caption{\textbf{Ablations on Open3DHOI~\cite{open3dhoi}.}
    We ablate the consistency loss $\mathcal{L}_\mathrm{cons}$ and the distance head.
    Both variants are trained without the penetration loss and compared to the control experiment w/o $\mathcal{L}_\mathrm{pen}$.
    Without $\mathcal{L}_\mathrm{cons}$, the distance token is still trained but no longer tied to the predicted geometry; without the distance head, there is no distance token and hence no $\mathcal{L}_\mathrm{cons}$.}
    \label{tab:ablations}
\end{table}

    \paragraph{Model design.}
        \cref{tab:ablations} ablates some of our design choices on loss and architecture. Specifically,
        we focus on the consistency loss $\mathcal{L}_\mathrm{cons}$ (3rd row) and the distance head (4th row). For faster iterations,
        we performed these ablations without the computationally costly penetration loss; therefore a control experiment without $\mathcal{L}_\mathrm{pen}$ is included (2nd row).
        Both the consistency loss and the distance head
        give a modest performance boost,
        while their respective baseline variants already achieve state-of-the-art performance
        (\cref{tab:open3dhoi_comparison}).

    \definecolor{dsA}{HTML}{B0602A}%
\definecolor{dsGray}{HTML}{8A8A8A}
\definecolor{dsS1}{HTML}{D9A057}%
\definecolor{dsS2}{HTML}{C47A36}
\definecolor{dsS3}{HTML}{A1572A}
\definecolor{dsS4}{HTML}{6B3E1E}

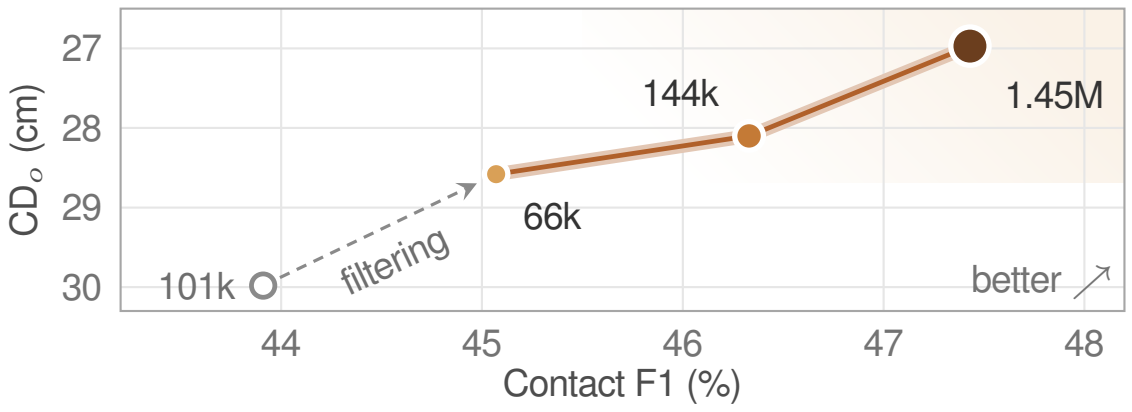
\begin{figure}[t]
    \centering
\begin{tikzpicture}[font=\scriptsize\sffamily, x=1cm, y=1cm]
\shade[top color=dsS1!14, bottom color=white, shading angle=-45] (3.055,0.853) rectangle (6.640,2.0);
\draw[black!10, line width=0.4pt] (0,0.158) -- (6.640,0.158);
\node[left, black!55] at (0,0.158) {30};
\draw[black!10, line width=0.4pt] (0,0.684) -- (6.640,0.684);
\node[left, black!55] at (0,0.684) {29};
\draw[black!10, line width=0.4pt] (0,1.211) -- (6.640,1.211);
\node[left, black!55] at (0,1.211) {28};
\draw[black!10, line width=0.4pt] (0,1.737) -- (6.640,1.737);
\node[left, black!55] at (0,1.737) {27};
\draw[black!10, line width=0.4pt] (1.062,0) -- (1.062,2.0);
\node[below, black!55] at (1.062,0) {44};
\draw[black!10, line width=0.4pt] (2.390,0) -- (2.390,2.0);
\node[below, black!55] at (2.390,0) {45};
\draw[black!10, line width=0.4pt] (3.719,0) -- (3.719,2.0);
\node[below, black!55] at (3.719,0) {46};
\draw[black!10, line width=0.4pt] (5.047,0) -- (5.047,2.0);
\node[below, black!55] at (5.047,0) {47};
\draw[black!10, line width=0.4pt] (6.375,0) -- (6.375,2.0);
\node[below, black!55] at (6.375,0) {48};
\draw[black!35, line width=0.4pt] (0,0) rectangle (6.640,2.0);
\node[black!70] at (3.320,-0.5) {Contact F1 (\%)};
\node[rotate=90, black!70, inner sep=0pt, inner ysep=0.33pt] at (-0.62,1.000) {CD$_o$ (cm)};
\draw[dsA!35, line width=2.6pt, line join=round, line cap=round] (2.484,0.905) -- (4.157,1.158) -- (5.618,1.752);
\draw[dsA, line width=0.9pt, line join=round, line cap=round] (2.484,0.905) -- (4.157,1.158) -- (5.618,1.752);
\fill[dsS1, draw=white, line width=1pt] (2.484,0.905) circle (2.2pt); \node[below right, black!80, inner sep=1.5pt, outer sep=3.7pt] at (2.484,0.905) {66k};
\fill[dsS2, draw=white, line width=1pt] (4.157,1.158) circle (2.7pt); \node[above left, black!80, inner sep=1.5pt, outer sep=4.2pt] at (4.157,1.158) {144k};
\fill[dsS4, draw=white, line width=1pt] (5.618,1.752) circle (3.6pt); \node[below right, black!80, inner sep=1.5pt, outer sep=5.1pt] at (5.618,1.752) {1.45M};
\draw[dsGray, line width=0.9pt, fill=white] (0.943,0.168) circle (2.2pt); \node[left, dsGray!80!black, outer sep=2pt] at (0.943,0.168) {101k};
\draw[-stealth, dsGray, line width=0.6pt, dash pattern=on 2pt off 1.5pt, shorten <=3.5pt, shorten >=4pt] (0.943,0.168) -- node[below, sloped, dsGray!80!black] {filtering} (2.484,0.905);
\node[black!55, anchor=south east, inner sep=2pt] at (6.640,0) {better $\nearrow$};
\end{tikzpicture}
    \vspace{-.1cm}
    \caption{\textbf{Effect of training data} on Open3DHOI. Each point is a model trained on a random subset of the filtered \oursdata, with darker and larger markers for more training pairs. Gray: the smallest subset before filtering (101k pairs); filtering it to 66k pairs improves both metrics despite using fewer pairs.}
    \label{fig:data_scaling_b4}
\end{figure}

    \paragraph{Training data.}
        \cref{fig:data_scaling_b4} shows results with different training data partitions.
        First, we see improvement when filtering noise in labels as described in \cref{ssec:data_filtering}, reducing from a set of 101k unfiltered HOI pairs to 66k. Second, we increase the amount of data from 66k (5\%) to 144k (10\%) before reaching the full 1.45M filtered set, and see improvement in performance with more data.

\section{Conclusion}
\label{sec:conclusion}

We introduced \ours, a feedforward approach to 3D HOI reconstruction, and \oursdata, a large-scale dataset of automatically annotated in-the-wild interactions. We achieve state-of-the-art results on Open3DHOI, BEHAVE, DAMON, and 3DIR, demonstrating the value of our pseudo-supervision for learning transferable interaction representations. Despite some filtering, \oursdata retains annotation noise, and \ours relies on a predefined architecture to leverage human-only PromptHMR pretraining.
Future work could explore custom generative model designs across human-only, object-only, and HOI data, and also exploit the dataset's rich metadata
to further advance 3D HOI understanding.

\clearpage
\iftoggle{cvprfinal}{%
\section*{Acknowledgments}
We thank Sonat Baltacı and Arijit Ghosh for many interesting discussions, feedback, and stylistic suggestions throughout the project.
This work was granted access to the HPC resources of IDRIS under the allocations 2026-AD011016553R1, 2026-AD011013395R4, and 2026-AD011012269R5 made by GENCI.
The authors acknowledge the Institute of Information \& Communications Technology Planning \& Evaluation (IITP) grant funded by the Korean Government (MSIT) (No.~RS-2024-00457882, National AI Research Lab Project), the ANR project CorVis (ANR-21-CE23-0003-01), and the Google Cloud Platform Credit Award enabling Gemini use.
This work also benefited from Hi!~PARIS and State funding managed by the ANR under the France 2030 program (reference: ANR-23-IACL-0005).
The authors also thank the International Max Planck Research School for Intelligent Systems (IMPRS-IS) for supporting I.~A.~Petrov.
G.~Pons-Moll is a member of the Machine Learning Cluster of Excellence, EXC number 2064/1 -- Project number 390727645.
The work of I.~A.~Petrov and G.~Pons-Moll is funded by the Deutsche Forschungsgemeinschaft (DFG) -- 409792180 (Emmy Noether Programme, project: Real Virtual Humans) and by the Carl Zeiss Foundation.
}{}

\section*{LLM Usage Statement}
We used coding agents Claude and Codex to assist with the implementation of the method, and to manage experiments. Additionally, Gemini was utilized to help pseudo-label our dataset. Claude and ChatGPT were used to refine the wording and improve the figures in this paper. Authors have fully reviewed the paper and take full responsibility for the content.

{
    \small
    \bibliographystyle{ieeenat_fullname_etal}
    \bibliography{main}
}

\ifsuppappended\clearpage
\ifdefined\sepappendix\setcounter{page}{1}\fi
\maketitlesupplementary

\appendix
\renewcommand{\thefigure}{A.\arabic{figure}}
\setcounter{figure}{0}
\renewcommand{\thetable}{A.\arabic{table}}
\setcounter{equation}{0}
\renewcommand{\theequation}{A.\arabic{equation}}
\renewcommand{\theHequation}{A.\arabic{equation}}
\setcounter{table}{0}

\ifdefined\sepappendix\sepappendixtrue\fi
\makeatletter
\let\supp@addtocontents\addtocontents
\def\supp@toc{toc}
\renewcommand{\addtocontents}[2]{\def\supp@arg{#1}\ifx\supp@arg\supp@toc\supp@addtocontents{stoc}{#2}\else\supp@addtocontents{#1}{#2}\fi}
\section*{\contentsname}\@starttoc{stoc}
\makeatother

\paragraph{Overview.} This document provides additional details on the dataset (\cref{sec:supp_data_stats}), implementation (\cref{sec:supp_impl}), and evaluation (\cref{sec:supp_eval}), as well as additional quantitative (\cref{sec:supp_experiments}) and qualitative results (\cref{sec:supp_qualitative}).

\section{\oursdata Dataset Details}
\label{sec:supp_data_stats}

\subsection{Source data}
\label{ssec:supp_source}
    The HOIGen-1M~\cite{hoigen1m} clips come from Panda-70M~\cite{panda70m} (YouTube), ViSR~\cite{visr} (movies), and the stock-footage sites Mixkit, Pixabay, and Pexels as collected by Open-Sora Plan~\cite{opensoraplan}.
    We use the middle frame of each clip to maximize the diversity of \oursdata for a given pseudo-labeling compute budget.
    \oursdata can still contain multiple frames from the same video, since several clips of one video can be part of the source datasets.
    The HOIGen-1M paper also lists clips from the lab datasets BEHAVE~\cite{behave}, InterCap~\cite{intercap}, and HOI4D~\cite{hoi4d}, but the release we use (1.06M clips) contains none of them (see next \cref{ssec:supp_overlap}).

\subsection{Benchmark deduplication}
\label{ssec:supp_overlap}
    Web-scale data can contain evaluation images, so we searched \oursdata for every image of Open3DHOI~\cite{open3dhoi}, DAMON~\cite{deco}, 3DIR~\cite{lemon}, and BEHAVE~\cite{behave}, including their training splits and, for BEHAVE, all four Kinect views.

    Following~\cite{dinov2,somepalli2023diffusion}, we use the copy-detection descriptor SSCD~\cite{sscd} to retrieve the nearest \oursdata images for every evaluation image.
    The DINOv2~\cite{dinov2} authors remove near-duplicates of evaluation images from the training data above an SSCD similarity of 0.45~\cite{dinov2}, while \cite{somepalli2023diffusion} uses 0.5 to classify images as ``same". Because we care not just for exact copies (the same image after edits) but also other frames of the same video (which naturally score lower)
    we use a more conservative threshold of 0.35. We then manually inspect image pairs with similarities above it. This threshold also captures 99.9\% of 1,800 automatically edited copies of evaluation images (re-encoding, resizing, cropping, flipping, color changes, and overlays) in our testing.

    \input{fig/supp_overlap_remaining}
    \input{fig/supp_overlap_pairs}
    \begin{table}
\centering
\footnotesize
\setlength{\tabcolsep}{3.5pt}
\begin{tabular}{lrccccc}
\toprule
Dataset & \#Img & Removed & Median & Max & ${>}\tau$ \\
\midrule
Open3DHOI~\cite{open3dhoi} & 2{,}560 & 4 & 0.27 & 0.39 & 0 \\
DAMON~\cite{deco} & 5{,}169 & 1 & 0.26 & 0.45 & 1 \\
3DIR~\cite{lemon} & 5{,}001 & 20 & 0.28 & 0.51 & 2 \\
BEHAVE~\cite{behave} & 63{,}604 & 0 & 0.27 & 0.36 & 0 \\
\bottomrule
\end{tabular}
\caption{\textbf{Train-benchmark overlap.} Nearest \oursdata training image of every evaluation image (training and test splits; for BEHAVE, all four Kinect views), under the SSCD copy-detection descriptor~\cite{sscd}, after removing the clips that share footage with an evaluation image. ${>}\tau$: evaluation images whose nearest neighbor has a similarity above $\tau=0.45$. The 3 remaining pairs above $\tau$ show different scenes (\cref{fig:supp_overlap_remaining}).}
\label{tab:supp_overlap}
\end{table}

    Among the inspected pairs, we found no copies, but seven evaluation images share footage with HOIGen-1M (\cref{fig:supp_overlap_pairs}): one Open3DHOI test image, one 3DIR validation image, one DAMON training image, and four 3DIR training images.
    We removed the 24 clips that share this footage from \oursdata, and one more clip from the same source video (25 clips from 10 videos).
    After the removal, no evaluation image has a neighbor that shows the same footage (\cref{tab:supp_overlap}, \cref{fig:supp_overlap_remaining}).

\paragraph{Similarity to benchmarks.}
    As an additional analysis, we provide a comparison between datasets as distributions in \cref{fig:supp_dataset_similarity}.
    The standard FID~\cite{fid} and KID~\cite{kid} compare Inception-v3 features, which have been criticized for their focus on ImageNet classes~\cite{kynkaanniemi2023role,stein2023exposing}.
    DINOv2 ViT-L/14~\cite{dinov2} features are less tied to these classes and agree better with human evaluations of generated images~\cite{stein2023exposing}, so we compute the same two distances on DINOv2-L features (FD$_\text{DINOv2}$, KD$_\text{DINOv2}$) and report FID and KID only for reference.
    Of the two, we rely on KD: FD has no unbiased estimator, so its value depends on the number of images, while KD makes no parametric assumption and has an unbiased estimator~\cite{kid}, which lets us use every image of both datasets.

    BEHAVE, captured in a lab, is far from every in-the-wild dataset, including \oursdata, which explains why our zero-shot performance on it is not competitive with methods that trained on it.
    \input{fig/supp_dataset_similarity}

\subsection{2D annotation}
\label{ssec:supp_2d}
    \paragraph{VLM detection.}
    We query Gemini~3.8 Flash~\cite{gemini38flash} once per frame through the Vertex AI batch API, with thinking level ``low'' and a JSON response schema that the output must follow.
    \Cref{fig:supp_vlm_prompt} gives the prompt and the schema.
    Frames are sent as JPEG (quality 85), with the longer side capped at 1280 pixels.
    On the 1.06M source frames, the VLM returns 2.11M person detections and 2.08M human-object pairs.

    \begin{figure*}
        \centering
        \newsavebox{\vlmbox}\begin{lrbox}{\vlmbox}
        \begin{minipage}{0.9\linewidth}
        \scriptsize
        \begingroup%
\begin{verbatim}
Analyze the provided image and perform the requested tasks below.
-----
### **Instructions**
Your goal is to extract specific information about Human-Object Interactions (HOI)
for **each** person in the image.
Provide your response in the requested JSON format as a JSON array (list) of detections.

Start by providing a holistic description of the overall scene and activity in the image.

Then, for each detected person, provide:
**1. Human Localization:**
  * The coordinates of the person's bounding box in the format `[ymin, xmin, ymax, xmax]` normalized to 0-1000.
**2. Object Identification & Localization:**
  * Identify all objects the detected person is physically interacting with. **IGNORE** basic clothing,
  jewelry and static environmental surfaces like the ground.
  * List the most important and salient interaction objects first (e.g., swinging a bat, holding a phone),
  followed by secondary or passive interactions (e.g., wearing a backpack).
  * For each object:
    * **Name** the object. Avoid adjectives and opt for single-word descriptions when possible.
    * **Name** the interaction. Opt for one or two words when possible.
    * **Describe** the detected human-object interaction starting with "A person".
    * **Locate** the object with a bounding box `[ymin, xmin, ymax, xmax]` normalized to 0-1000.
    * **Specify** the body part involved in the interaction (e.g., "left hand", "right foot").
  * If no object interaction is observed, return null or an empty list for objects.
**3. Action Identification:**
  * A brief overall description of what the human is doing that includes all interacting objects.
**4. Child Identification:**
  * True if the person is a small child. False otherwise.

**Almost always there is at least one person in the image.**
However, if it's the exception and no people are detected in the image, return null or an empty list.
\end{verbatim}
\vspace{-0.5em}\hrule\vspace{0.3em}
\begin{verbatim}
{
    "image_description": string,                                // holistic description of the scene
    "detections": [                                             // one entry per person; null if no people
        {
            "human_bounding_box": [ymin, xmin, ymax, xmax],     // normalized to 0-1000
            "objects": [                                        // all interacted objects, most salient first;
                                                                // ignore basic clothing, jewelry;
                                                                // null if none
                {
                    "object_name": string,                      // no adjectives, single word when possible
                    "interaction_name": string,                 // 1-2 words, e.g. "holding"
                    "hoi_description": string,                  // starts with "A person"
                    "bounding_box": [ymin, xmin, ymax, xmax],   // normalized to 0-1000
                    "interacting_human_part": string            // e.g. "right hand", "right foot"
                }
            ],
            "human_description": string,                        // what the human does, over all objects
            "is_child": boolean                                 // true if the person is a child
        }
    ]
}
\end{verbatim}
        \endgroup
        \end{minipage}
        \end{lrbox}%
        \resizebox{\linewidth}{!}{\usebox{\vlmbox}}
        \caption{\textbf{VLM prompt and response schema.} Top: the prompt sent with every frame. Bottom: the JSON response schema enforced by the API, with compacted field descriptions.}
        \label{fig:supp_vlm_prompt}
    \end{figure*}

    \paragraph{Segmentation.}
    SAM~3~\cite{sam3} is prompted with ``person'' for every human and with the VLM object name for every object; it returns all instances of the concept with a score above 0.2, and we binarize their mask logits at 0.5.
    We keep the instance whose box has the highest IoU with the VLM box; if none overlaps it, we prompt SAM~3 again with that box, padded by 10\% of its width and height on each side, and select in the same way.
    The box of the selected human mask is used as the input of NLF.

    \paragraph{Hand boxes.}
    We run Sapiens2~\cite{khirodkar2026sapiens2} (the 1B pose model) on $512\times384$ crops, with horizontal-flip test-time augmentation inside each human box.
    Each hand has 21 keypoints.
    A hand keypoint is usable if its score is at least 0.35, it lies inside the image, and it falls inside the human mask $\mathbf{S}_\mathrm{H}$.
    We accept a hand only if at least 30\% of its keypoints are usable, and take the tight box around the usable keypoints, enlarged to at least $32\times32$ pixels and then padded by 20\% on each side.
    As a check against hands of other people, we also project the hand of the NLF body mesh with $\mathbf{K}$ and drop the keypoint box if less than 10\% of its area is covered by the projected hand box.
    WiLoR~\cite{wilor} then runs only on the accepted boxes.

    \paragraph{Interaction vocabulary.}
    For the statistics of \appendixref{Sec.~3.4}{\cref{ssec:data_filtering}} of the main paper and \cref{ssec:supp_stats}, we map the 7,437 free-form interaction names to canonical relations: the verb in its base form, with a preposition when it changes the meaning (``sit on'', ``cut with''), without object words, and with passive forms kept distinct (``covered by'' $\rightarrow$ ``be covered'').
    An LLM~\cite{claude} produced the mapping, checked against a WordNet-based baseline~\cite{wordnet}, and grouped the object classes into the 24 categories in the same way.
    The filtered set has 1,923 relations; \ours never sees them.

\subsection{Reconstruction and depth alignment}
\label{ssec:supp_align}

    \paragraph{Human-hand stitching.}
    We use the large NLF~\cite{nlf} model (NLF-L), with 10 shape coefficients.
    In \appendixref{Eq.~(1)}{\cref{eq:hand_stitch}} of the main paper, the parent of each wrist is the elbow; since SMPL-X~\cite{smplx} uses the MANO~\cite{mano} hand skeleton, the 15 local finger-joint rotations (three per finger) predicted by WiLoR~\cite{wilor} are written directly into the SMPL-X hand pose.
    Following the elbow-twist compensation of PyMAF-X~\cite{pymafx}, we then measure the twist of each stitched wrist about the forearm axis and move any twist beyond $\pm72^\circ$ to the elbow.
    This keeps the global hand orientation and the wrist position, and it only modifies wrists that received a WiLoR hand.

    \paragraph{Object.}
    SAM~3D~\cite{sam3dobj} receives the image with the object segmentation mask $\mathbf{S}_\mathrm{O}$ as alpha channel and the point map $\mathbf{P}$ of the whole frame, which MoGe-2~\cite{moge2} (ViT-L) predicts at the full frame resolution.
    We run its two stages with 15 and 10 sampling steps, without distillation, layout post-processing, or texture baking, and with a fixed seed.
    We store the posed mesh $s_\mathrm{O}\mathbf{R}_\mathrm{O}\mathcal{M}_\mathrm{O}+\mathbf{t}_\mathrm{O}$ in the metric camera frame of the point map, together with $(s_\mathrm{O},\mathbf{R}_\mathrm{O},\mathbf{t}_\mathrm{O})$.

    \paragraph{Depth alignment.}
    Besides the pixels outside $\mathbf{S}_\mathrm{H}$, the depth interpolation of \appendixref{Sec.~3.3}{\cref{ssec:data_3d_align}} in the main paper also ignores depth discontinuities: the 5\% of pixels with the largest mean 3D distance to their $3\times3$ neighbors.
    We solve \appendixref{Eq.~(2)}{\cref{eq:procrustes}} of the main paper in closed form~\cite{procrustes,umeyama}, with equal weights and without RANSAC; if fewer than 30 pairs remain, we keep the unaligned meshes, and the checks of step~5 (\cref{ssec:supp_filtering}) decide whether the pair is kept.
    \appendixref{Eq.~(2)}{\cref{eq:procrustes}} of the main paper is written as a transform of the human; in practice, since SMPL-X has no global scale, we keep the NLF human and apply the inverse transform to the object instead, which gives the same relative human-object configuration at the metric scale of the human.

\begin{table*}
    \centering
    \small
    \setlength{\tabcolsep}{4pt}
    \begin{tabular}{llrrrrrr}
        \toprule
        & & \multicolumn{3}{c}{HOI pairs} & \multicolumn{3}{c}{Images} \\
        \cmidrule(lr){3-5}\cmidrule(lr){6-8}
        \raisebox{0.65\normalbaselineskip}[0pt][0pt]{Step} & \raisebox{0.65\normalbaselineskip}[0pt][0pt]{After} & Removed & \% & Left & Removed & \% & Left \\
        \midrule
        \multicolumn{2}{l}{Candidates (VLM output)} & & & 2,078,931 & & & 951,636 \\
        \thinrule
        1 Metadata & VLM & 112,285 & 5.4 & 1,966,646 & 29,716 & 3.1 & 921,920 \\
        2 Mask, depth & SAM 3, MoGe-2 & 28,138 & 1.4 & 1,938,508 & 6,181 & 0.6 & 915,739 \\
        3 Keypoints & Sapiens2 & 207,997 & 10.0 & 1,730,511 & 114,783 & 12.1 & 800,956 \\
        4 Human mesh & NLF & 44,587 & 2.1 & 1,685,924 & 18,600 & 2.0 & 782,356 \\
        5 Object mesh & SAM 3D & 234,760 & 11.3 & 1,451,164 & 56,854 & 6.0 & 725,502 \\
        \midrule
        Total & & 627,767 & 30.2 & 1,451,164 & 226,134 & 23.8 & 725,502 \\
        \bottomrule
    \end{tabular}
    \caption{\textbf{Filtering funnel} of \oursdata, over human-object pairs and over images. \emph{After}: the models whose outputs the step checks. \%: removed pairs or images over the candidates (2,078,931 pairs in 951,636 images). An image is removed when none of its pairs is left.}
    \label{tab:supp_filter_funnel}
\end{table*}

\subsection{Filtering}
\label{ssec:supp_filtering}
    The VLM~\cite{gemini38flash} finds 2,108,684 humans, of which 754,834 do not interact with an object; the ones that do
    give 2,078,931 candidate human-object pairs ($\sim$1.5 objects per human).
    \Cref{tab:supp_filter_funnel,tab:supp_filter_criteria} give the pairs removed by each step and criterion, and \cref{fig:supp_filter_examples} shows examples.
    Since the filters run between the generation stages, the full dataset has no unfiltered version.

    \begin{table*}
        \centering
        \small
        \begin{tabular}{llllr}
            \toprule
            Step & Unit & Criterion: the unit is removed if & Threshold & Pairs \\
            \midrule
            1 Metadata & human & the VLM flags the human as a child & -- & 110,663 \\
              & object & the object is a person, a body part, or not an object (\eg, fire) & -- & 1,664 \\
            \thinrule
            2 Mask, depth & object & mask area & $<100$\,px & 738 \\
              & object & mask area / box area & $<0.05$ & 15,433 \\
              & object & fraction of the mask without valid depth & $>0.3$ & 1,363 \\
              & object & gap between the human and object depth ranges (10th to 90th percentile) & $>1$\,m & 11,680 \\
              & human & same mask and depth criteria as for the object & & 242 \\
            \thinrule
            3 Keypoints & human & confident torso keypoints (shoulders, hips) & $<2$ & 197,224 \\
              & human & confident keypoints outside the hands and face & $<2$ & 118,315 \\
              & human & confident keypoints outside the face & $<8$ & 25,615 \\
            \thinrule
            4 Human mesh & human & IoU of the projected NLF mesh and the human mask & $<0.2$ & 27,875 \\
              & human & fraction of the human mask covered by the projected mesh & $<0.5$ & 34,266 \\
              & human & shape parameters $|\beta_0|$, $|\beta_1|$ & $>10$, $>5$ & 8,742 \\
              & human & missing or unprojectable mesh & -- & 571 \\
            \thinrule
            5 Object mesh & \textit{a.} human & largest extent of the aligned human mesh & $\notin[0.3, 3]$\,m & 42,103 \\
              & \textit{b.} object & IoU of the projected SAM~3D mesh and the object mask & $<0.1$ & 147,910 \\
              & \hspace{6pt} object & fraction of the object mask covered by the projected mesh & $<0.2$ & 121,023 \\
              & \textit{c.} object & 2nd percentile of object-to-human surface distances & $>0.35$\,m & 45,270 \\
              & \hspace{6pt} object & missing or degenerate object mesh or alignment & -- & 4,417 \\
            \bottomrule
        \end{tabular}
        \caption{\textbf{Filtering criteria and thresholds.} A human-level criterion removes all pairs of that human, an object-level one only its pair. A keypoint is confident if its Sapiens2~\cite{khirodkar2026sapiens2} score is at least 0.3; face keypoints never count. Pairs: pairs that fail the criterion among those that reach the step. A pair often fails several criteria of the same step (\eg, a human without a visible torso usually also has few keypoints outside the hands), so the rows do not sum to the step totals of \cref{tab:supp_filter_funnel}.}
        \label{tab:supp_filter_criteria}
    \end{table*}

    \paragraph{Human extent.}
    The pipeline relies on metric depth to place the human, so step~5 checks the largest extent of the aligned human and removes 2.0\% of candidates.
    No adult exceeds 3\,m in any direction, and the NLF bodies have normal size before alignment (median 1.6\,m); therefore, an aligned human outside $[0.3, 3]$\,m indicates that the metric depth, and thus the alignment scale $s^*$ of \appendixref{Eq.~(2)}{\cref{eq:procrustes}} in the main paper, is wrong.
    Of these cases, 96\% exceed 3\,m; most are close-ups that fill the frame, for which the depth is about twice too large.
    We conservatively discard such pairs rather than trust their depth.

    \begin{figure*}
        \centering
        \footnotesize
        \setlength{\tabcolsep}{1pt}
        \begin{minipage}{0.85\linewidth}\centering
        \newcommand{\fex}[1]{\includegraphics[width=0.134\linewidth]{fig/supp_filtering/#1.jpg}}
        \begin{tabular}{r@{\hspace{3pt}}ccccccc}
            & 1 VLM: child & 2 Depth gap & 3 Torso keypoints & 4 Human mesh & 5a Human extent & 5b Object mesh & 5c Distance \\
            \rotatebox{90}{\hspace{6pt}Removed} &
            \fex{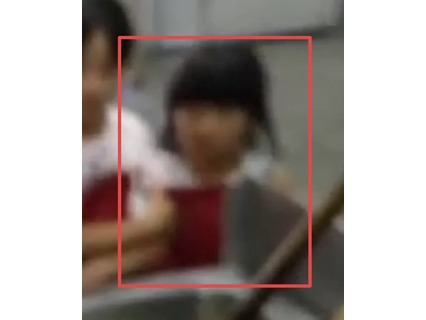} & \fex{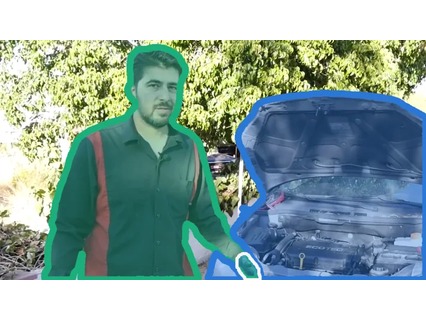} & \fex{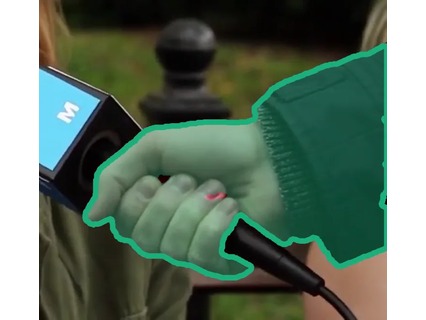} & \fex{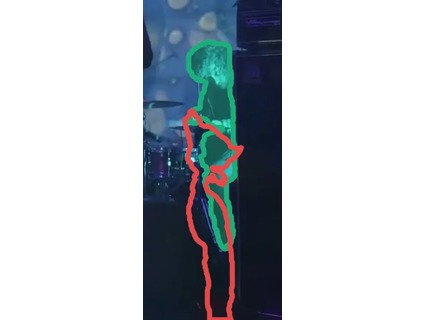} & \fex{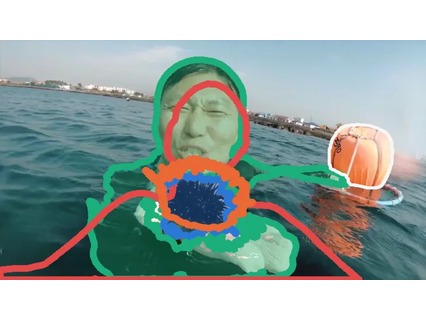} & \fex{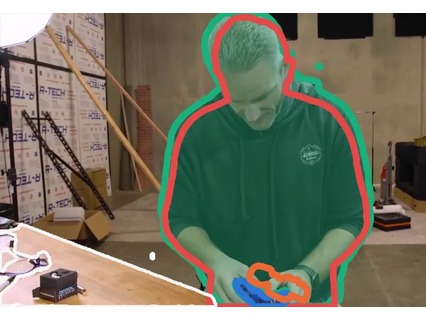} & \fex{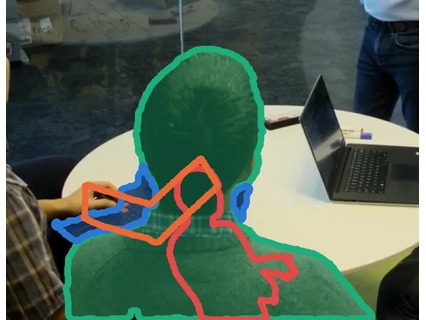} \\
            & child & 1.32\,m & 0 & cov.\ 0.33 & 5.14\,m & IoU 0.04 & 0.61\,m\\[2pt]
            \rotatebox{90}{\hspace{14pt}Kept} &
            \fex{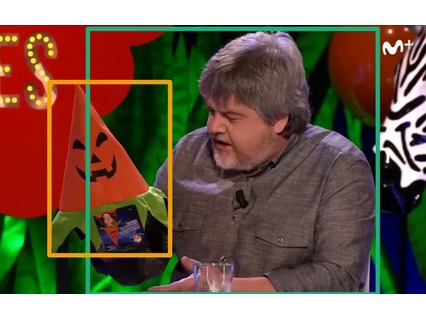} & \fex{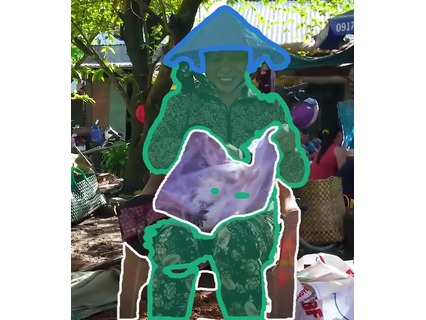} & \fex{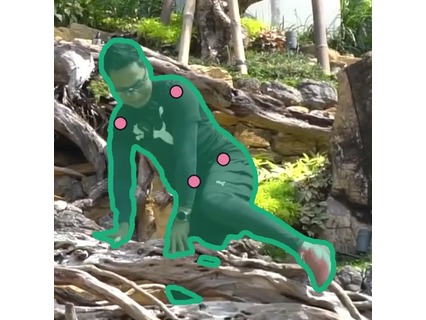} & \fex{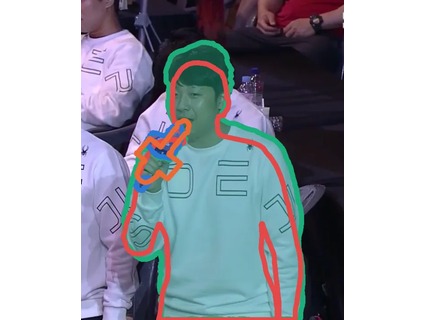} & \fex{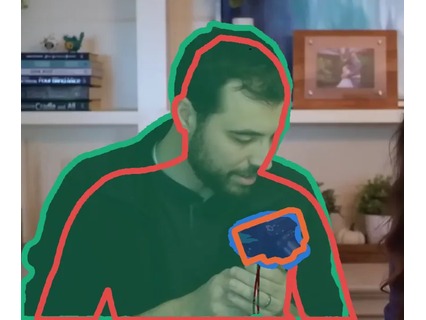}  & \fex{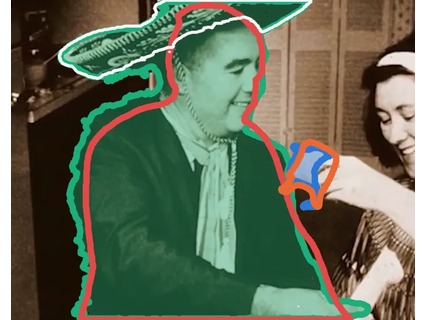} & \fex{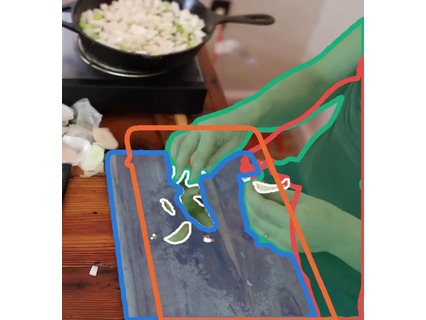}\\
            & adult & 0.00\,m & 4 & cov.\ 0.86 & 1.53\,m & IoU 0.49 & 0.02\,m \\
        \end{tabular}
        \end{minipage}
        \caption{\textbf{Removed (top) and kept (bottom) pairs} for the main criteria of \cref{tab:supp_filter_criteria}, with the value of the criterion below each image. Green: human mask; blue: object mask; red: projected human mesh; orange: projected object mesh; dots: confident Sapiens2~\cite{khirodkar2026sapiens2} torso keypoints.}
        \label{fig:supp_filter_examples}
    \end{figure*}

\subsection{Pseudo-labeling pipeline}
\label{ssec:supp_pseudolabel_ablation}
    \Cref{tab:pseudolabel_ablation} evaluates the pseudo-labels themselves, without learning, with the in-the-wild evaluation protocol of the main paper.
    Without alignment (first row), the object keeps the pose SAM~3D estimates in the point-map frame, while the human stays in the NLF camera frame.
    Aligning the human to the point map (\appendixref{Sec.~3.3}{\cref{ssec:data_3d_align}} of the main paper), as in \oursdata, reduces the object error on Open3DHOI from 135.8 to 37.5\,cm.
    Replacing the SAM~3D pose with FoundationPose~\cite{foundationpose} lowers the object error on BEHAVE (27.1 to 25.1\,cm) but raises it on Open3DHOI (37.5 to 49.1\,cm), and a FoundPose-style~\cite{foundpose} refinement, which re-estimates the pose with RANSAC from DINOv2 feature matches between object renderings and the image, barely changes Open3DHOI (37.2\,cm) and raises the BEHAVE error to 28.5\,cm; we therefore keep the original SAM~3D pose.
    Note that while we monitor the performance on in-lab BEHAVE, we assess our pseudo-labeling quality by evaluating on the in-the-wild Open3DHOI, which is similar in nature to our \oursdata, because best-performing models on BEHAVE do not necessarily obtain satisfactory results on \oursdata.
    Trained on these pseudo-labels, \ours (last row) reconstructs both the human and the object of Open3DHOI better than the pseudo-labels themselves (CD$_h$ 7.3 to 6.5\,cm, CD$_o$ 37.5 to 27.0\,cm).

    \begin{table}
    \centering
    \setlength{\tabcolsep}{4pt}
    \resizebox{.8\linewidth}{!}{
    \begin{tabular}{lcccc}
        \toprule
        & \multicolumn{2}{c}{BEHAVE} & \multicolumn{2}{c}{Open3DHOI} \\
        \cmidrule(lr){2-3} \cmidrule(lr){4-5}
        Pseudo-labels & \textcolor{gray}{CD$_h$$\downarrow$} & CD$_o$$\downarrow$ & \textcolor{gray}{CD$_h$$\downarrow$} & CD$_o$$\downarrow$ \\
        \midrule
        NLF~\cite{nlf} + SAM~3D~\cite{sam3dobj} & \textcolor{gray}{3.4} & 28.0 & \textcolor{gray}{7.3} & 135.8 \\
        \rowcolor{oursrow}
        \enspace + human alignment & \textcolor{gray}{3.4} & \underline{27.1} & \textcolor{gray}{7.3} & \phantom{0}\underline{37.5} \\
        \enspace\enspace + FoundationPose~\cite{foundationpose} & \textcolor{gray}{3.4} & \textbf{25.1} & \textcolor{gray}{7.3} & \phantom{0}49.1 \\
        \enspace\enspace + FoundPose~\cite{foundpose}-style & \textcolor{gray}{3.4} & 28.5 & \textcolor{gray}{7.3} & \textbf{\phantom{0}37.2} \\
        \thinrule
        \ourstable & \textcolor{gray}{--} & -- & \phantom{0}6.5 & \phantom{0}27.0 \\
        \bottomrule
    \end{tabular}}
    \caption{\textbf{Pseudo-label quality} on BEHAVE~\cite{behave} and Open3DHOI~\cite{open3dhoi}. Chamfer distances in cm, without learning; CD$_h$ (gray) is the same in all pseudo-label rows, since the protocol aligns the human to the ground truth; the highlighted row is the pipeline of \oursdata. The last row is \ours, trained on these pseudo-labels.}
    \label{tab:pseudolabel_ablation}
\end{table}

\subsection{Pseudo-label quality}
\label{ssec:supp_label_quality}
    To find the common sources of error in our pseudo-labeling pipeline, we manually inspected 200 human-object pairs from 100 randomly sampled images of \oursdata.
    We attribute each error to a pipeline component, with examples in \cref{fig:supp_labelfail}.
    The most common source (41\% of errors) is disagreement between depth estimation and human mesh recovery. Because of the depth-scale ambiguity of single-image 3D reconstruction, MoGe-2 and NLF can produce different predictions that are both plausible.
    These disagreements appear mostly as small errors, usually below 10\,cm, and affect fine details such as the hand-object contact (first row of \cref{fig:supp_labelfail}).
    SAM~3D errors come second (29\%), typically in the object pose and scale.
    Errors of the point map itself (22\%) place the object at an inconsistent depth relative to the human.
    Inaccurate NLF poses (5\%) and VLM detection failures (3\%) are rare.
    \begin{figure*}[t]
    \centering
    \begin{minipage}{0.85\linewidth}
    \newlength{\lfl}\setlength{\lfl}{1.4em}%
    \newlength{\lfw}\setlength{\lfw}{\dimexpr(\linewidth-2\lfl-0.02\linewidth)/2\relax}
    \newlength{\lfh}\setlength{\lfh}{0.40385\lfw}%
    \newcommand{\lflab}[1]{\makebox[\lfl][l]{\rotatebox{90}{\parbox[b]{\lfh}{\centering\footnotesize #1}}}}
    \newcommand{\lfimg}[1]{\includegraphics[width=\lfw]{fig/supp_labelfail/#1.jpg}}
    \newcommand{\lfrow}[4]{\noindent\lflab{#1}\lfimg{#2}\hfill\lflab{#3}\lfimg{#4}\par\vspace{5pt}}
    \lfrow{Depth-HMR}{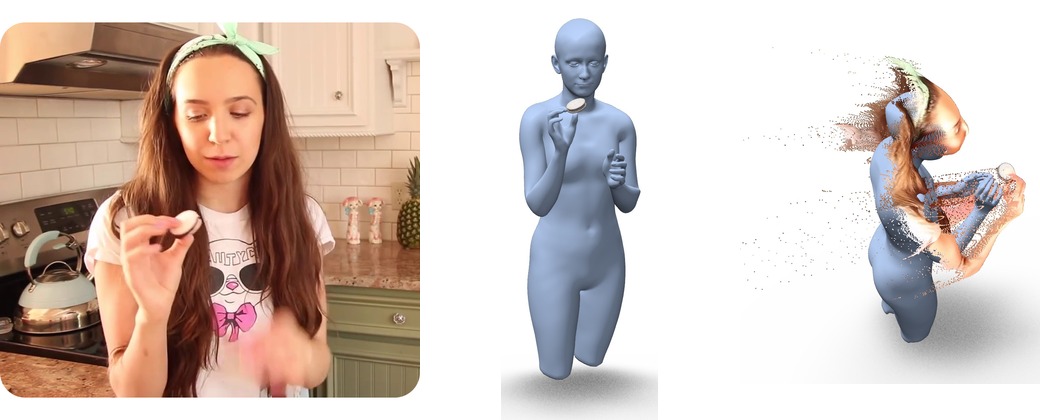}{}{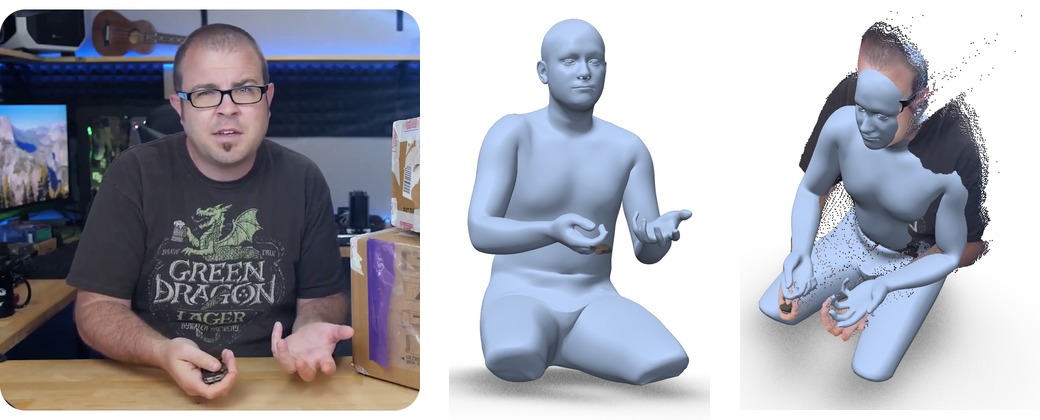}
    \lfrow{SAM~3D}{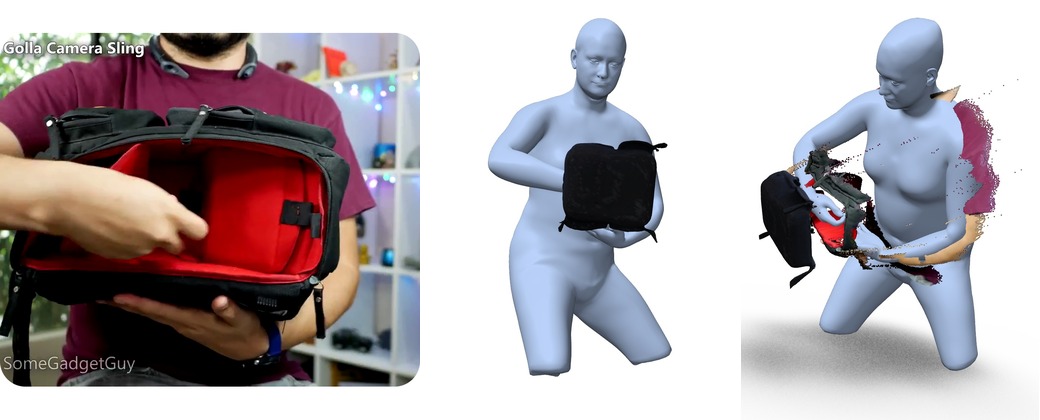}{}{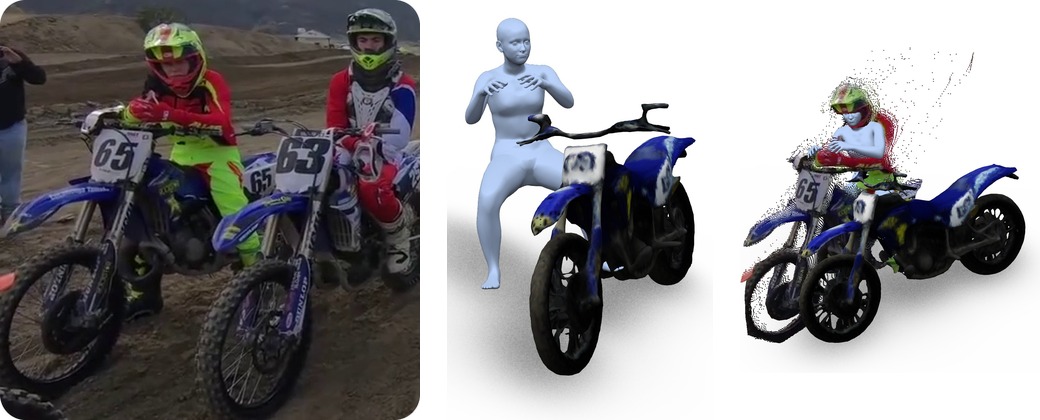}
    \lfrow{Depth}{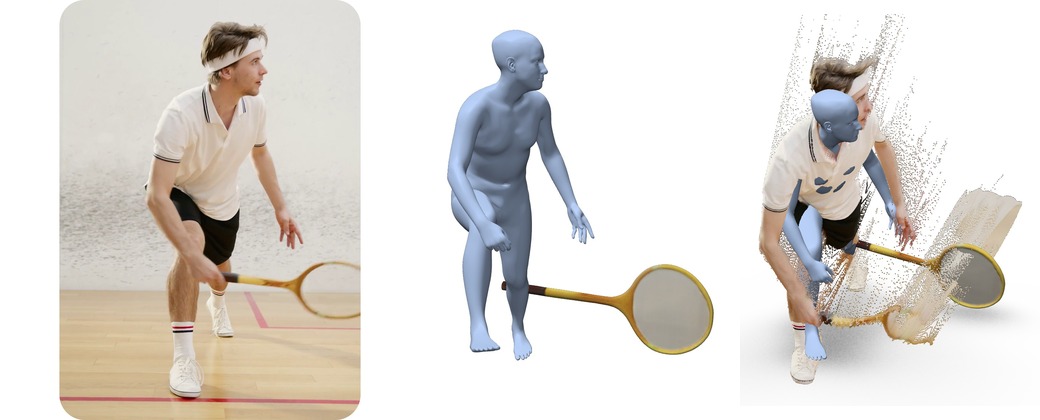}{}{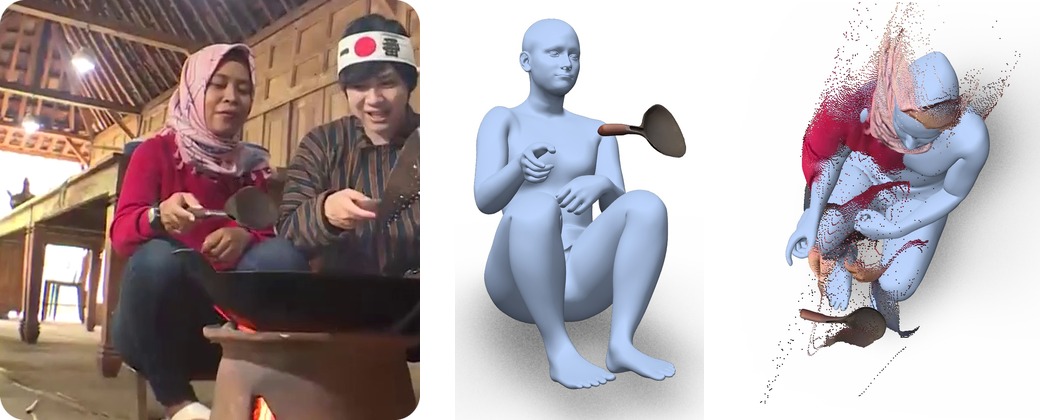}
    \lfrow{HMR}{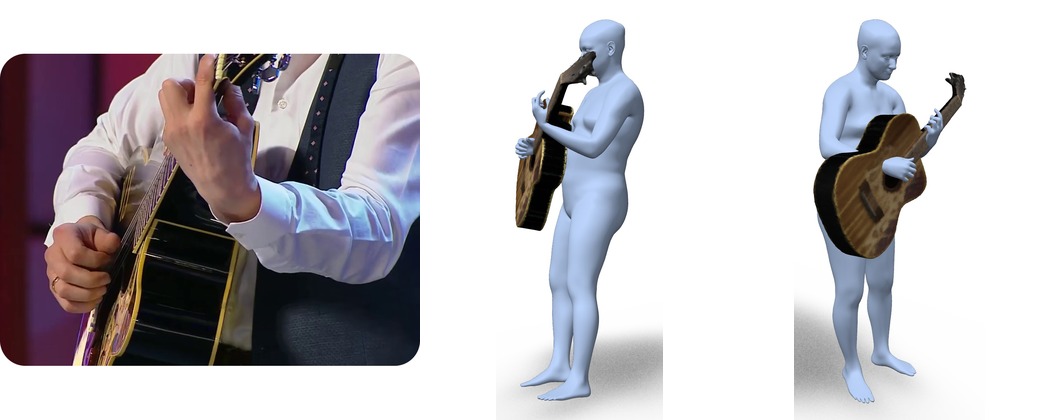}{VLM detection}{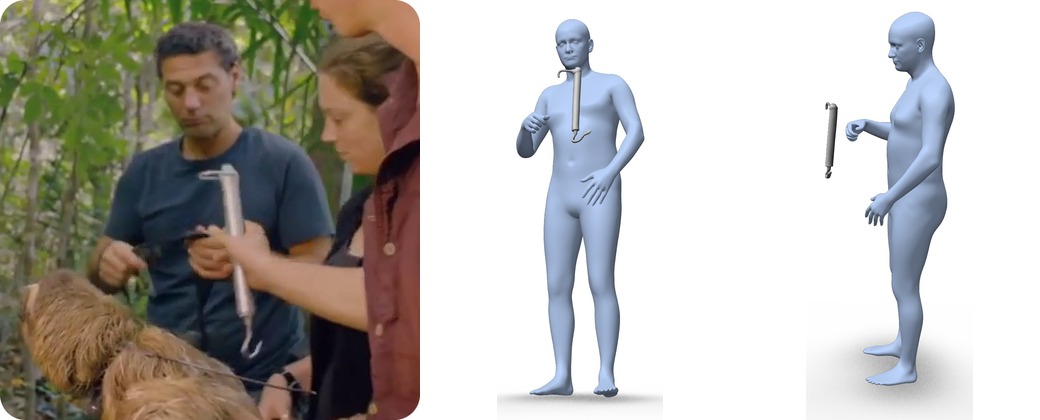}
    \end{minipage}
    \caption{\textbf{Failure cases of the pseudo-labeling pipeline}, grouped by the component that causes them (\cref{ssec:supp_label_quality}). Each panel shows the input, the pseudo-label from the camera, and the pseudo-label from a second view. In the first three rows, the second view also shows the MoGe-2 points inside the human and object masks, which indicate where the estimated depth places the two.}
    \label{fig:supp_labelfail}
\end{figure*}

\subsection{Dataset statistics}
\label{ssec:supp_stats}
    \Cref{tab:supp_categories} gives the exact pair counts of the 24 object categories of \appendixref{Fig.~2}{\cref{fig:data_pipeline}} of the main paper, and \cref{fig:relation_treemap,fig:relation_sankey} the relations; there are two pairs per image on average, and the objects have 3{,}466 distinct names.
    Of the 1{,}923 relations, hold (39\% of the pairs) and wear (29\%) alone cover two thirds of the data.
    As in visual relationship datasets~\cite{vrd,visualgenome}, such relations are coarse: \eg,
    hold covers a phone at the ear, a bowl in both hands, and a microphone in front of the mouth.
    \begin{table}
\centering
\footnotesize
\setlength{\tabcolsep}{3pt}
\resizebox{\linewidth}{!}{%
\begin{tabular}{lrrrl}
\toprule
Category & Pairs & \% & Classes & Most frequent classes \\
\midrule
kitchenware \& tableware & 173{,}698 & 12.0 & 205 & bowl, bottle, cup, glass \\
electronics & 160{,}436 & 11.1 & 229 & phone, microphone, laptop, camera \\
furniture & 137{,}522 & 9.5 & 63 & chair, table, couch, seat \\
headwear & 123{,}496 & 8.5 & 57 & cap, hat, helmet, headband \\
eyewear & 113{,}916 & 7.8 & 11 & glasses, sunglasses, goggles, blindfold \\
clothing & 83{,}918 & 5.8 & 105 & apron, glove, vest, scarf \\
paper, office \& art supplies & 75{,}522 & 5.2 & 127 & paper, pen, book, card \\
other & 62{,}607 & 4.3 & 424 & board, wood, strap, stick \\
food \& drink & 60{,}773 & 4.2 & 360 & food, dough, sandwich, meat \\
bag \& luggage & 60{,}711 & 4.2 & 25 & bag, backpack, handbag, pouch \\
vehicle & 56{,}807 & 3.9 & 204 & bicycle, car, boat, wheel \\
container \& packaging & 50{,}673 & 3.5 & 85 & box, container, package, jar \\
jewelry \& accessories & 43{,}661 & 3.0 & 49 & watch, lanyard, belt, badge \\
household \& textile & 43{,}303 & 3.0 & 129 & towel, brush, cloth, mat \\
tool \& hardware & 39{,}363 & 2.7 & 297 & tool, machine, rope, drill \\
sports \& fitness & 37{,}614 & 2.6 & 205 & ball, dumbbell, skateboard, harness \\
musical instrument & 33{,}099 & 2.3 & 142 & guitar, drum, violin, drumstick \\
personal care \& health & 29{,}273 & 2.0 & 172 & mask, wheelchair, stethoscope, lipstick \\
animal & 17{,}569 & 1.2 & 173 & dog, fish, horse, cat \\
structure \& fixture & 12{,}945 & 0.9 & 169 & counter, railing, door, bathtub \\
toy \& game & 10{,}026 & 0.7 & 95 & toy, balloon, slime, doll \\
plant & 9{,}752 & 0.7 & 63 & plant, flower, bouquet, leaf \\
weapon & 8{,}808 & 0.6 & 63 & gun, rifle, sword, shield \\
footwear & 5{,}672 & 0.4 & 14 & shoe, boot, sandal, slipper \\
\midrule
Total & 1{,}451{,}164 & 100 & 3{,}466 & \\
\bottomrule
\end{tabular}}
\caption{\textbf{Object categories} of the human-object pairs of \oursdata (all filtering stages passed), with the number of object classes per category and the most frequent ones. The categories are those of \appendixref{Fig.~2}{\cref{fig:data_pipeline}} (right) in the main paper.}
\label{tab:supp_categories}
\end{table}

    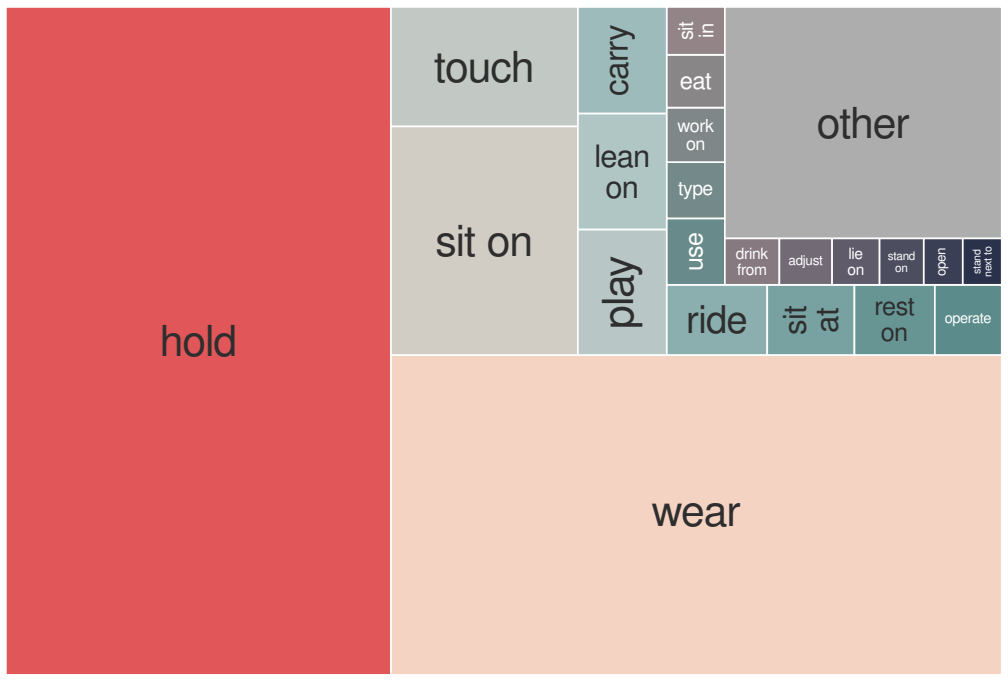
\begin{figure}
        \centering
        \resizebox{0.8\linewidth}{!}{\begin{tikzpicture}[font=\sffamily]
\definecolor{r0}{HTML}{E15759}
\definecolor{r1}{HTML}{F5D3C3}
\definecolor{r2}{HTML}{D1CCC4}
\definecolor{r3}{HTML}{C2C9C5}
\definecolor{r4}{HTML}{B8C7C5}
\definecolor{r5}{HTML}{AFC6C5}
\definecolor{r6}{HTML}{9EBBBB}
\definecolor{r7}{HTML}{8BAEAE}
\definecolor{r8}{HTML}{78A1A1}
\definecolor{r9}{HTML}{669594}
\definecolor{r10}{HTML}{5B8B8B}
\definecolor{r11}{HTML}{688A8A}
\definecolor{r12}{HTML}{748989}
\definecolor{r13}{HTML}{7F8789}
\definecolor{r14}{HTML}{898688}
\definecolor{r15}{HTML}{938487}
\definecolor{r16}{HTML}{86797F}
\definecolor{r17}{HTML}{726A75}
\definecolor{r18}{HTML}{5F5B6A}
\definecolor{r19}{HTML}{4D4D60}
\definecolor{r20}{HTML}{3B3F55}
\definecolor{r21}{HTML}{2A324B}
\fill[r0, draw=white, line width=0.4pt] (0.000,0.000) rectangle (3.171,5.500);
\fill[r1, draw=white, line width=0.4pt] (3.171,0.000) rectangle (8.200,2.634);
\fill[r2, draw=white, line width=0.4pt] (3.171,2.634) rectangle (4.710,4.517);
\fill[r3, draw=white, line width=0.4pt] (3.171,4.517) rectangle (4.710,5.500);
\fill[r4, draw=white, line width=0.4pt] (4.710,2.634) rectangle (5.442,3.668);
\fill[r5, draw=white, line width=0.4pt] (4.710,3.668) rectangle (5.442,4.623);
\fill[r6, draw=white, line width=0.4pt] (4.710,4.623) rectangle (5.442,5.500);
\fill[r7, draw=white, line width=0.4pt] (5.442,2.634) rectangle (6.269,3.212);
\fill[r8, draw=white, line width=0.4pt] (6.269,2.634) rectangle (6.987,3.212);
\fill[r9, draw=white, line width=0.4pt] (6.987,2.634) rectangle (7.649,3.212);
\fill[r10, draw=white, line width=0.4pt] (7.649,2.634) rectangle (8.200,3.212);
\fill[r11, draw=white, line width=0.4pt] (5.442,3.212) rectangle (5.920,3.759);
\fill[r12, draw=white, line width=0.4pt] (5.442,3.759) rectangle (5.920,4.222);
\fill[r13, draw=white, line width=0.4pt] (5.442,4.222) rectangle (5.920,4.671);
\fill[r14, draw=white, line width=0.4pt] (5.442,4.671) rectangle (5.920,5.106);
\fill[r15, draw=white, line width=0.4pt] (5.442,5.106) rectangle (5.920,5.500);
\fill[r16, draw=white, line width=0.4pt] (5.920,3.212) rectangle (6.369,3.595);
\fill[r17, draw=white, line width=0.4pt] (6.369,3.212) rectangle (6.803,3.595);
\fill[r18, draw=white, line width=0.4pt] (6.803,3.212) rectangle (7.194,3.595);
\fill[r19, draw=white, line width=0.4pt] (7.194,3.212) rectangle (7.558,3.595);
\fill[r20, draw=white, line width=0.4pt] (7.558,3.212) rectangle (7.879,3.595);
\fill[r21, draw=white, line width=0.4pt] (7.879,3.212) rectangle (8.200,3.595);
\fill[black!32, draw=white, line width=0.4pt] (5.920,3.595) rectangle (8.200,5.500);
\node[font=\sffamily\fontsize{10.00}{10.50}\selectfont, text=black!82, align=center, inner sep=0pt, rotate=0] at (1.586,2.750) {hold};
\node[font=\sffamily\fontsize{10.00}{10.50}\selectfont, text=black!82, align=center, inner sep=0pt, rotate=0] at (5.686,1.317) {wear};
\node[font=\sffamily\fontsize{10.00}{10.50}\selectfont, text=black!82, align=center, inner sep=0pt, rotate=0] at (3.940,3.576) {sit on};
\node[font=\sffamily\fontsize{10.00}{10.50}\selectfont, text=black!82, align=center, inner sep=0pt, rotate=0] at (3.940,5.009) {touch};
\node[font=\sffamily\fontsize{10.00}{10.50}\selectfont, text=black!82, align=center, inner sep=0pt, rotate=90] at (5.076,3.151) {play};
\node[font=\sffamily\fontsize{7.22}{7.58}\selectfont, text=black!82, align=center, inner sep=0pt, rotate=0] at (5.076,4.145) {lean\\on};
\node[font=\sffamily\fontsize{7.79}{8.18}\selectfont, text=black!82, align=center, inner sep=0pt, rotate=90] at (5.076,5.062) {carry};
\node[font=\sffamily\fontsize{8.96}{9.41}\selectfont, text=black!82, align=center, inner sep=0pt, rotate=0] at (5.855,2.923) {ride};
\node[font=\sffamily\fontsize{7.31}{7.68}\selectfont, text=black!82, align=center, inner sep=0pt, rotate=90] at (6.628,2.923) {sit\\at};
\node[font=\sffamily\fontsize{5.91}{6.20}\selectfont, text=black!82, align=center, inner sep=0pt, rotate=0] at (7.318,2.923) {rest\\on};
\node[font=\sffamily\fontsize{3.40}{3.57}\selectfont, text=white, align=center, inner sep=0pt, rotate=0] at (7.924,2.923) {operate};
\node[font=\sffamily\fontsize{5.86}{6.16}\selectfont, text=white, align=center, inner sep=0pt, rotate=90] at (5.681,3.486) {use};
\node[font=\sffamily\fontsize{4.53}{4.76}\selectfont, text=white, align=center, inner sep=0pt, rotate=0] at (5.681,3.991) {type};
\node[font=\sffamily\fontsize{4.19}{4.40}\selectfont, text=white, align=center, inner sep=0pt, rotate=0] at (5.681,4.446) {work\\on};
\node[font=\sffamily\fontsize{5.57}{5.85}\selectfont, text=white, align=center, inner sep=0pt, rotate=0] at (5.681,4.888) {eat};
\node[font=\sffamily\fontsize{4.73}{4.96}\selectfont, text=white, align=center, inner sep=0pt, rotate=90] at (5.681,5.303) {sit\\in};
\node[font=\sffamily\fontsize{3.64}{3.83}\selectfont, text=white, align=center, inner sep=0pt, rotate=0] at (6.145,3.404) {drink\\from};
\node[font=\sffamily\fontsize{3.15}{3.31}\selectfont, text=white, align=center, inner sep=0pt, rotate=0] at (6.586,3.404) {adjust};
\node[font=\sffamily\fontsize{3.64}{3.83}\selectfont, text=white, align=center, inner sep=0pt, rotate=0] at (6.999,3.404) {lie\\on};
\node[font=\sffamily\fontsize{2.75}{2.89}\selectfont, text=white, align=center, inner sep=0pt, rotate=0] at (7.376,3.404) {stand\\on};
\node[font=\sffamily\fontsize{3.14}{3.29}\selectfont, text=white, align=center, inner sep=0pt, rotate=90] at (7.719,3.404) {open};
\node[font=\sffamily\fontsize{2.49}{2.62}\selectfont, text=white, align=center, inner sep=0pt, rotate=90] at (8.040,3.404) {stand\\next to};
\node[font=\sffamily\fontsize{10.00}{10.50}\selectfont, text=black!82, align=center, inner sep=0pt, rotate=0] at (7.060,4.548) {other};
\end{tikzpicture}}
        \caption{\textbf{Interaction types} of the 1.45M human-object pairs that pass all filtering stages: the 22 most frequent relations, sized by pair count. The other 1,901 relations (9.6\% of pairs) form the gray box.}
        \label{fig:relation_treemap}
    \end{figure}

    \begin{figure}
        \centering
        {\tikzset{every picture/.append style={xscale=1.178, yscale=1.06}}\input{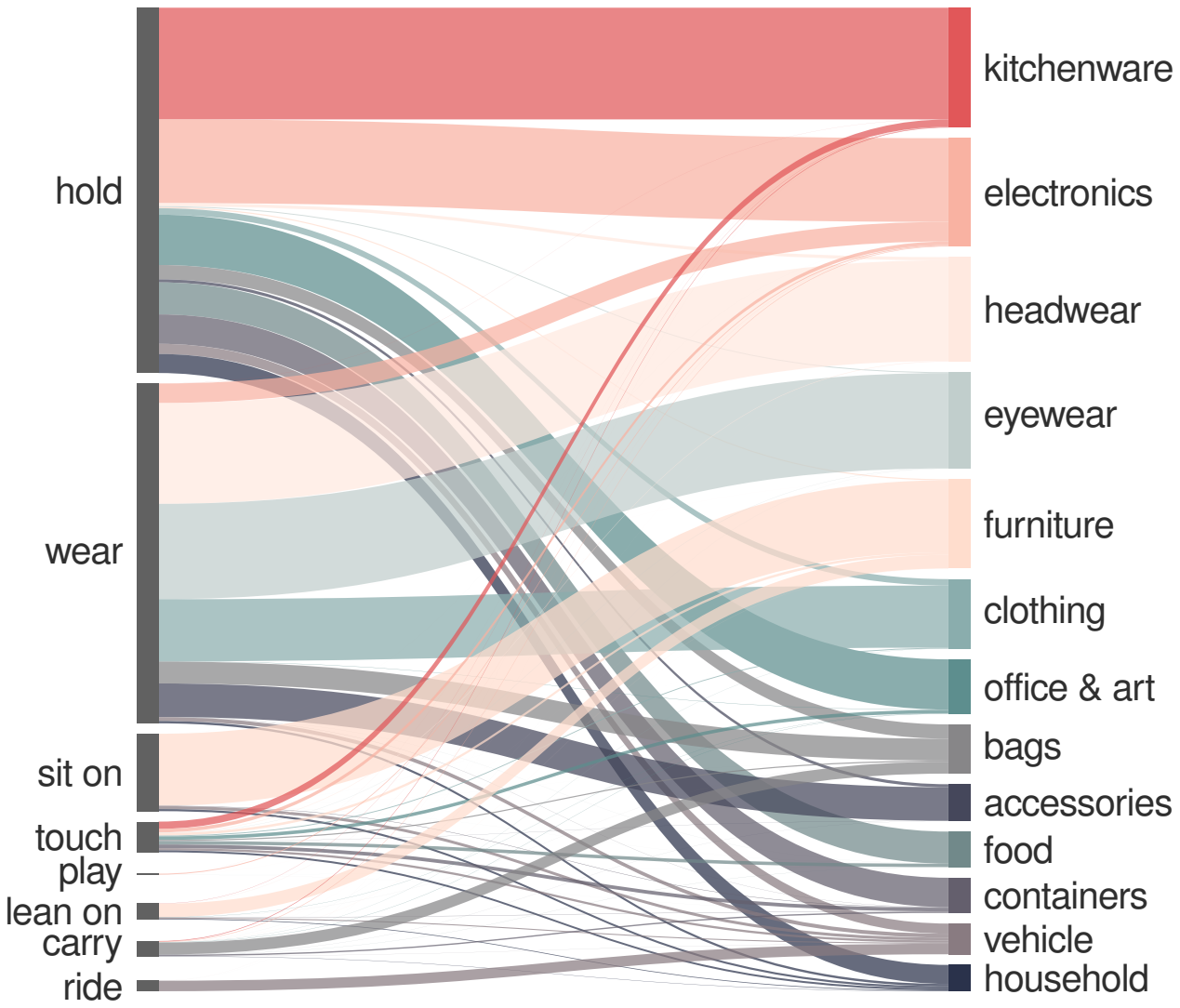}}
        \caption{\textbf{Interactions per object category:} pairs that pass all filtering stages, from the 8 most frequent relations (left) to the 13 largest object categories of \appendixref{Fig.~2}{\cref{fig:data_pipeline}} of the main paper (right).
        Band widths are proportional to pair count; other relations and categories are not shown.}
        \label{fig:relation_sankey}
    \end{figure}

\section{\texorpdfstring{\ours}{Crumble} Method Implementation Details}
\label{sec:supp_impl}

\subsection{Object encoding}
\label{ssec:supp_bps}
    For the BPS~\cite{bps} encoding of \appendixref{Sec.~4.1}{\cref{ssec:method_arch}} in the main paper, we sample 16{,}384 points uniformly on the SAM~3D mesh in its canonical frame, \ie, without its predicted pose, center them at their mean, and scale them so that the farthest point lies at distance 1; the object size is thus carried only by $s_\mathrm{O}$.
    The $K = 1024$ basis points are drawn once with a fixed seed, uniformly in the unit ball (a normalized Gaussian direction and a radius $u^{1/3}$, $u \sim \mathcal{U}(0,1)$), and $\mathbf{x}_\mathrm{O}\in\mathbb{R}^{3072}$ stacks their offsets to the nearest of the 16{,}384 points.

\subsection{Torso frame}
\label{ssec:supp_torso}
    For the torso frame of \appendixref{Sec.~4.1}{\cref{ssec:method_arch}} in the main paper, $\mathbf{R}_\mathrm{torso}$ is the rotation of a Kabsch fit~\cite{procrustes}, without scale, between the 11 centered pelvis, hip, spine, neck, collar, and shoulder joints of the rest-pose and the posed SMPL-X.
    The object targets are expressed next to the pseudo-label human $\mathcal{H}$, whose body shape comes from NLF, while \ours places the object next to its own human $\hat{\mathcal{H}}$, whose shape comes from the frozen PromptHMR~\cite{prompthmr}.
    During training, we therefore multiply the target offset $\boldsymbol\tau_\mathrm{O}$ and scale $s_\mathrm{O}$ by the size ratio of $\hat{\mathcal{H}}$ to $\mathcal{H}$, where the size of a human is the root mean square distance of its rest-pose vertices to their mean, so that the ratio depends only on the shapes; ratios above 1.6 or below 1/1.6 are treated as failed fits and left at 1.

\subsection{Losses}
\label{ssec:supp_losses}
    \paragraph{Reconstruction losses.}
    Following previous works~\cite{multihmr,osx}, we supervise the pose parameters with L1 losses.
    For the 3D geometry (vertices and keypoints), we use a smooth L1 loss~\cite{fastrcnn}: quadratic below $\beta = 10$\,cm, like the L2 losses of \cite{prompthmr}, and linear beyond, like the L1 losses of \cite{multihmr,osx}, chosen for its robustness to outliers.
    The geometry terms cover the posed 3D human vertices and joints, compared after subtracting the pelvis of each side, and the 16{,}384 canonical object points posed by the predicted and the target rotation and scale, relative to the object translation.
    The 20 finger keypoints of each hand are compared relative to its wrist, which isolates the finger articulation from the wrist placement; these offsets of a few centimeters lie within the quadratic range of the smooth L1 loss, where its gradient shrinks with the error, so we use a plain L1 loss, whose gradient does not.

    Specifically, the parameter terms are L1 losses,
    \begin{equation}
        \mathcal{L}_\mathrm{param} = \lVert\hat{\boldsymbol\psi}-\boldsymbol\psi\rVert_1,
        \label{eq:supp_param_loss}
    \end{equation}
    where $\boldsymbol\psi$ is, in turn, the global orientation, the body and hand joint rotations, and the object rotation, all in the 6D representation~\cite{zhou2019rot6d}, the object offset $\boldsymbol\tau_\mathrm{O}$, and $\log s_\mathrm{O}$.
    The geometry terms average the smooth L1 loss $\ell_\beta$ over the $M$ points $\mathbf{x}_m$ and their coordinates $j$,
    \begin{equation}
        \mathcal{L}_\mathrm{geo} = \frac{1}{3M}\sum_{m=1}^{M}\sum_{j=1}^{3}\ell_\beta\big(\hat{x}_{m,j}-x_{m,j}\big),
        \label{eq:supp_geo_loss}
    \end{equation}
    \begin{equation}
        \ell_\beta(a) =
        \begin{cases}
            a^2/2\beta, & |a| < \beta,\\
            |a| - \beta/2, & \text{otherwise},
        \end{cases}
        \label{eq:supp_smooth_l1}
    \end{equation}
    with $\beta = 10$\,cm; the offset $\beta/2$ only makes the two branches meet at $|a| = \beta$.
    The points $\mathbf{x}_m$ are the human vertices and joints minus the pelvis, and the points $s_\mathrm{O}\mathbf{R}_\mathrm{O}\bar{\mathbf{y}}_m$, where $\{\bar{\mathbf{y}}_m\}$ are the 16{,}384 points sampled on the canonical object mesh $\bar{\mathcal{M}}_\mathrm{O}$; the hand keypoints use plain $|a|$ instead of $\ell_\beta$.
    All terms are averaged over the batch.

    \paragraph{Interaction losses.}
    In \appendixref{Eq.~(5)}{\cref{eq:contact}} of the main paper, the sets $\mathcal{C}^{+}$ and $\mathcal{C}^{-}$ gather the contact and non-contact vertices of the whole batch, not of each sample, so that both are almost never empty; if one of them is, only the other term is kept.
    The Laplace scale is $b_i = b_\mathrm{min} + \mathrm{softplus}(\cdot)$ with $b_\mathrm{min} = 2$\,mm, which bounds the weight $1/b_i$ in \appendixref{Eqs.~(4) and (6)}{\cref{eq:dist,eq:cons}} of the main paper.
    In \appendixref{Eq.~(4)}{\cref{eq:dist}}, we use $\log(b_i / b_\mathrm{min})$ instead of $\log 2b_i$; the two differ only by the constant $\log 2b_\mathrm{min}$ and thus give the same gradients, but the former keeps the loss non-negative, as assumed by the uncertainty weighting of \appendixref{Eq.~(8)}{\cref{eq:total}} in the main paper.
    The distances $d_i$ of \appendixref{Eqs.~(4)-(6)}{\cref{eq:dist,eq:contact,eq:cons}} are unsigned and do not tell whether a vertex lies inside or outside the object; this is left to the penetration loss of \appendixref{Eq.~(7)}{\cref{eq:pen}} in the main paper.

    \paragraph{Loss weights.}
    \Cref{tab:supp_loss_weights} lists the fixed weights within each group of \appendixref{Eq.~(8)}{\cref{eq:total}} in the main paper.
    The learned group weights start after 400 steps, before which the groups are weighted equally, and their log-variances use a learning rate ten times higher than the network.
    \begin{table}
        \centering
        \footnotesize
        \setlength{\tabcolsep}{4pt}
        \begin{tabular}{llc}
            \toprule
            Group & Term & Weight \\
            \midrule
            Human $\mathcal{L}_\mathrm{H}$ & global orientation & 0.71 \\
            & body and hand rotations & 0.13 \\
            & posed vertices & 1.64 \\
            & posed joints & 1.34 \\
            & hand keypoints & 1.34 \\
            \midrule
            Object $\mathcal{L}_\mathrm{O}$ & rotation & 1.02 \\
            & translation $\boldsymbol\tau_\mathrm{O}$ & 1.17 \\
            & log-scale & 0.69 \\
            & posed points & 0.64 \\
            & $\mathcal{L}_\mathrm{contact}$ & 0.05 \\
            & $\mathcal{L}_\mathrm{dist}$ & 1.00 \\
            & $\mathcal{L}_\mathrm{cons}$ & 0.50 \\
            \midrule
            Fixed & $\lambda_\mathrm{pen}$ & 1.20 \\
            \bottomrule
        \end{tabular}
        \caption{\textbf{Loss weights} of \ours within the groups of \appendixref{Eq.~(8)}{\cref{eq:total}} in the main paper.}
        \label{tab:supp_loss_weights}
    \end{table}

\subsection{Volume points}
\label{ssec:supp_volume}
    The point sets $\mathcal{P}_\mathrm{s}$ and $\mathcal{P}_\mathrm{v}$ of \appendixref{Eq.~(7)}{\cref{eq:pen}} in the main paper have 16{,}384 points per object each, sampled once, offline, in the canonical frame of the object, and posed with the predicted rotation, translation, and scale during training.
    $\mathcal{P}_\mathrm{s}$ is drawn uniformly over the area of the full SAM~3D mesh.
    Sampling $\mathcal{P}_\mathrm{v}$ is not trivial, since the provided meshes can be hollow, double-walled shells.
    We sample candidates uniformly in the mesh's bounding box and keep those with a winding number~\cite{jacobson2013winding,barill2018fastwinding} above $0.5$ or those for which all $32$ random rays hit the mesh.
    The winding number is exact for closed surfaces, but on a double-walled shell it marks only the thin gap between the walls as inside, and is close to zero in the enclosed cavity, since the two walls have opposite orientations.
    Still, every ray from a point in the cavity hits a wall, so the ray test fills it; requiring all 32 rays to hit, rather than a majority, keeps concave regions that are open in some direction, such as a mug or a pipe, open.
    The candidates are drawn in batches within the bounding box, padded by 2\% per axis, until 16{,}384 points pass; for very thin objects that never reach this number, we resample the points found with replacement.

\subsection{Training}
\label{ssec:supp_training}
    \paragraph{Optimization.}
    We hold out 9k of the pairs of \oursdata for validation and train on the rest.
    \ours is trained for 10k steps on 4$\times$H100 GPUs (22 hours) with an effective batch of 1024 pairs, \ie, 128 pairs per GPU with two gradient-accumulation steps.
    We use AdamW~\cite{adamw} with $\beta = (0.9, 0.95)$, a weight decay of $10^{-4}$, and a peak learning rate of $2\times10^{-4}$, under a warmup-stable-decay schedule: the learning rate warms up with a cosine over the first 4\% of the steps, stays constant, and then decays with a cosine over 60\% of the steps to 2\% of its peak.
    We train with mixed precision.
    We start the consistency loss, $\mathcal{L}_\mathrm{cons}$, after 1k steps, so that the distance token has time to learn from the pseudo-labels; the loss weights and their schedule are in \cref{ssec:supp_losses}.
    We evaluate an exponential moving average of the weights, with a decay of 0.9995, starting after 400 steps.

    \paragraph{Input crops.}
    At training time, we flip the image horizontally with probability 0.5, together with the labels and the canonical object.
    We then crop a random window that covers at least half of the human and object masks, with an area between 0.6 and 2 times that of their joint extent and an aspect ratio between 3:4 and 4:3, pad it to a square, and resize it to $532 \times 532$ pixels; the masks are resized to $152 \times 152$.
    At test time, we pad the image to a square, take a square window around the human and the object, 1.2 times their joint extent, and resize it to $532 \times 532$ pixels.

\subsection{Runtime}
\label{ssec:supp_runtime}
    On an RTX 5000 Ada GPU, with batches of 32 images, a forward pass of \ours takes 52\,ms per image in fp32 and 14\,ms with fp16 mixed precision (72 and 41\,ms for a single image).
    For reference, InteractVLM~\cite{interactvlm} takes about 18\,s per image on the same GPU, with its VLM in bf16.
    In both cases, object mesh input comes from SAM~3D~\cite{sam3dobj}, which adds around 5\,s per object on average on the same GPU.

\subsection{Full scene reconstruction}
\label{ssec:supp_full_scene}

    \ours reconstructs one human-object pair at a time; since every crop keeps the intrinsics of the full image, all pairs of an image share one camera frame. We assemble a scene in two steps.
    \emph{One body per person.} A person with several objects (\eg, \appendixref{Fig.~1}{\cref{fig:teaser}} of the main paper, \cref{fig:supp_wild}) has one prediction per object. We average their shape coefficients and pelvis positions, take the chordal mean of each joint rotation (the rotation closest to the mean rotation matrix), and move each object with its pair's torso frame, so it keeps its placement relative to the person.
    \emph{One copy per shared object.} An object shared by several people (mask IoU above 0.5) is placed at the mean of its copies (mean centroid and scale, chordal-mean rotation). Each person, with their other objects, is then moved to keep their predicted placement relative to it; a person who shares several objects gets the average of these moves.
    These merges only serve the qualitative scenes; all quantitative results are per pair.

\section{Evaluation Details}
\label{sec:supp_eval}

\subsection{Metrics and protocol}
\label{ssec:supp_metrics}
    \paragraph{Open3DHOI.}
    Like the baselines, we prompt \ours with the provided human and object masks and boxes, and give it the SAM~3D shape reconstructed from the image and the object mask, without the SAM~3D pose, as for LEXIS-Flow~\cite{lexisflow}; all methods without initialization, except HDM~\cite{hdm}, use this shape.
    The ground-truth objects share no vertices with the SAM~3D meshes, hence the human-only alignment~\cite{lexisflow}, which moves errors of the human, \eg, a wrong global orientation, into the object metrics.
    Let $\hat{\mathcal{X}}$ and $\mathcal{X}$ be 10k points sampled uniformly over the area of the aligned predicted and the ground-truth mesh of the human for CD$_h$ and of the object for CD$_o$:
    \begin{equation}
        \mathrm{CD}(\hat{\mathcal{X}}, \mathcal{X}) = \frac{1}{|\hat{\mathcal{X}}|}\sum_{\hat{\mathbf{x}}\in\hat{\mathcal{X}}}\min_{\mathbf{x}\in\mathcal{X}}\|\hat{\mathbf{x}}-\mathbf{x}\|_2 + \frac{1}{|\mathcal{X}|}\sum_{\mathbf{x}\in\mathcal{X}}\min_{\hat{\mathbf{x}}\in\hat{\mathcal{X}}}\|\mathbf{x}-\hat{\mathbf{x}}\|_2.
        \label{eq:supp_cd}
    \end{equation}
    For contact, $\hat{C}_n$ is the set of SMPL-X vertices of image $n$ that lie within 5\,cm of the predicted object, and $C_n$ its ground-truth counterpart; contact is relative, so it needs no alignment.
    As in CONTHO~\cite{contho}, precision and recall are averaged over the sets $\mathcal{N}_P$ and $\mathcal{N}_R$ of images with predicted and with ground-truth contact, and $\mathrm{F1} = 2PR/(P+R)$:
    \begin{equation}
        P = \frac{1}{|\mathcal{N}_P|}\sum_{n\in\mathcal{N}_P}\frac{|\hat{C}_n\cap C_n|}{|\hat{C}_n|} \\
        R = \frac{1}{|\mathcal{N}_R|}\sum_{n\in\mathcal{N}_R}\frac{|\hat{C}_n\cap C_n|}{|C_n|}
        \label{eq:supp_f1}
    \end{equation}
    As in LEXIS, the collision is the fraction of human points inside the object mesh $\hat{\mathcal{M}}_\mathrm{O}$, tested by ray parity, here on 10k points $\hat{\mathcal{Y}}$ sampled uniformly over the area of the predicted human:
    \begin{equation}
        \mathrm{Col} = \frac{1}{|\hat{\mathcal{Y}}|}\sum_{\mathbf{y}\in\hat{\mathcal{Y}}}\mathbb{I}\big[\mathbf{y}\ \text{inside}\ \hat{\mathcal{M}}_\mathrm{O}\big].
        \label{eq:supp_col}
    \end{equation}
    The ground-truth pairs have a collision score of 2.6\%.

    \paragraph{BEHAVE.}
    We evaluate on the official BEHAVE~\cite{behave} test sequences split.
    The object meshes are the BEHAVE templates, so the predicted and ground-truth objects share their vertices.
    We therefore follow the standard protocol~\cite{chore,contho,hoitg}: we convert the predicted SMPL-X mesh to SMPL-H before the joint alignment and compute \cref{eq:supp_cd} on 10k surface points per mesh.

\subsection{Baselines}
\label{ssec:supp_baselines}
    To favor competing methods, we generally retain their best reported result when results are available from multiple papers.

    \paragraph{Open3DHOI (\appendixref{Tab.~2}{\cref{tab:open3dhoi_comparison}} of the main paper).}
    We report baseline results from Tab.~1 of LEXIS~\cite{lexisflow}, the only work evaluating these methods on Open3DHOI with the same metrics. For consistency, we express the reported collision and contact F1 values as percentages. Like HDM~\cite{hdm}, LEXIS-Flow is trained exclusively on ProciGen~\cite{hdm}. It generates the human and object from noise, conditioned on the SAM~3D object shape, with test-time guidance from masks and its interaction fields. In contrast, LEXIS-Flow$^*$ is trained on both ProciGen and a refined version of InterAct~\cite{interact}. Rather than starting from pure noise, it adds noise to the ``CameraHMR\,+\,SAM~3D'' estimate up to step 15 of 25 and subsequently denoises it with guidance, following SDEdit~\cite{sdedit}. This distinction motivates the two groups in \appendixref{Tab.~2}{\cref{tab:open3dhoi_comparison}} of the main paper. HDM~\cite{hdm} is evaluated with scale alignment, using category-specific models for seen categories and the general model otherwise.

    \paragraph{BEHAVE (\appendixref{Tab.~3}{\cref{tab:behave_comparison}} of the main paper).}
    PHOSA~\cite{phosa} was run by the CHORE~\cite{chore} authors (CHORE, Tab.~1), on the test frames where the object is less than 70\% occluded.
    The CHORE numbers come from VisTracker~\cite{vistracker}, and are also reported by Huo~\etal~\cite{wildhoi}; the CHORE paper itself reports $5.58$ and $10.66$\,cm.
    For StackFLOW~\cite{stackflow}, we report the best result of its paper (Tab.~1, $4.33$ and $8.87$\,cm), obtained by its variant trained with additional images rendered from new viewpoints; without them, StackFLOW reports $4.61$ and $9.86$\,cm.
    Huo~\etal~\cite{wildhoi} (Tab.~1) is trained with 2D keypoints rendered from BEHAVE.
    CONTHO~\cite{contho} (Tab.~4), HOI-TG~\cite{hoitg} (Tab.~1), and ScoreHOI~\cite{scorehoi} (Tab.~1) come from their own papers.
    HDM~\cite{hdm} only reports F-scores in its paper, so its numbers and those of LEXIS-Flow come from Tab.~3 of LEXIS~\cite{lexisflow}.
    This LEXIS-Flow model is trained on BEHAVE and samples from noise, without external initialization.

    \paragraph{Contact estimation (\appendixref{Tab.~4}{\cref{tab:contact_estimation}} of the main paper).}
    On DAMON, the POSA$^\text{PIXIE}$~\cite{posa,pixie}, BSTRO~\cite{rich}, and DECO~\cite{deco} numbers come from Tab.~1 of DECO, where BSTRO was retrained on the same data as DECO.
    InteractVLM~\cite{interactvlm} later found an issue in its DAMON evaluation and released corrected numbers and a corrected model~\cite{interactvlmfix}.
    We report these corrected numbers instead of the ones in its paper.
    For DECO, we take the numbers reported by InteractVLM (Tab.~1); its precision of 65.0 is the better of the two DECO variants in Tab.~1 of DECO, which reports 64.0 for DECO and 65.0 for DECO with its 2D contact loss.
    They are computed per image, with zero precision for an empty prediction, on the full DAMON test split, and we evaluate our probes in the same way.
    On 3DIR, the BSTRO, DECO, and LEMON~\cite{lemon} numbers come from Tab.~1 of LEMON, which retrains BSTRO and DECO on the 3DIR training set and 5k BEHAVE images.
    LEMON also takes the object point cloud as input.
    The InteractVLM number comes from Tab.~S.1 of its supplementary material, where it is trained only with the human contacts of 3DIR.
    We train the DINOv2~\cite{dinov2} and PromptHMR~\cite{prompthmr} probes as described in \cref{ssec:supp_contact_probe}.

\subsection{Open3DHOI quality}
\label{ssec:supp_open3dhoi}
    Open3DHOI~\cite{open3dhoi} builds its ground truth semi-automatically: OSX~\cite{osx} reconstructs the human and InstantMesh~\cite{instantmesh} the object, an automatic step places both against a monocular depth estimate, and annotators filter the results and adjust the 3D placement by hand.
    \Cref{fig:supp_o3d_gt} shows the most common errors we found while inspecting a few of its images.
    Wrong segmentations are frequent: the masks that point to which human and which object from the image to reconstruct can cover the wrong instance, only part of it, or none of it.
    To quantify this, we project the ground-truth meshes into the image and inspect the 200 samples whose projections agree least with the masks (lowest object box IoU or human mask coverage): 17 human and 24 object masks cover the wrong instance, and 42 human and 6 object masks are imprecise or incomplete. Overall, at least 3.4\% of the Open3DHOI samples have a wrong or imprecise mask.
    Additionally, some objects are completely flat, and the human or the object pose can be wrong.
    Bench meshes also seem particularly problematic: many have sizing issues, often being quite shorter than the bench in the image, which may partly explain the errors of \ours on benches (\cref{fig:supp_category_bubble}).

\begin{figure}
    \centering
    \includegraphics[width=0.85\linewidth]{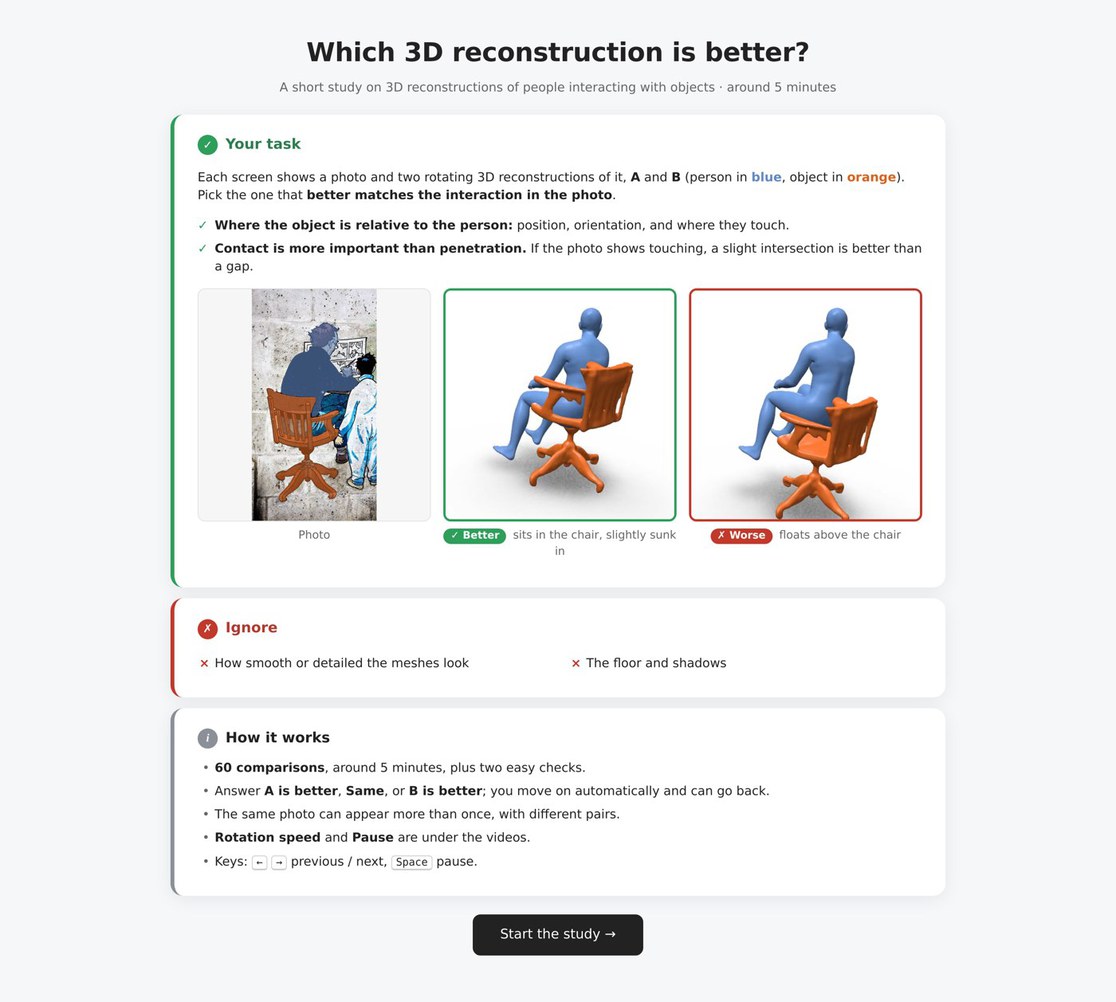}\\[3pt]
    \includegraphics[width=0.85\linewidth]{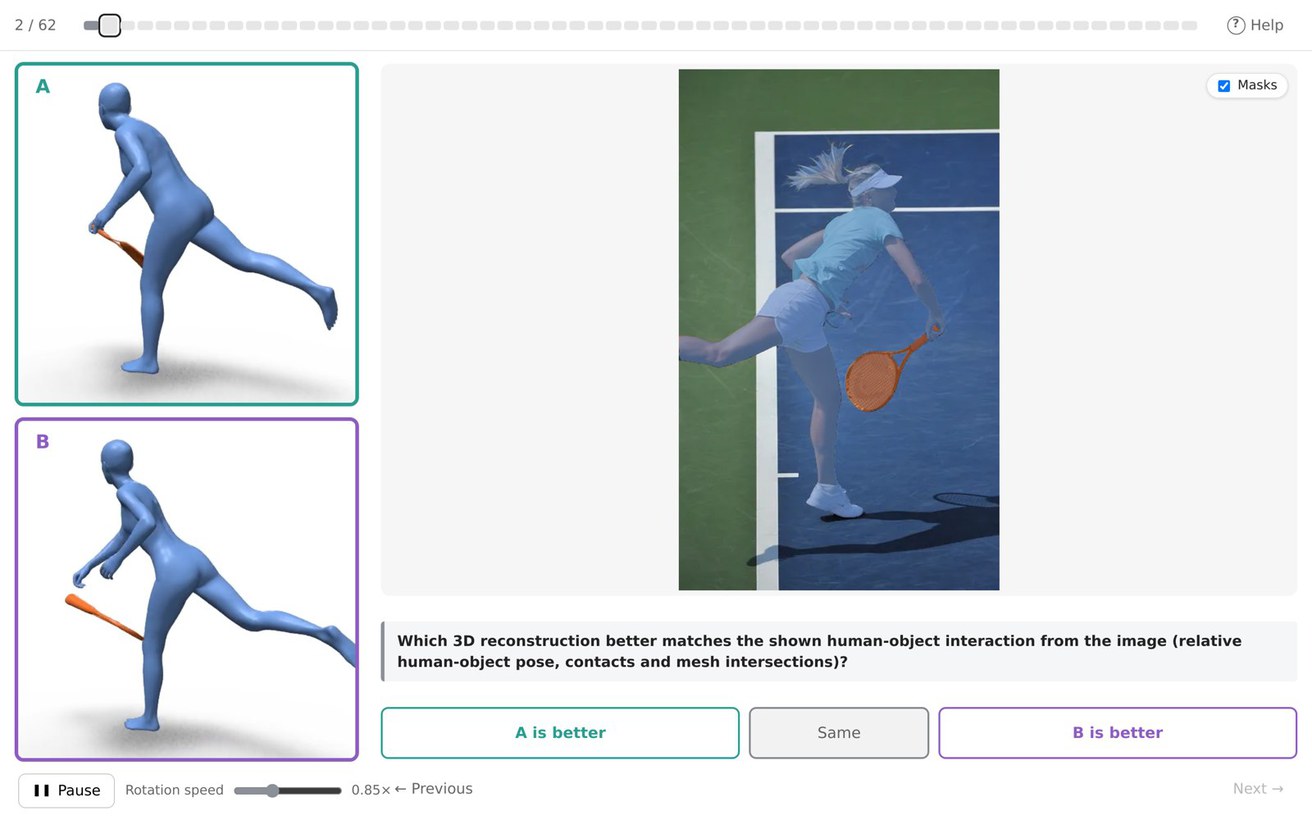}
    \caption{\textbf{Perceptual study interface.} Top: the instructions shown before the study. Bottom: a comparison, with the two turntable videos (A, B), the photo with the masks, and the three answers.}
    \label{fig:supp_study}
\end{figure}

\subsection{BEHAVE fine-tuning}
\label{ssec:supp_behave}
    For evaluating on BEHAVE, we start from the final \ours model and fine-tune it for 2k steps on the BEHAVE training set, with the same losses except the penetration loss and a warmup-stable-decay schedule with 200 warmup steps.
    Since BEHAVE provides the body shape of its subjects, we also unfreeze the shape head of PromptHMR and supervise the shape parameters with an L1 loss.
    The \emph{scratch} model uses the same architecture, losses, number of steps, and PromptHMR setup (frozen except for the shape head), but starts with a random interaction stream.
    Zero-shot, \ours is less accurate on BEHAVE, which is consistent with BEHAVE dissimilarity to every in-the-wild dataset, including \oursdata (\cref{fig:supp_dataset_similarity}).

\subsection{Dense human contact estimation}
\label{ssec:supp_contact_probe}
    Each probe of \appendixref{Tab.~4}{\cref{tab:contact_estimation}} in the main paper is a two-layer MLP (hidden size 2048, ReLU, dropout of 0.3) that outputs one contact logit per vertex of the SMPL~\cite{smpl} mesh.
    It reads the \ours distance token, DINOv2-L features, or the concatenated tokens of the PromptHMR SMPL decoder, prompted with the human box and mask, since PromptHMR has no object input.
    DINOv2-L sees the full image; we use its CLS token concatenated with the mean patch features inside the human mask and inside the object mask.
    For \ours, we use the final model and give it the human and object boxes and masks, while we replace the object encoding with the mean encoding of the \oursdata training set.

    Following previous works~\cite{interactvlm,lisa}, we combine binary cross-entropy with a soft Dice loss~\cite{vnet}.
    We weight the Dice term by 2 and compute it per image, and we apply label smoothing~\cite{labelsmoothing} of 0.5 to the binary cross-entropy targets.
    We also apply dropout of 0.2 to the input features.
    We train for 60 epochs with AdamW~\cite{adamw} (learning rate $3\cdot10^{-4}$, weight decay $10^{-4}$, batch size 256) and cosine learning-rate decay~\cite{sgdr}.
    Ten percent of the training images are held out to select the best epoch.

    \paragraph{Pairs and images.}
        On 3DIR~\cite{lemon}, each image contains a single human-object pair, so the probe reads one feature per image.
        In DAMON~\cite{deco}, an image can show contact with several objects.
        DAMON provides a contact label per object, and the binary benchmark evaluates their union per image.
        We therefore treat each image as a bag of human-object pairs, in the multiple-instance learning sense~\cite{mil}.
        The same MLP scores every pair, and the image prediction is the per-vertex maximum over its pairs, which is supervised with the union label.

    \paragraph{Masks.}
        All backbones use the same masks, and the prompt boxes are their bounding boxes.
        On DAMON, previous methods do not use ground-truth masks at test time~\cite{deco,interactvlm}, so we obtain the test masks with SAM~3~\cite{sam3}, prompted with the names of the annotated contact objects.
        InteractVLM~\cite{interactvlm} also uses these names: it queries each annotated contact object by name.
        On 3DIR, we use the provided human and object masks, following the original protocol~\cite{lemon}.

\subsection{Perceptual study}
\label{ssec:supp_perceptual}

    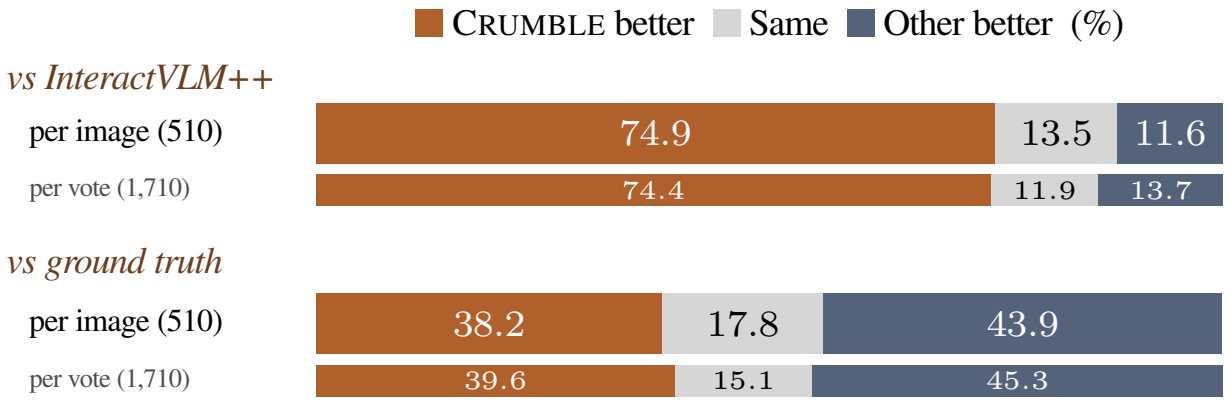
\begin{figure}
    \centering
    \definecolor{sbSame}{gray}{0.84}%
    \definecolor{sbOther}{RGB}{84,98,122}%
    \colorlet{sbOurs}{crumble}%
    \def\sbu{0.060}%
    \newcommand{\sbseg}[7]{%
        \fill[#5] ({(#1)*\sbu},#3) rectangle ++({(#2)*\sbu},#4);
        \pgfmathparse{(#2>=7)&&(#4>0.15)?1:0}\ifnum\pgfmathresult=1
            \pgfmathparse{(#2)*\sbu<0.6?1:0}\ifnum\pgfmathresult=1\def\sbfont{\tiny}\else\def\sbfont{#7}\fi
            \node[text=#6,font=\sbfont,inner sep=0] at ({((#1)+(#2)/2)*\sbu},{#3+#4/2}) {\pgfmathprintnumber[fixed,fixed zerofill,precision=1]{#2}};\fi}
    \newcommand{\sbbar}[6]{%
        \sbseg{0}{#3}{#1}{#2}{sbOurs}{white}{#6}%
        \sbseg{#3}{#4}{#1}{#2}{sbSame}{black}{#6}%
        \sbseg{#3+#4}{#5}{#1}{#2}{sbOther}{white}{#6}}
    \newcommand{\sbkey}[1]{\tikz[baseline=0.05em]\fill[#1] (0,0) rectangle (0.75em,0.75em);}
    \begin{tikzpicture}
        \pgfmathsetmacro\th{0.21}%
        \pgfmathsetmacro\gap{0.07}%
        \pgfmathsetmacro\blk{0.40+\gap+\th}%
        \node[anchor=south,inner sep=0] at (50*\sbu,{2*\blk+0.98})
            {\scriptsize\sbkey{sbOurs}~\ours better\enspace \sbkey{sbSame}~Same\enspace \sbkey{sbOther}~Other better\enspace (\%)};
        \foreach \i/\grp/\a/\b/\c/\aa/\bb/\cc in {1/vs InteractVLM++/74.9/13.5/11.6/74.4/11.9/13.7, 0/vs ground truth/38.2/17.8/43.9/39.6/15.1/45.3}{
            \pgfmathsetmacro\y{\i*(\blk+0.58)}
            \node[anchor=south west,font=\scriptsize\itshape,text=grouplabel,inner sep=0] at (-2.05,{\y+\blk+0.08}) {\grp};
            \node[anchor=west,font=\fontsize{6}{7}\selectfont,inner sep=0] at (-1.9,{\y+\th+\gap+0.20}) {per image (510)};
            \node[anchor=west,font=\tiny,text=black!70,inner sep=0] at (-1.9,{\y+\th/2}) {per vote (1{,}710)};
            \sbbar{\y+\th+\gap}{0.40}{\a}{\b}{\c}{\scriptsize}
            \sbbar{\y}{\th}{\aa}{\bb}{\cc}{\tiny}}
    \end{tikzpicture}
    \caption{\textbf{Perceptual study results} on Open3DHOI, in \%. Per image (thick bars): majority choice, with non-majority cases resolved by the net score. Per vote (thin bars): fraction of all votes from participants passing both attention checks. Other: InteractVLM++ or the ground truth.}
    \label{fig:supp_study_results}
\end{figure}

    We compare \ours with InteractVLM++~\cite{interactvlm,lexisflow} and with the ground truth on randomly sampled Open3DHOI test images.
    For every comparison, participants see the photo, with the human and object masks, and two 360$^\circ$ turntable videos, A and B, of the two reconstructions (\cref{fig:supp_study}, bottom).
    As in the metrics, each reconstruction is aligned to the ground-truth human by a similarity transform, and the three videos of an image share their camera and zoom.
    Participants choose whether A or B better matches the interaction in the photo, or answer Same; the instructions ask them to judge the relative pose and the contacts, and to ignore the mesh quality, the floor, and the shadows (\cref{fig:supp_study}, top).
    The method shown as A and the order of the comparisons are random.
    Each participant rates 60 comparisons, which takes about five minutes (median 5.0\,s per comparison).
    Participants fill the images in order until each comparison has three votes, and no participant rates the same comparison twice.
    Because comparisons are reserved for 20 minutes, six participants submitted later than that, so 150 images got four or five votes.

    \paragraph{Attention checks.}
    Every session contains two checks (additional to the 60 comparisons) at random positions: the same video on both sides, which must be answered ``Same", and the ground truth against a copy with the object moved 0.8 human heights away and rotated by 120$^\circ$, where the ground truth must be chosen.
    Of the 64 participants, 7 (11\%) failed the \textit{identical} video check, and we discard their 420 votes.
    The remaining 57 give 3{,}420 votes on 510 images, each with at least three votes in both comparisons.

    \paragraph{Results.}
    \Cref{fig:supp_study_results} summarizes preferences per image and per vote. For each image, we take the majority choice. If no option receives a majority, we assign scores of +1 to \ours, 0 to ``Same'', and -1 to the competing method, and take the sign of their sum (with zero interpreted as ``Same''). This happened on 18 images against InteractVLM++ and on 45 against the ground truth. Per-vote results simply report the fraction of votes for each option.
    Both aggregations show consistent trends. Against InteractVLM++, \ours is preferred on 75\% of images. Against the ground truth, the ground truth is preferred on only 44\% of images.

\section{Additional Quantitative Results}
\label{sec:supp_experiments}

\subsection{Multiple seeds}
\label{ssec:supp_seeds}
    We train \ours without $\mathcal{L}_\mathrm{pen}$ with two additional seeds.
    This is the ablation variant in the second row of \appendixref{Tab.~5}{\cref{tab:ablations}} of the main paper, and the same model as ``\ours\,{\footnotesize(w/o $\mathcal{L}_\mathrm{pen}$)}'' in \cref{tab:supp_loss_ablation}.
    We use it instead of the full model because the penetration loss is computationally costly.
    The two models differ only in this loss, so we expect a similar variance across seeds for \ours.
    Over the three seeds, the standard deviation is 0.02\,cm for CD$_h$, 0.08\,cm for CD$_o$, 0.3 for F1, and 0.03 for Col.
    The run of this variant reported in the main paper matches the mean on all metrics except F1, where it is about one standard deviation above (46.9 vs.\ 46.6).

\subsection{Losses}
\label{ssec:supp_loss_ablation}
    \begin{table}
        \centering
        \small
        \setlength{\tabcolsep}{3.5pt}
        \begin{tabular}{lccccc}
            \toprule
            Variant & $\mathcal{L}_\mathrm{pen}$ & CD$_h$$\downarrow$ & CD$_o$$\downarrow$ & F1$\uparrow$ & Col.$\downarrow$ \\
            \midrule
            \ourstable$^*$ & \cmark & \underline{6.53} & \textbf{26.97} & \textbf{47.4} & \underline{1.86} \\
            \quad w/o $\mathcal{L}_\mathrm{cons}$ & \cmark & 6.65 & 27.26 & 46.1 & 2.23 \\
            \quad w/o distance head & \cmark & 6.65 & 27.54 & 45.8 & 2.34 \\
            \thinrule
            \ourstable\,{\footnotesize (w/o $\mathcal{L}_\mathrm{pen}$)}\,$^*$ & \xmark & 6.55 & \underline{26.98} & \underline{46.9} & 2.09 \\
            \quad w/o $\mathcal{L}_\mathrm{cons}$$^*$ & \xmark & 6.60 & 27.75 & 45.1 & 2.41 \\
            \quad\quad w/o $\mathcal{L}_\mathrm{contact}$ & \xmark & \textbf{6.51} & 27.16 & 44.8 & \textbf{1.66} \\
            \quad w/o distance head\,$^*$ & \xmark & 6.66 & 27.65 & 45.6 & 2.45 \\
            \bottomrule
        \end{tabular}
        \caption{\textbf{Loss ablation} on Open3DHOI. Rows marked with $^*$ are from \appendixref{Tab.~5}{\cref{tab:ablations}} of the main paper and repeated here for completeness. An indented row removes its component in addition to those of the row above it.
        Without the distance head, there is no distance field, hence neither $\mathcal{L}_\mathrm{dist}$ nor $\mathcal{L}_\mathrm{cons}$ is used.}
        \label{tab:supp_loss_ablation}
    \end{table}

    \Cref{tab:supp_loss_ablation} extends \appendixref{Tab.~5}{\cref{tab:ablations}} of the main paper by training its variants with $\mathcal{L}_\mathrm{pen}$, which was omitted in the main paper to save compute, and by additionally removing $\mathcal{L}_\mathrm{contact}$.
    With $\mathcal{L}_\mathrm{pen}$, removing $\mathcal{L}_\mathrm{cons}$ worsens the object error, the contacts, and the collisions, same as without $\mathcal{L}_\mathrm{pen}$.
    Removing the distance head altogether, and with it $\mathcal{L}_\mathrm{dist}$, worsens all three further.

    $\mathcal{L}_\mathrm{pen}$ and $\mathcal{L}_\mathrm{cons}$ have some complementary properties.
    Adding $\mathcal{L}_\mathrm{pen}$ reduces Collisions both with $\mathcal{L}_\mathrm{cons}$ and without it, without worsening CD$_o$ or F1.
    With $\mathcal{L}_\mathrm{pen}$, $\mathcal{L}_\mathrm{cons}$ further reduces Collisions.
    A likely explanation is that due to its unsigned distance target to the object surface, $\mathcal{L}_\mathrm{cons}$ pulls deeply penetrating vertices back toward the surface.
    It can therefore partly reduce collisions despite not being a signed penetration loss.

    Cumulatively removing $\mathcal{L}_\mathrm{contact}$ from the variant without $\mathcal{L}_\mathrm{pen}$ and $\mathcal{L}_\mathrm{cons}$ reduces contacts F1 and Col.\ to the lowest value across the ablations.
    This trade-off occurs since $\mathcal{L}_\mathrm{contact}$ encourages contacts by pulling vertices labeled as contact toward the object surface, but ends up placing some vertices inside the object, especially when no penetration loss is used.

\subsection{Human-object distances vs contacts}
\label{ssec:supp_dist_vs_contact}
    \Cref{tab:supp_dist_vs_contact} compares the distance head of \ours with a head that predicts binary contacts.
    The binary head outputs one contact logit per vertex, trained with the class-balanced cross-entropy of \appendixref{Eq.~(5)}{\cref{eq:contact}} in the main paper against the labels $c_i$.
    For its consistency loss, the soft contacts $\tilde p_i$ of the predicted meshes are pulled toward the predicted contact probabilities, with a stop-gradient on the latter as in \appendixref{Eq.~(6)}{\cref{eq:cons}} of the main paper, through the Kullback-Leibler divergence between the two Bernoulli distributions.
    Without consistency, the two heads perform similarly.
    With consistency, the distance head gives the larger gain: a binary label does not say how far a vertex is from contact, so it cannot pull a vertex that is 20\,cm away differently from one that is 6\,cm away, and its consistency target is less informative.
    \begin{table}
        \centering
        \small
        \setlength{\tabcolsep}{3.5pt}
        \begin{tabular}{lcccccc}
            \toprule
            Head & $\mathcal{L}_\mathrm{pen}$ & $\mathcal{L}_\mathrm{cons}$ & CD$_h$$\downarrow$ & CD$_o$$\downarrow$ & F1$\uparrow$ & Col.$\downarrow$ \\
            \midrule
            none & \xmark & -- & 6.66 & 27.65 & 45.6 & 2.45 \\
            binary & \xmark & \xmark & 6.65 & 27.83 & 45.1 & 2.41 \\
            binary & \xmark & \cmark & 6.65 & 27.49 & 46.1 & 2.51 \\
            distance & \xmark & \xmark & 6.60 & 27.75 & 45.1 & 2.41 \\
            distance & \xmark & \cmark & \textbf{6.55} & \textbf{26.98} & \textbf{46.9} & \textbf{2.09} \\
            \bottomrule
        \end{tabular}
        \caption{\textbf{Distance vs.\ binary contact head} on Open3DHOI, without the penetration loss. The last row is the w/o $\mathcal{L}_\mathrm{pen}$ row of \appendixref{Tab.~5}{\cref{tab:ablations}} in the main paper.}
        \label{tab:supp_dist_vs_contact}
    \end{table}

\subsection{Human stream}
\label{ssec:supp_human_stream}
    \Cref{tab:supp_human_stream} compares three ways to handle the human stream, all trained without $\mathcal{L}_\mathrm{pen}$.
    Without the residual and hand tokens, the human is the frozen PromptHMR prediction. The object error is then slightly lower (26.88 vs.\ 26.98\,cm), as the model devotes all its capacity to the object, but the contact F1 drops from 46.9 to 44.1, since the human cannot adapt to the interaction.
    Fine-tuning all PromptHMR weights instead of learning residuals improves the human slightly (CD$_h$ 6.38 to 6.40 vs.\ 6.55\,cm), but gives a higher object error and a lower contact F1, with or without the attention mask, and it is slower to train, as PromptHMR then needs gradients and optimizer states.
    The residual and hand tokens thus give the best interaction at a small cost in human accuracy.
    \begin{table}
        \centering
        \small
        \setlength{\tabcolsep}{2.8pt}
        \begin{tabular}{lccccc}
            \toprule
            Human stream & $\mathcal{L}_\mathrm{pen}$ & CD$_h$$\downarrow$ & CD$_o$$\downarrow$ & F1$\uparrow$ & Col.$\downarrow$ \\
            \midrule
            frozen + tokens (\ours) & \xmark & 6.55 & 26.98 & \textbf{46.9} & 2.09 \\
            fine-tuned, w/o masking & \xmark & \textbf{6.38} & 27.29 & 45.3 & 2.08 \\
            fine-tuned, w/ masking & \xmark & 6.40 & 27.38 & 44.6 & \textbf{2.04} \\
            frozen, no human tokens & \xmark & 6.87 & \textbf{26.88} & 44.1 & 2.06 \\
            \bottomrule
        \end{tabular}
        \caption{\textbf{Human stream variants} on Open3DHOI, all trained without $\mathcal{L}_\mathrm{pen}$; the first row is the w/o $\mathcal{L}_\mathrm{pen}$ row of \appendixref{Tab.~5}{\cref{tab:ablations}} in the main paper. ``Human tokens'' are the SMPL residual and hand tokens, and ``masking'' is the asymmetric attention mask of \appendixref{Sec.~4.1}{\cref{ssec:method_arch}} in the main paper.}
        \label{tab:supp_human_stream}
    \end{table}

\subsection{Object-mesh input}
\label{ssec:supp_mesh_input}
    To measure how much \ours considers the object mesh, we replace its encoding $\mathbf{x}_\mathrm{O}$ at test time, either with the mean encoding of the \oursdata training set or with zeros, and keep everything else unchanged (\cref{tab:supp_mesh_input}).
    The output object is still the posed SAM~3D mesh, so the error increase comes only from the predicted pose and scale.
    Without the object shape, the object error grows by 7 to 10\,cm and the contact F1 drops by 7 to 14 points, while the human is unchanged.
    The lower collision with zero encoding is not an improvement: the predicted objects become much too small (in the image, the box of the projected object covers on average 31\% of the ground-truth object box), so they touch the human less.
    The model therefore uses the object geometry, and the shape from SAM~3D is not only a template to pose.
    \begin{table}
        \centering
        \small
        \setlength{\tabcolsep}{3.5pt}
        \begin{tabular}{lcccc}
            \toprule
            Object encoding & CD$_h$$\downarrow$ & CD$_o$$\downarrow$ & F1$\uparrow$ & Col.$\downarrow$ \\
            \midrule
            SAM~3D mesh (\ours) & 6.53 & \textbf{26.97} & \textbf{47.4} & 1.86 \\
            mean of the training set & 6.53 & 33.86 & 40.1 & 1.82 \\
            zeros & \textbf{6.51} & 37.28 & 33.7 & \textbf{0.70} \\
            \bottomrule
        \end{tabular}
        \caption{\textbf{Object-mesh input sensitivity} on Open3DHOI: the BPS encoding for the given SAM~3D mesh is replaced at test time.}
        \label{tab:supp_mesh_input}
    \end{table}

\subsection{Open3DHOI results breakdown}
\label{ssec:supp_breakdowns}
    \Cref{fig:supp_category_bubble} breaks down the Open3DHOI results by the 133 object categories of the dataset.
    Most categories have only a few images (79 of them have three or fewer), so the position of the small bubbles is noisy, while the large ones, such as bench (300 images), chair (285), and motorcycle (194), are more stable.
    The object error grows with the size of the object: small hand-held objects such as bottles have the lowest errors and the highest F1, while large objects, such as beds, boats, and elephants, are the hardest (Spearman correlation 0.63 over the categories with at least five images).
    Per image (\cref{tab:supp_breakdown_size}), the object error also grows with the object size (Spearman correlation 0.42), but more slowly than the size itself: the median ratio of CD$_o$ to the bounding-box diagonal falls from 0.51 for the smallest fifth of the objects to 0.09 for the largest, which contributes 29\% of the total CD$_o$.
    Large objects also collide more with the human (4.9\% vs.\ 0.06\%) and have a lower contact F1 (35.5 vs.\ 64.6).

\begin{figure*}[t]
    \centering
    \begin{minipage}{0.84\linewidth}
    \newlength{\flw}\setlength{\flw}{0.323\linewidth}
    \newcommand{\fltitle}[2]{\parbox[b]{#1\flw}{\centering\footnotesize #2\par\nointerlineskip\vspace{1.5pt}\rule{0.25\linewidth}{0.4pt}}}
    \newcommand{\flheader}{\fltitle{0.43523}{Input}\hspace{0.02176\flw}\fltitle{0.54301}{\ourstable[ours]}}
    \newcommand{\flrow}[3]{\noindent\includegraphics[width=\flw]{fig/supp_fail/#1.jpg}\hfill\includegraphics[width=\flw]{fig/supp_fail/#2.jpg}\hfill
        \includegraphics[width=\flw]{fig/supp_fail/#3.jpg}\par\vspace{4pt}}
    \noindent\flheader\hfill\flheader\hfill\flheader\par\vspace{3pt}
    \flrow{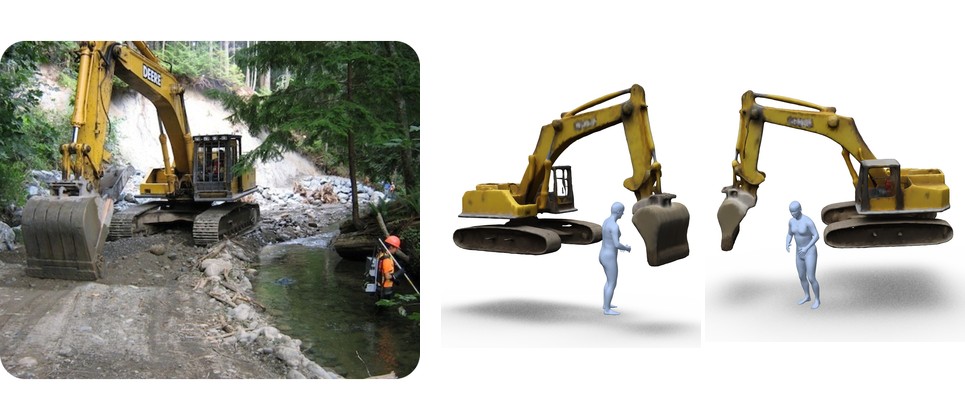}{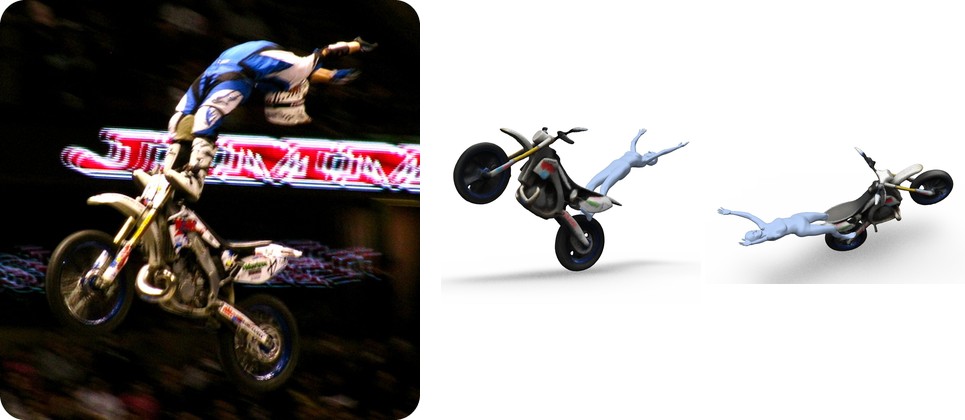}{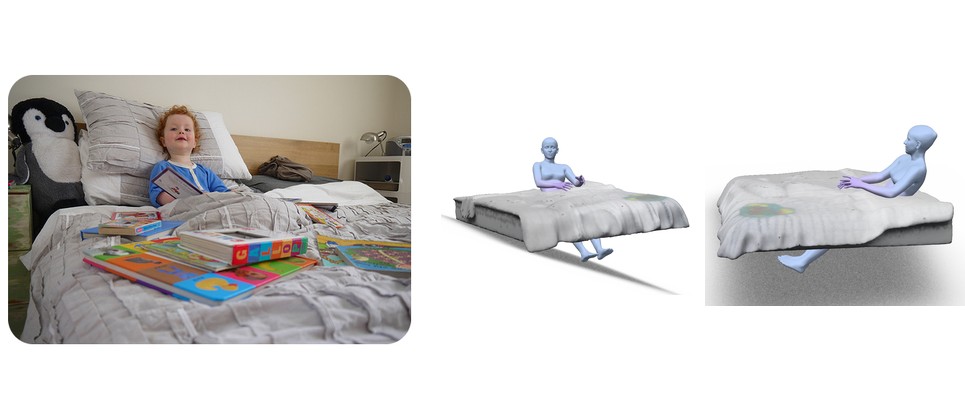}
    \flrow{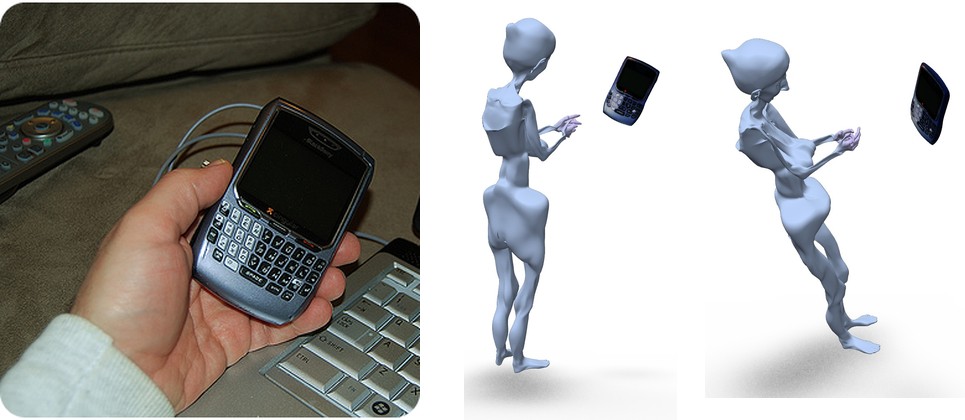}{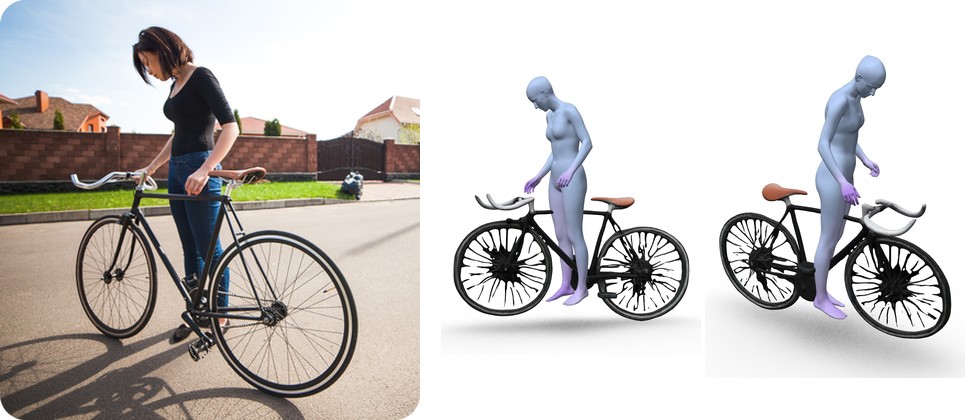}{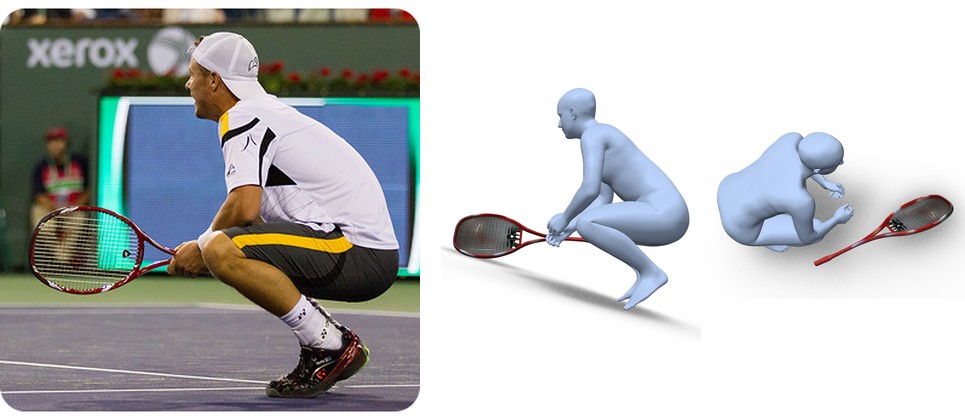}
    \flrow{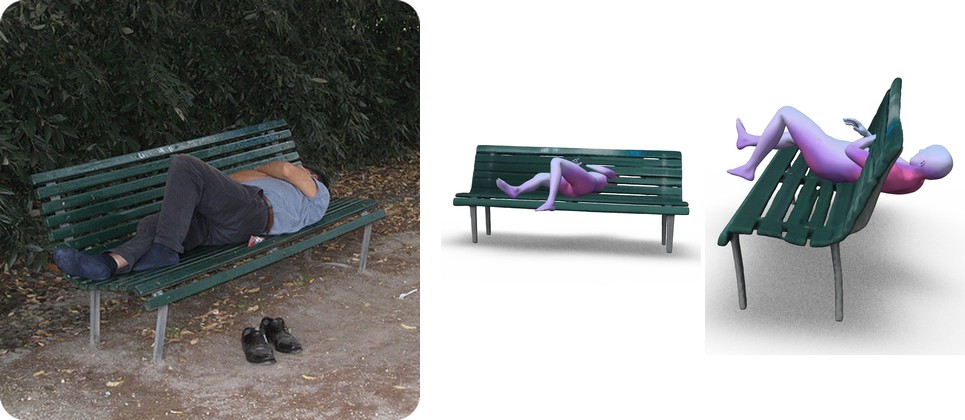}{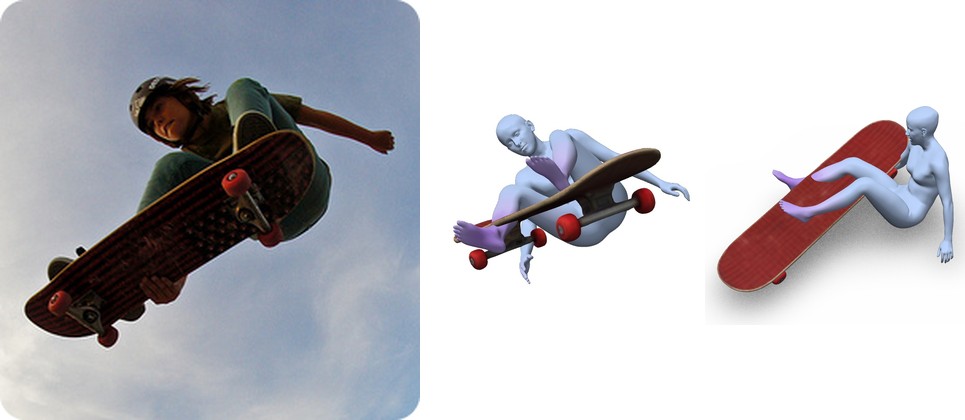}{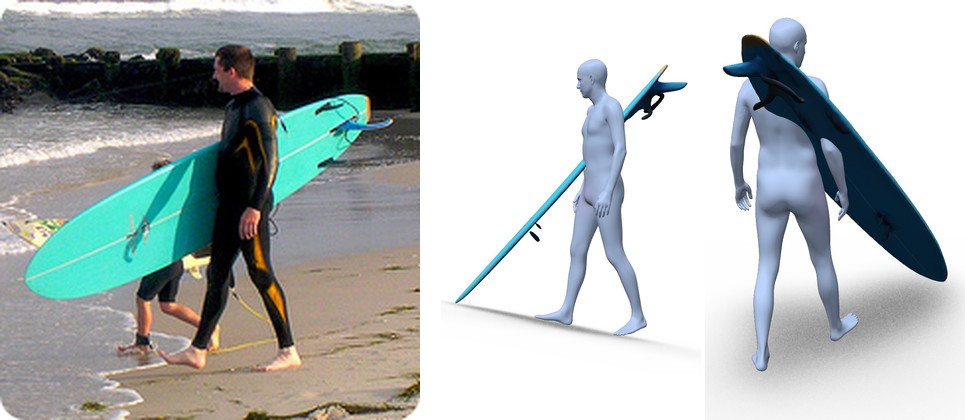}
    \end{minipage}
    \caption{\textbf{Failure cases of \ours} on Open3DHOI test images. Each panel shows the input and the prediction from two views.}
    \label{fig:supp_fail}
\end{figure*}

\begin{figure}
    \centering
    \resizebox{0.90\linewidth}{!}{\input{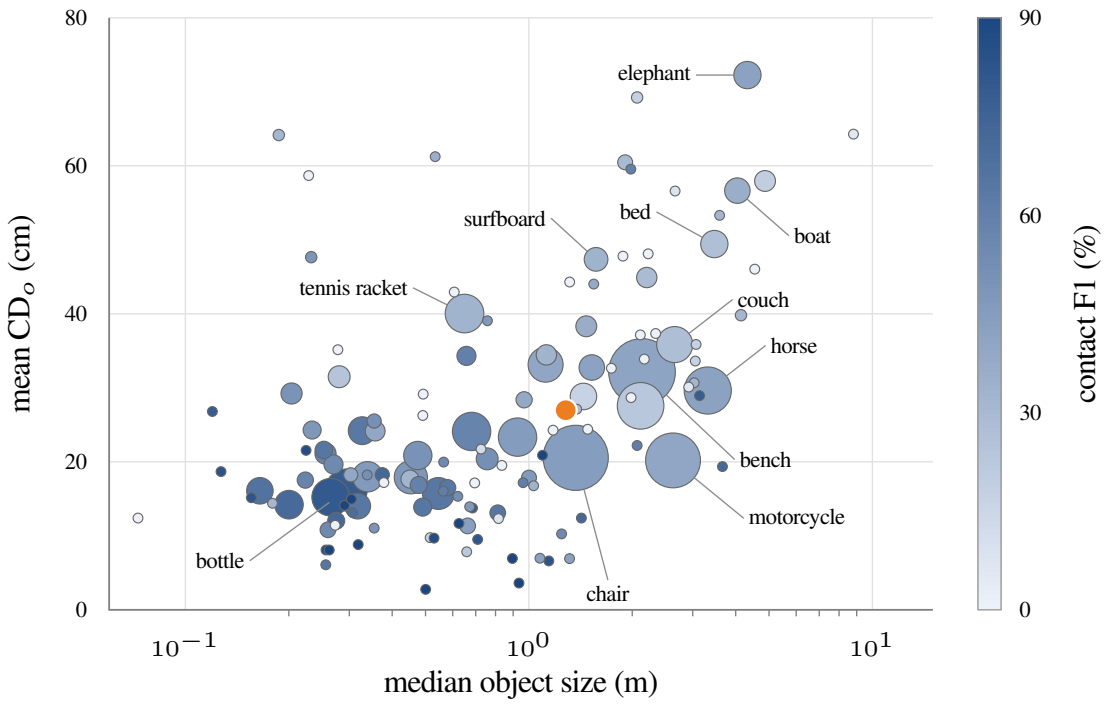}}
    \caption{\textbf{Results per object category} on Open3DHOI. One bubble per category: median size of the ground-truth objects (diagonal of their bounding box) against the mean object error CD$_o$; the area is proportional to the number of images, and the color is the contact F1. The orange dot is the whole test set (median size, mean CD$_o$). Two categories with a single image lie outside the plot: backhoe (594\,cm) and airplane (232\,cm).}
    \label{fig:supp_category_bubble}
\end{figure}

    \begin{table}
        \centering
        \footnotesize
        \setlength{\tabcolsep}{3pt}
        \begin{tabular}{lccccc}
            \toprule
            Object size (m) & CD$_h$$\downarrow$ & CD$_o$$\downarrow$ (mean / med.) & CD$_o$ / size & F1$\uparrow$ & Col.$\downarrow$ \\
            \midrule
            0.07$\leftrightarrow$0.39 & 7.63 & 18.09 / 12.90 & 0.51 & 64.6 & 0.06 \\
            0.39$\leftrightarrow$0.93 & 6.84 & 24.15 / 17.13 & 0.28 & 52.2 & 0.18 \\
            0.93$\leftrightarrow$1.69 & 6.19 & 24.68 / 18.79 & 0.15 & 44.3 & 1.27 \\
            1.69$\leftrightarrow$2.54 & 5.97 & 29.30 / 24.06 & 0.12 & 34.9 & 2.88 \\
            2.54$\leftrightarrow$12.2 & 6.04 & 38.78 / 28.78 & 0.09 & 35.5 & 4.92 \\
            \bottomrule
        \end{tabular}
        \caption{\textbf{Results by object size} on Open3DHOI, in five bins of 512 images by the bounding-box diagonal of the ground-truth object. CD$_o$\,/\,size is the median ratio of the object error to this diagonal.}
        \label{tab:supp_breakdown_size}
    \end{table}

\subsection{Does the distance field agree with the meshes?}
\label{ssec:supp_dist_geometry}
    \ours predicts a distance field and meshes, and the consistency loss ties the two only during training.
    We measure how well they agree on Open3DHOI by comparing, for every vertex of the field, the predicted distribution $(\mu_i, b_i)$ with the distance $\tilde d_i$ between the vertex of the predicted human and the predicted object.
    The two rank the vertices consistently: the Spearman correlation between $\mu_i$ and $\tilde d_i$, both clamped at $d_\mathrm{max}$, is 0.79, and the contact probability $P(d \le \delta)$ of the field separates the vertices that the predicted meshes put in contact from the others with an AUROC of 0.946.
    Its uncertainty roughly matches the spread of the mesh distances: on the vertices with $\mu_i < d_\mathrm{max}$, the central 50\% and 90\% intervals of the Laplace distributions contain 48\% and 98\% of the mesh distances.
    Against the ground truth, the contact probability of the field also has a higher AUROC than the distances of the predicted meshes (0.916 vs.\ 0.888).

\section{Qualitative Results}
\label{sec:supp_qualitative}

\begin{figure*}[t]
    \centering
    \newlength{\gtl}\setlength{\gtl}{1.4em}%
    \newlength{\gtg}\setlength{\gtg}{0.012\linewidth}%
    \newcommand{\gtscale}{0.95}%
    \newlength{\gtw}\setlength{\gtw}{\dimexpr\gtscale\dimexpr(\linewidth-\gtl-2\gtg)/3\relax\relax}
    \newlength{\gtpad}\setlength{\gtpad}{\dimexpr(\linewidth-\gtl-2\gtg-3\gtw)/2\relax}
    \newlength{\gtv}\setlength{\gtv}{4pt}%
    \newcommand{\gtimg}[1]{\includegraphics[width=\gtw]{fig/supp_o3d_gt/#1.jpg}}
    \newcommand{\gtbadgeshape}{\fill[crumble] (0,0) circle (0.55em); \fill[white] (0,0) circle (0.1833em);}
    \DeclareRobustCommand{\gtbadge}{\tikz[baseline={(0,-0.25em)}]{\gtbadgeshape}}
    \newcommand{\gtmimg}[3]{\gtimg{#1}\llap{\makebox[\gtw][l]{\hspace{#2\gtw}\makebox[0pt]{\raisebox{#3\gtw}{\tikz[baseline={(0,0)}]{\gtbadgeshape}}}}}}
    \newcommand{\gtrow}[3]{\gtimg{#1}\hspace{\gtg}\gtimg{#2}\hspace{\gtg}\gtimg{#3}}
    \newcommand{\gtrowc}[3]{#1\hspace{\gtg}#2\hspace{\gtg}#3}%
    \newcommand{\gtsep}{\par\vspace{\gtv}}
    \newsavebox{\gtbox}\newsavebox{\gtlab}\newlength{\gtlh}
    \newcommand{\gtgroup}[2]{\sbox{\gtbox}{\begin{minipage}[b]{\dimexpr\linewidth-\gtl-2\gtpad\relax}\lineskip=0pt\lineskiplimit=0pt#2\end{minipage}}%
        \setlength{\gtlh}{\dimexpr\ht\gtbox+\dp\gtbox\relax}\sbox{\gtlab}{\footnotesize #1}%
        \ifdim\wd\gtlab>0.97\gtlh\sbox{\gtlab}{\resizebox{0.97\gtlh}{!}{\usebox{\gtlab}}}\fi
        \noindent\hspace*{\gtpad}\makebox[\gtl][l]{\raisebox{-\dp\gtbox}{\rotatebox{90}{\parbox[b]{\gtlh}{\centering\usebox{\gtlab}}}}}%
        \usebox{\gtbox}\par\vspace{5pt}}
    \gtgroup{Wrong or imprecise masks}{%
        \gtrow{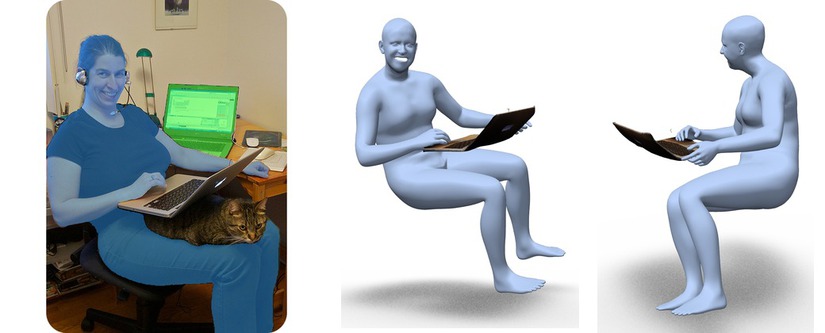}{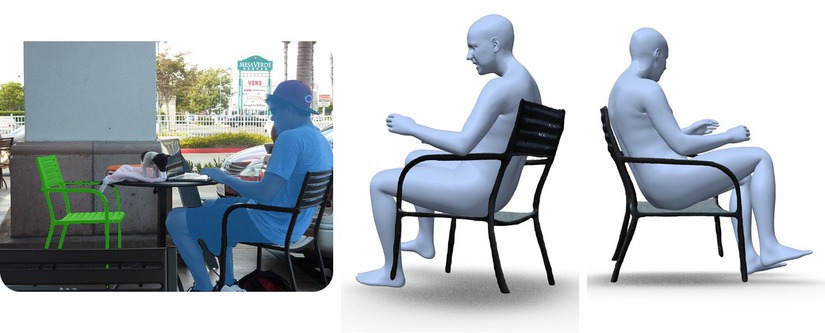}{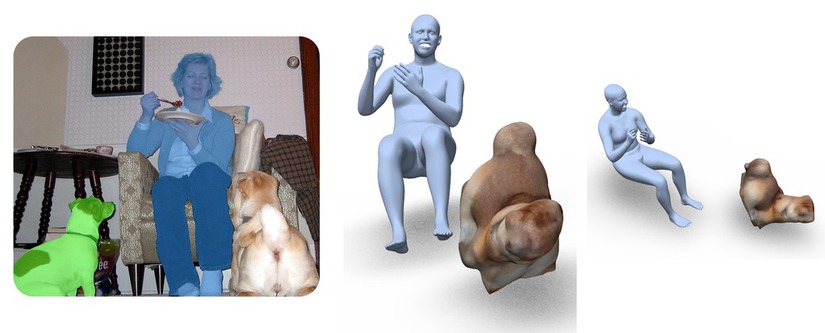}\gtsep
        \gtrowc{\gtimg{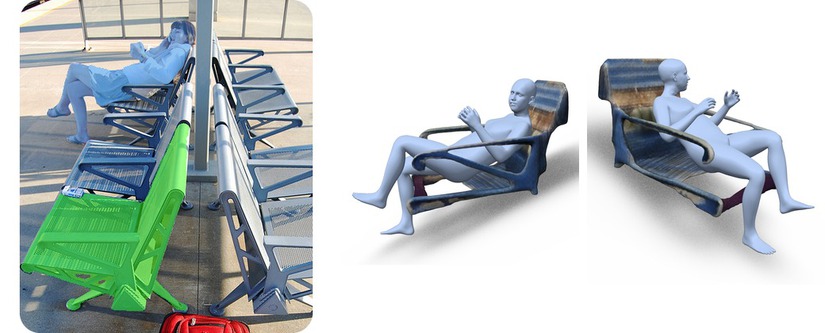}}{\gtimg{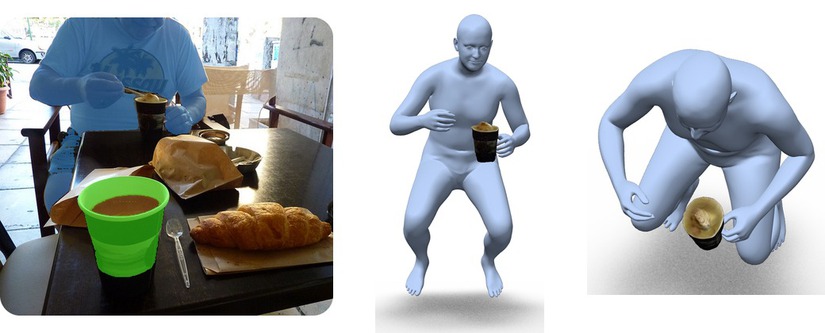}}{\gtmimg{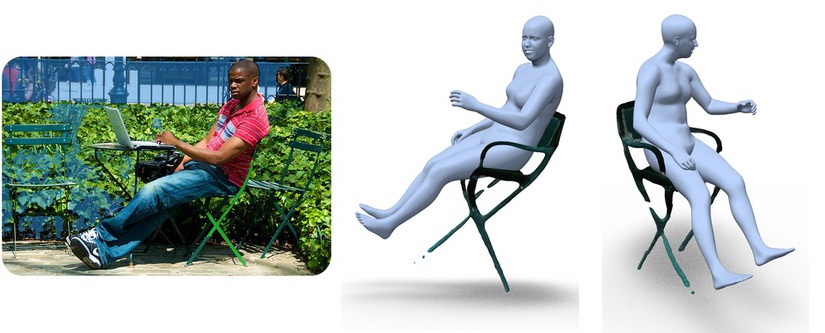}{0.4029}{0.3375}}\gtsep
        \gtrowc{\gtmimg{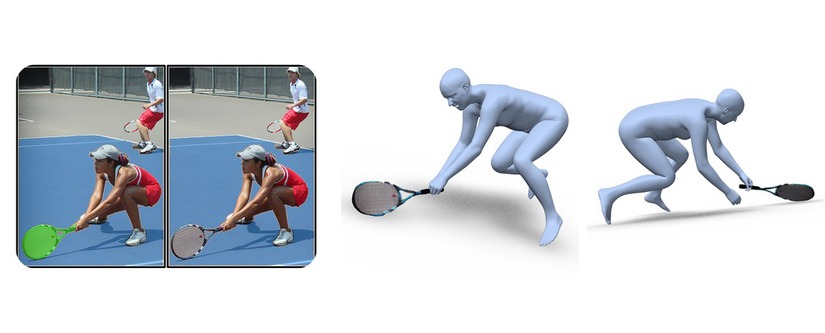}{0.3837}{0.3260}}{\gtmimg{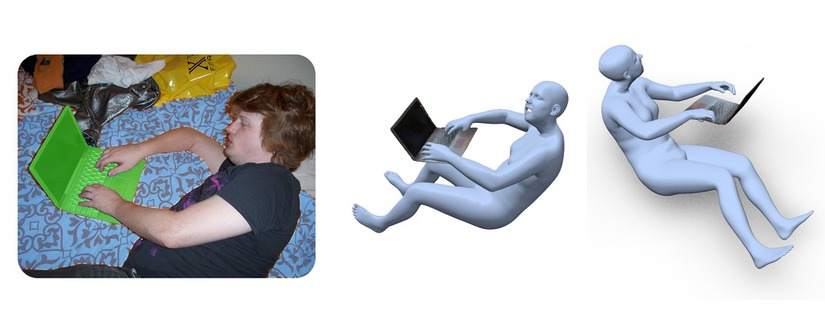}{0.3837}{0.3404}}{\gtmimg{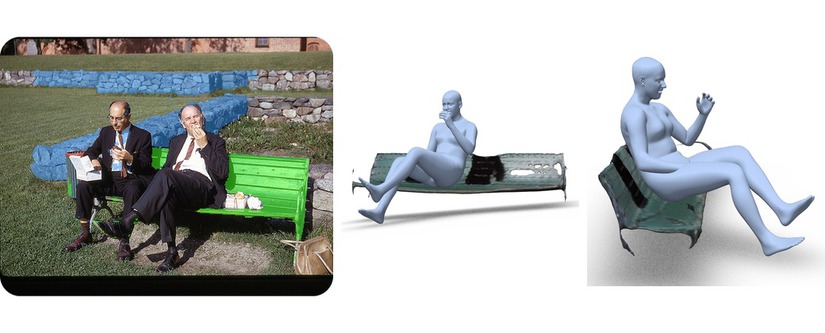}{0.4038}{0.3596}}}
    \gtgroup{Flat objects}{%
        \gtrow{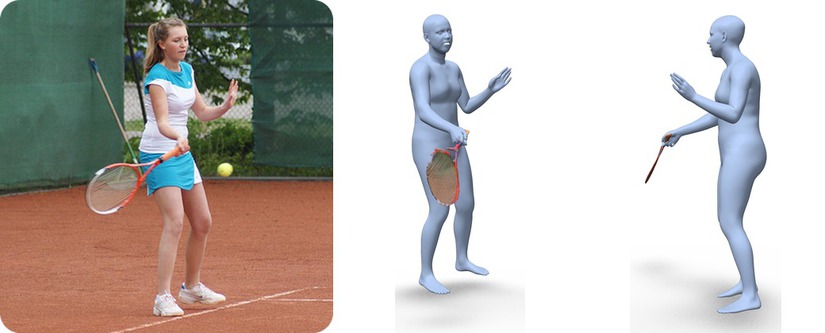}{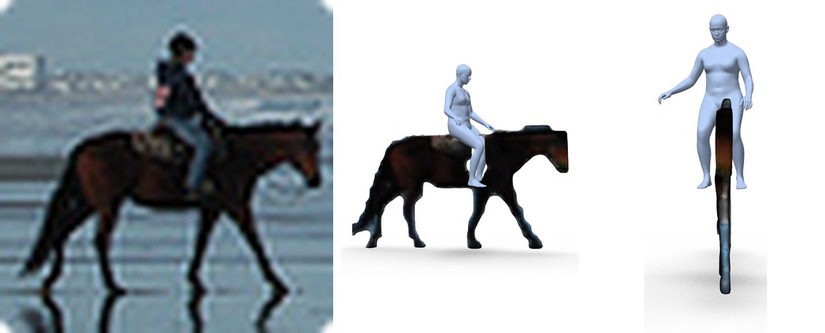}{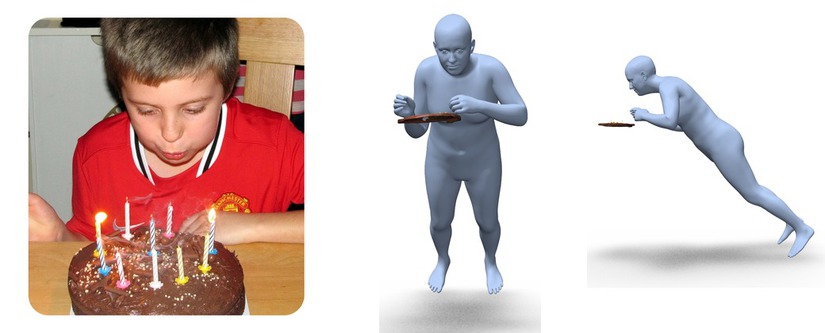}}
    \gtgroup{Narrow benches}{%
        \gtrow{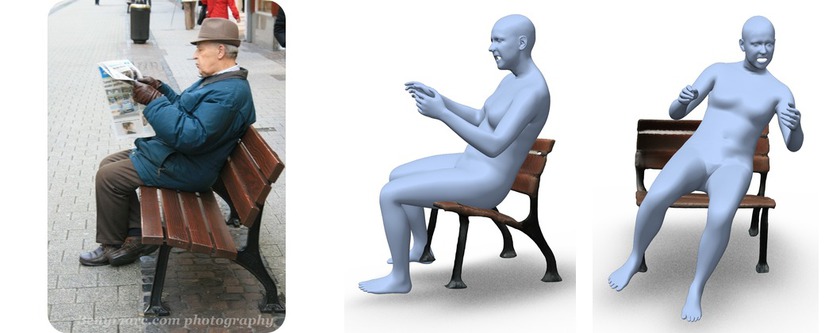}{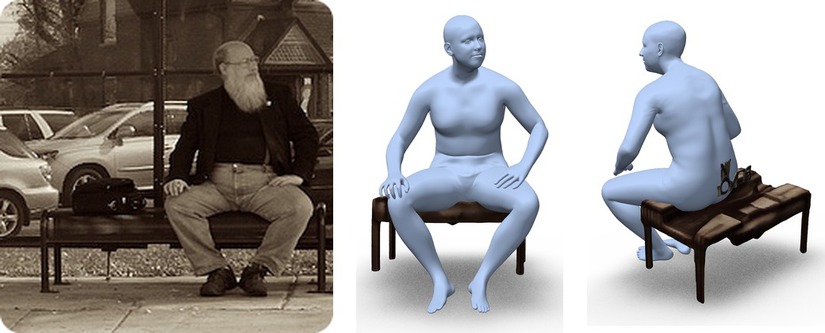}{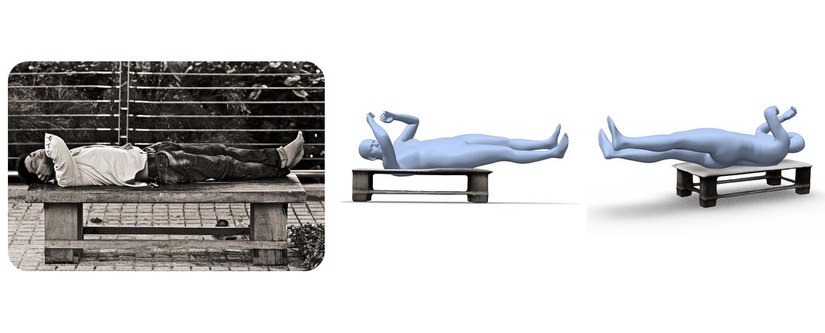}\gtsep
        \gtrow{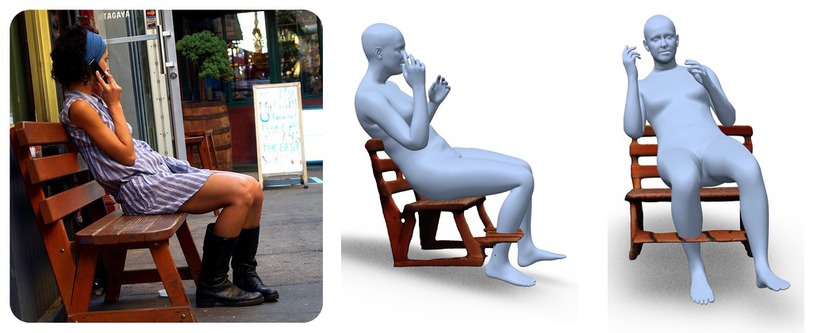}{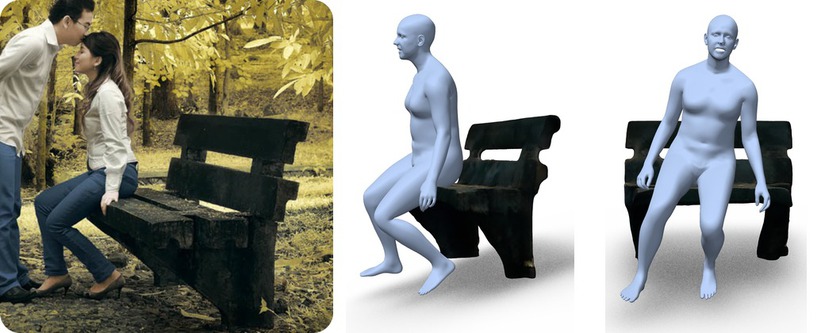}{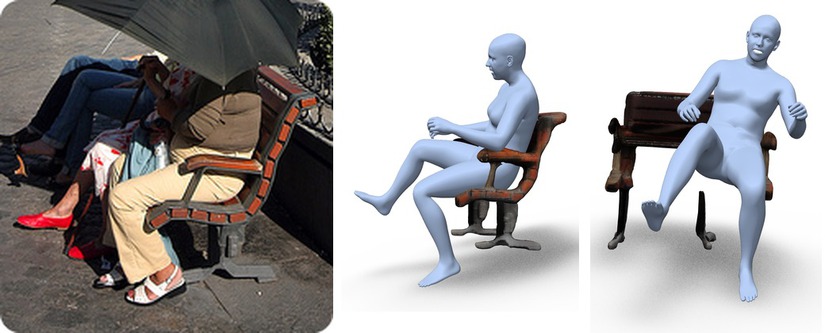}}
    \gtgroup{Bad or no human}{%
        \gtrow{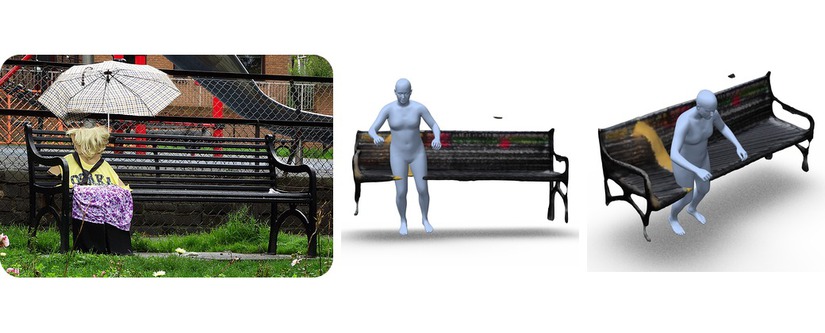}{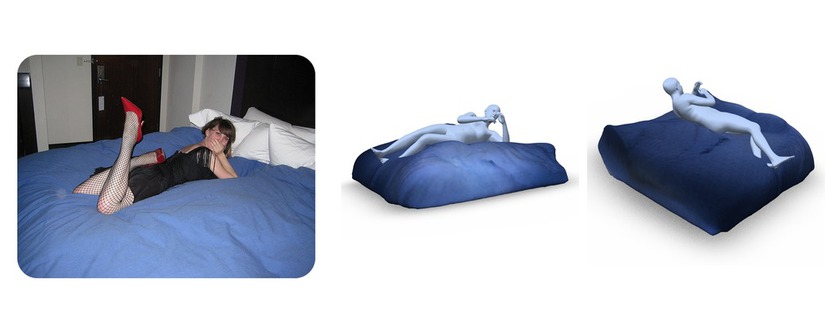}{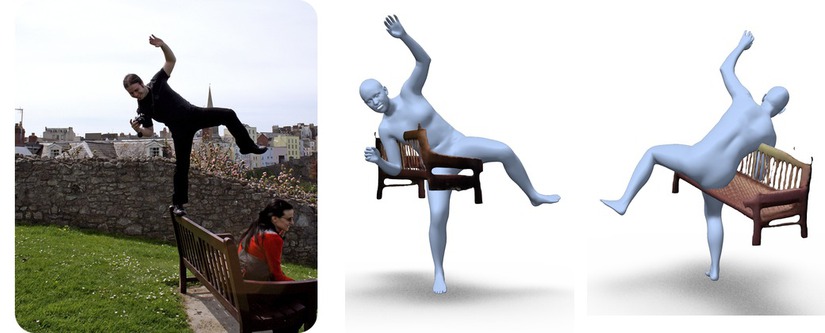}}
    \gtgroup{Bad object pose}{%
        \gtrow{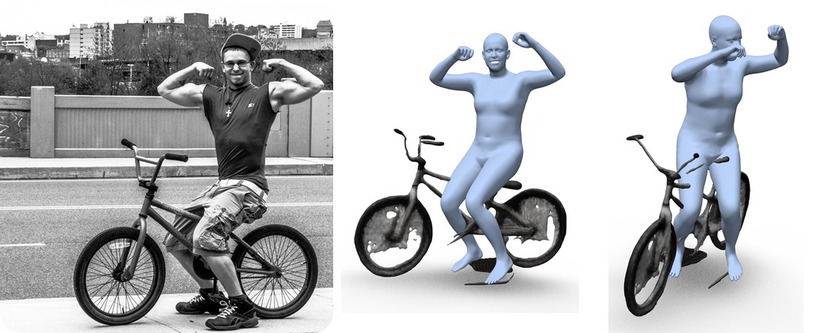}{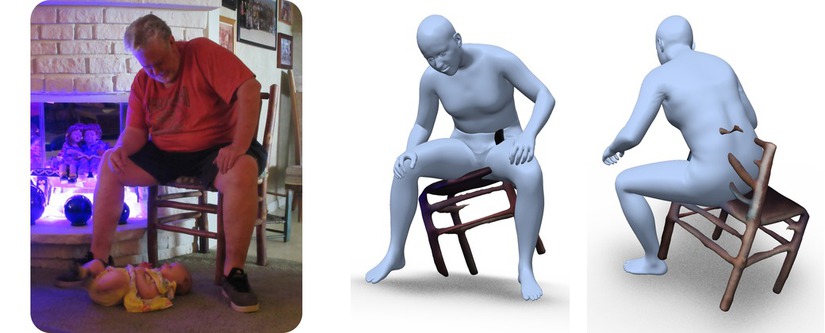}{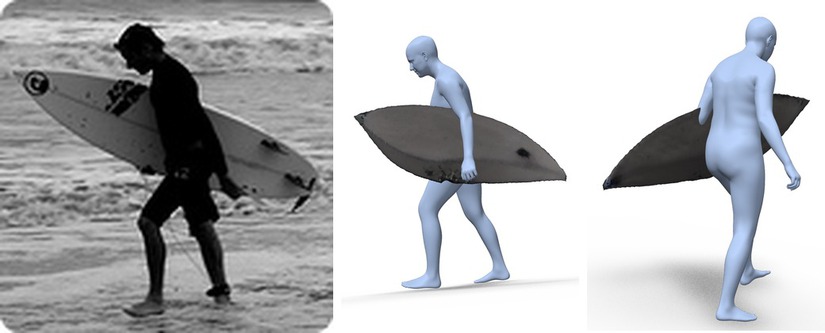}}
    \caption{\textbf{Errors in the Open3DHOI ground truth.} Each example shows the image and the ground-truth human and object from the camera and from a second viewpoint. Wrong or imprecise masks: the human (blue) or object (green) mask covers another instance than the one reconstructed or, for the examples marked with \protect\gtbadge, misses part of the target (or the entirety of it) and/or includes background. Flat objects: the object mesh has almost no thickness, \eg, a horse 11\,cm thick. Narrow benches: the bench is much shorter than in the image. Bad or no human: the human mesh does not match the person. Bad object pose: the object is placed or rotated incorrectly relative to the human.}
    \label{fig:supp_o3d_gt}
\end{figure*}

\subsection{Open3DHOI}
    \Cref{fig:supp_o3d} shows more \ours results on Open3DHOI.
    \begin{figure*}[p]
    \centering
    \newlength{\otdw}\setlength{\otdw}{0.2425\linewidth}
    \newlength{\otdgap}\setlength{\otdgap}{0.01\linewidth}
    \newcommand{\otdtitle}[2]{\parbox[b]{#1\otdw}{\centering\footnotesize #2\par\nointerlineskip\vspace{1.5pt}\rule{0.25\linewidth}{0.4pt}}}
    \newcommand{\otdheader}{\otdtitle{0.43523}{Input}\hspace{0.02176\otdw}\otdtitle{0.54301}{\ourstable[ours]}}
    \newcommand{\otdrow}[4]{\noindent\includegraphics[width=\otdw]{fig/supp_o3d/#1.jpg}\hfill\includegraphics[width=\otdw]{fig/supp_o3d/#2.jpg}\hfill
        \includegraphics[width=\otdw]{fig/supp_o3d/#3.jpg}\hfill\includegraphics[width=\otdw]{fig/supp_o3d/#4.jpg}\par\vspace{4pt}}
    \noindent\otdheader\hfill\otdheader\hfill\otdheader\hfill\otdheader\par\vspace{3pt}
    \otdrow{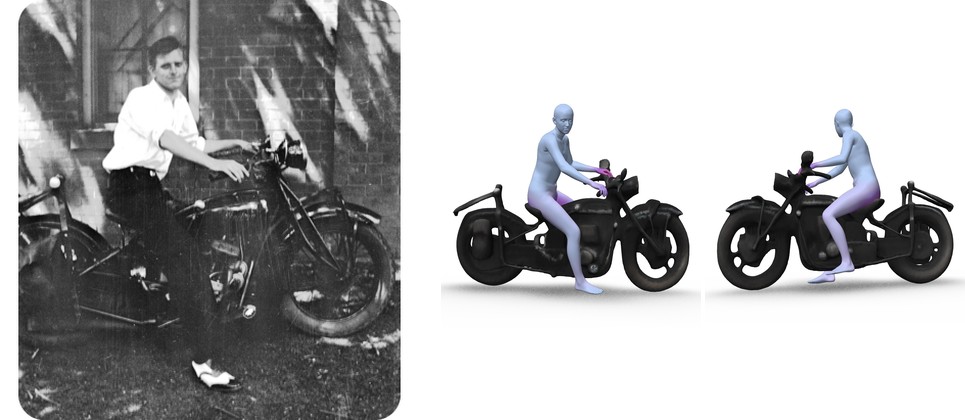}{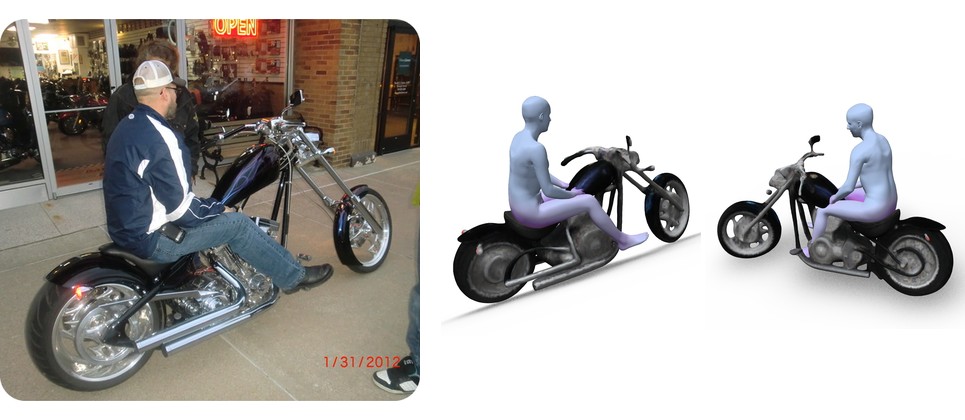}{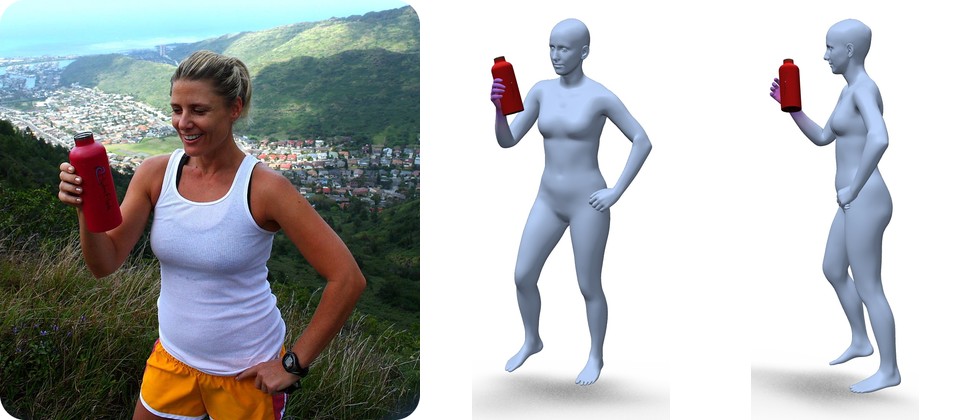}{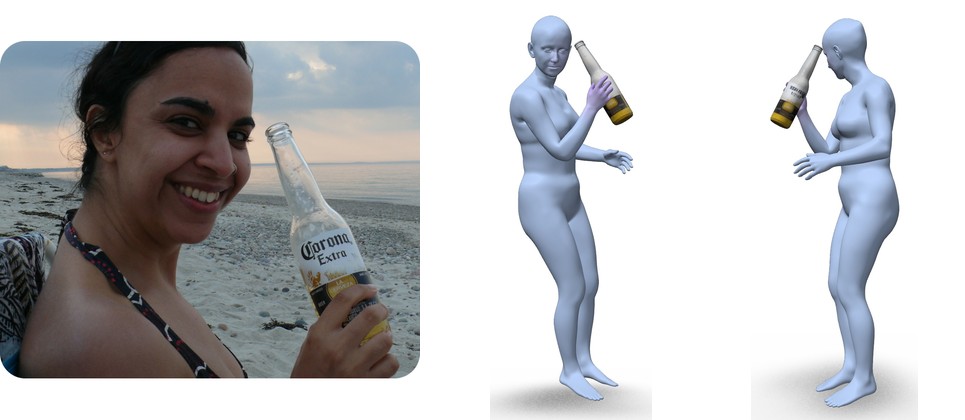}
    \otdrow{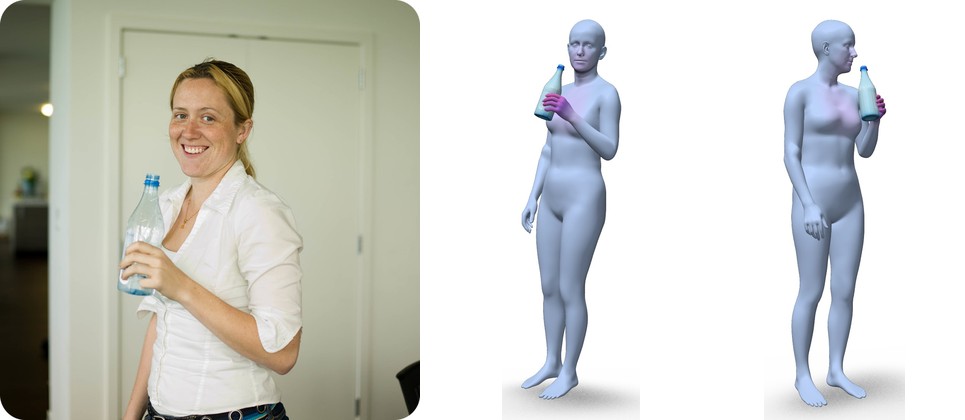}{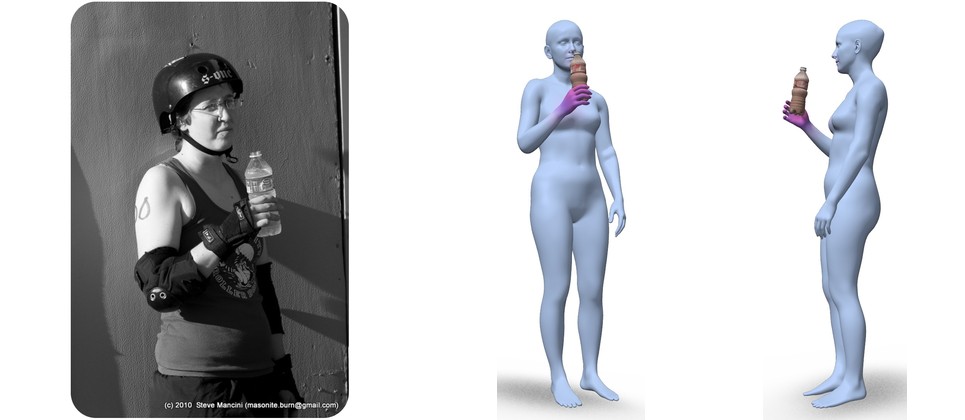}{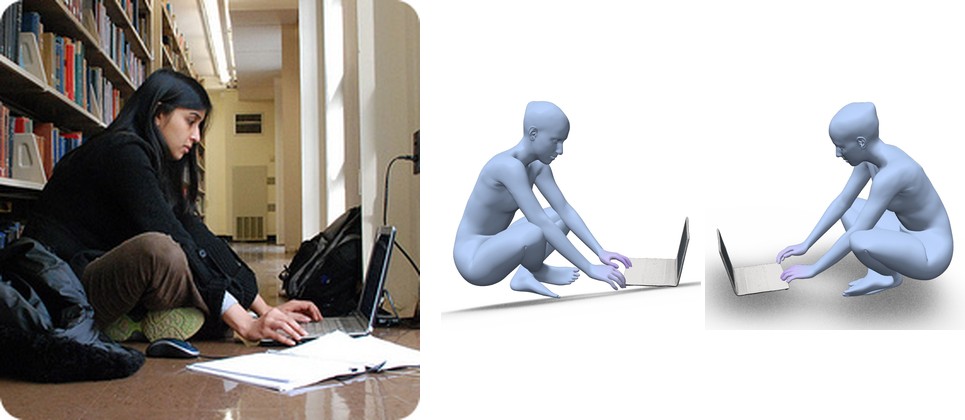}{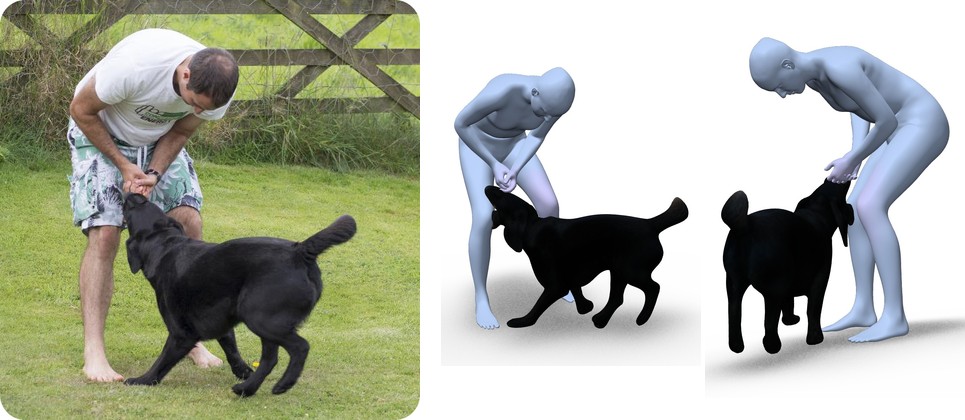}
    \otdrow{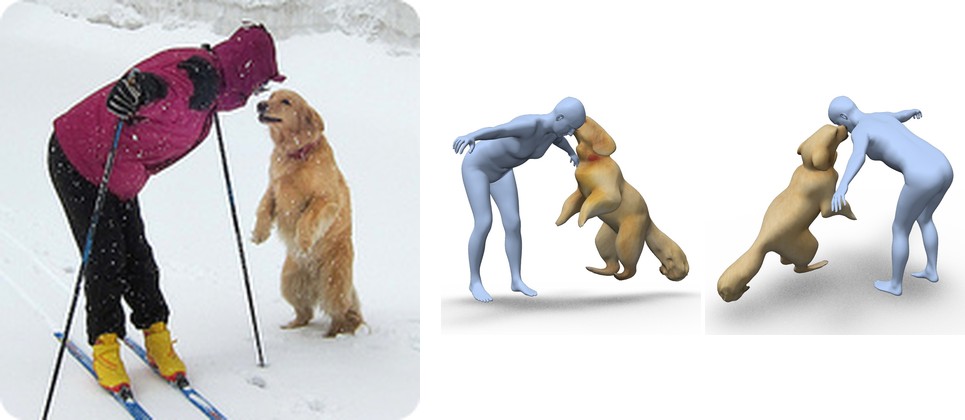}{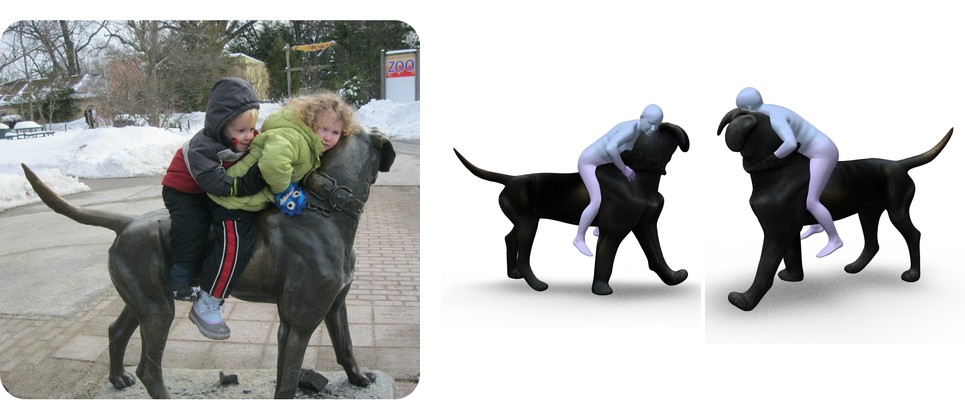}{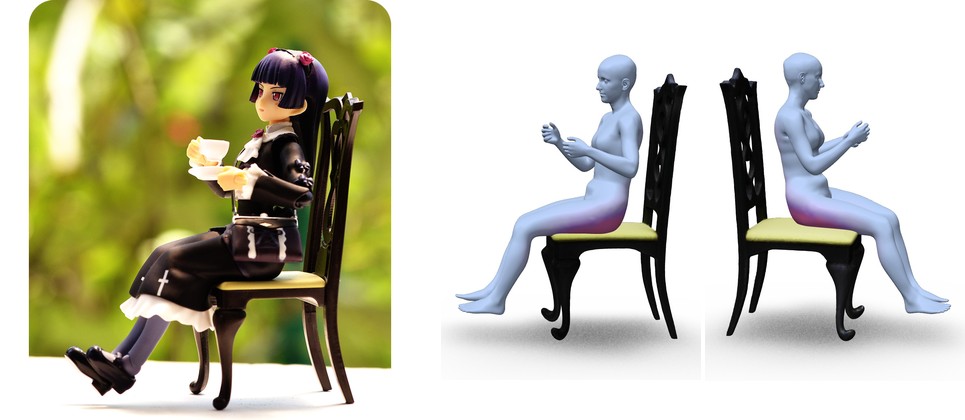}{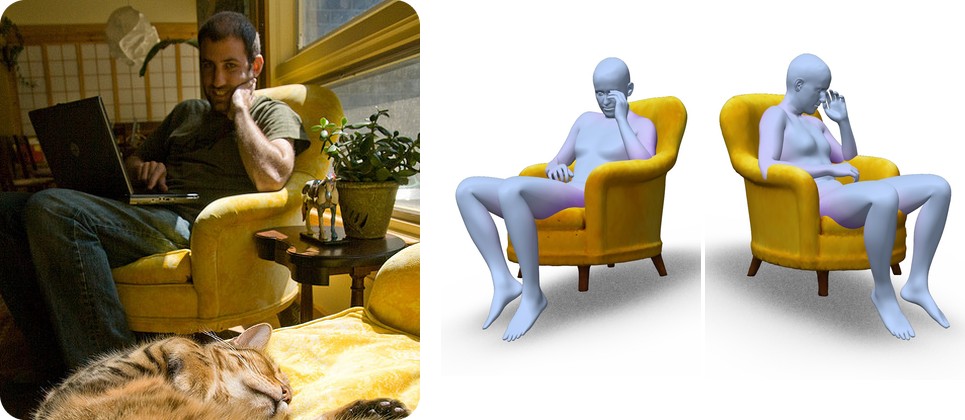}
    \otdrow{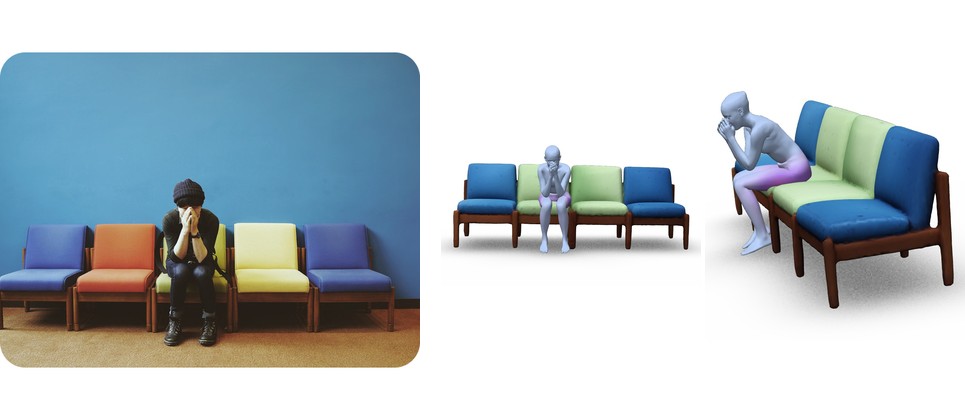}{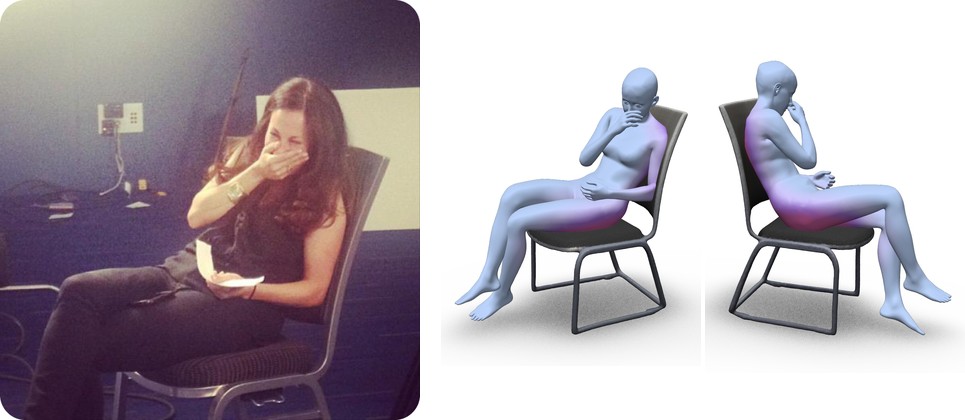}{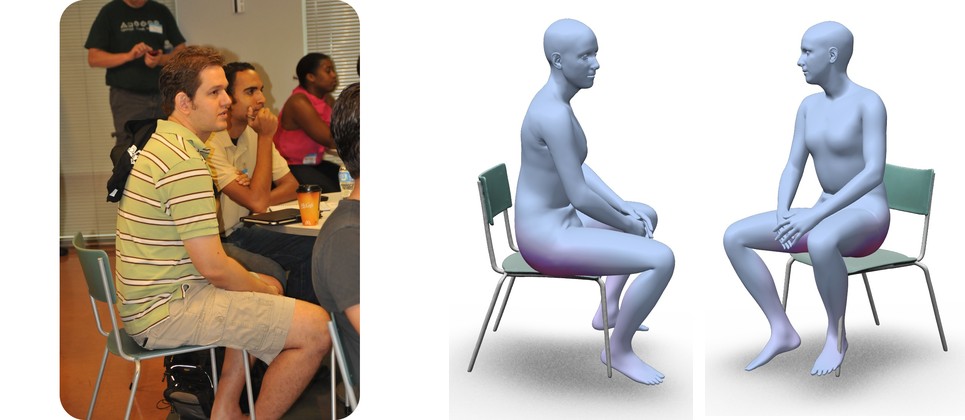}{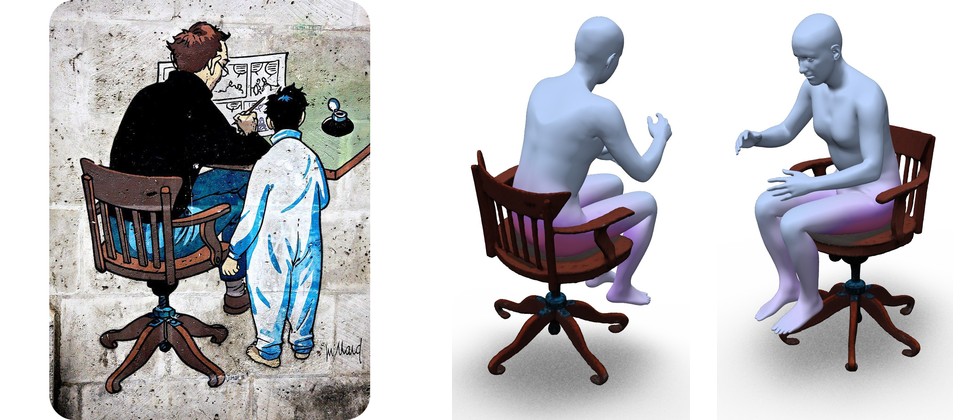}
    \otdrow{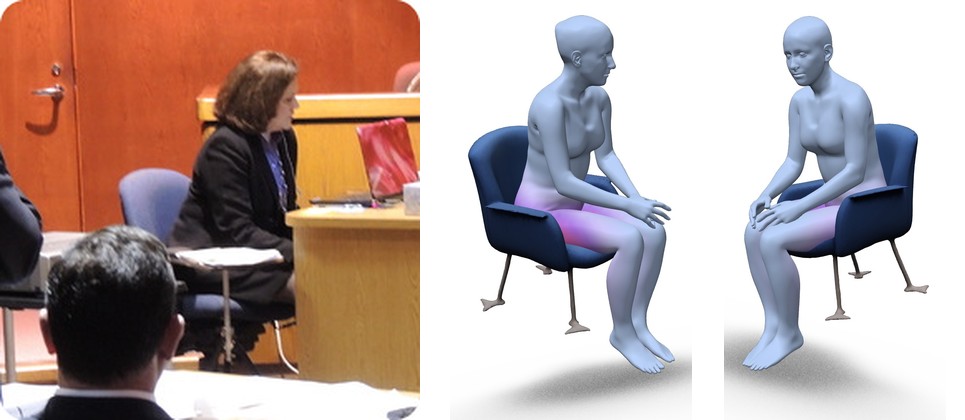}{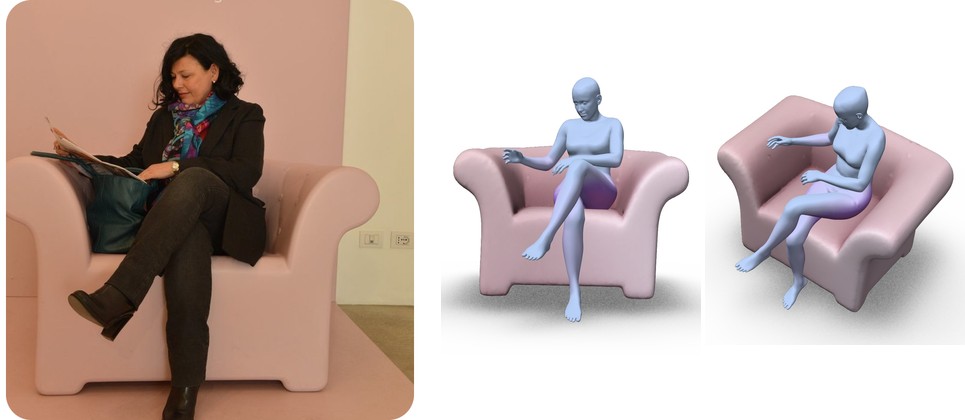}{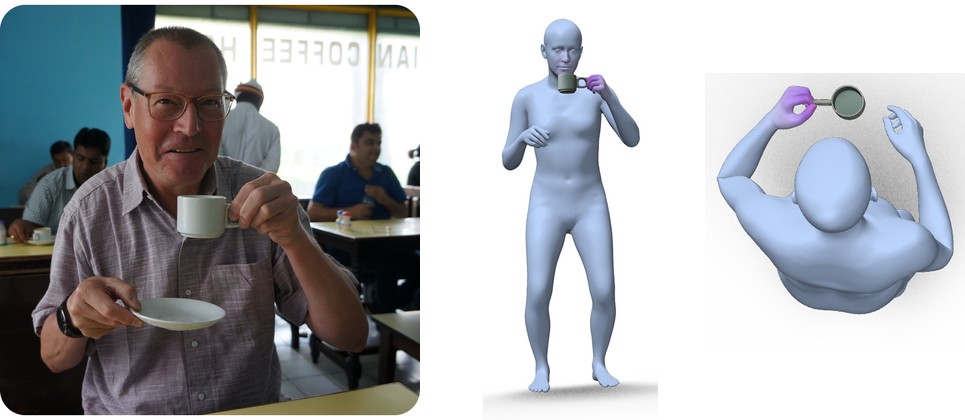}{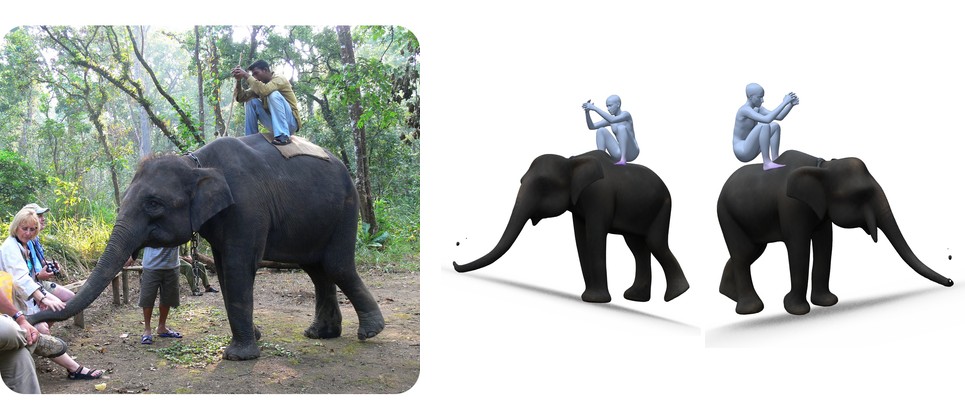}
    \otdrow{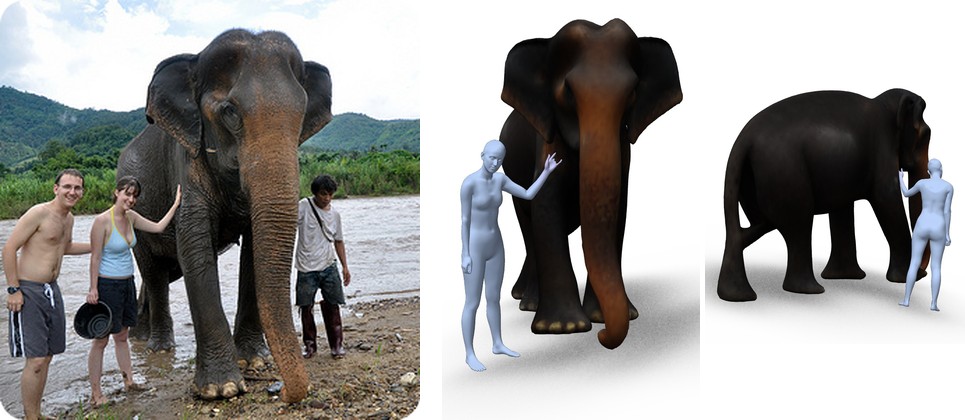}{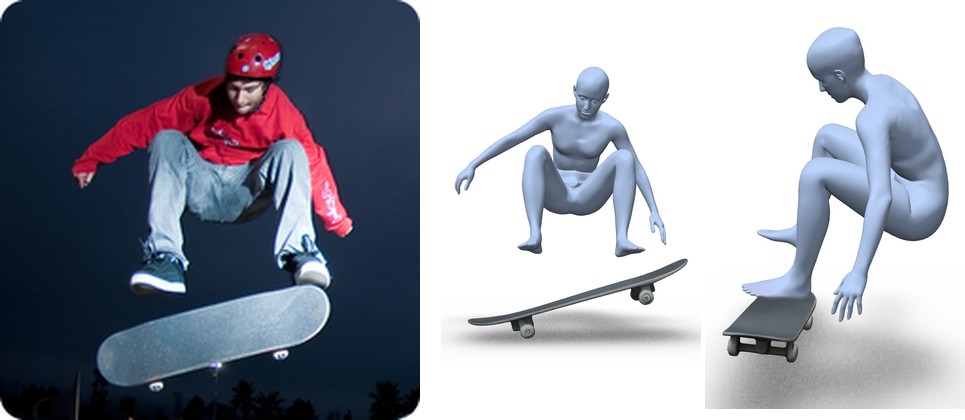}{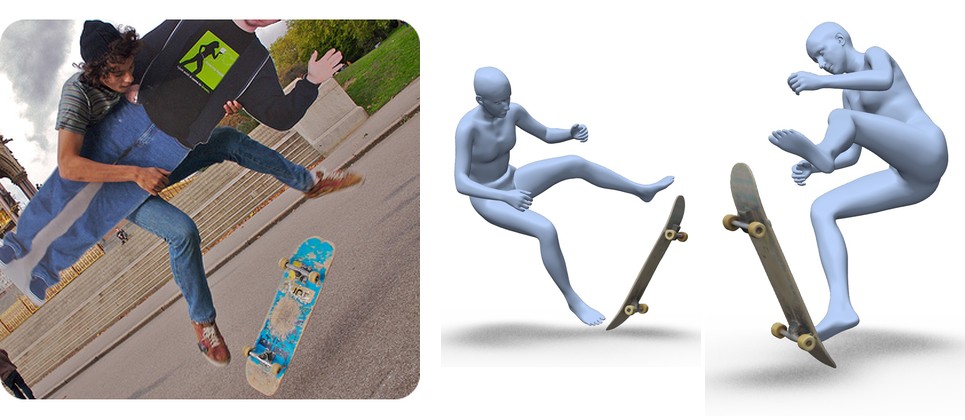}{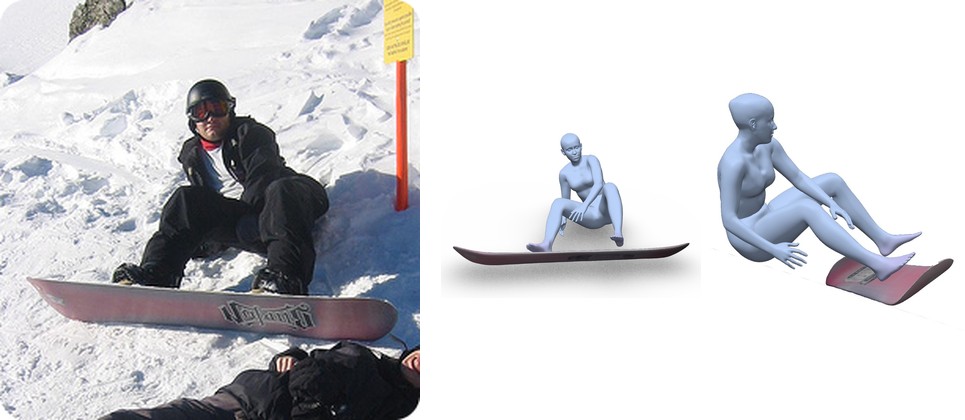}
    \otdrow{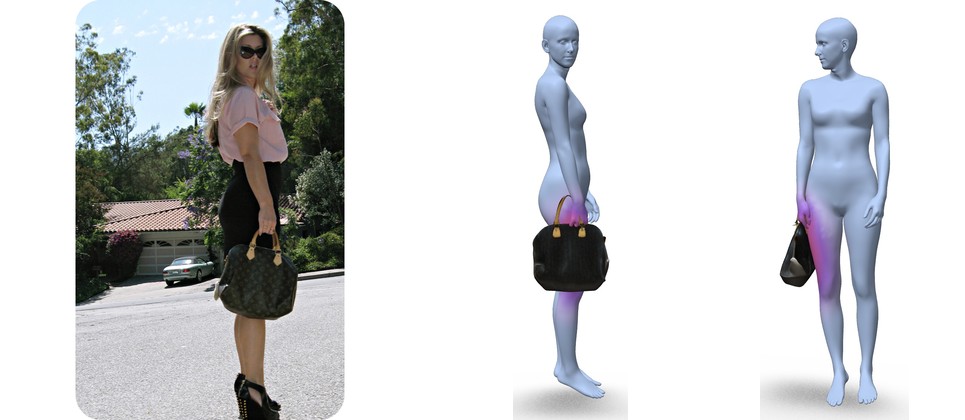}{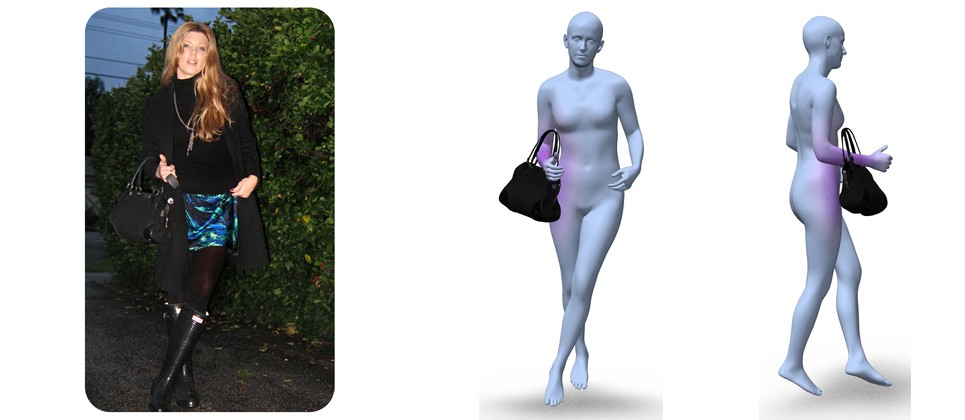}{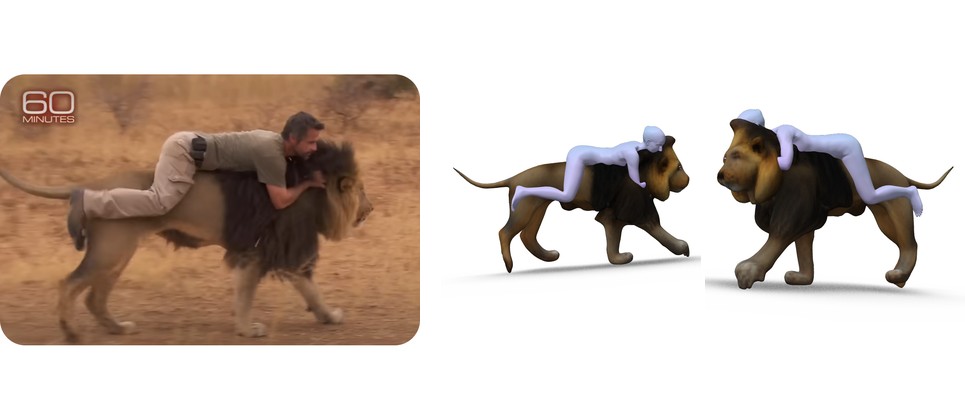}{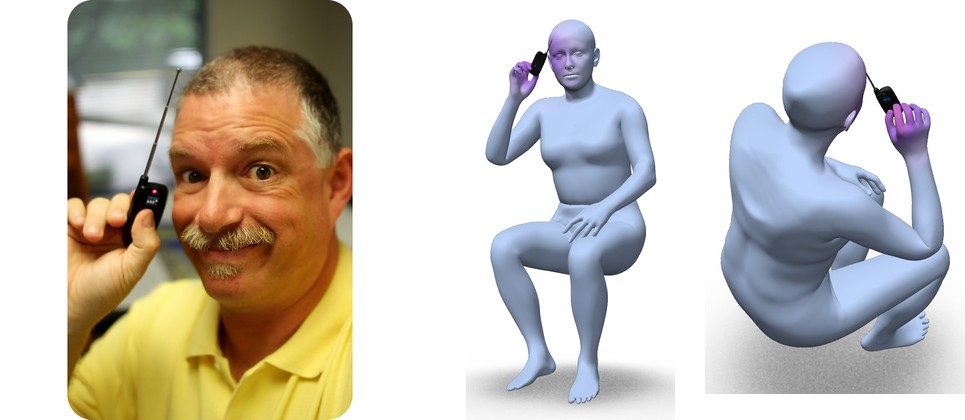}
    \otdrow{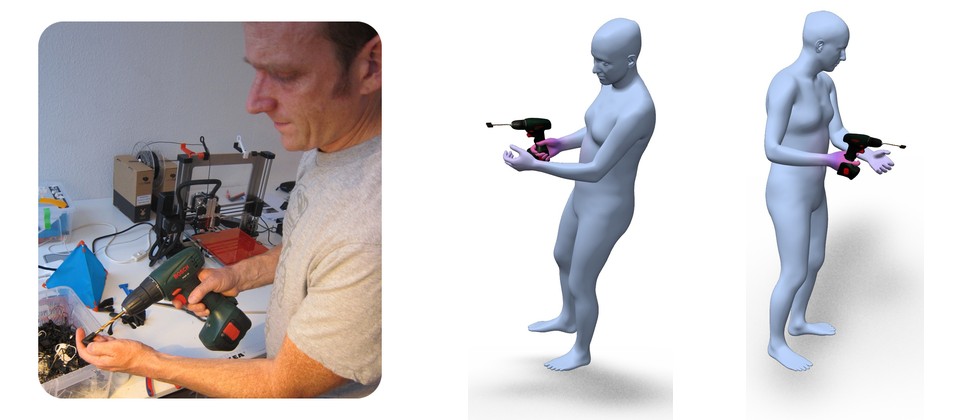}{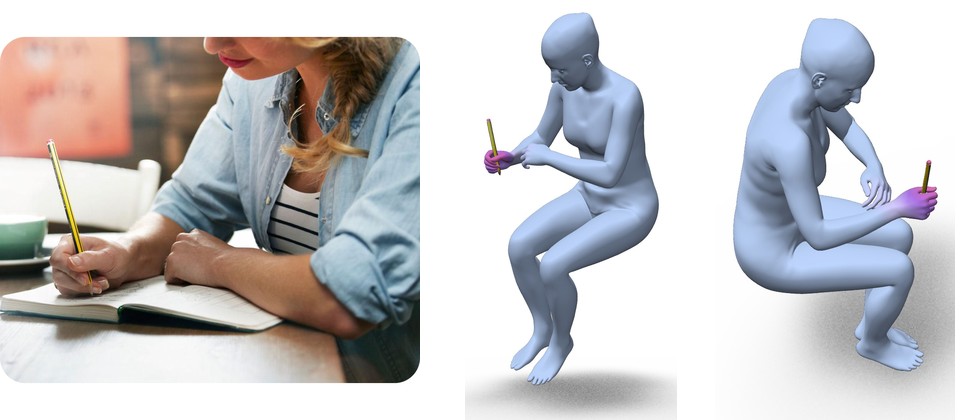}{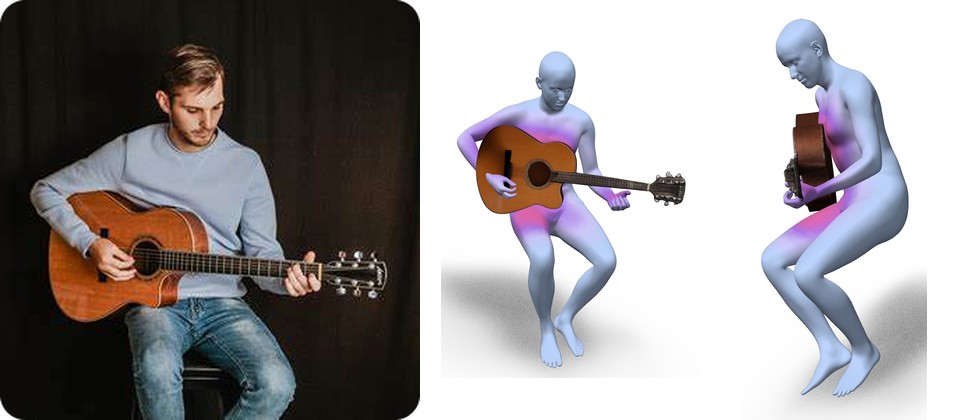}{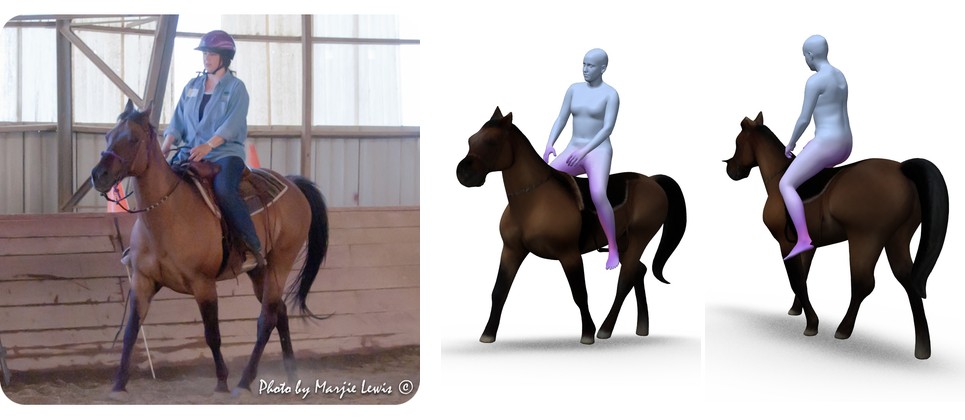}
    \otdrow{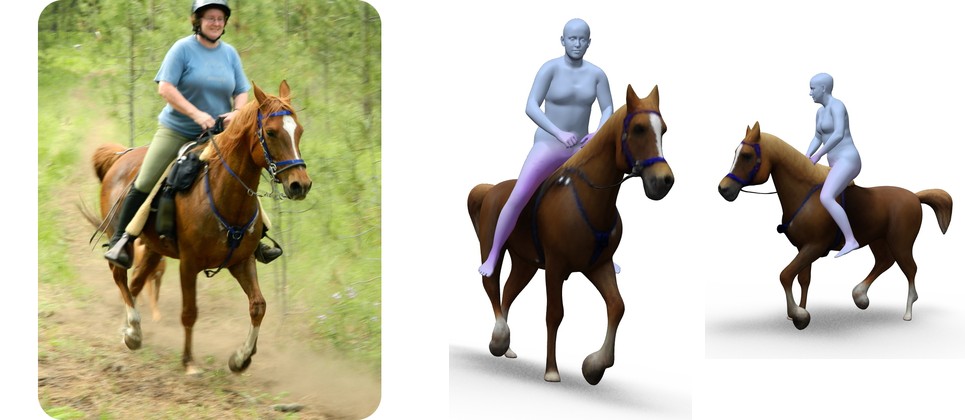}{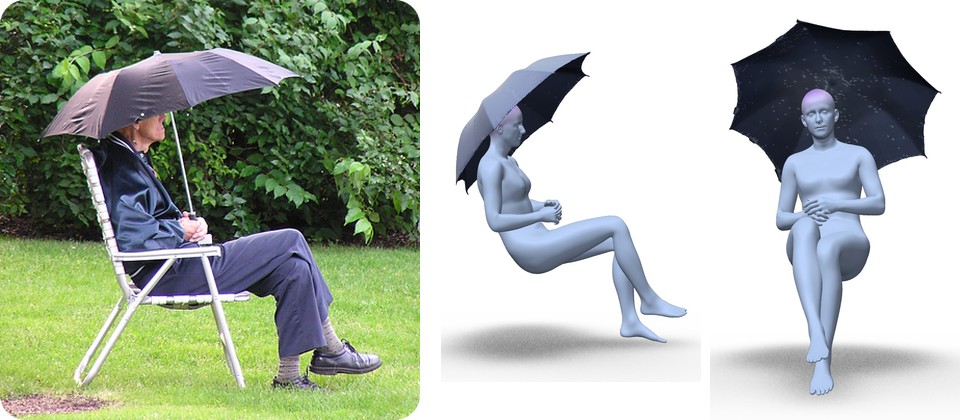}{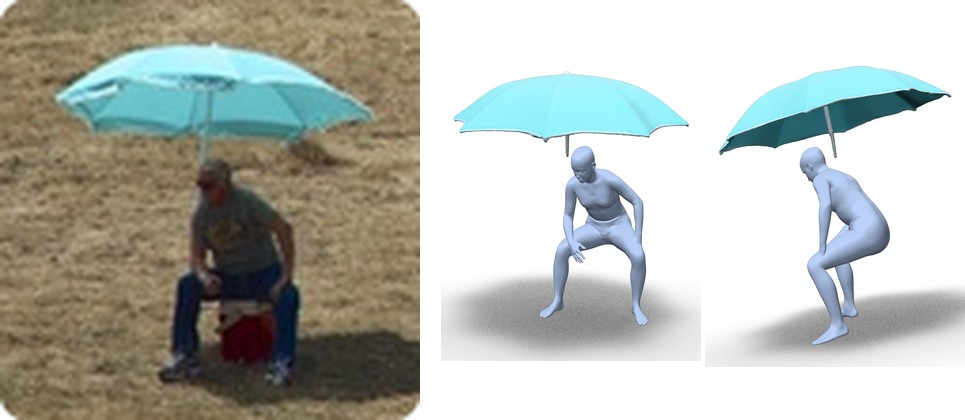}{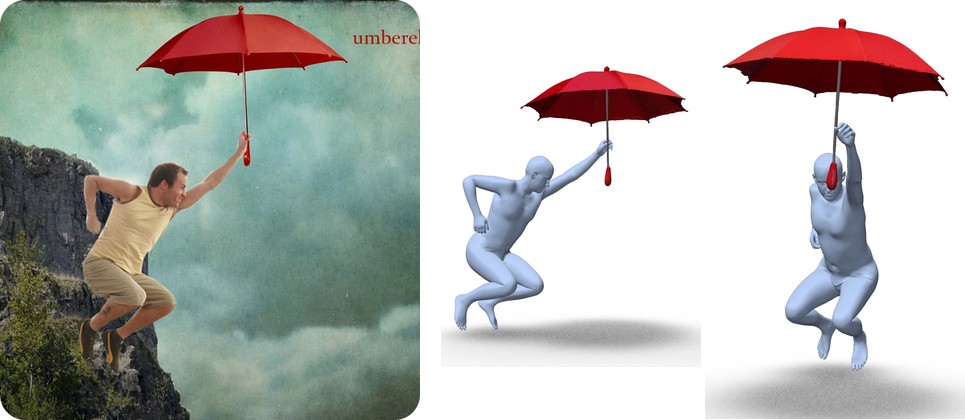}
    \caption{\textbf{More results on Open3DHOI.} \ours on Open3DHOI test images that are not in \appendixref{Fig.~4 of the main paper}{\cref{fig:qualitative}}.}
    \label{fig:supp_o3d}
\end{figure*}

\subsection{Multi-human and multi-object scenes}
    \Cref{fig:supp_wild} shows \ours on crowded in-the-wild photos from the HICO-DET~\cite{hico_det} test set, with three to seven people and several objects each.
    None of these images is in \oursdata, and the model sees one human-object pair at a time; the pairs are merged as described in \cref{ssec:supp_full_scene}.
    \begin{figure*}[p]
    \centering
    \newlength{\wildw}\setlength{\wildw}{0.485\linewidth}
    \newcommand{\wildtitle}[2]{\parbox[b]{#1\wildw}{\centering\footnotesize #2\par\nointerlineskip\vspace{1.5pt}\rule{0.2\linewidth}{0.4pt}}}
    \newcommand{\wildheader}{\wildtitle{0.33520}{Input}\hspace{0.01117\wildw}\wildtitle{0.32123}{Camera view}\hspace{0.01117\wildw}\wildtitle{0.32123}{Rotated view}}
    \newcommand{\wildpair}[2]{\includegraphics[width=\wildw]{fig/supp_wild/HICO_test2015_#1.jpg}\hfill
        \ifx&#2&\hspace*{\wildw}\else\includegraphics[width=\wildw]{fig/supp_wild/HICO_test2015_#2.jpg}\fi\par\vspace{3pt}}
    \noindent\wildheader\hfill\wildheader\par\vspace{3pt}
    \wildpair{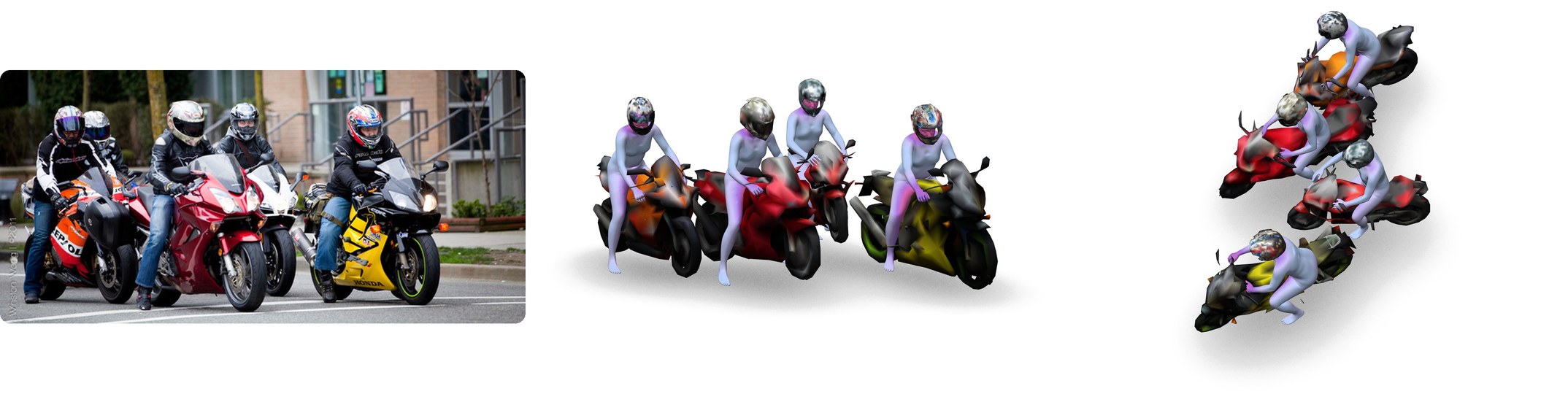}{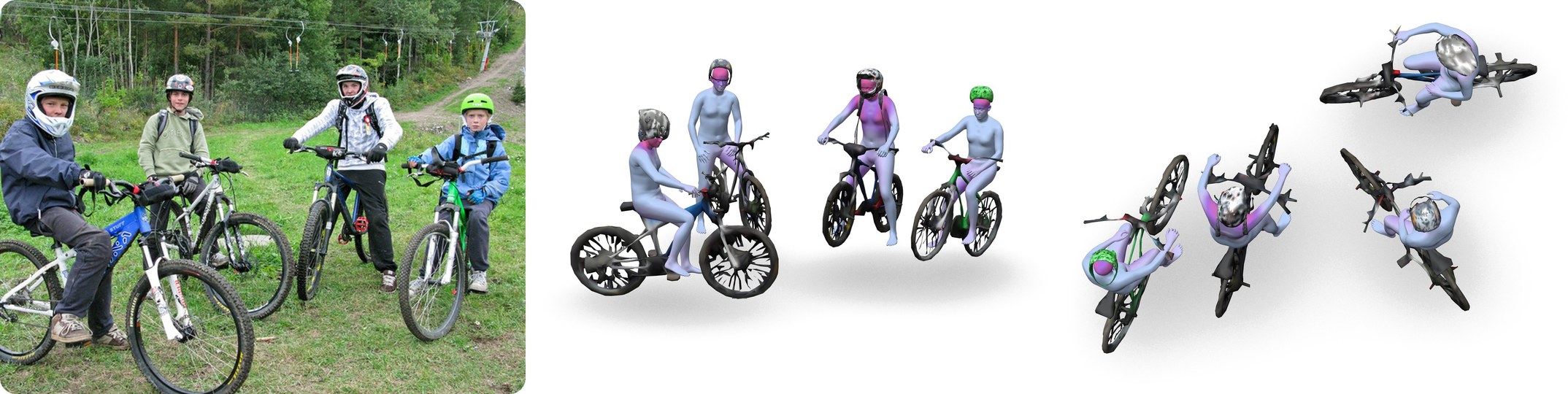}
    \wildpair{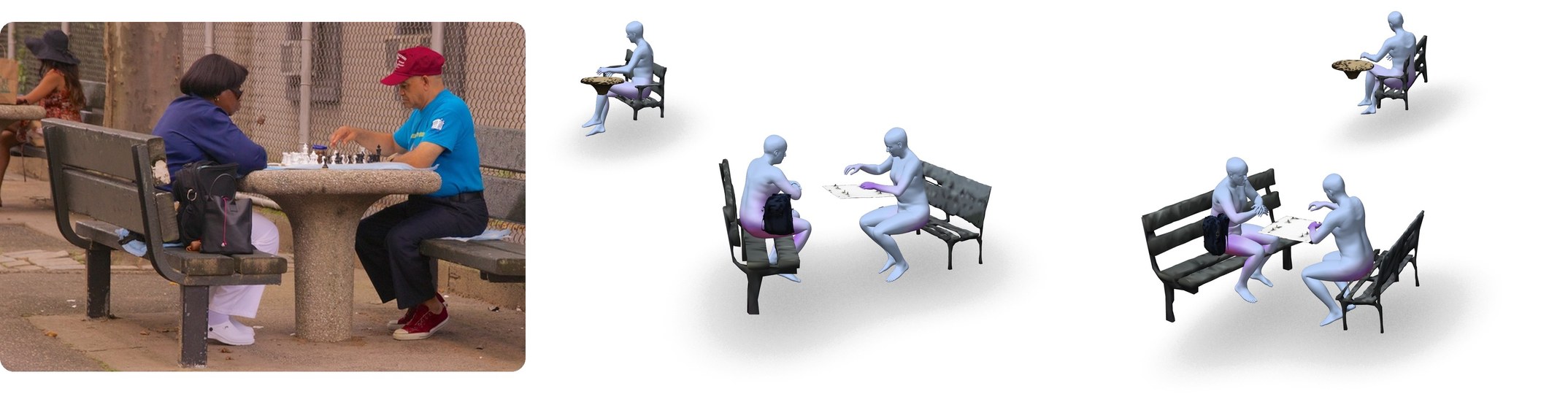}{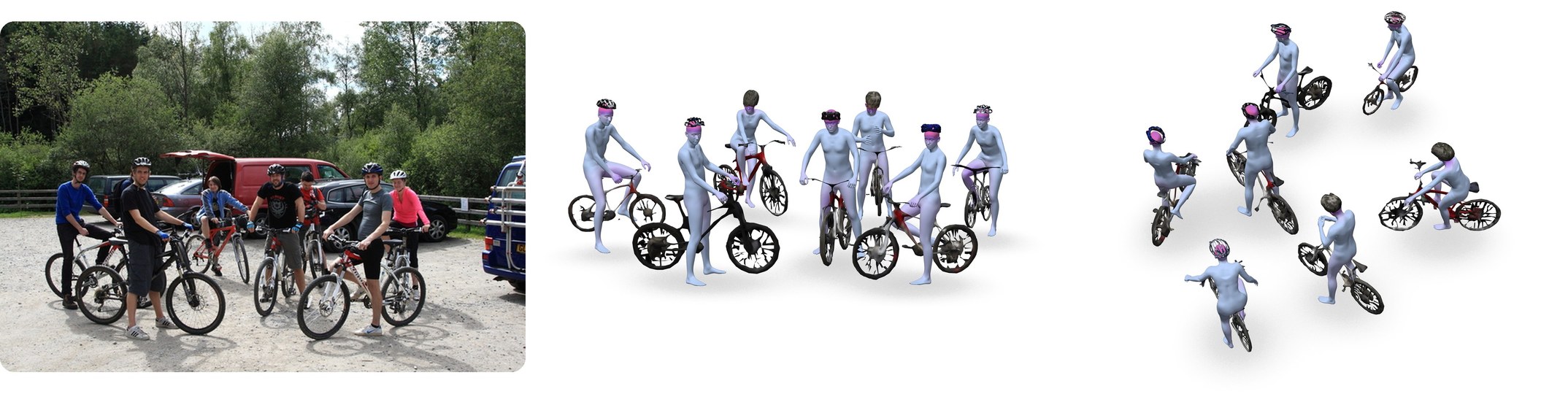}
    \wildpair{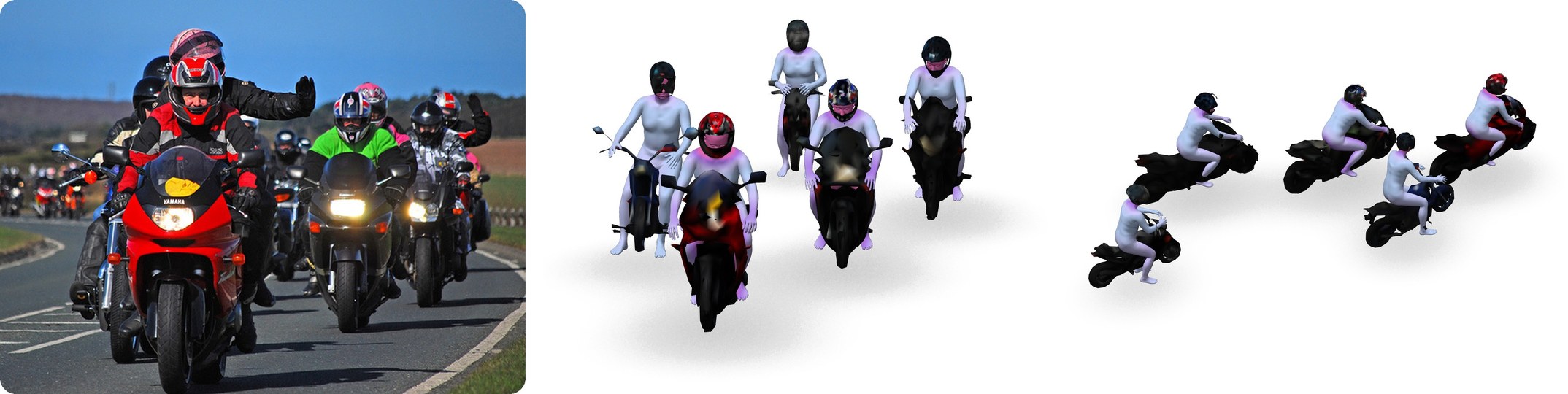}{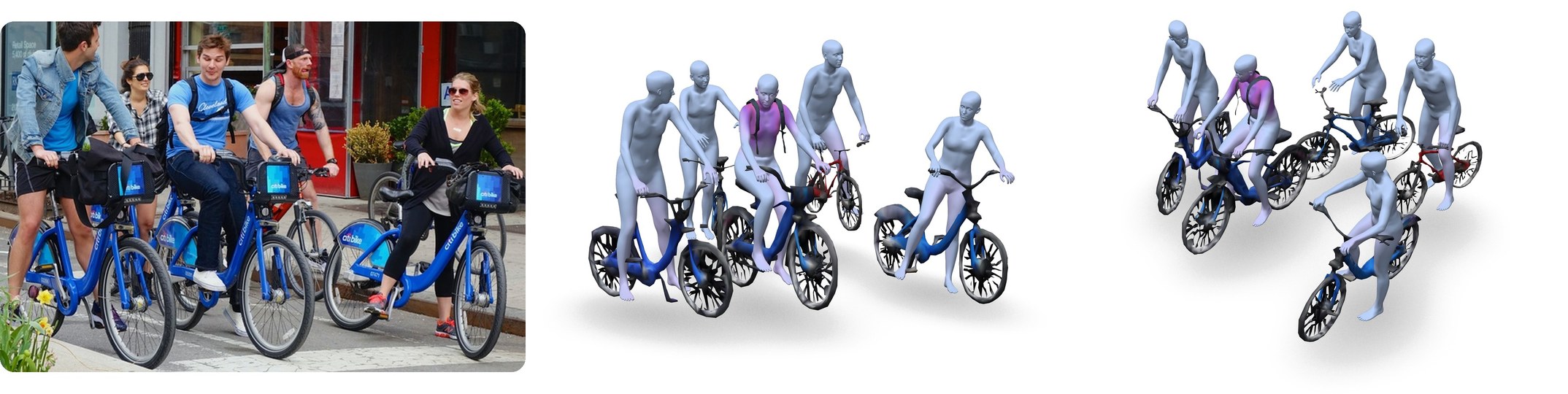}
    \wildpair{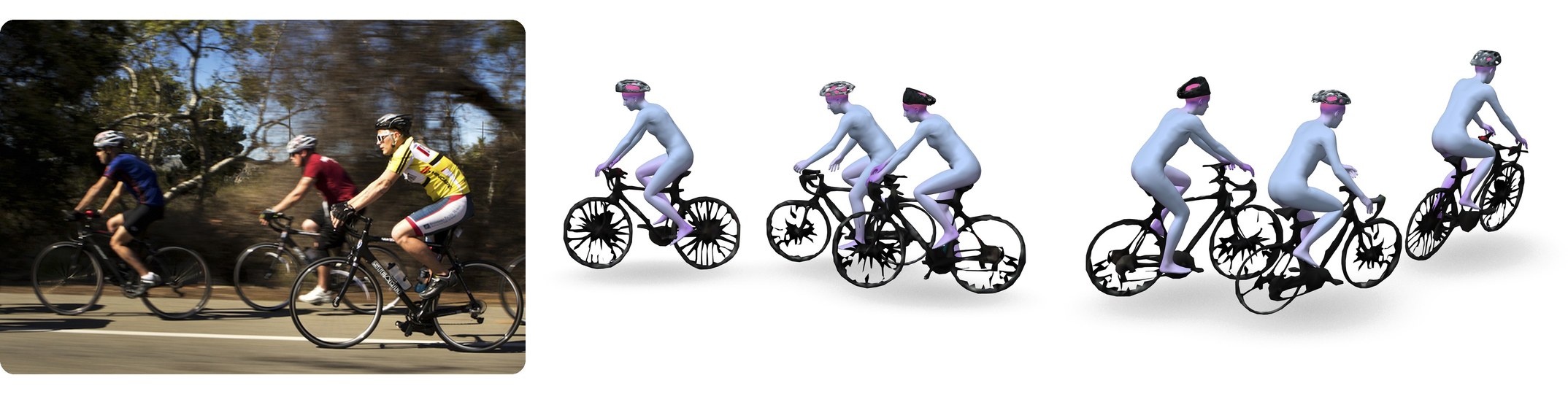}{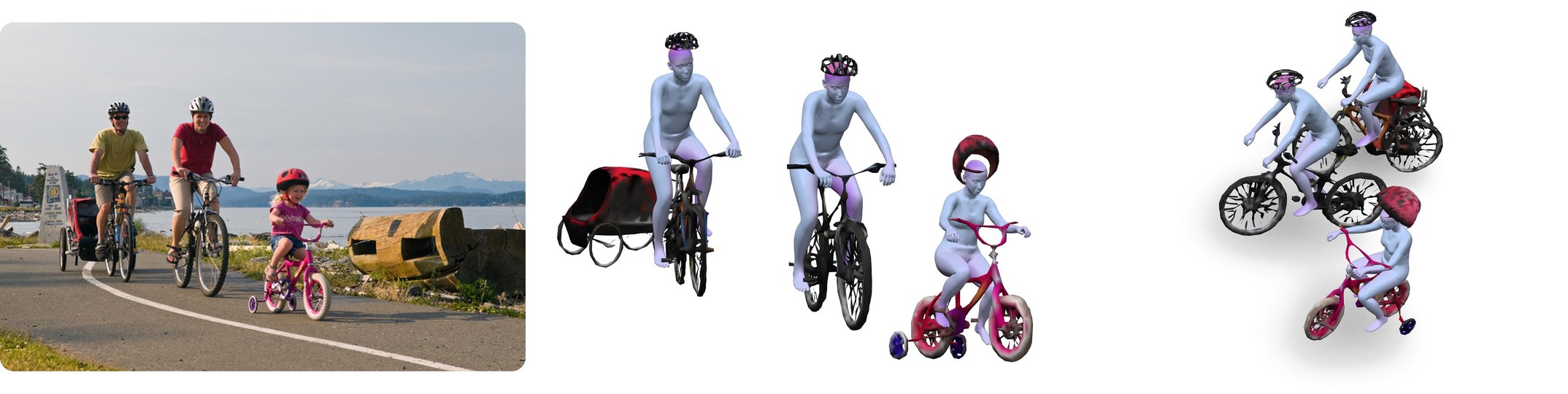}
    \wildpair{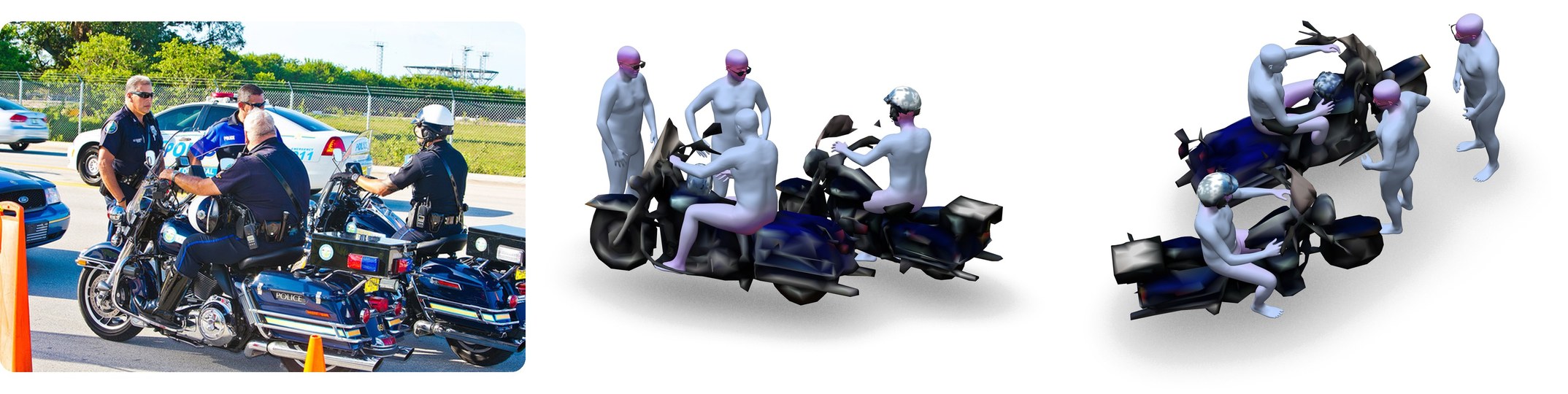}{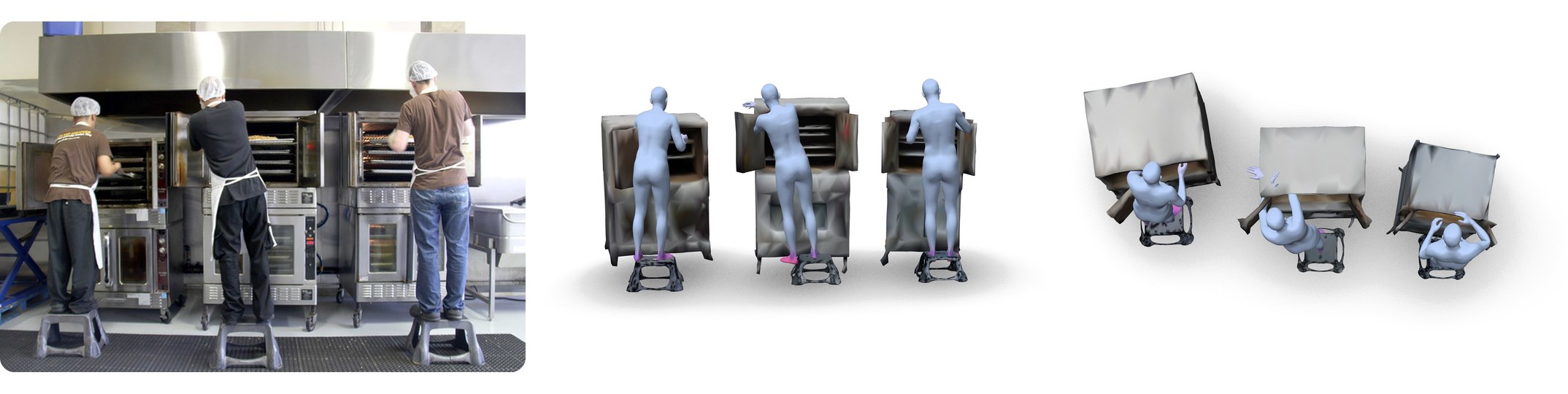}
    \wildpair{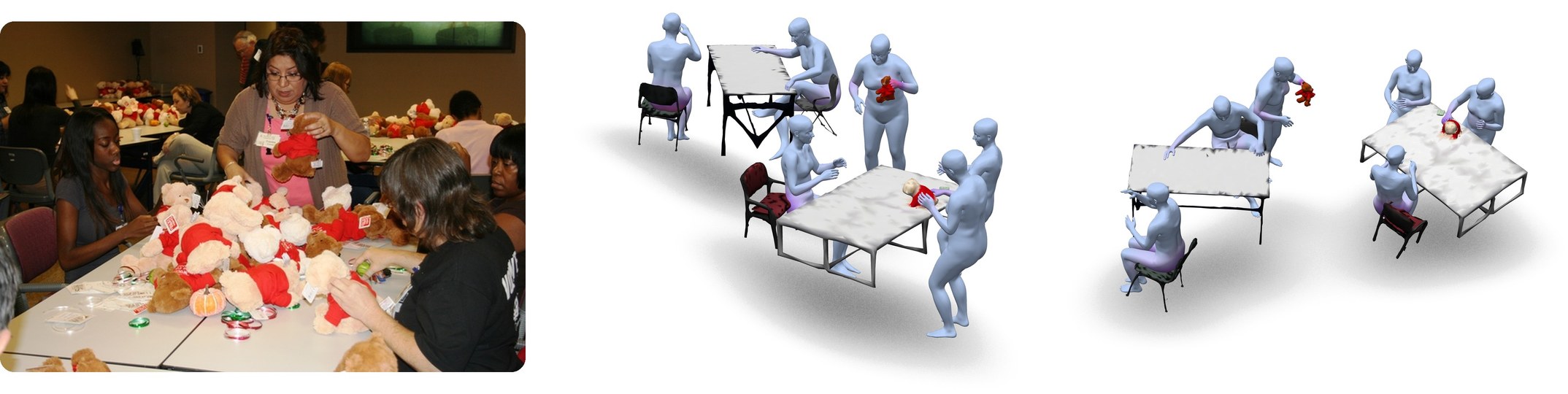}{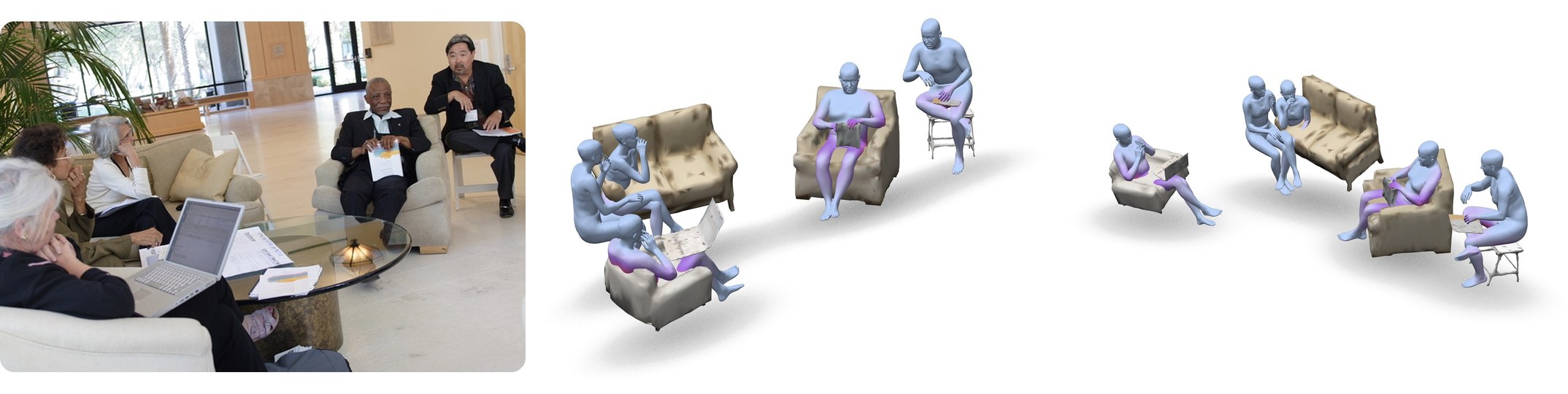}
    \wildpair{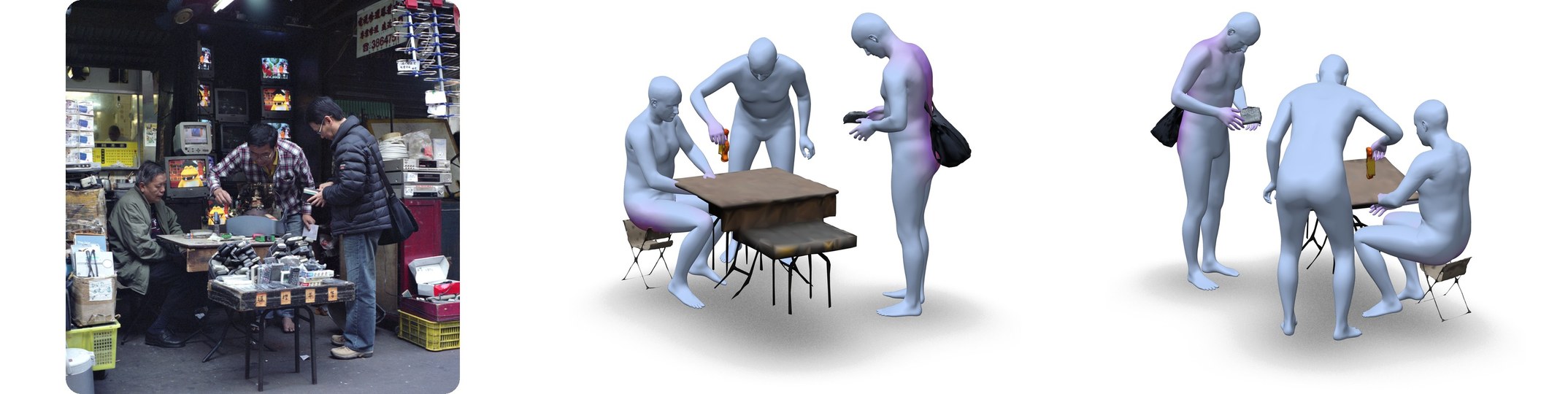}{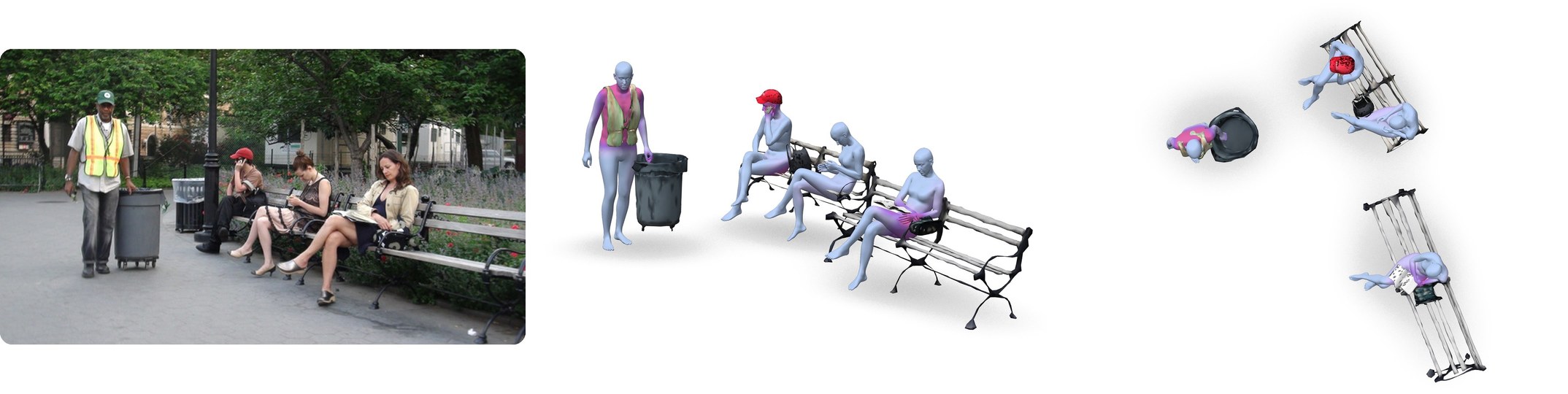}
    \wildpair{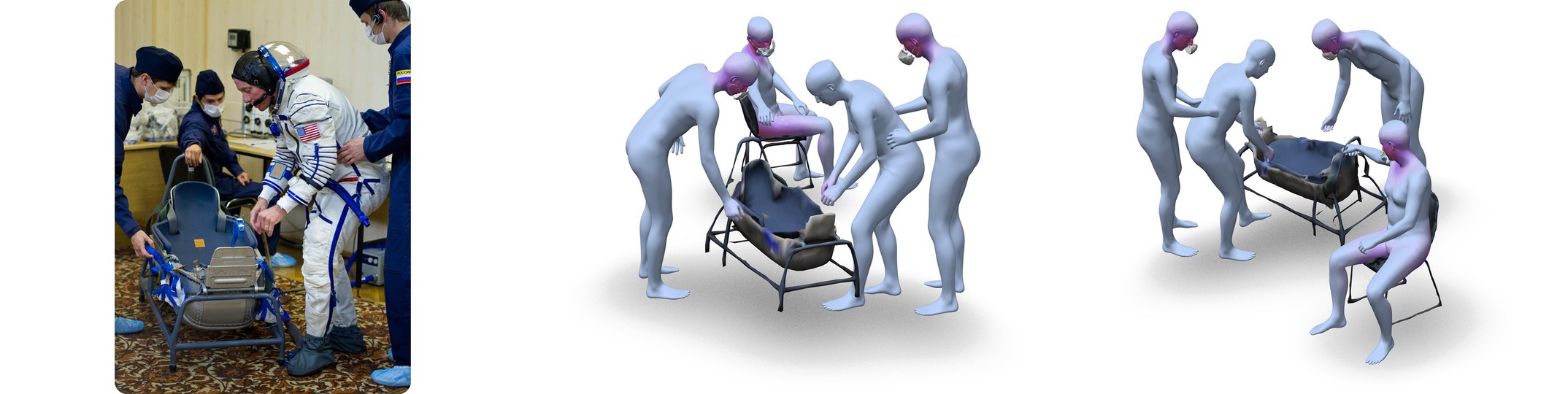}{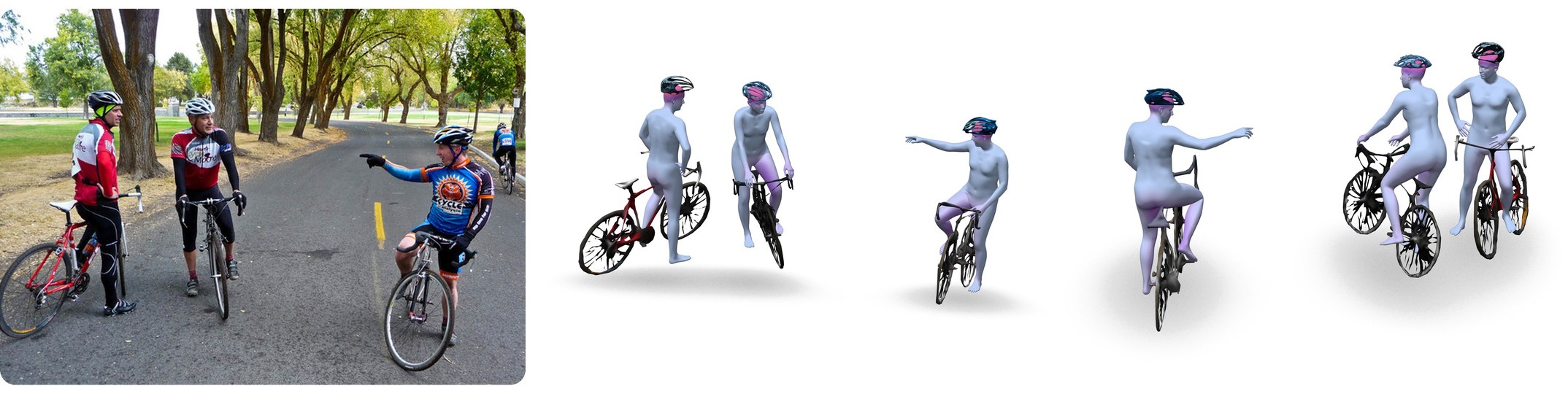}
    \caption{\textbf{In-the-wild multi-person scenes.}
        \ours on HICO-DET~\cite{hico_det} test images, which are neither in \oursdata nor in any benchmark we evaluate on.
        Every human-object pair is reconstructed independently and the pairs are merged into one scene (\cref{ssec:supp_full_scene}); humans are colored by the predicted human-object distance field.
        For better visibility, the camera view is raised by 10$^\circ$ about the scene center.}
    \label{fig:supp_wild}
\end{figure*}

\subsection{\oursdata}
    \Cref{fig:supp_hoigen} shows \ours on validation images of \oursdata. For images with multiple humans or objects, our model sees one human-object pair at a time; the pairs are merged as described in \cref{ssec:supp_full_scene}.
    \begin{figure*}[p]
    \centering
    \newlength{\hoigenw}\setlength{\hoigenw}{0.485\linewidth}
    \newcommand{\hoigentitle}[2]{\parbox[b]{#1\hoigenw}{\centering\footnotesize #2\par\nointerlineskip\vspace{1.5pt}\rule{0.2\linewidth}{0.4pt}}}
    \newcommand{\hoigenheader}{\hoigentitle{0.33520}{Input}\hspace{0.01117\hoigenw}\hoigentitle{0.32123}{Camera view}\hspace{0.01117\hoigenw}\hoigentitle{0.32123}{Rotated view}}
    \newcommand{\hoigenpair}[2]{\includegraphics[width=\hoigenw]{fig/supp_hoigen/#1.jpg}\hfill\includegraphics[width=\hoigenw]{fig/supp_hoigen/#2.jpg}\par\vspace{3pt}}
    \noindent\hoigenheader\hfill\hoigenheader\par\vspace{3pt}
    \hoigenpair{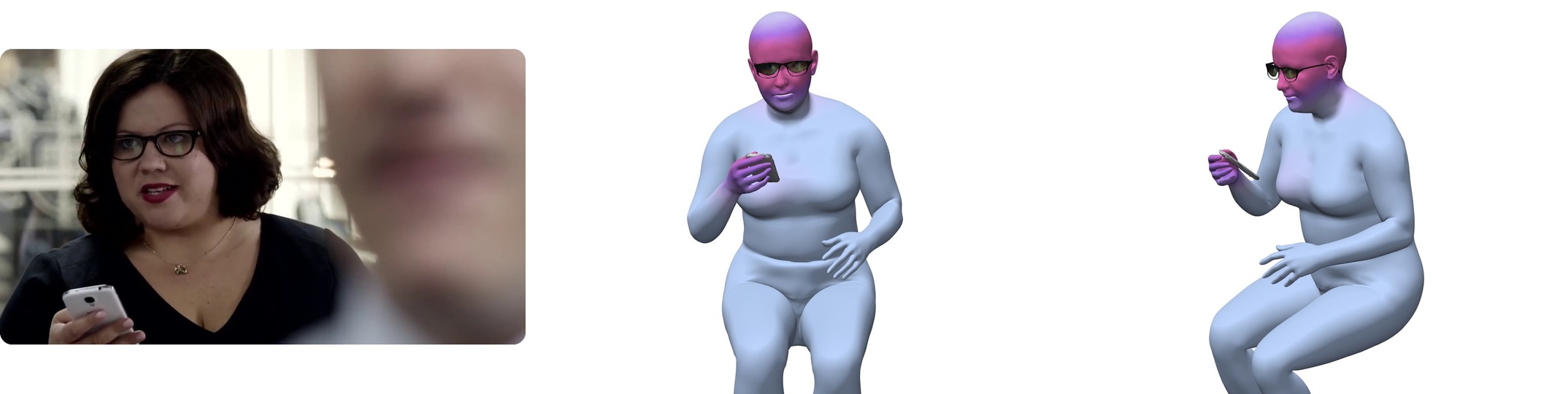}{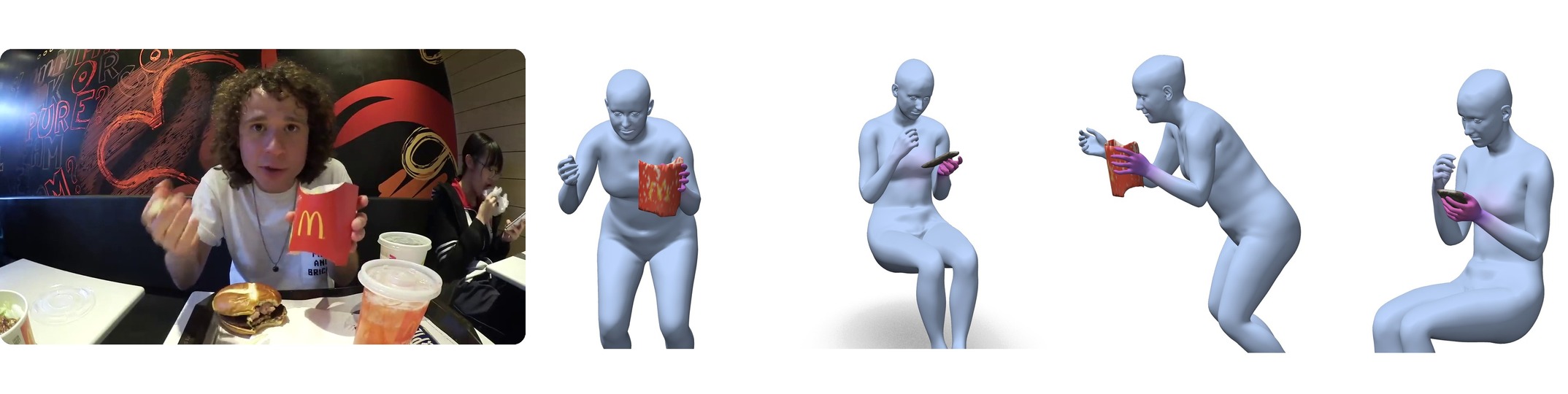}
    \hoigenpair{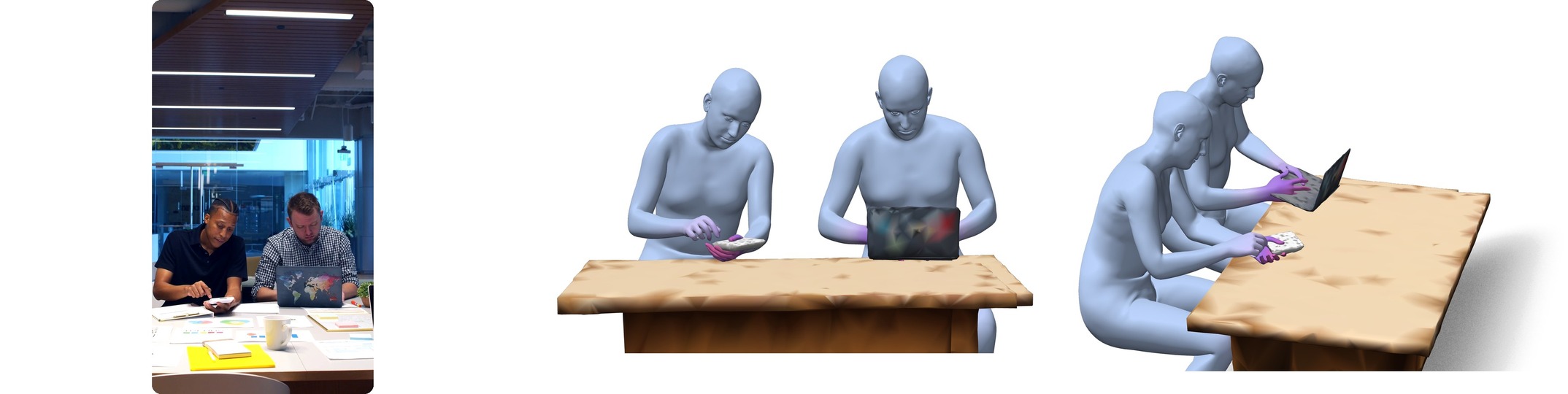}{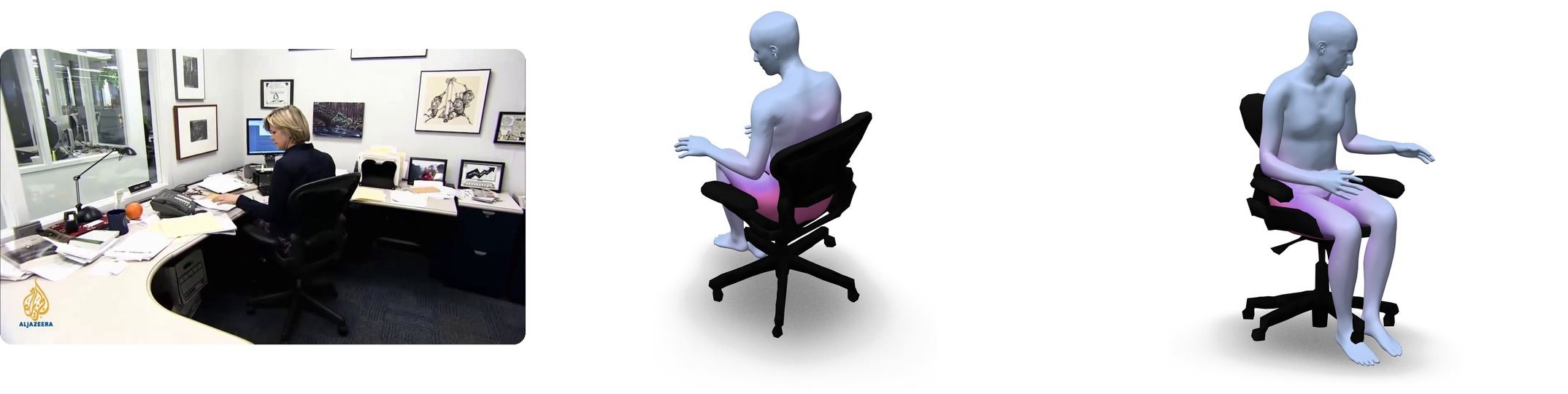}
    \hoigenpair{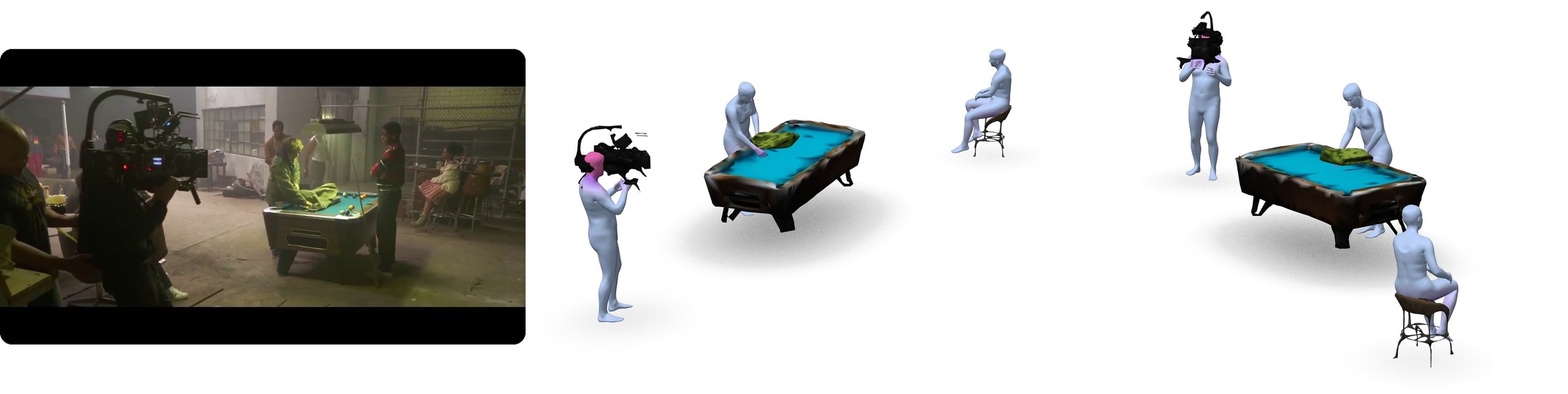}{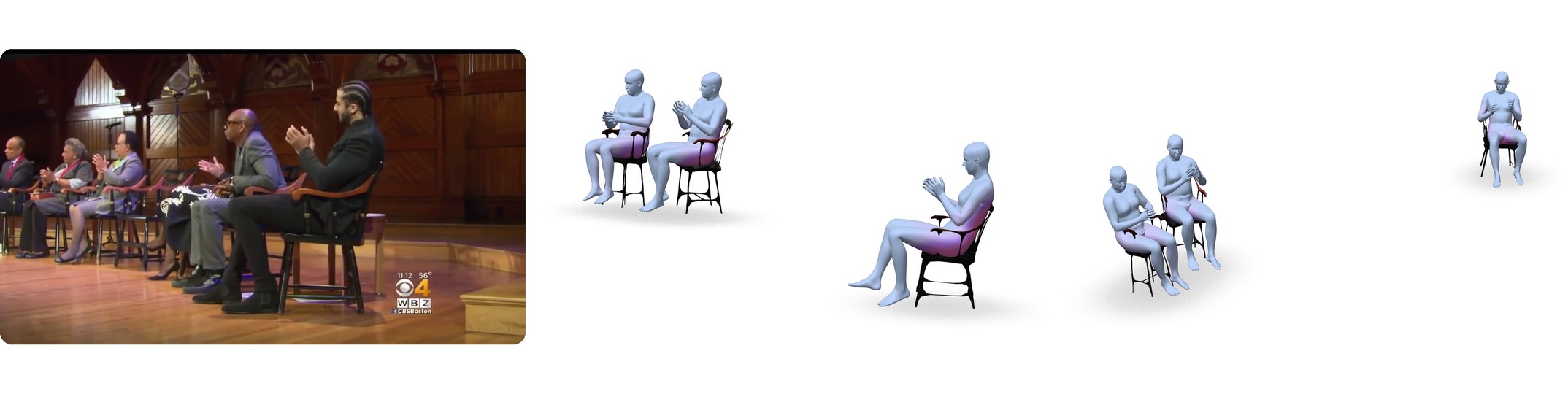}
    \hoigenpair{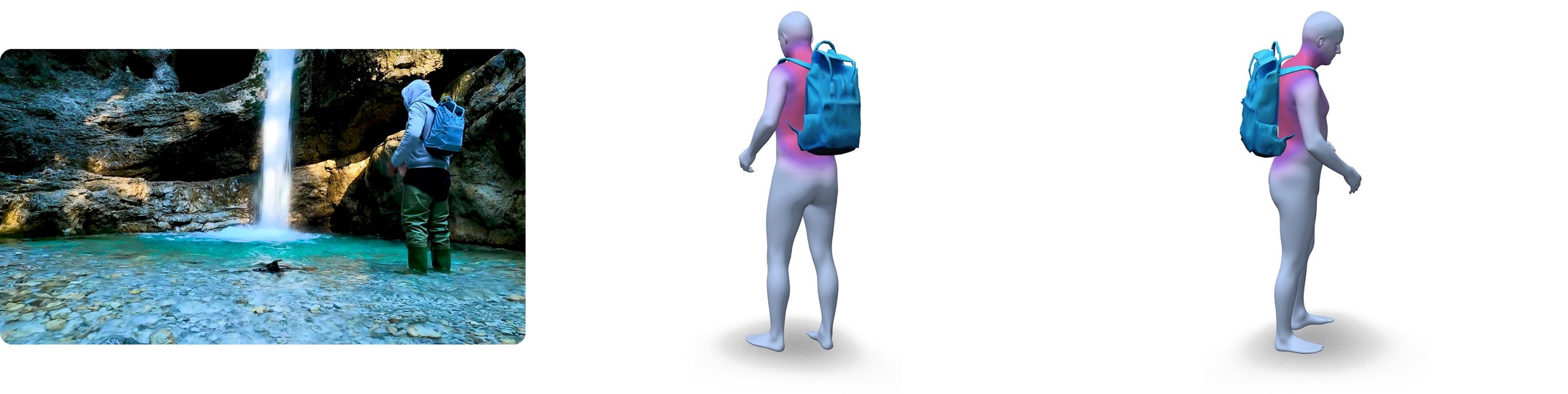}{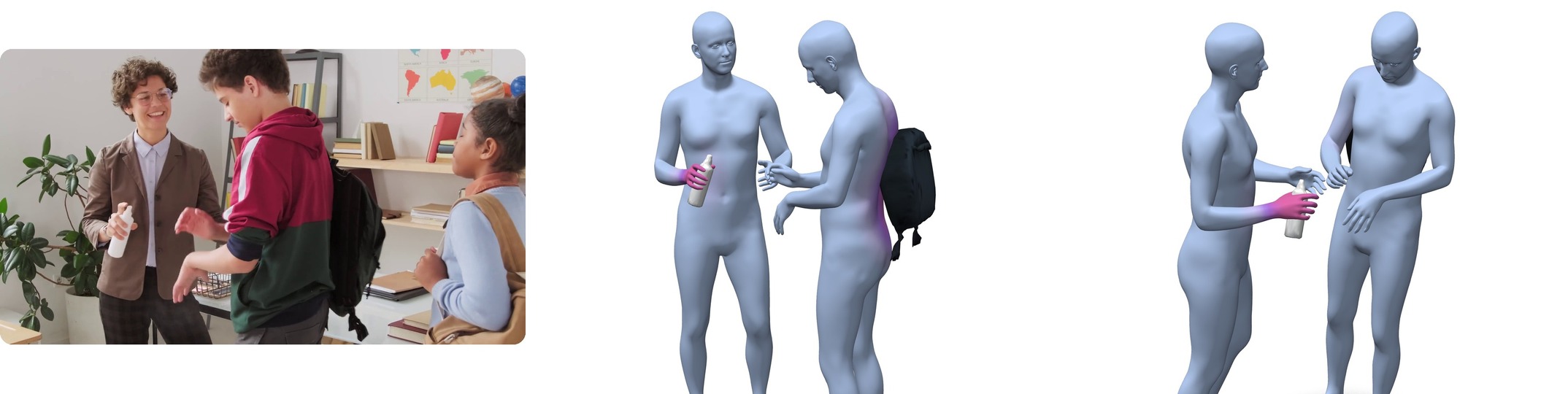}
    \hoigenpair{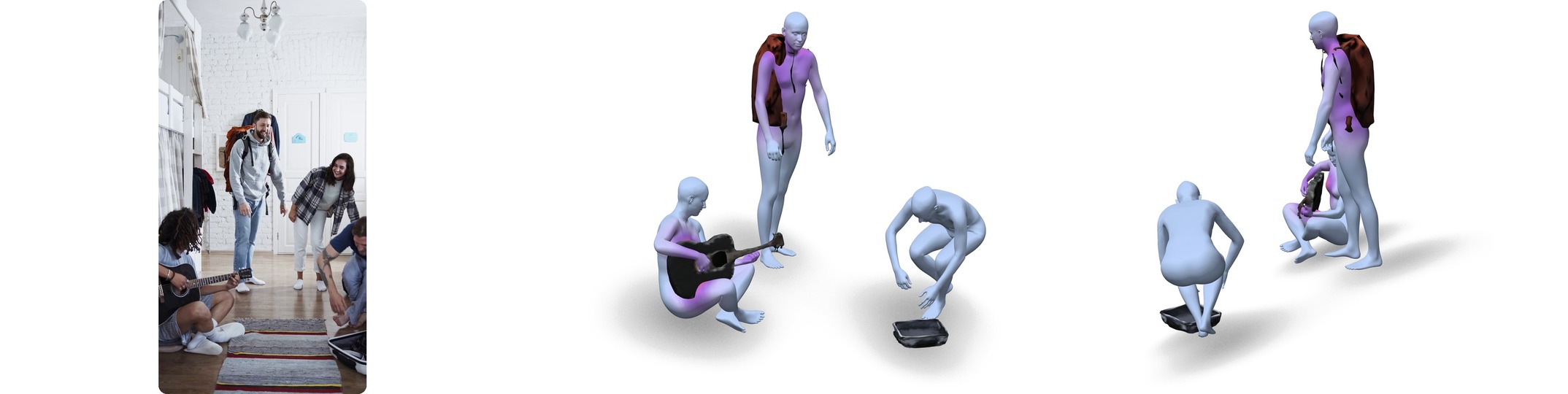}{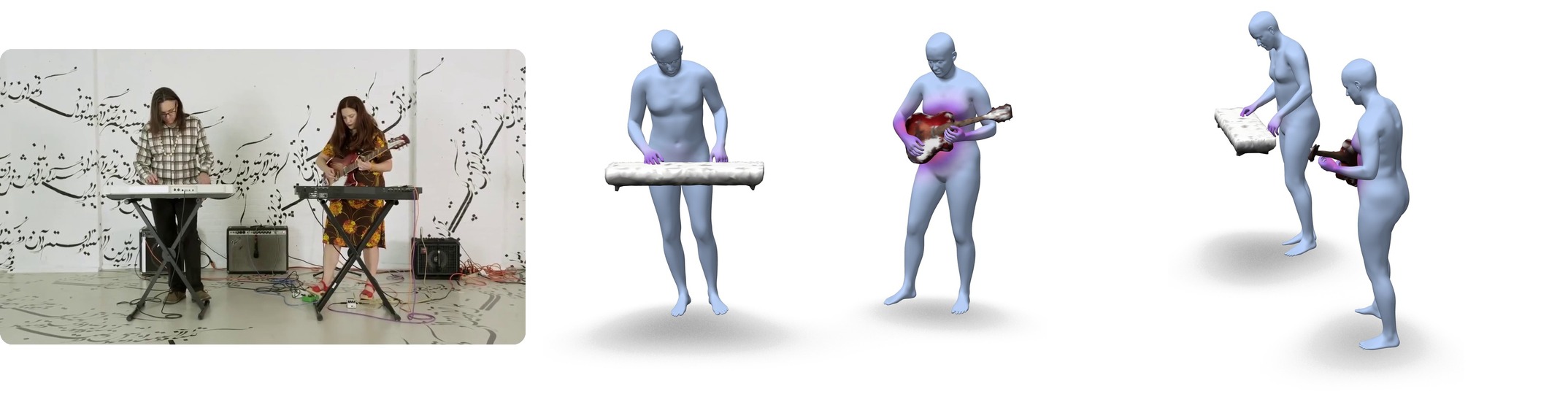}
    \hoigenpair{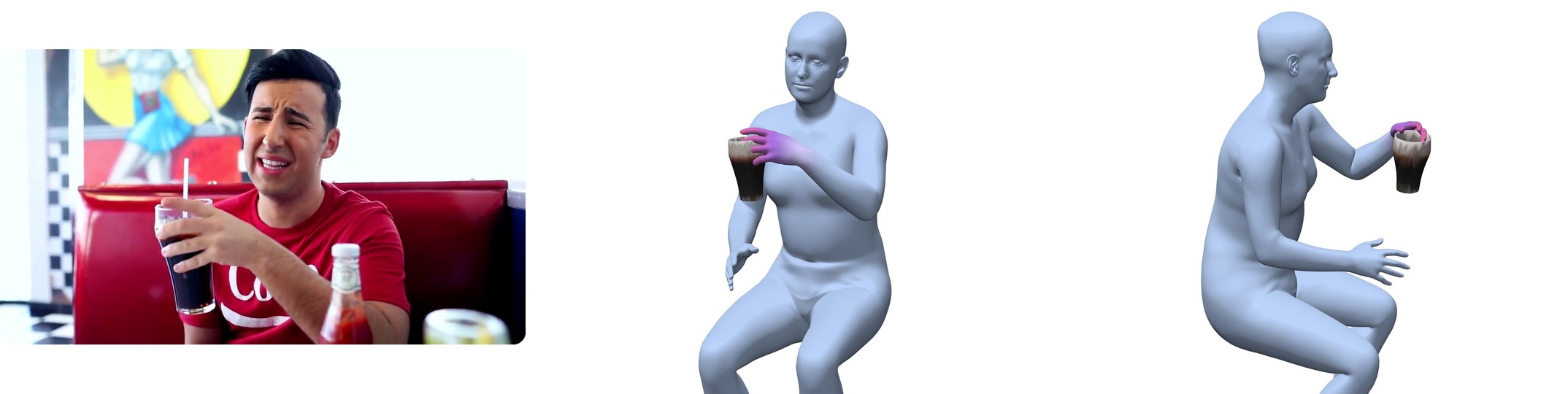}{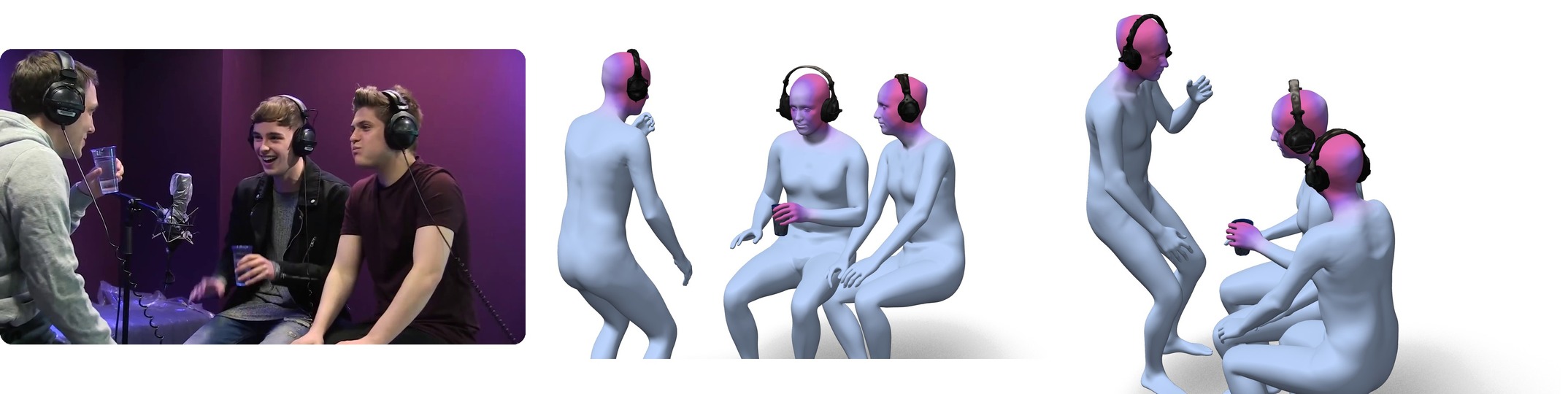}
    \hoigenpair{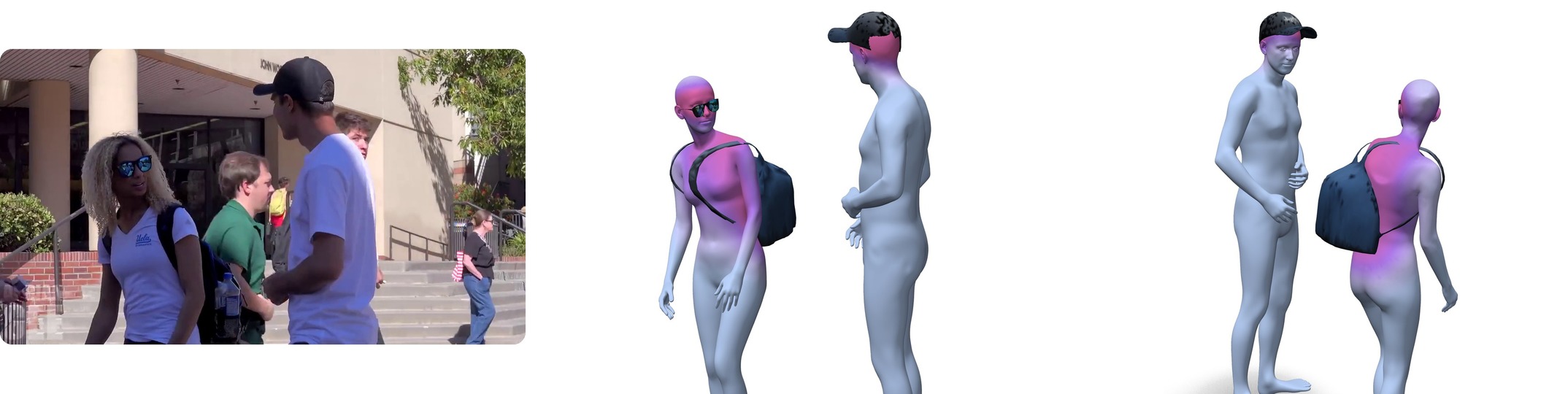}{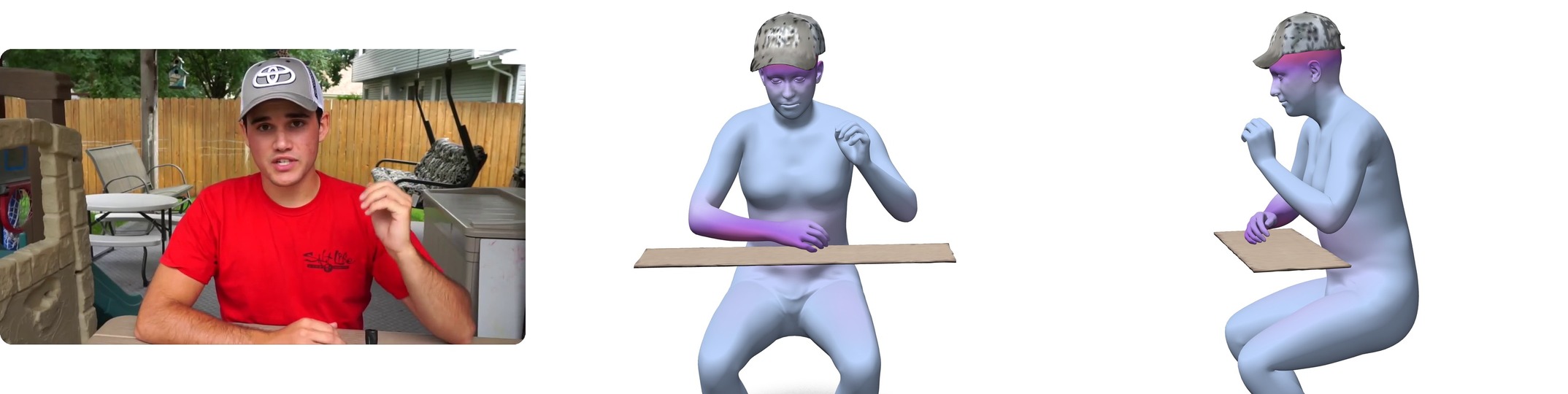}
    \hoigenpair{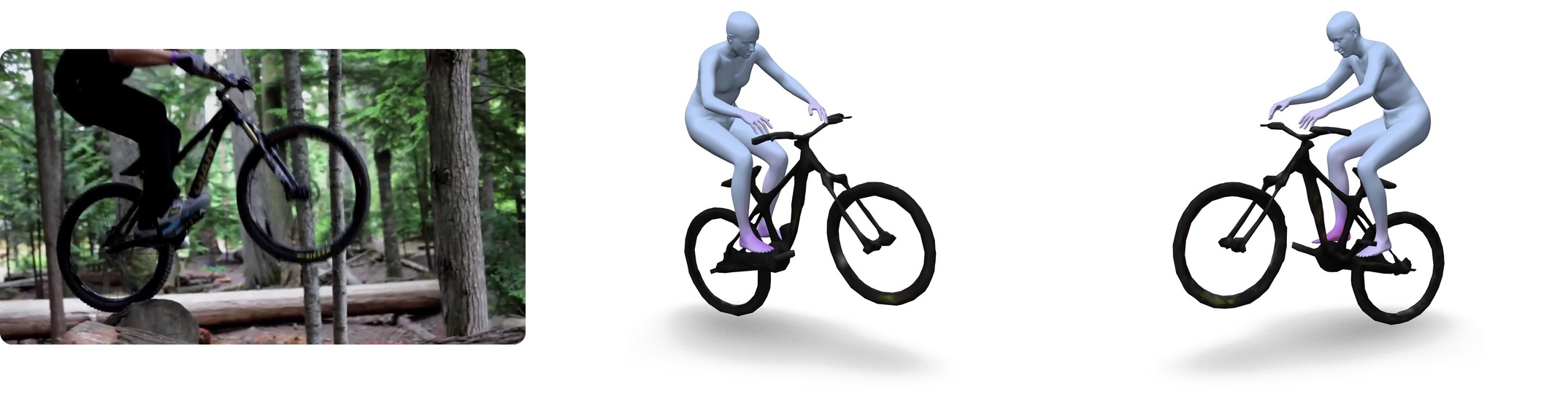}{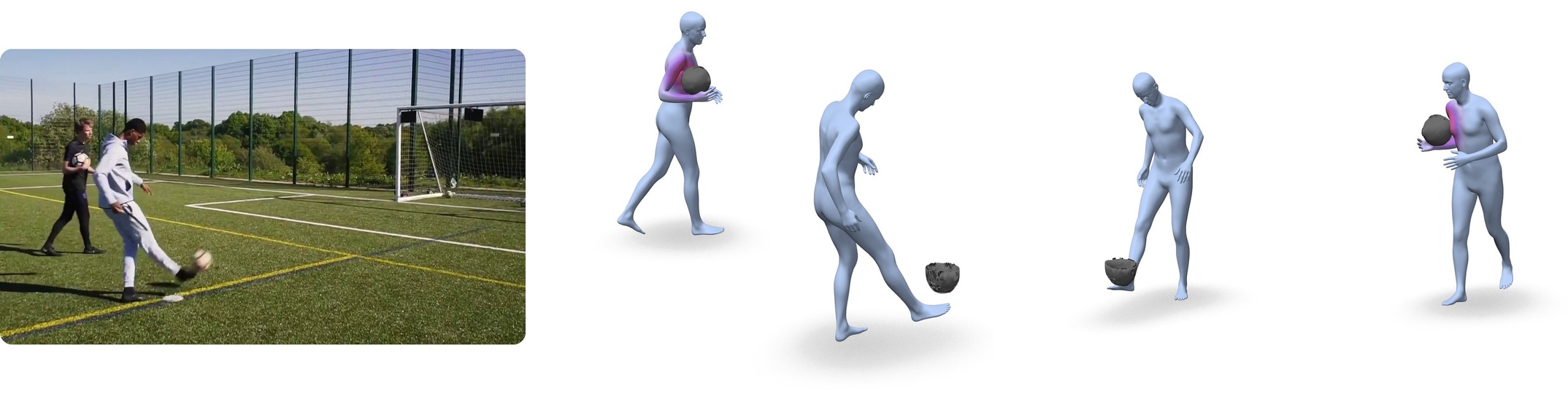}
    \hoigenpair{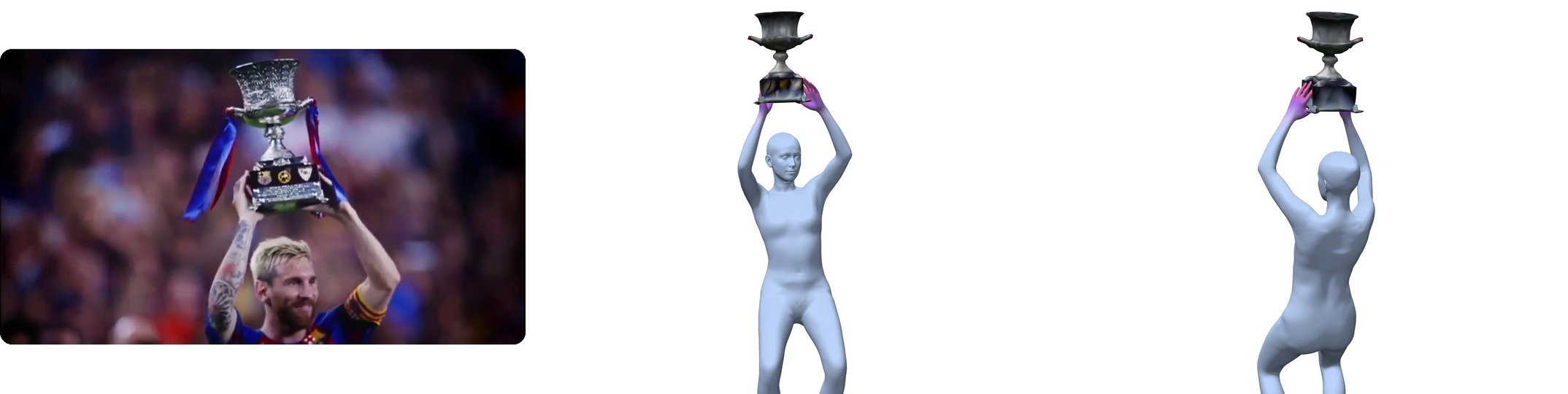}{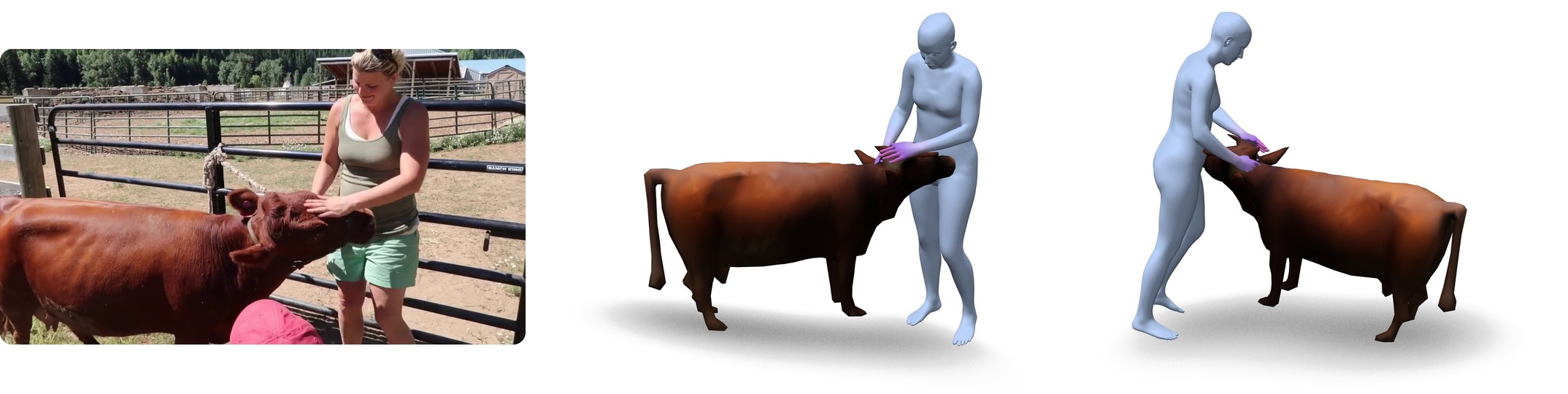}
    \caption{\textbf{Results on \oursdata validation images.}
        \ours on validation images of \oursdata whose source videos have no clip in the training split.
        Every human-object pair is reconstructed independently and the pairs are merged into one scene (\cref{ssec:supp_full_scene}); humans are colored by the predicted human-object distance field.
        For some close-up and seated scenes, the renders are cropped below the knees for better visibility.}
    \label{fig:supp_hoigen}
\end{figure*}

\subsection{BEHAVE}
    \Cref{fig:supp_behave} shows \ours fine-tuned on BEHAVE (\cref{ssec:supp_behave}) and the ground truth on one test frame per object.
    \begin{figure*}
    \centering
    \newlength{\bhw}\setlength{\bhw}{0.395\linewidth}
    \newlength{\bhgap}\setlength{\bhgap}{0.03\linewidth}
    \newcommand{\bhtitle}[2]{\parbox[b]{#1\bhw}{\centering\footnotesize #2\par\nointerlineskip\vspace{1.5pt}\rule{0.25\linewidth}{0.4pt}}}
    \newcommand{\bhheader}{\bhtitle{0.27815}{Input}\hspace{0.01391\bhw}\bhtitle{0.34702}{Ground truth}\hspace{0.01391\bhw}\bhtitle{0.34702}{\ourstable[ours]}}
    \makebox[\linewidth]{\bhheader\hspace{\bhgap}\bhheader}\par\vspace{3pt}
    \makebox[\linewidth]{\includegraphics[width=\bhw]{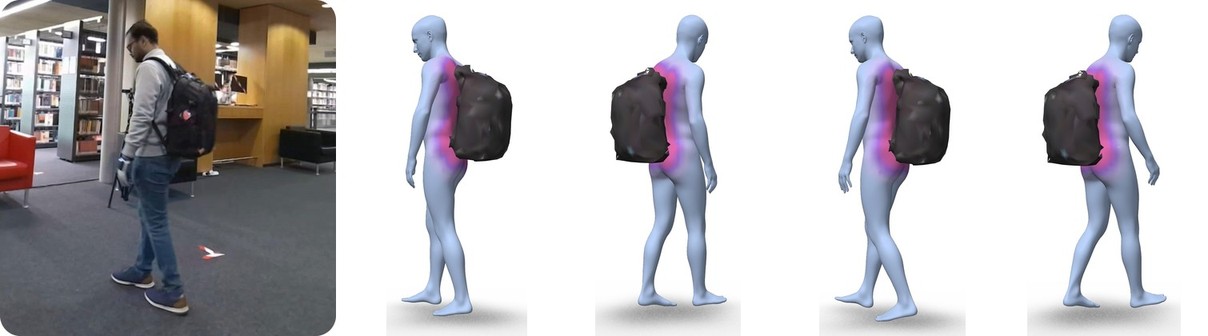}\hspace{\bhgap}\includegraphics[width=\bhw]{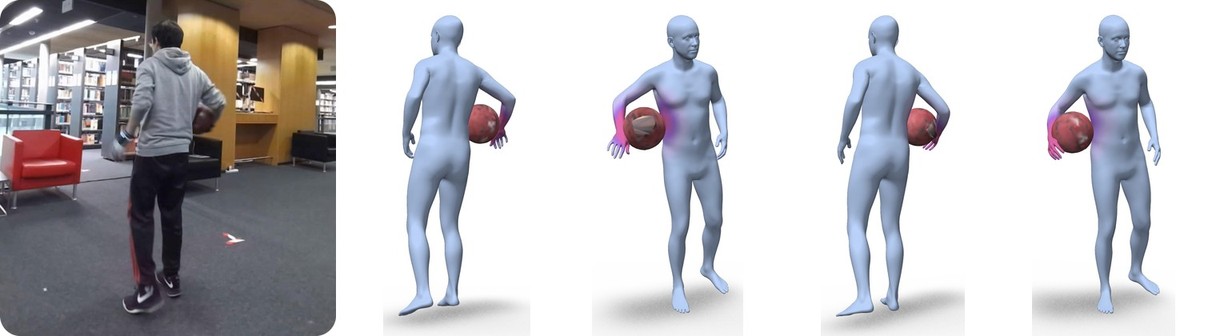}}\par\vspace{3pt}
    \makebox[\linewidth]{\includegraphics[width=\bhw]{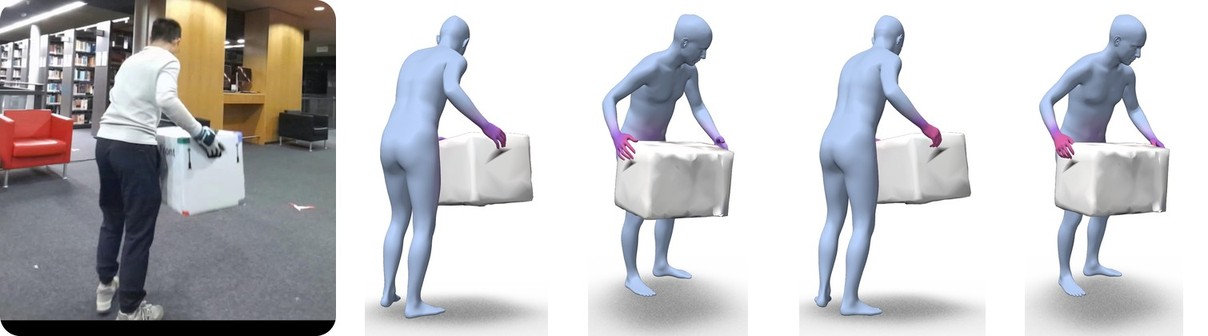}\hspace{\bhgap}\includegraphics[width=\bhw]{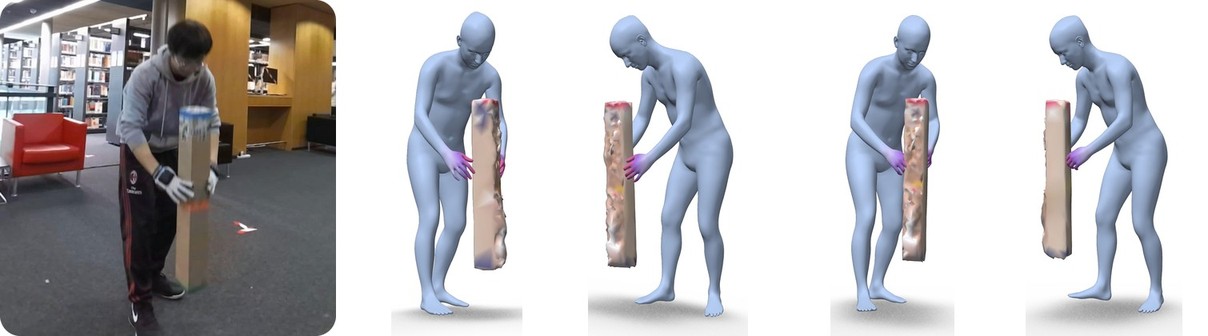}}\par\vspace{3pt}
    \makebox[\linewidth]{\includegraphics[width=\bhw]{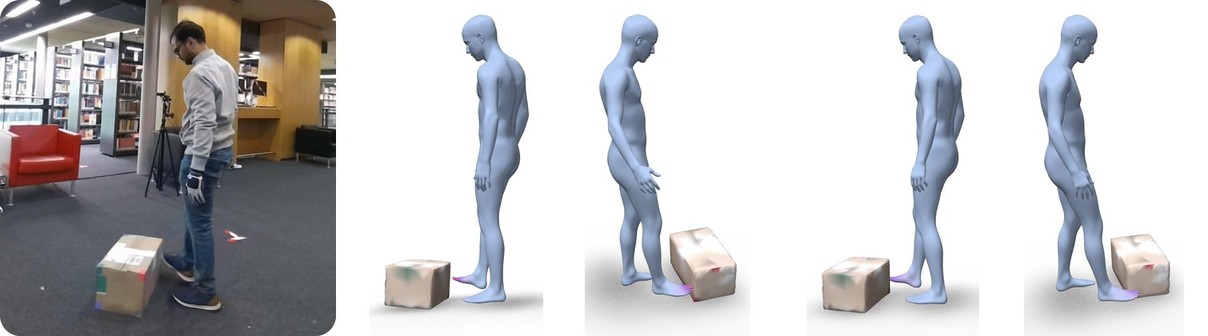}\hspace{\bhgap}\includegraphics[width=\bhw]{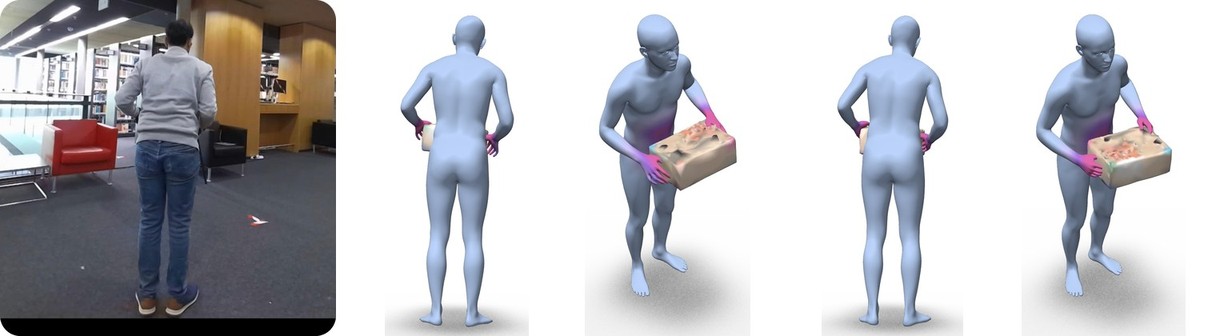}}\par\vspace{3pt}
    \makebox[\linewidth]{\includegraphics[width=\bhw]{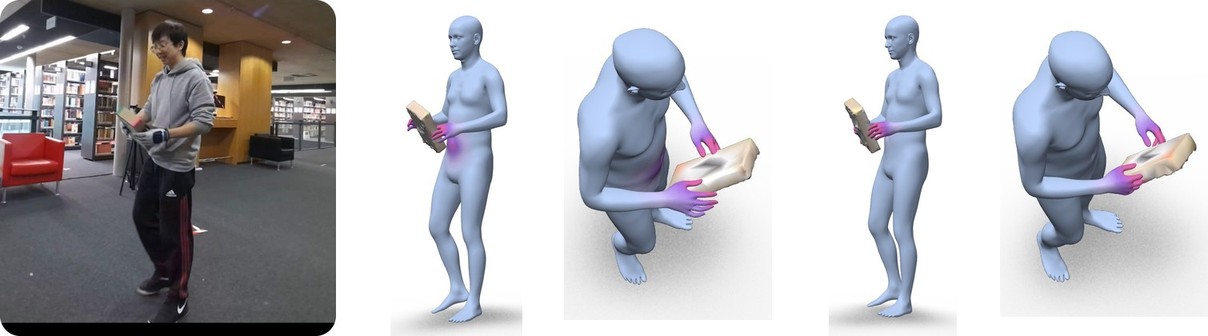}\hspace{\bhgap}\includegraphics[width=\bhw]{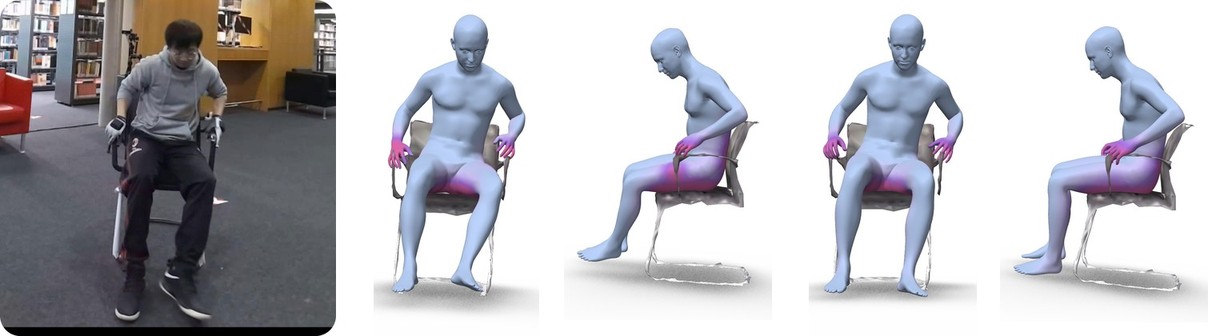}}\par\vspace{3pt}
    \makebox[\linewidth]{\includegraphics[width=\bhw]{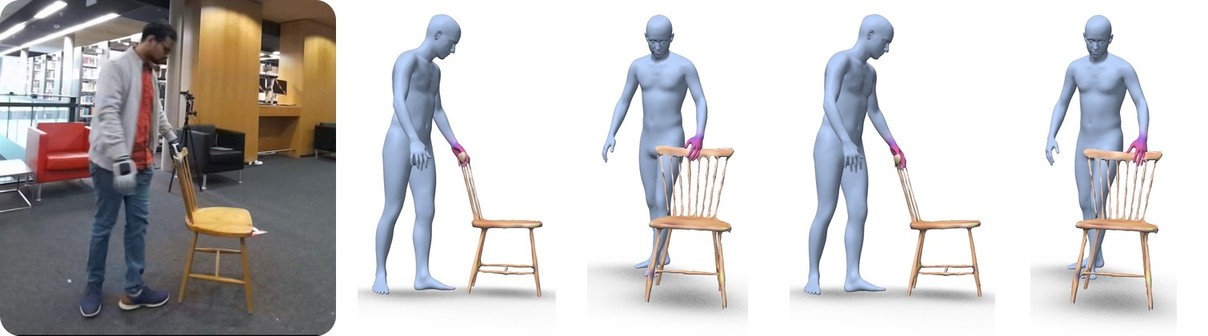}\hspace{\bhgap}\includegraphics[width=\bhw]{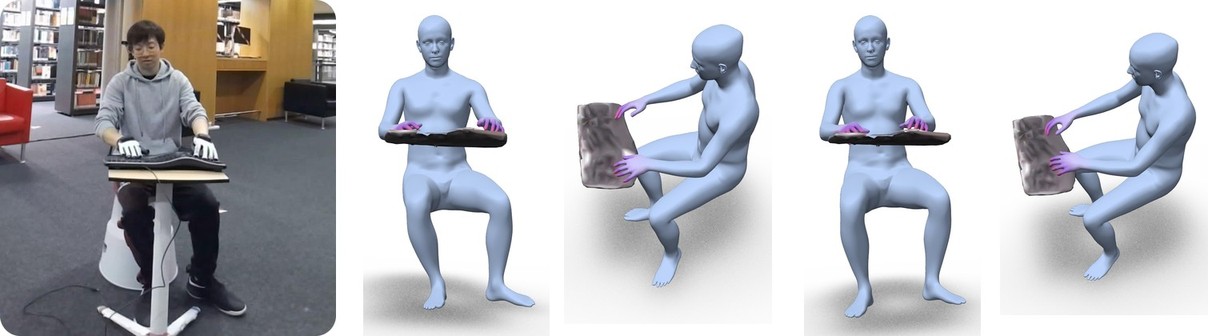}}\par\vspace{3pt}
    \makebox[\linewidth]{\includegraphics[width=\bhw]{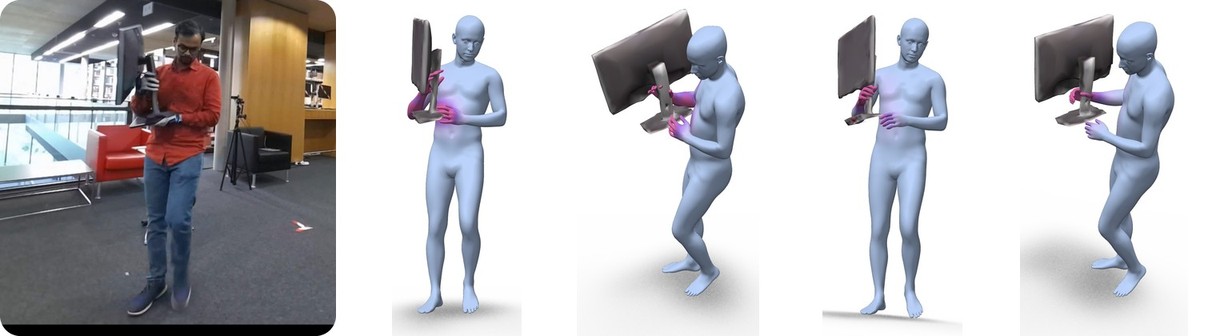}\hspace{\bhgap}\includegraphics[width=\bhw]{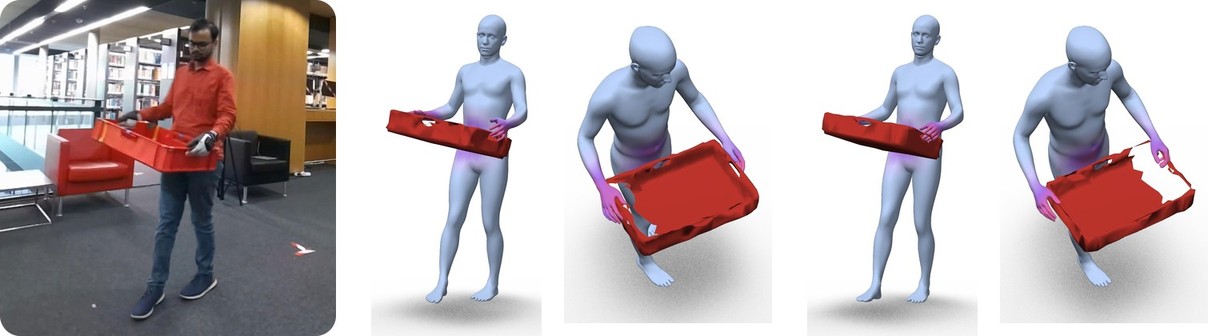}}\par\vspace{3pt}
    \makebox[\linewidth]{\includegraphics[width=\bhw]{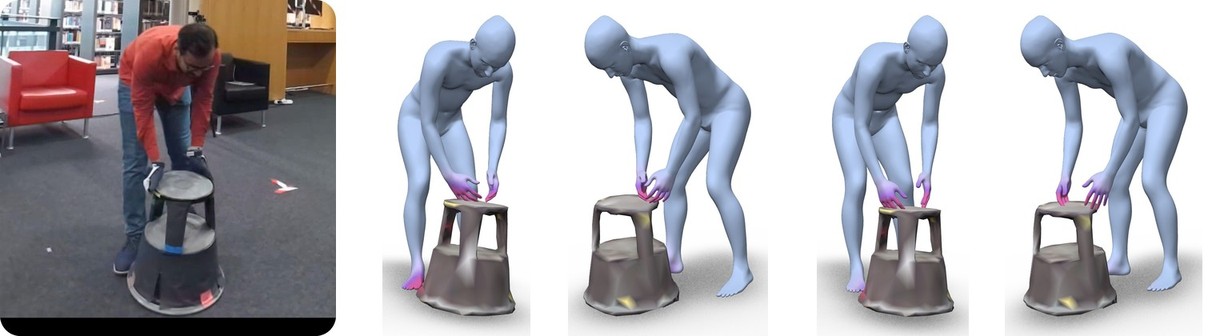}\hspace{\bhgap}\includegraphics[width=\bhw]{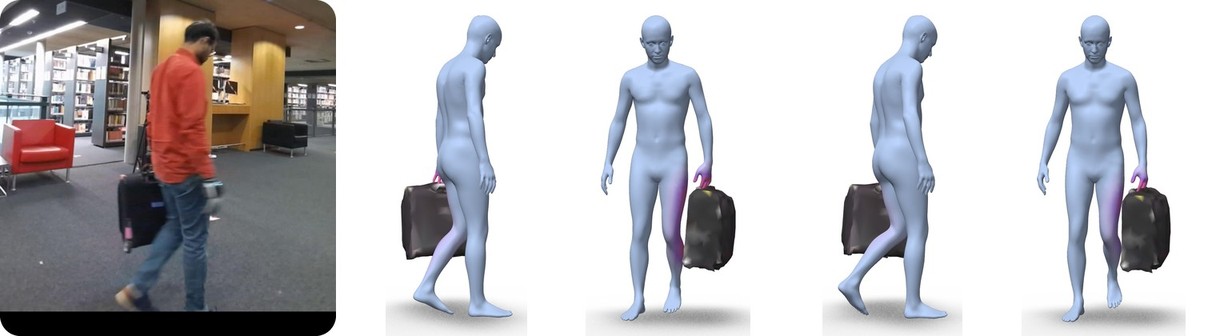}}\par\vspace{3pt}
    \makebox[\linewidth]{\includegraphics[width=\bhw]{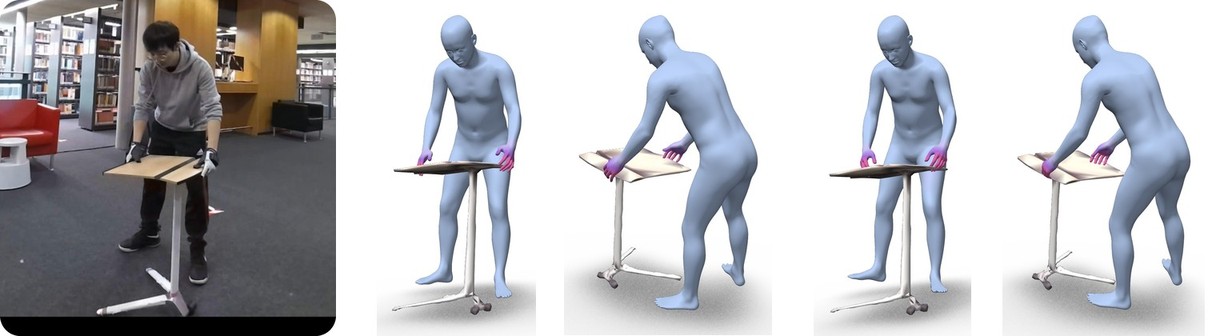}\hspace{\bhgap}\includegraphics[width=\bhw]{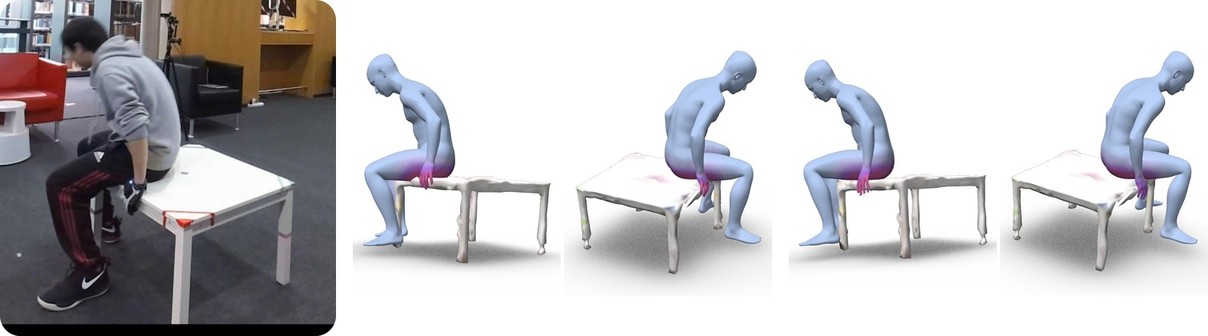}}\par\vspace{3pt}
    \makebox[\linewidth]{\includegraphics[width=\bhw]{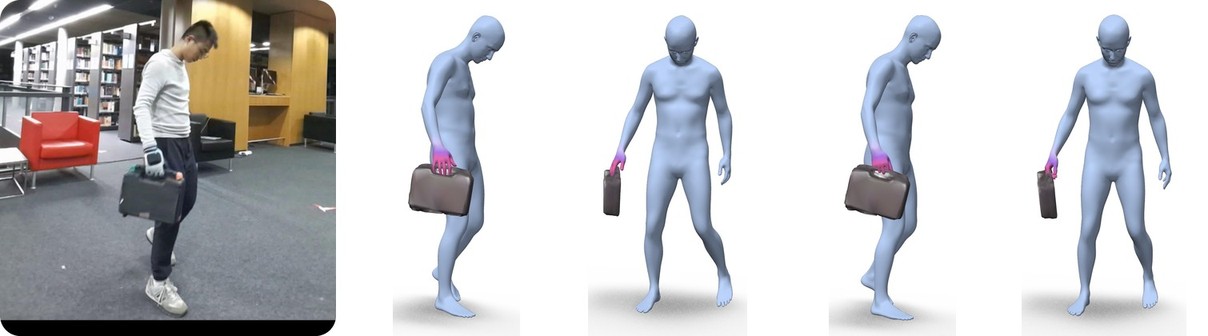}\hspace{\bhgap}\includegraphics[width=\bhw]{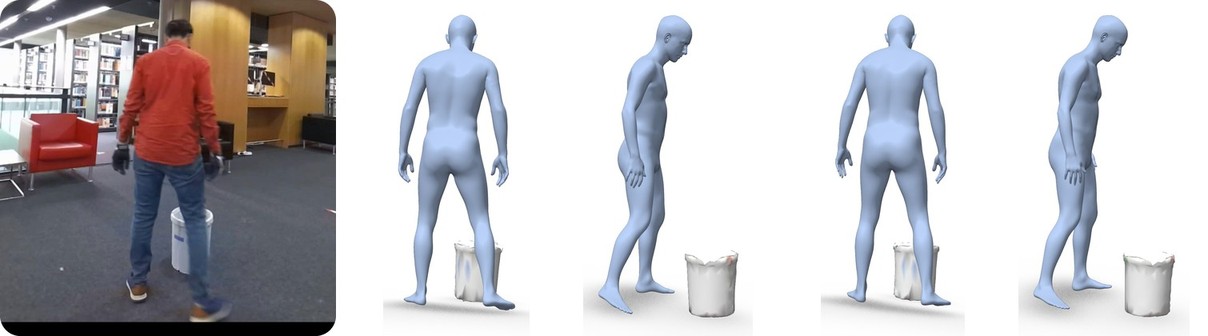}}\par\vspace{3pt}
    \makebox[\linewidth]{\includegraphics[width=\bhw]{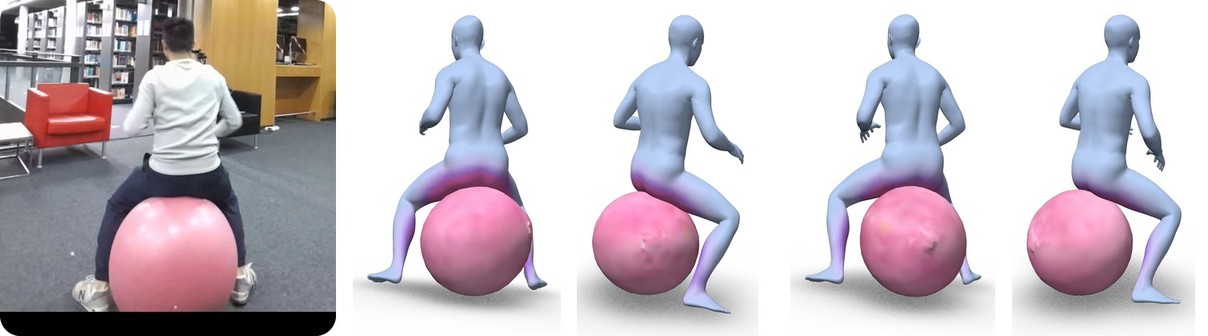}\hspace{\bhgap}\includegraphics[width=\bhw]{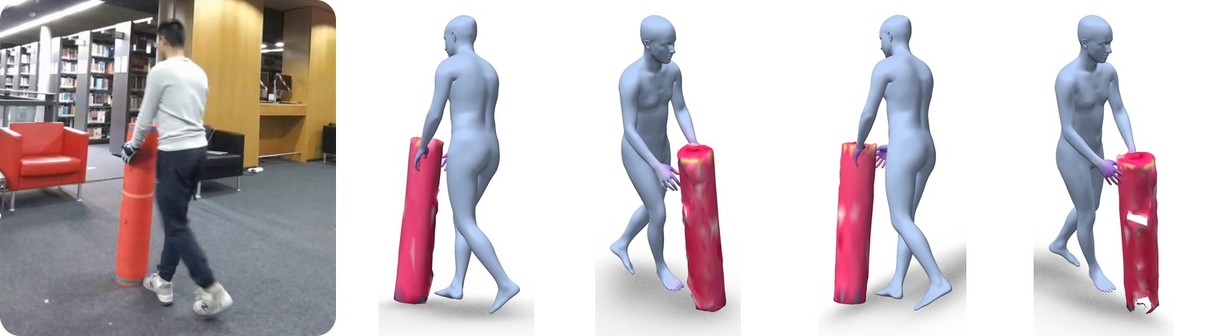}}\par\vspace{3pt}
    \caption{\textbf{Results on BEHAVE.} \ours fine-tuned on BEHAVE (\appendixref{Tab.~3 of the main paper}{\cref{tab:behave_comparison}}), one test sequence frame per object. For the ground truth, each human vertex is colored by its distance to the closest point of the object; for \ours, by the predicted human-object distance field (\appendixref{Sec.~4.2 of the main paper}{\cref{ssec:method_distance}}), on the same color scale.}
    \label{fig:supp_behave}
\end{figure*}

\subsection{Dense contact estimation}
    \label{ssec:supp_contact_qual}
    \Cref{fig:supp_contacts} shows the per-vertex contacts that the probe of \cref{ssec:supp_contact_probe} predicts from the frozen features of \ours on DAMON and 3DIR test images (\appendixref{Tab.~4}{\cref{tab:contact_estimation}} of the main paper).
    Most DAMON examples also have contact on the feet, as DAMON annotates contact with supporting surfaces such as the ground, while 3DIR annotates only contact with the interacting object.
    \begin{figure*}[p]
    \centering
    \newlength{\ctw}\setlength{\ctw}{0.485\linewidth}
    \newlength{\ctgap}\setlength{\ctgap}{0.03\linewidth}
    \newcommand{\cttitle}[2]{\parbox[b]{#1\ctw}{\centering\footnotesize #2\par\nointerlineskip\vspace{1.5pt}\rule{0.25\linewidth}{0.4pt}}}
    \newcommand{\ctheader}{\cttitle{0.19531}{Input}\hspace{0.00293\ctw}\cttitle{0.39941}{Ground truth}\hspace{0.00293\ctw}\cttitle{0.39941}{\ourstable[ours]}}
    \makebox[\linewidth]{\parbox[b]{\ctw}{\centering\small DAMON}\hspace{\ctgap}\parbox[b]{\ctw}{\centering\small 3DIR}}\par\vspace{2pt}
    \makebox[\linewidth]{\ctheader\hspace{\ctgap}\ctheader}\par\vspace{3pt}
    \makebox[\linewidth]{\includegraphics[width=\ctw]{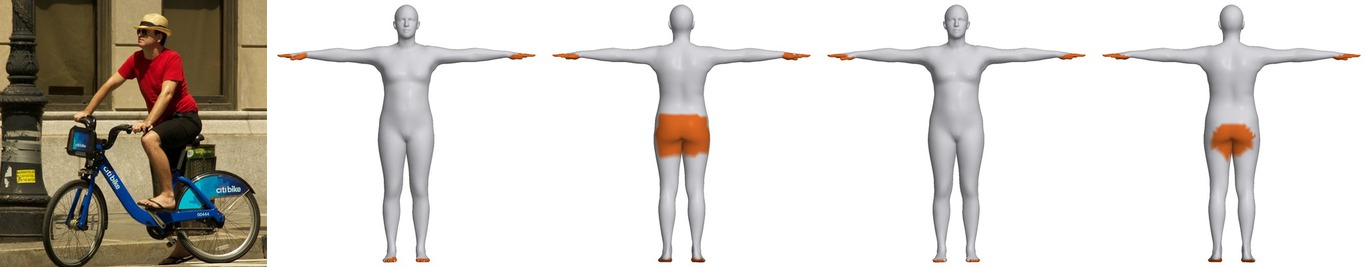}\hspace{\ctgap}\includegraphics[width=\ctw]{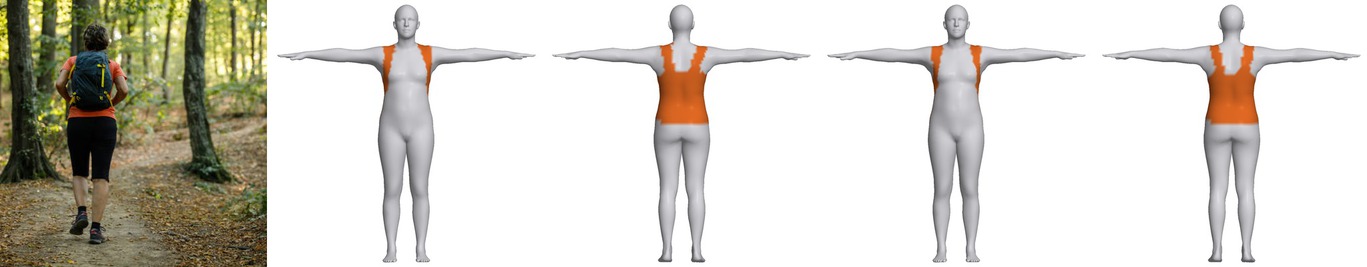}}\par\vspace{3pt}
    \makebox[\linewidth]{\includegraphics[width=\ctw]{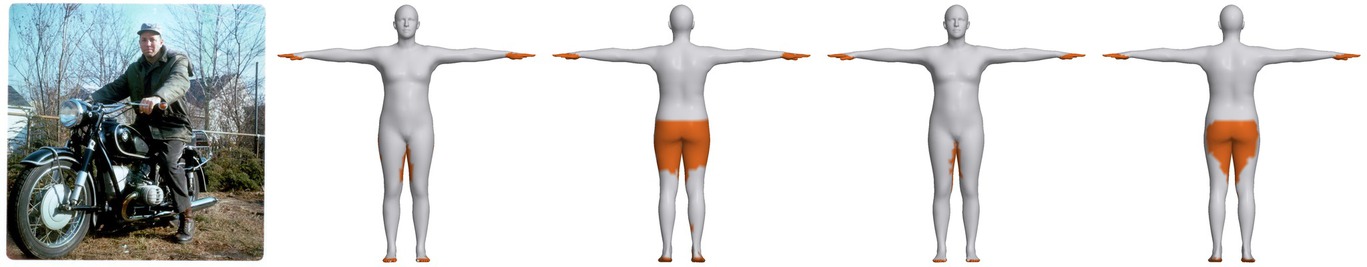}\hspace{\ctgap}\includegraphics[width=\ctw]{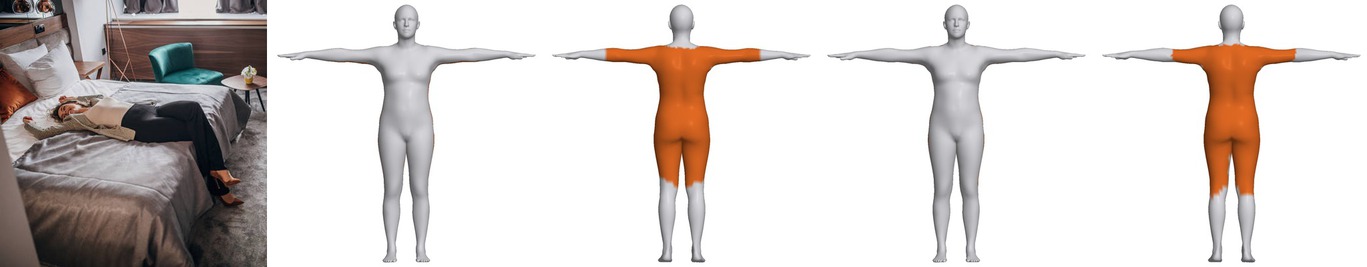}}\par\vspace{3pt}
    \makebox[\linewidth]{\includegraphics[width=\ctw]{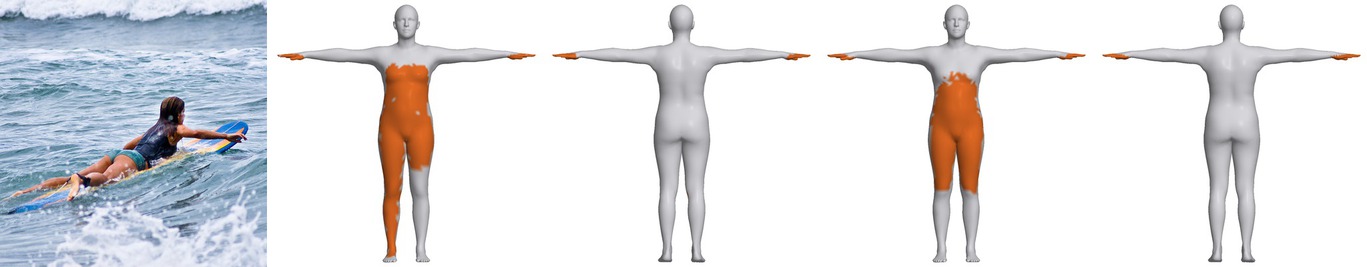}\hspace{\ctgap}\includegraphics[width=\ctw]{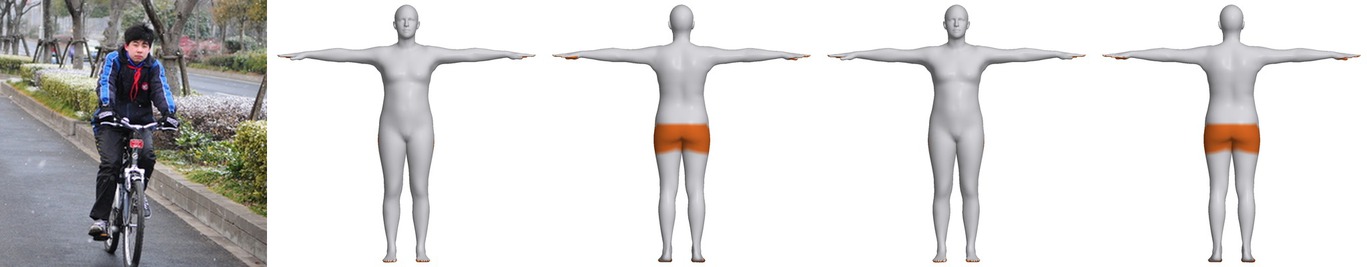}}\par\vspace{3pt}
    \makebox[\linewidth]{\includegraphics[width=\ctw]{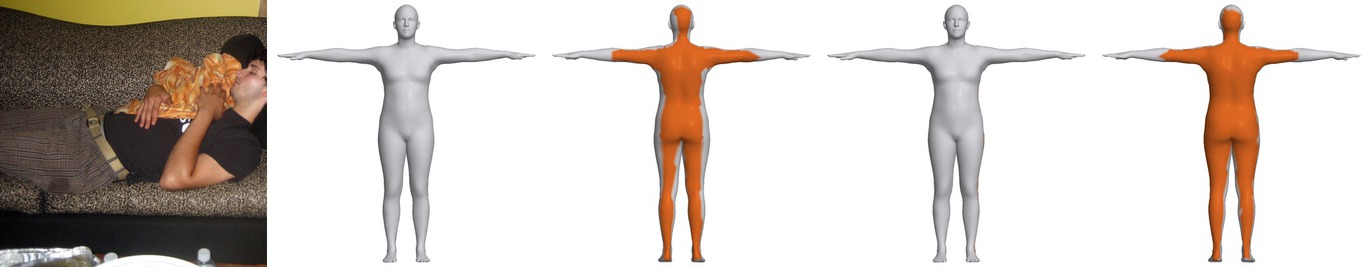}\hspace{\ctgap}\includegraphics[width=\ctw]{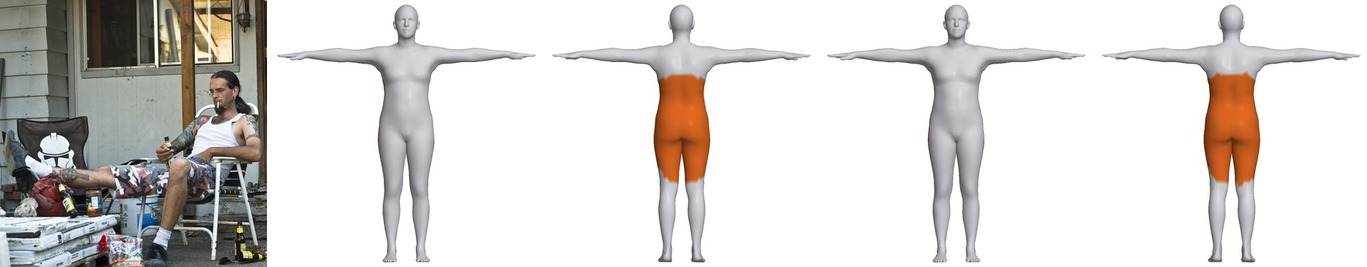}}\par\vspace{3pt}
    \makebox[\linewidth]{\includegraphics[width=\ctw]{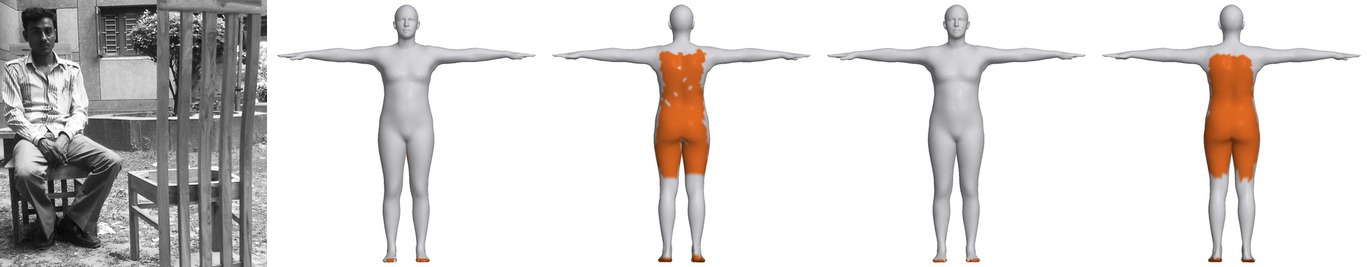}\hspace{\ctgap}\includegraphics[width=\ctw]{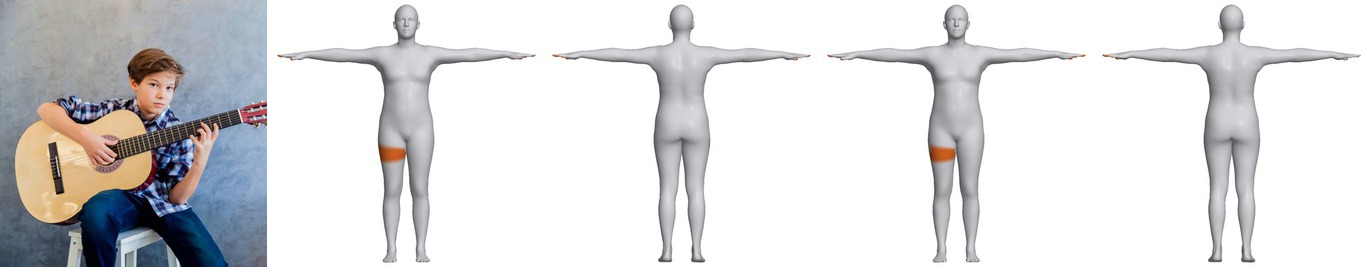}}\par\vspace{3pt}
    \makebox[\linewidth]{\includegraphics[width=\ctw]{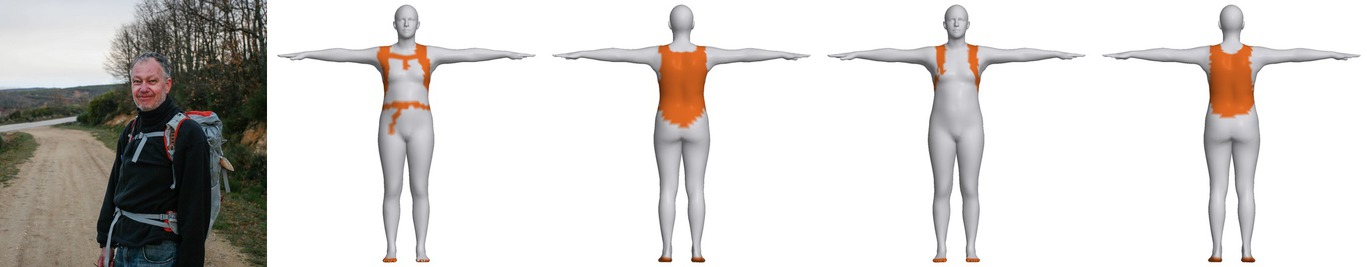}\hspace{\ctgap}\includegraphics[width=\ctw]{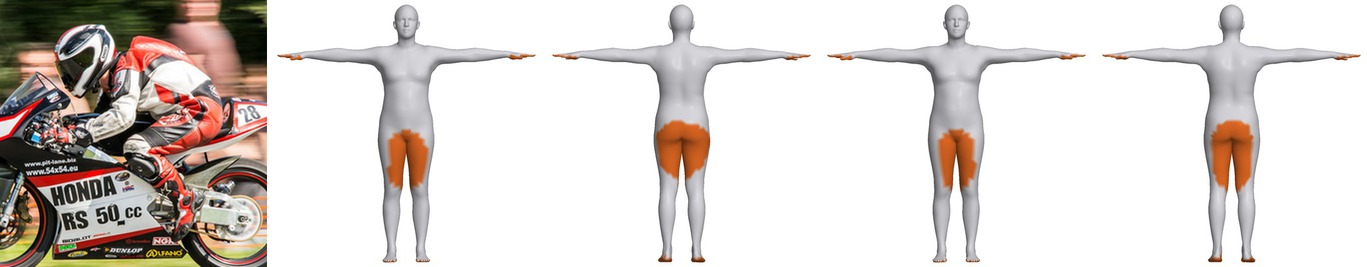}}\par\vspace{3pt}
    \makebox[\linewidth]{\includegraphics[width=\ctw]{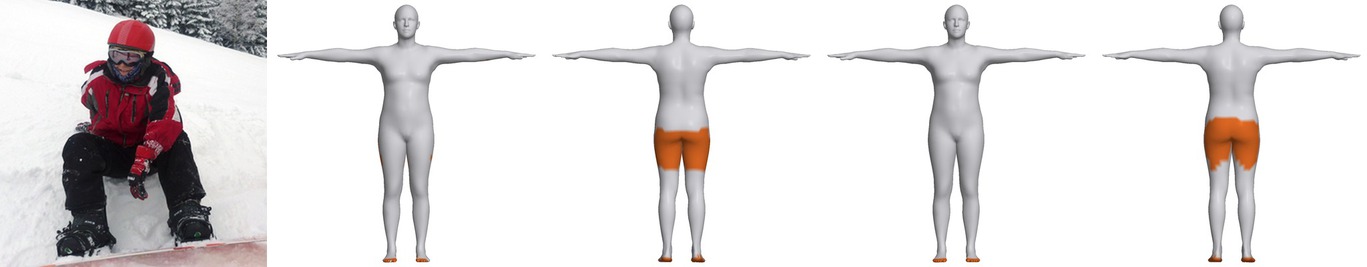}\hspace{\ctgap}\includegraphics[width=\ctw]{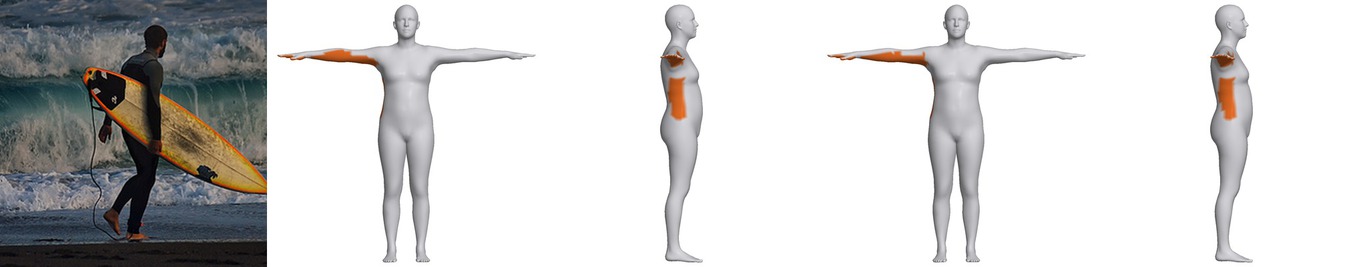}}\par\vspace{3pt}
    \makebox[\linewidth]{\includegraphics[width=\ctw]{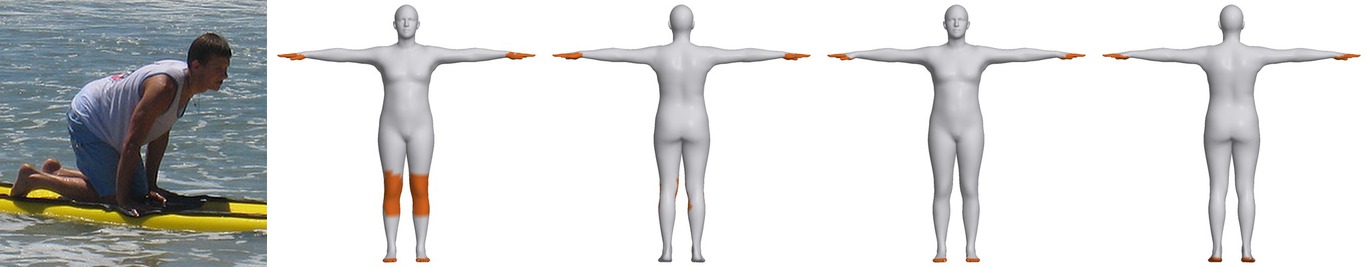}\hspace{\ctgap}\includegraphics[width=\ctw]{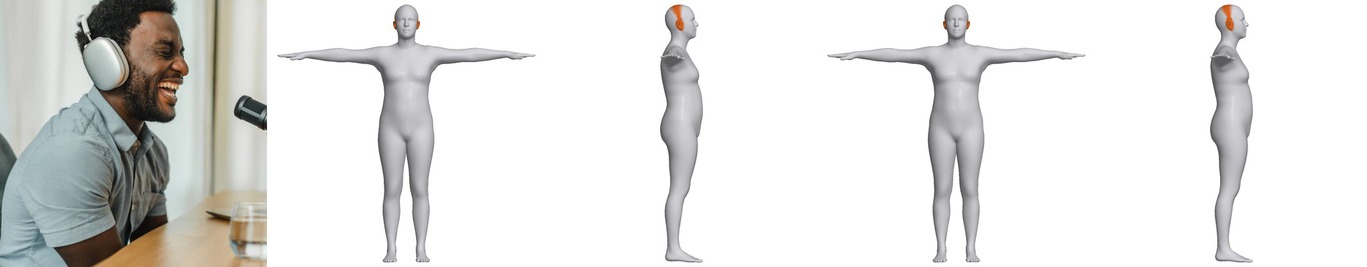}}\par\vspace{3pt}
    \makebox[\linewidth]{\includegraphics[width=\ctw]{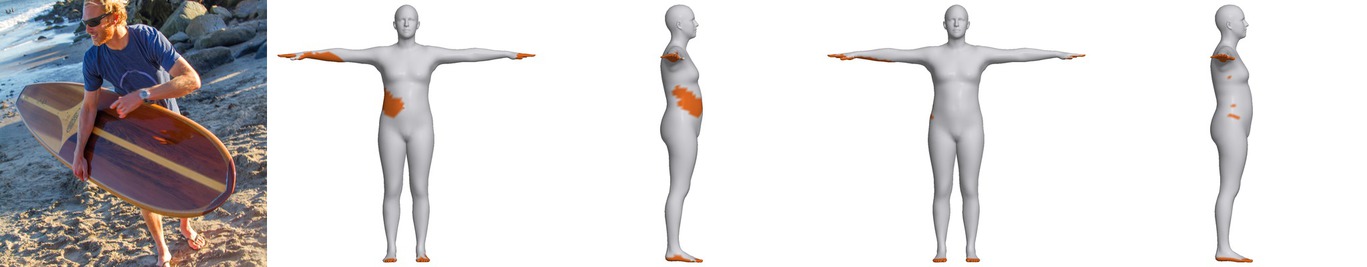}\hspace{\ctgap}\includegraphics[width=\ctw]{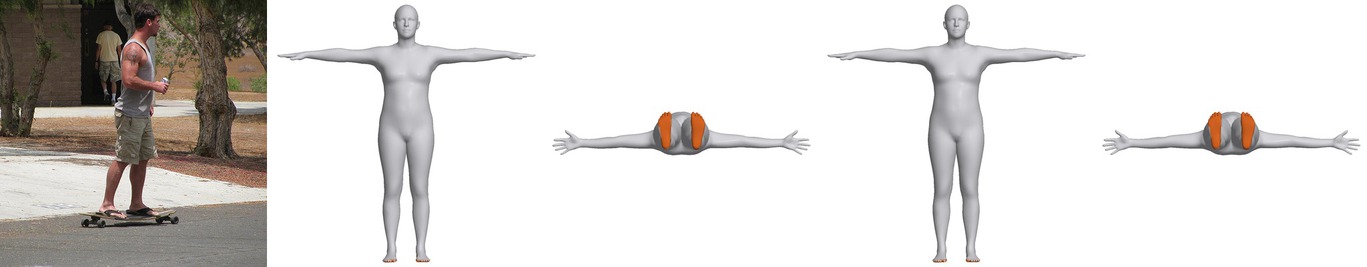}}\par\vspace{3pt}
    \makebox[\linewidth]{\includegraphics[width=\ctw]{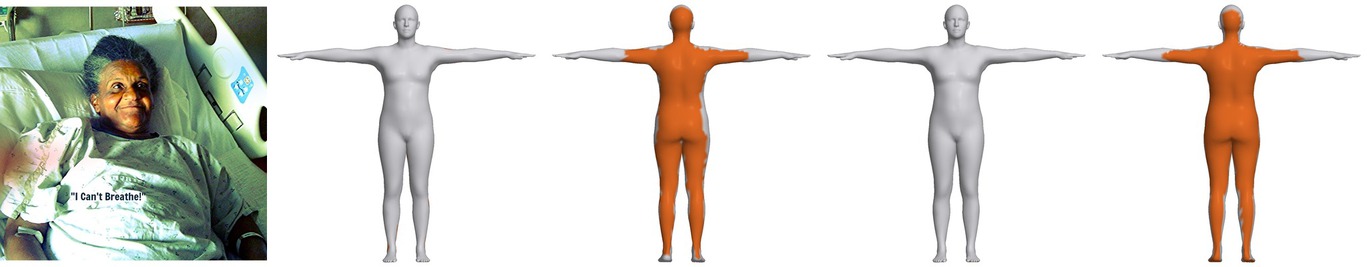}\hspace{\ctgap}\includegraphics[width=\ctw]{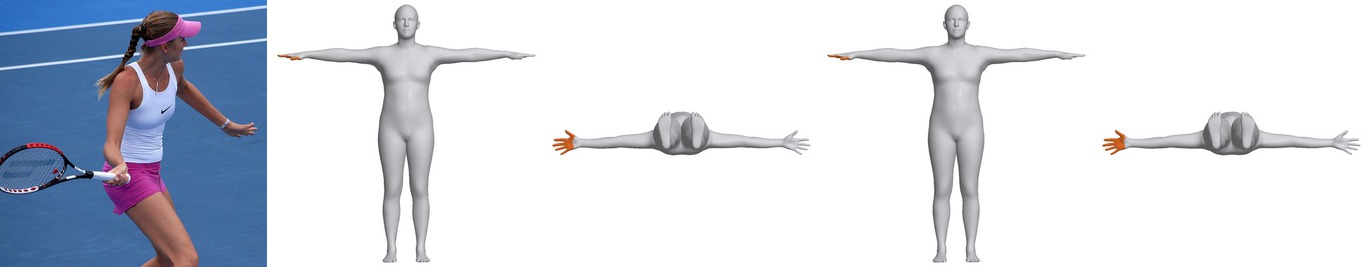}}\par\vspace{3pt}
    \caption{\textbf{Dense contact estimation on DAMON (left) and 3DIR (right).} Contacts predicted by the probe on the features of \ours (\cref{ssec:supp_contact_probe}), shown alongside the ground truth on the SMPL template in T-pose. We show front and back views, or side and bottom views where appropriate.}
    \label{fig:supp_contacts}
\end{figure*}

\subsection{Pseudo-labeling}
    \label{ssec:supp_pseudolabel_qual}
    \Cref{fig:supp_dataset} shows qualitative results of the pseudo-labeling pipeline on images from \oursdata, including samples with multiple interaction pairs.
    \begin{figure*}[p]
    \centering
    \newlength{\dsw}\setlength{\dsw}{0.325\linewidth}
    \newcommand{\dsrow}[3]{\noindent\includegraphics[width=\dsw]{fig/supp_dataset/#1.jpg}\hfill\includegraphics[width=\dsw]{fig/supp_dataset/#2.jpg}\hfill
        \includegraphics[width=\dsw]{fig/supp_dataset/#3.jpg}\par\vspace{6pt}}
    \dsrow{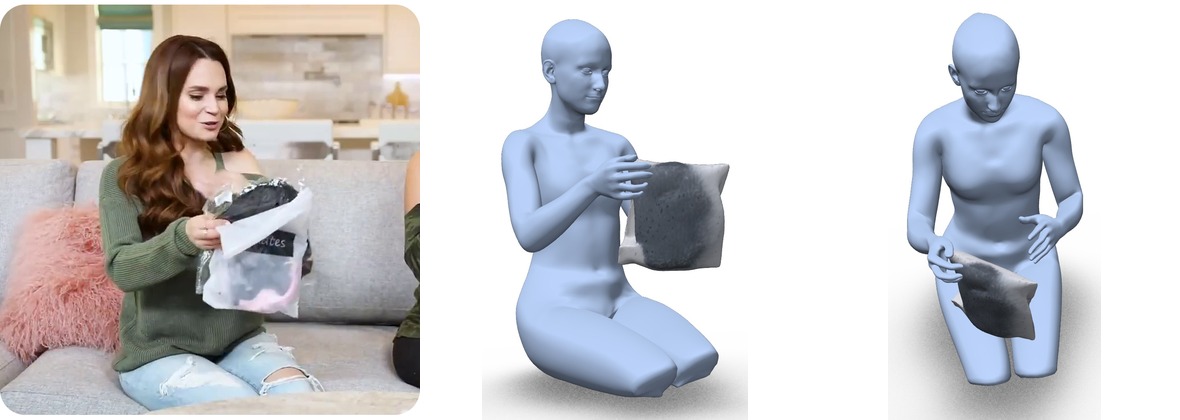}{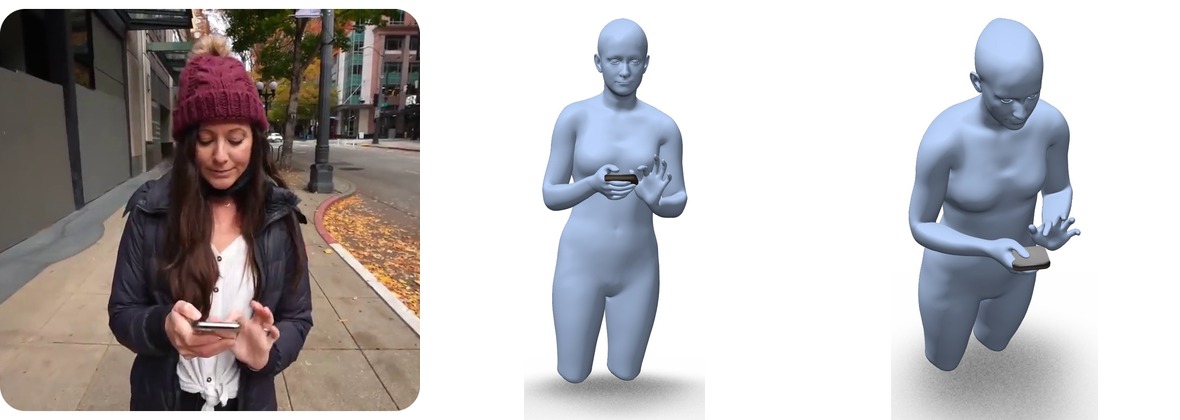}{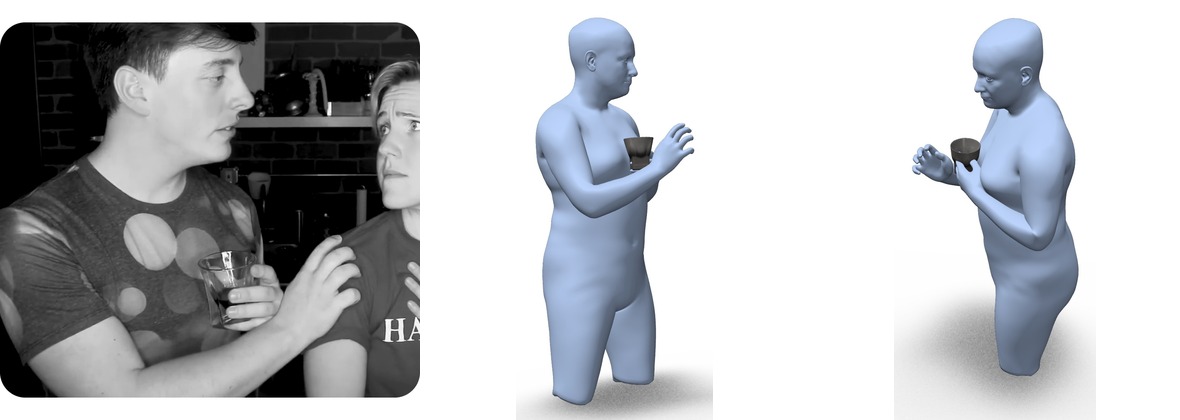}
    \dsrow{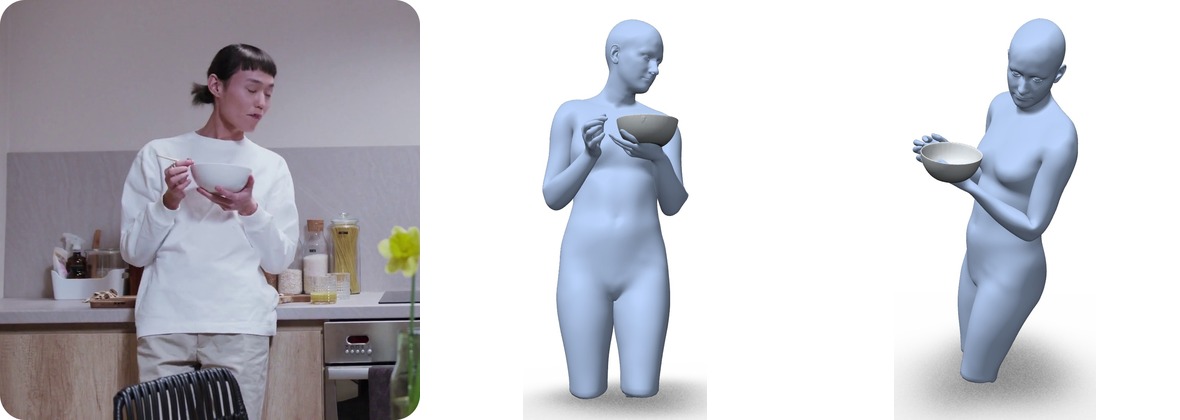}{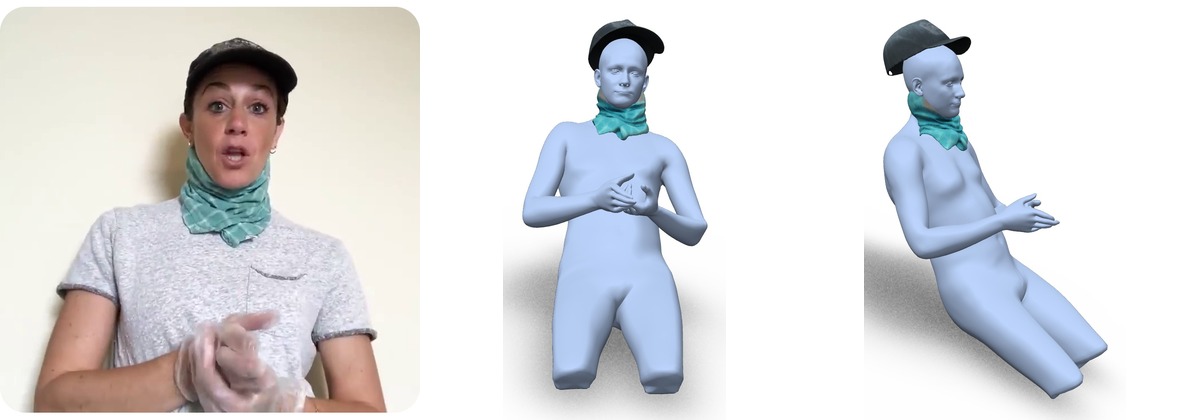}{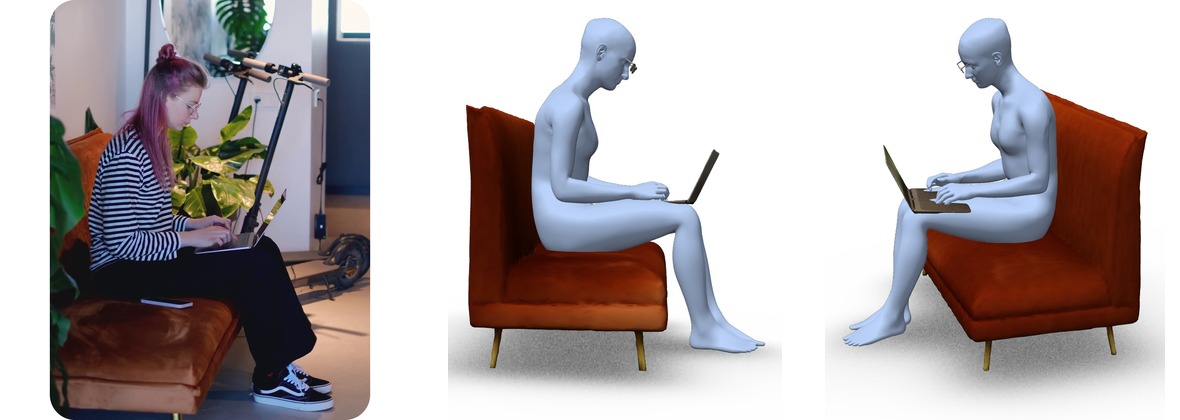}
    \dsrow{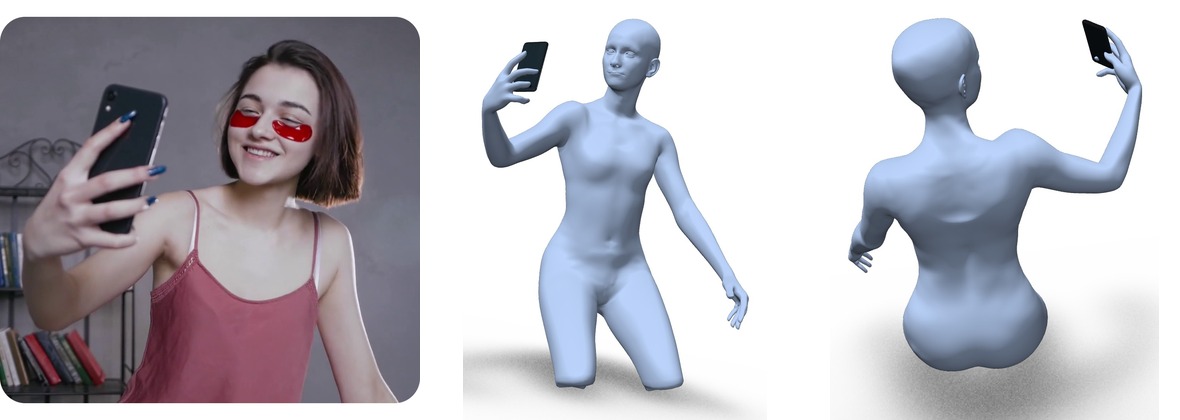}{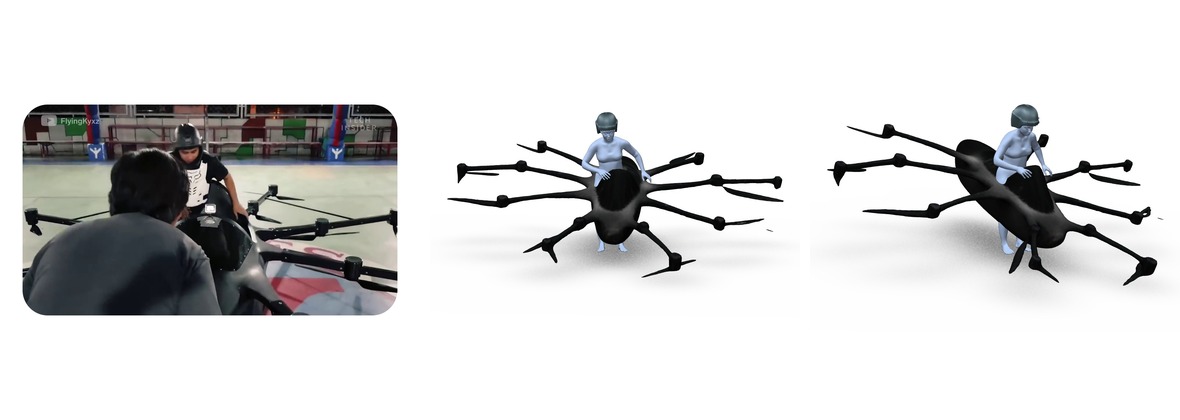}{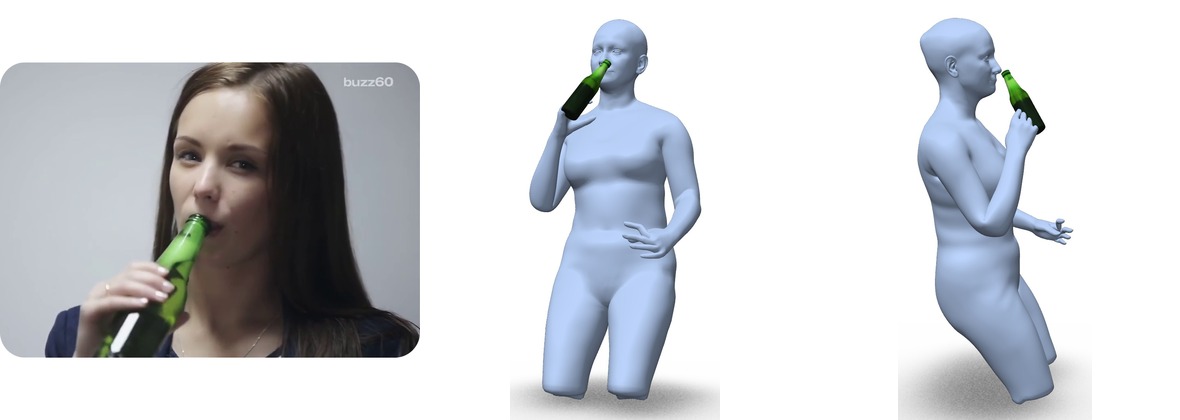}
    \dsrow{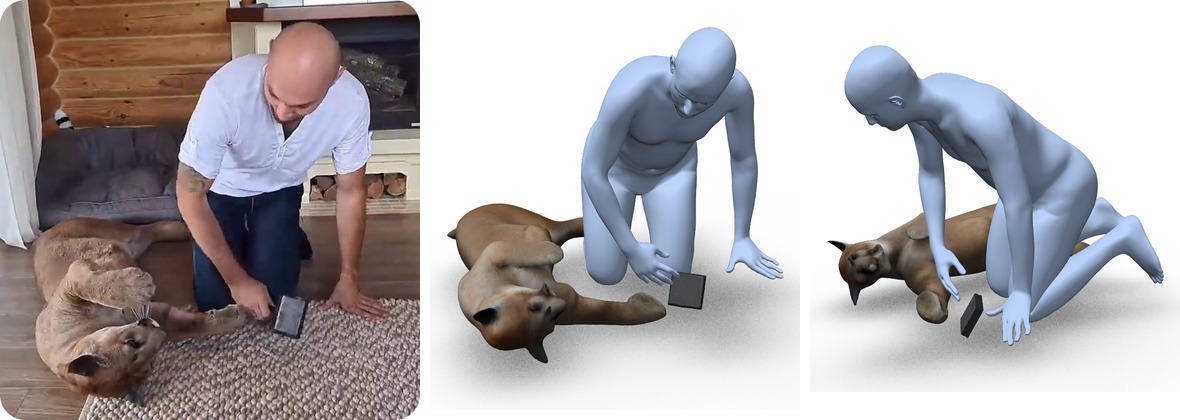}{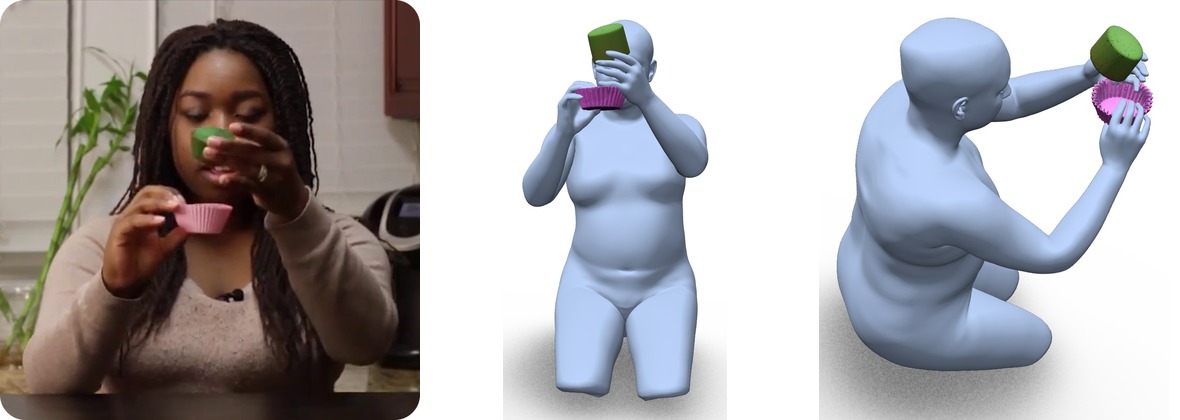}{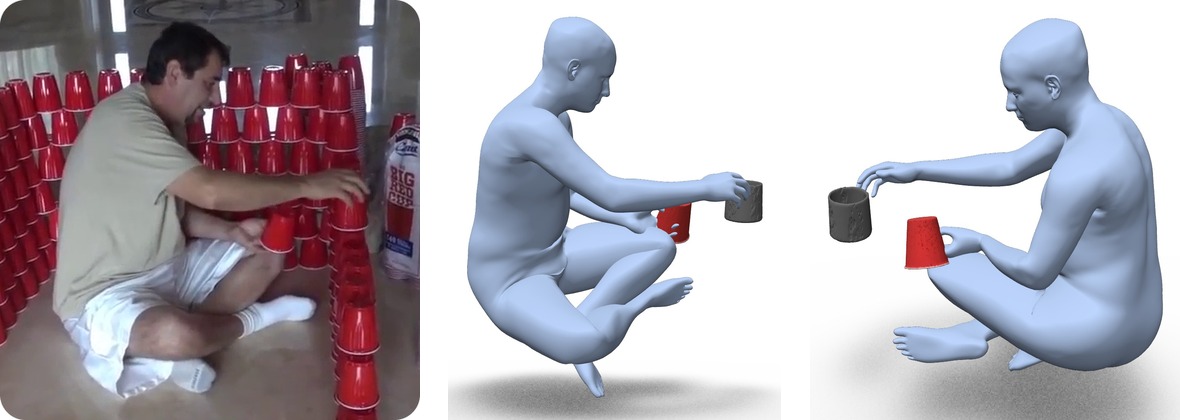}
    \dsrow{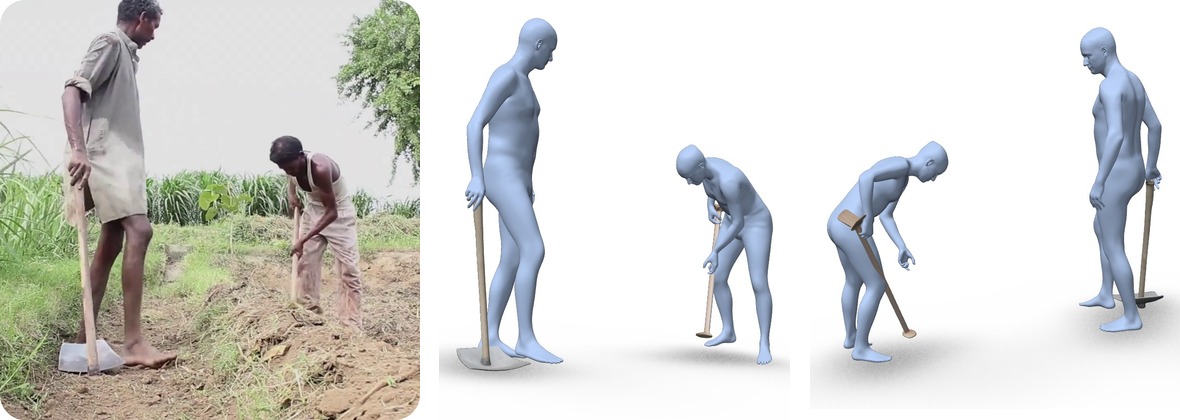}{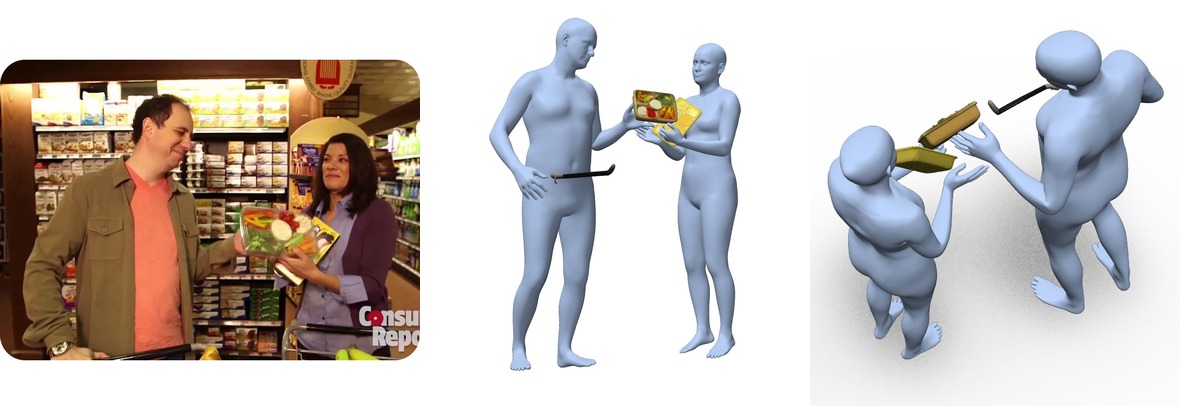}{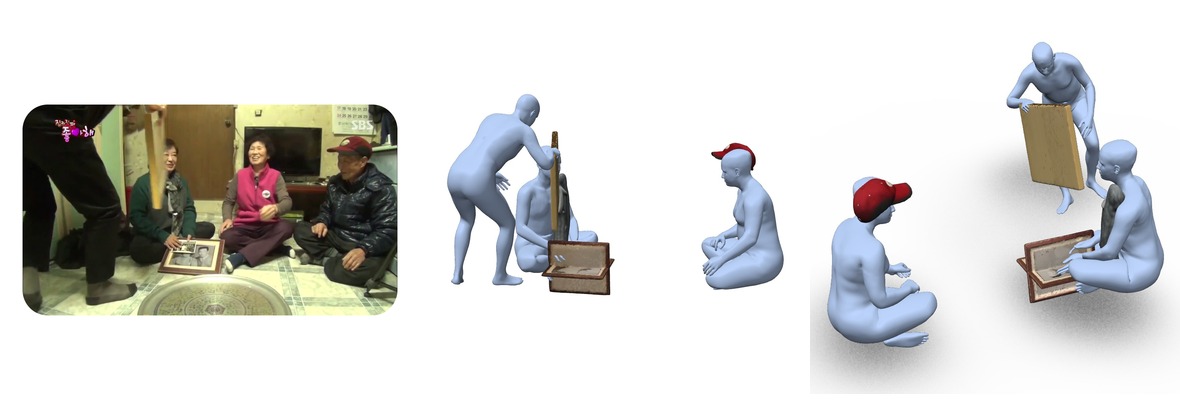}
    \dsrow{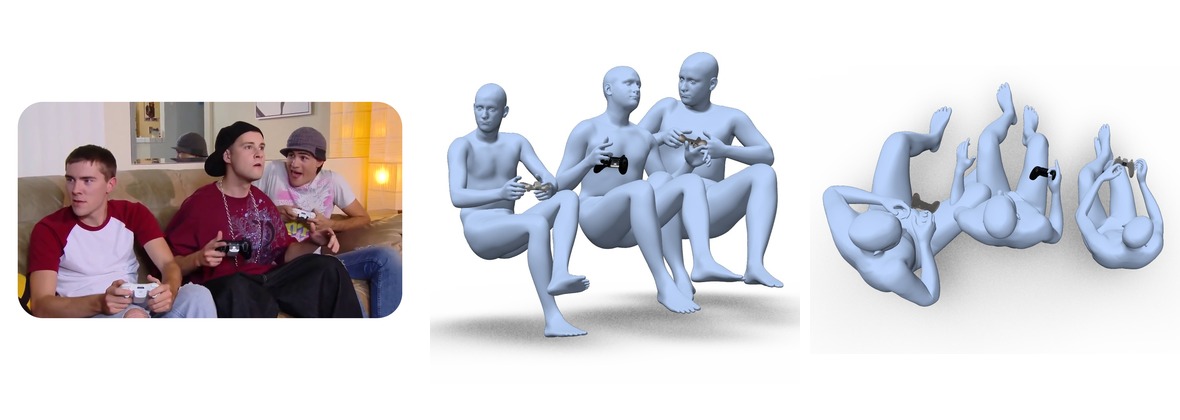}{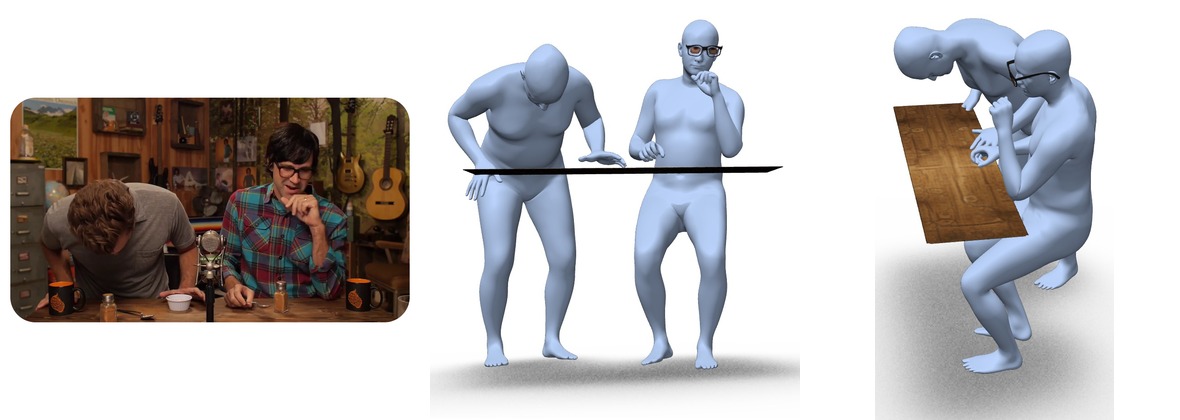}{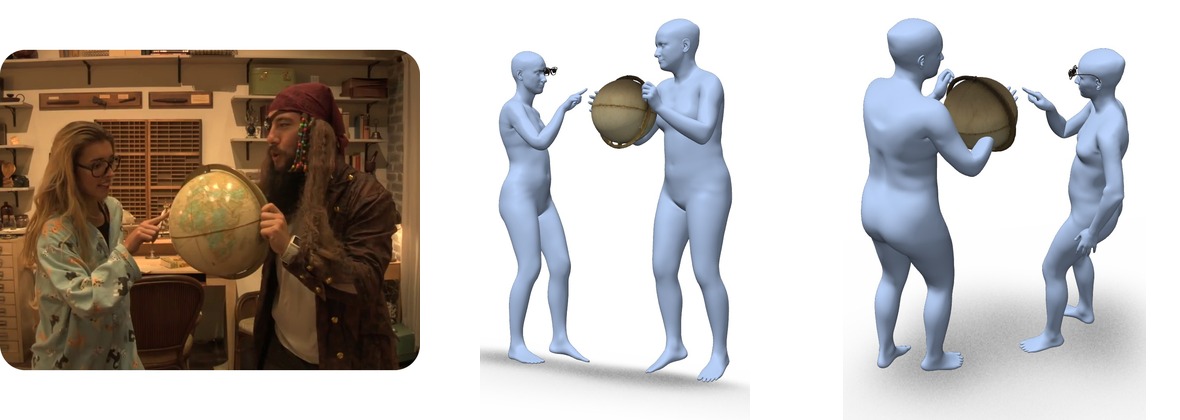}
    \dsrow{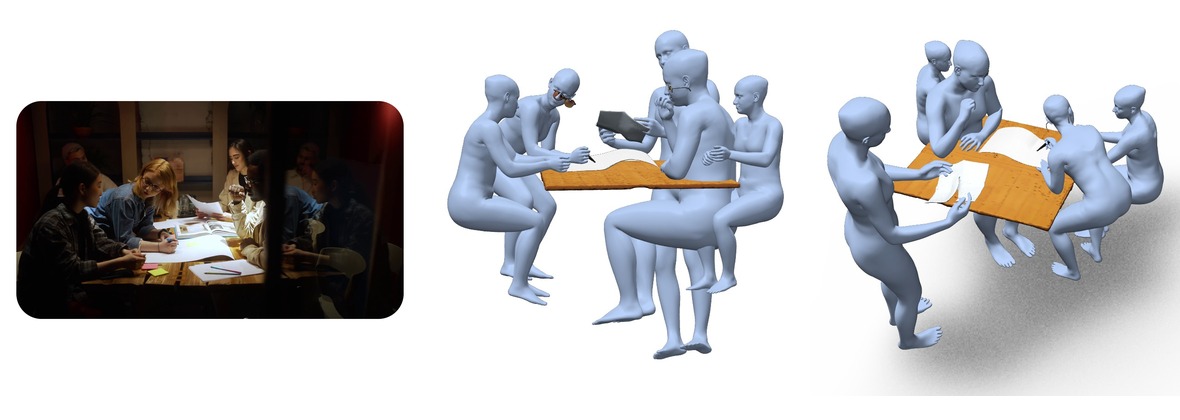}{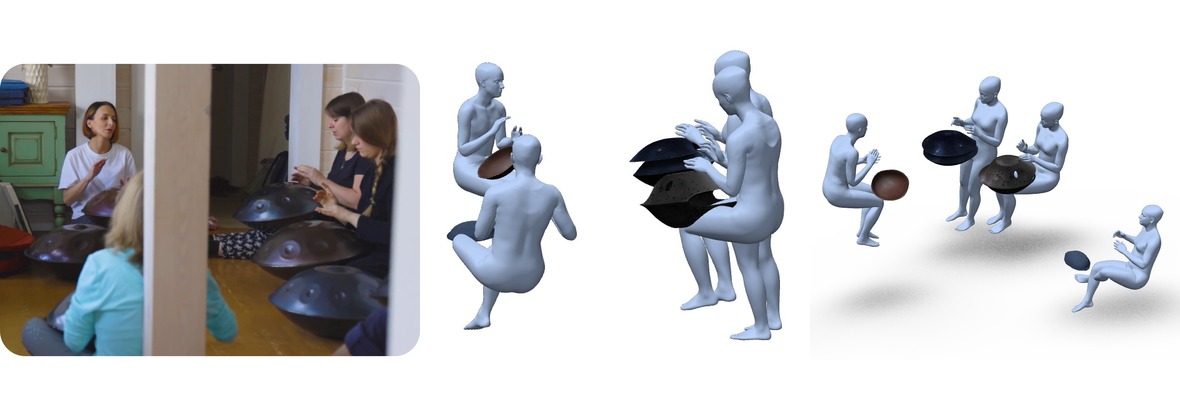}{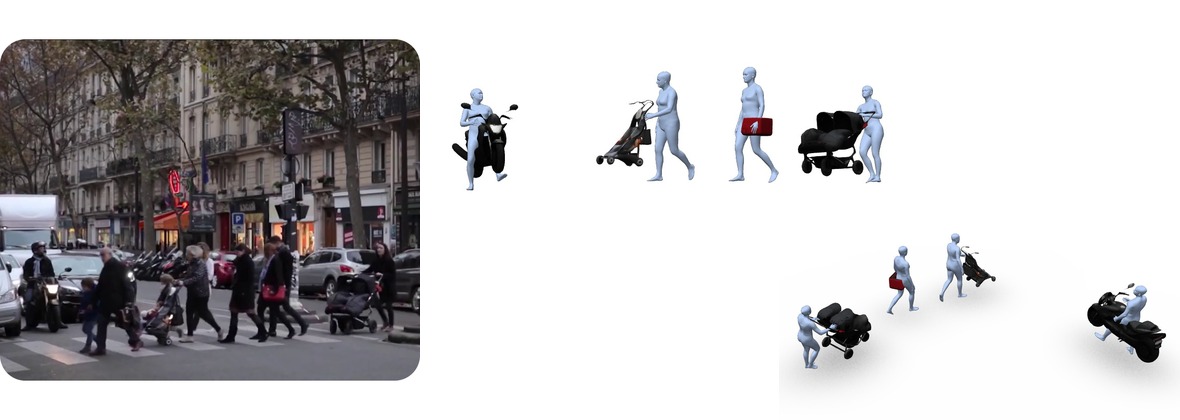}
    \dsrow{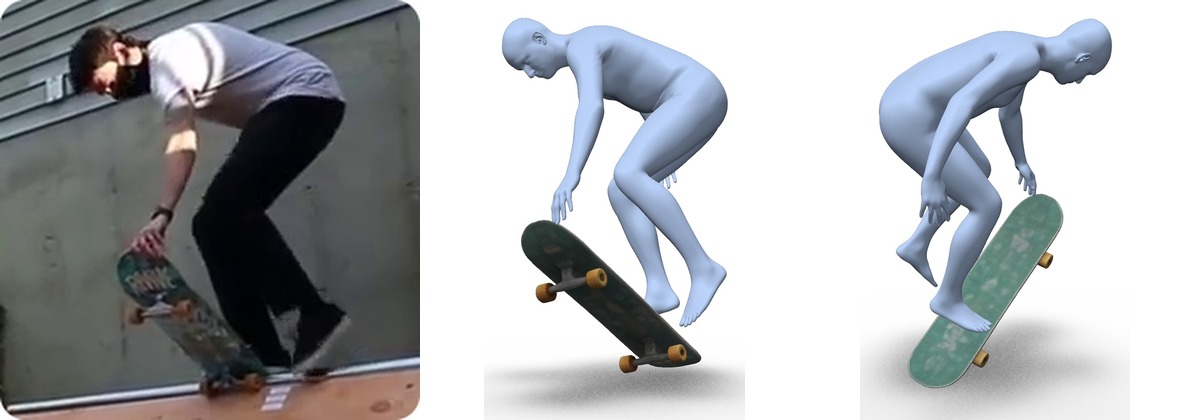}{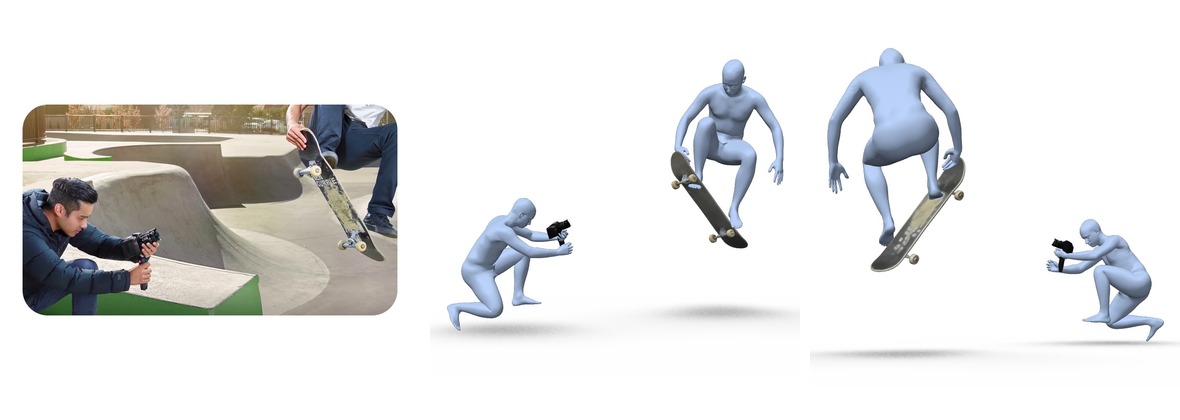}{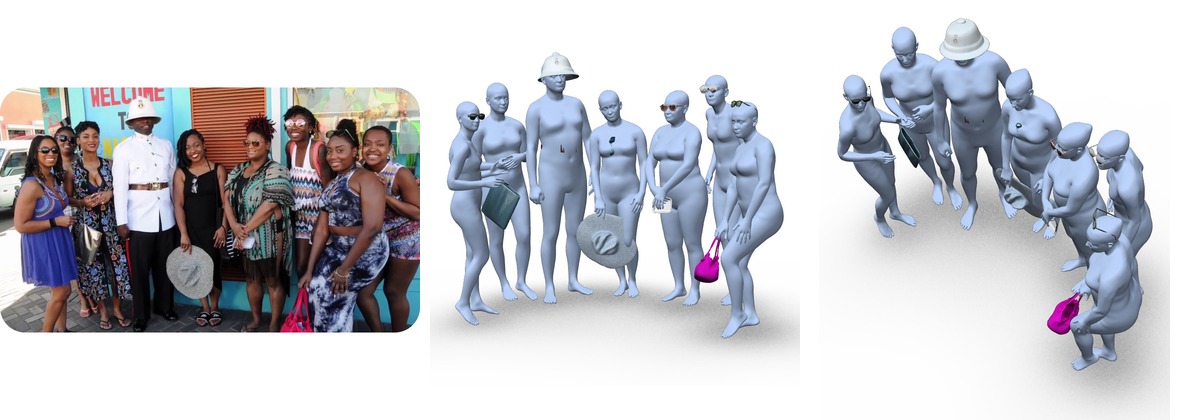}
    \caption{\textbf{Pseudo-labels of \oursdata}: input, pseudo-label from the camera, and pseudo-label from second view.}
    \label{fig:supp_dataset}
\end{figure*}

\subsection{Failure cases}
    \Cref{fig:supp_fail} shows failure cases of \ours, selected among the Open3DHOI test images with the highest object error.
    When a close-up image shows little of the human (middle left), the body can collapse and the object can float away from the hand.
    An unusually large object that is far from the human may be placed inconsistently with respect to it (top left).
    Rare poses and extreme camera angles can confuse the model (top center, bottom center).
    In the center example, a person standing next to a bicycle is placed as if riding it, which suggests a bias towards the more common interaction.
    When the human rests on a large object such as a bed or a bench, the two can interpenetrate (top right, bottom left), in line with the higher collision rate of large objects (\cref{ssec:supp_breakdowns}).
    Thin objects such as skateboards and surfboards are sometimes misplaced (bottom center, bottom right).
    Some errors on see-through objects such as tennis rackets (middle right) can be traced back to the pseudo-labels.
    There, the depth estimated through the strings can fall between the racket and the background (\cref{fig:supp_labelfail}, Depth row), and the model may inherit this displacement.

\fi

\end{document}